%% file: main.tex
\documentclass[10pt]{article}
\PassOptionsToPackage{table}{xcolor}
\usepackage[preprint]{tmlr}

\usepackage{amsfonts,amsmath}
\usepackage{xcolor}
\usepackage{graphicx}
\usepackage{booktabs,nicefrac}
\usepackage{microtype}
\usepackage{enumitem,array,multirow,makecell}
\usepackage{subcaption,wrapfig,float}
\usepackage{algorithm,algpseudocode}
\usepackage{hyperref}
\usepackage{url}

\newcommand{\releasedmark}{\raisebox{0.55ex}{\scalebox{0.65}{\normalsize\ensuremath{\dagger}}}}

\title{Aligning Flow Models with Pairwise Trajectory Optimization}

\author{%
  \begin{minipage}[t]{\linewidth}
    \centering\normalfont\fontfamily{ptm}\selectfont
    \scalebox{1.16}{%
      Zhenghe Zhao\textsuperscript{1}\hspace{0.75em}%
      Zhenyu Zhou\textsuperscript{1}\hspace{0.75em}%
      Jiawei Chen\textsuperscript{1}\hspace{0.75em}%
      Can W{}ang\textsuperscript{1}\hspace{0.75em}%
      Defang Chen\textsuperscript{2$\dagger$}}\\[2pt]
    \scalebox{1.12}{\textsuperscript{1}Zhejiang University\quad
    \textsuperscript{2}UC Berkeley}\\[2.4pt]
    \scalebox{0.94}{\ttfamily
      \{zhaozhenghe,zhyzhou,sleepyhunt,wcan\}@zju.edu.cn\quad
      defchern@berkeley.edu}
  \end{minipage}%
}
\definecolor{PTOCite}{HTML}{006A50}
\definecolor{PTOLink}{HTML}{204D9B}
\definecolor{PTOUrl}{HTML}{006589}
\hypersetup{
  pdftitle={Aligning Flow Models with Pairwise Trajectory Optimization},
  pdfauthor={Zhenghe Zhao, Zhenyu Zhou, Jiawei Chen, Can Wang, Defang Chen},
  colorlinks=true,
  citecolor=PTOCite,
  linkcolor=PTOLink,
  urlcolor=PTOUrl
}
\renewcommand{\headrulewidth}{0pt}

\begin{document}

\maketitle
\makeatletter
\begingroup
\long\def\@makefntext#1{\noindent#1}
\footnotetext{\raisebox{0.45ex}{\scalebox{0.62}{\normalsize$\dagger$}}Corresponding author.}
\endgroup
\makeatother
\input{Sections/abstract}
\input{Sections/introduction}

\input{Sections/related_work}

\input{Sections/preliminaries}

\input{Sections/method}
\input{Sections/experiments}
\input{Sections/conclusion}

\bibliographystyle{tmlr}
\bibliography{reference}

\clearpage
\appendix

\input{Sections/appendix}

\end{document}

%% file: Sections/abstract.tex
\begin{abstract}
\label{sec:abstract}
Group Relative Policy Optimization (GRPO) has emerged as a promising framework for aligning visual generative models with human preferences. Prior methods typically adapt GRPO to deterministic flow-based models by reformulating ODE sampling as a stochastic process, incurring substantial computational overhead. In this paper, we propose \textbf{Pairwise Trajectory Optimization (PTO)}, an ODE-native method inspired by GRPO that operates directly on deterministic sampling trajectories. For each prompt, PTO generates a group of correlated trajectories by perturbing a shared initial noise sample. After ranking the trajectories by their final rewards, PTO selects the middle-ranked trajectories as primaries for optimization and retains the others as fixed references. At selected denoising steps, the objective pushes each primary prediction toward reference states with above-average rewards and away from those with below-average rewards. On FLUX.1-dev, PTO achieves strong preference alignment and image quality with approximately 27 GPU-hours of training. PTO reaches DanceGRPO's peak smoothed HPS-v2.1 reward with an estimated \textbf{12\texttimes} speedup. Experiments with multiple reward objectives on FLUX.1-dev, Z-Image-Turbo, and SD3.5-Medium further demonstrate the applicability of PTO across backbones and reward settings. Code is available at \url{https://github.com/zju-pi/PTO}.
\end{abstract}

%% file: Sections/introduction.tex
\suppressfloats[t]
\begin{figure}[t]
    \centering
    \includegraphics[width=\linewidth]{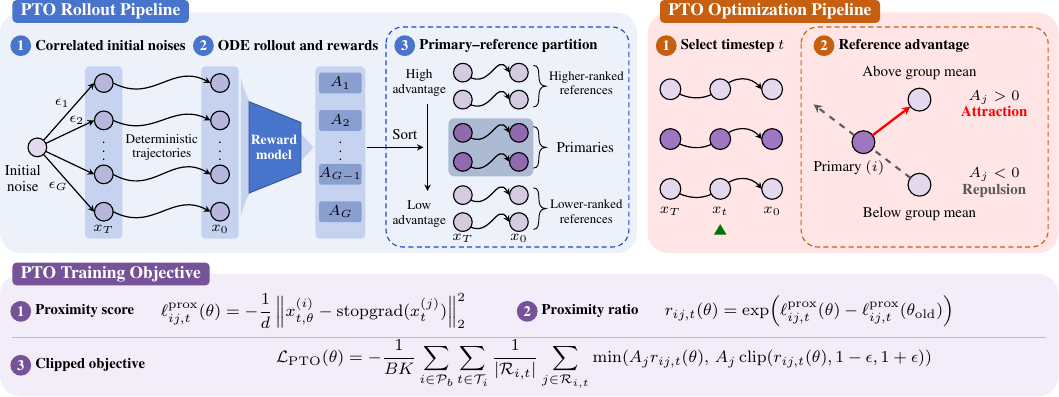}
    \caption{PTO ranks trajectories by their group-relative advantages and selects the middle ranks as primaries. At each selected step, references with positive advantages attract the primary prediction, while those with negative advantages repel it.}
    \label{fig:overview}
\end{figure}

\section{Introduction}
\label{sec:introduction}

While large-scale pre-training endows diffusion and flow-based models~\citep{ho2020denoising,rombach2022high,chen2024trajectory,flux2024,lipmanflow,rectified_flow} with strong generative priors, aligning their outputs with nuanced human preferences remains a significant challenge. Inspired by the success of Reinforcement Learning from Human Feedback (RLHF) in large language models~\citep{stiennon2020learning,ouyang2022training,rafailov2023direct}, recent efforts have extended post-training alignment to image and video generation tasks~\citep{videoalign,liu2024videodpo,wallace2024diffusion,xu2023imagereward}.
Among the emerging approaches, Group Relative Policy Optimization (GRPO)~\citep{shao2024deepseekmath} provides a framework for preference alignment by leveraging relative rewards among samples generated for the same prompt.

Despite its success, applying GRPO to modern flow-based models remains challenging due to the discrepancy between deterministic flow-based sampling and the stochastic nature of policy optimization in GRPO. To bridge this gap, existing methods~\citep{liu2025flow,xue2025dancegrpo} typically reformulate deterministic ordinary differential equation (ODE) sampling as a stochastic differential equation (SDE) process~\citep{albergo2023stochastic,domingo2024adjoint,song2020score}, thereby enabling the computation of policy ratios. While this reformulation facilitates policy optimization, it deviates from the native sampling dynamics of flow-based models by introducing stochasticity at individual denoising steps. Moreover, evaluating and optimizing stochastic transitions along each trajectory can incur substantial computational costs, especially for large-scale generative models.

Nevertheless, variations in the initial noise provide an alternative means of exploration under deterministic sampling. The resulting diversity of trajectories offers an opportunity to exploit inter-trajectory relationships for reward-based optimization. In this paper, we propose \textbf{Pairwise Trajectory Optimization (PTO)}, a reward-based optimization framework that operates directly on deterministic ODE trajectories (Figure~\ref{fig:overview}). 
Each rollout provides a sequence of intermediate states along with the reward of its final sample. Within each prompt group, we select the middle-ranked trajectories as primaries for optimization and retain the remaining trajectories as fixed references. For each primary--reference pair, we construct a proximity ratio by comparing the distances of the original and current primary predictions to the same reference state at each selected denoising step. 
By weighting this ratio with the group-relative advantage of the reference trajectory, PTO induces attraction toward reference states from trajectories with above-average rewards and repulsion from those with below-average rewards.

Our contributions are summarized as follows:
\begin{itemize}[leftmargin=15pt,topsep=3pt,itemsep=3pt,parsep=0pt,partopsep=0pt]
    \item We propose Pairwise Trajectory Optimization (PTO), an ODE-native framework that exploits the geometric relationships between deterministic trajectories generated from correlated initial noise to derive optimization signals from final reward feedback.
    \item We partition each rollout group into primary trajectories for optimization and fixed reference trajectories, and formulate a pairwise objective based on proximity ratios weighted by the reference advantages.
    \item On FLUX.1-dev, PTO achieves strong preference alignment in approximately 27 GPU-hours. Experiments on FLUX.1-dev, Z-Image-Turbo, and SD3.5-Medium further demonstrate its applicability across backbones and reward settings.
\end{itemize}

%% file: Sections/related_work.tex
\section{Related Work}
\label{sec:relatedwork}

\subsection{Reward-Based and Preference-Based Fine-Tuning for Diffusion Models}

Reward-based fine-tuning optimizes diffusion models using scalar rewards assigned to generated samples, often provided by reward models trained on human preference data, such as ImageReward~\citep{xu2023imagereward}. DDPO~\citep{black2024training} and DPOK~\citep{fan2023dpok} formulate denoising as a sequence of decisions and optimize the denoising policy using rewards evaluated on the final samples.

Preference-based methods instead optimize generative models using pairwise preference comparisons. Diffusion-DPO~\citep{wallace2024diffusion} adapts DPO~\citep{rafailov2023direct} to diffusion models using offline preference data. D3PO~\citep{yang2024using} fine-tunes denoising policies using pairwise feedback. SPO~\citep{liang2025aesthetic} performs preference optimization at individual denoising steps by ranking sampled candidates with a step-aware preference model. Pairwise preference optimization has also been applied to video generation~\citep{furuta2024improving,videoalign,liu2024videodpo,zhang2024onlinevpo}.  In contrast to offline preference learning, online alignment methods construct training signals from samples generated by the current policy, allowing the optimization to adapt to its evolving output distribution.

\subsection{GRPO-Based Post-Training for Visual Generation}

GRPO~\citep{shao2024deepseekmath} adopts a PPO-style clipped objective~\citep{ppo} and estimates advantages from relative rewards within each prompt group. DanceGRPO~\citep{xue2025dancegrpo} and Flow-GRPO~\citep{liu2025flow} pioneered the extension of this paradigm to visual generation by reformulating deterministic ODE sampling as an SDE process, thereby enabling a tractable policy-ratio computation for both diffusion and flow-based models.

Subsequent studies have explored various strategies to improve the efficiency and stability of GRPO-based post-training. TempFlowGRPO~\citep{he2025tempflow} and GRPO-Guard~\citep{wang2025grpo} employ noise-aware weighting to modulate optimization across denoising steps, prioritizing exploration in the early stages while maintaining stability in the later stages. Other works~\citep{deng2026densegrpo,savani2026stepwise} address stepwise credit assignment by deriving dense rewards from incremental reward improvements. MixGRPO~\citep{li2025mixgrpo} adopts a hybrid ODE-SDE sampling strategy to improve efficiency, while Granular-GRPO~\citep{zhou2025g2rpo} explores finer-grained reward propagation. BranchGRPO~\citep{li2025branchgrpo} and TreeGRPO~\citep{ding2025treegrpo} leverage tree-structured branching rollouts to facilitate denser reward fusion.

Among methods that retain deterministic ODE sampling, DGPO~\citep{luo2026dgpo} groups the final images by reward and models preferences between groups with a Bradley--Terry objective. At intermediate denoising steps, NeighborGRPO~\citep{he2025neighbor} normalizes proximity scores across candidates for a given anchor.

%% file: Sections/preliminaries.tex
\section{Preliminaries}
\label{sec:preliminary}
\textbf{Flow Matching.}
Let $x_0 \sim X_0$ denote a data sample and $x_1 \sim X_1$ denote a noise sample. Flow matching defines the noised sample at time $t\in[0,1]$ as $x_t=(1-t)x_0+t x_1$~\citep{lipmanflow,rectified_flow}. A velocity model $v_\theta(x_t,t)$ is trained by minimizing the regression objective
\begin{equation}
\mathcal{L}(\theta)
=
\mathbb{E}_{t,\,x_0\sim X_0,\,x_1\sim X_1}
\big[
\|v-v_\theta(x_t,t)\|_2^2
\big],
\end{equation}
where the target velocity is $v=x_1-x_0$. At inference time, samples are generated by integrating the ODE defined by the learned velocity field $v_\theta(x_t,t)$ from $t=1$ to $t=0$. In the rest of the paper, we denote the discretized sampling trajectory by $\{x_T,\ldots,x_0\}$, where $T$ is the number of sampling steps, $x_T$ is the initial noise, and $x_0$ is the generated sample.

\textbf{GRPO Objective.}
Flow-based GRPO optimizes a policy using group-relative advantages computed
from multiple rollouts under the same prompt~\citep{liu2025flow,xue2025dancegrpo}.
Given a prompt $c$, the old policy samples a group of trajectories
$\mathcal{G}(c)=\{\tau^{(i)}\}_{i=1}^{G}$, where
$\tau^{(i)}=\{x_T^{(i)},x_{T-1}^{(i)},\ldots,x_0^{(i)}\}$ and $G$ is the group
size. Each trajectory is assigned a terminal reward $R_i=R(x_0^{(i)},c)$, and
its group-normalized advantage is computed as
\begin{equation}
A_i
=
\frac{
R_i-\mathrm{mean}\left(\{R_j\}_{j=1}^{G}\right)
}{
\mathrm{std}\left(\{R_j\}_{j=1}^{G}\right)
}.
\label{eq:grpo_adv}
\end{equation}
The GRPO objective without KL regularization against a reference policy is defined as
\begin{equation}
\mathcal{J}_{\mathrm{GRPO}}(\theta)
=
\mathbb{E}_{c,\{\tau^{(i)}\}_{i=1}^{G}\sim \theta_{\mathrm{old}}}
\left[
\frac{1}{G}\sum_{i=1}^{G}
\frac{1}{T}\sum_{t=1}^{T}
\min\left(
r_t^{(i)}(\theta) A_i,\;
\mathrm{clip}\big(r_t^{(i)}(\theta),1-\epsilon,1+\epsilon\big)A_i
\right)
\right],
\label{eq:grpo_obj}
\end{equation}
where $\epsilon$ denotes the clipping range, and the policy ratio for each
trajectory $i$ and timestep $t$ is defined as
\begin{equation}
r_t^{(i)}(\theta)
=
\frac{
p_\theta(x_{t-1}^{(i)}\mid x_t^{(i)},c)
}{
p_{\theta_{\mathrm{old}}}(x_{t-1}^{(i)}\mid x_t^{(i)},c)
}.
\label{eq:grpo_ratio}
\end{equation}

\textbf{SDE-Based Sampling for GRPO.}
The key advantage of GRPO is that it only requires relative reward comparisons within a prompt-conditioned group, making it well-suited for preference optimization~\citep{shao2024deepseekmath}. However, deterministic flow-based sampling does not naturally yield the probability ratio in Eq.~\eqref{eq:grpo_ratio}. Existing methods, such as DanceGRPO~\citep{xue2025dancegrpo} and Flow-GRPO~\citep{liu2025flow}, reformulate ODE sampling as SDE sampling to enable tractable policy ratio computation. Under this stochastic formulation, each denoising transition follows a conditional Gaussian distribution, with $\mu_\theta(x_t,t,c)$ denoting the model-predicted mean and $s_t$ the transition standard deviation~\citep{he2025neighbor,wang2025grpo}.

The policy ratio in Eq.~\eqref{eq:grpo_ratio} can then be computed using the corresponding Gaussian log-probability, which consists of a variance-scaled negative squared distance and a $t$-dependent constant $C_t$:
\begin{equation}
\log p_\theta(x_{t-1}\mid x_t,c)
=
-\frac{
\|x_{t-1}-\mu_\theta(x_t,t,c)\|_2^2
}{
2s_t^2
}
-C_t.
\label{eq:sde_logprob}
\end{equation}

%% file: Sections/method.tex
\begin{figure}[!t]
    \centering
    \includegraphics[width=0.88\textwidth]{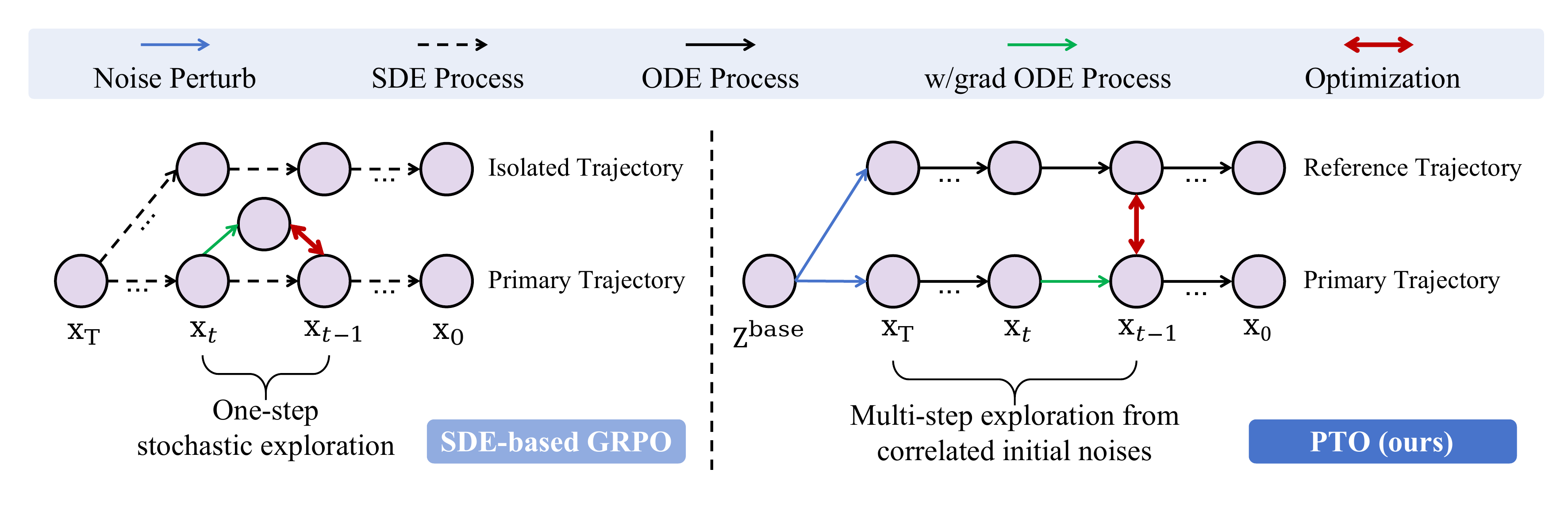}
    \caption{In SDE-based GRPO (left), the red arrow compares the predicted mean with the next state sampled on the same trajectory. In PTO (right), it compares the primary prediction with a reference state at the same denoising step on another trajectory. The green arrow marks the primary step through which gradients pass.}
    \label{fig:compare}
\end{figure}

\section{Pairwise Trajectory Optimization (PTO)}
\label{sec:method}

\paragraph{From transition likelihoods to trajectory comparisons.}

In SDE-based GRPO, the rollout policy samples $x_{t-1}$ around its predicted mean $\mu_{\rm old}$ at $x_t$ (Figure~\ref{fig:compare}, left). Let $\mu_\theta$ be the current prediction at the same input. With a shared variance $s_t^2$, Eq.~\eqref{eq:sde_logprob} gives
\[
\log\frac{p_\theta(x_{t-1}\mid x_t,c)}
{p_{\theta_{\rm old}}(x_{t-1}\mid x_t,c)}
=\frac{\|\mu_{\rm old}-x_{t-1}\|_2^2 - \|\mu_\theta-x_{t-1}\|_2^2}{2s_t^2}.
\]
The two policies thus compare their predictions with the same sampled state. The noise injected at this step displaces that state from $\mu_{\rm old}$, giving the update a direction even when $\mu_\theta=\mu_{\rm old}$.

Under deterministic ODE sampling, the next state coincides with the rollout prediction, leaving no such displacement. However, varying the initial noise still produces distinct trajectories for the same prompt. PTO exploits these differences by comparing states from different trajectories at the same denoising step (Figure~\ref{fig:compare}, right).

For each primary--reference pair, let $x$ and $y$ denote the original and current primary predictions given the same input, and $z$ the reference state. We define the proximity score as the negative mean squared distance $\ell(y,z)=-\|y-z\|_2^2/d$, where $d$ is the latent dimension. The corresponding proximity ratio is given by
\[
r(y)=\frac{\exp(\ell(y,z))}{\exp(\ell(x,z))}
=\exp\!\left(\frac{\|x-z\|_2^2-\|y-z\|_2^2}{d}\right).
\]
The proximity ratio exceeds one when the primary prediction moves closer to the reference state and falls below one when it moves away. In SDE-based GRPO, the sampled next state and the advantage come from the same trajectory. Following the same principle, we weight the proximity ratio by the advantage $A_j$ of the reference trajectory that provides $z$. At $y=x$, the resulting gradient is
\[
\left.\nabla_y\big[A_j\,r(y)\big]\right|_{y=x}
=\frac{2A_j}{d}(z-x).
\]
Thus, the objective encourages each primary prediction to move toward reference states from trajectories with above-average rewards and away from those with below-average rewards.

\paragraph{Constructing the trajectory group.}
Under deterministic ODE sampling, identical initial noise yields identical trajectories for the same prompt, while independent noise samples can produce images that differ in both composition and appearance. To control the initial separation between trajectories, we perturb a shared noise sample $z^{\mathrm{base}}$. For each prompt $c$, we draw $z^{\mathrm{base}}$ and $G$ perturbations $\epsilon^{(1)},\ldots,\epsilon^{(G)}$ independently from the standard Gaussian distribution and set
\begin{equation}
x_T^{(i)}
=
\sqrt{1-\alpha^2}\, z^{\mathrm{base}}
+
\alpha \epsilon^{(i)},
\qquad
z^{\mathrm{base}}, \epsilon^{(i)} \sim \mathcal{N}(0,I),
\label{eq:correlated_noise}
\end{equation}
where $\alpha\in[0,1]$ controls the perturbation strength. Since the shared noise cancels in the difference between two initial states, their expected squared distance per dimension is $2\alpha^2$. This allows us to adjust the separation between trajectories while preserving the standard Gaussian distribution of each initial state. Starting from these initial states, we generate a group of trajectories through deterministic ODE sampling and compute their group-relative advantages from the final rewards using Eq.~\eqref{eq:grpo_adv}.

\paragraph{Primary--Reference partition.}
To reduce the computational cost, we partition each rollout group into primary trajectories and fixed reference trajectories. We can then compare each primary prediction with multiple reference states while backpropagating only through the primaries. For a fixed displacement $z-x$, the gradient magnitude at $y=x$ is proportional to $|A_j|$. We therefore reserve both ends of the reward ranking for references and select middle-ranked trajectories as primaries. For each prompt $c$, we rank the trajectories in ascending order of their group-relative advantages. Let $\pi(k)$ denote the index of the trajectory at rank $k$. We select the middle $2m$ trajectories as primaries,
\begin{equation}
\mathcal{P}(c)
=\left\{\pi(k):
\left\lfloor G/2\right\rfloor-m < k \leq \left\lfloor G/2\right\rfloor+m
\right\},
\label{eq:primary_set}
\end{equation}
where $2m<G$ and $\mathcal{R}(c)=\{1,\ldots,G\}\setminus\mathcal{P}(c)$ denotes the reference set. In practice, we select the middle third of each rollout group ($2m=G/3$), leaving an equal number of higher- and lower-ranked trajectories as references.

\paragraph{Pairwise proximity score and ratio.}
For each primary--reference pair, we evaluate the proximity of the original and current primary predictions to the same reference state. At step $t$, we use the current model to recompute the primary prediction from the preceding state $x_{t+1}^{(i)}$ saved during the rollout under $\theta_{\mathrm{old}}$. For multistep solvers, we also reuse the corresponding solver history. For Euler sampling, this yields
\begin{equation}
x_{t,\theta}^{(i)}
=x_{t+1}^{(i)}+(\sigma_t-\sigma_{t+1})
v_\theta(x_{t+1}^{(i)},\sigma_{t+1},c),
\label{eq:one_step_replay}
\end{equation}
where $\sigma_t$ denotes the noise level at step $t$. By reusing the intermediate states from the original rollout, we only need to backpropagate through the selected denoising step. Applying the proximity score introduced above to the current prediction $x_{t,\theta}^{(i)}$ and the cached reference state $x_t^{(j)}$ at the same noise level gives
\begin{equation}
\ell_{ij,t}^{\mathrm{prox}}(\theta)
=
-\frac{1}{d}\left\|
x_{t,\theta}^{(i)}
-
x_t^{(j)}
\right\|_2^2.
\label{eq:pairwise_prox}
\end{equation}
For primary $i$ and reference $j$ at step $t$, the proximity ratio becomes
\begin{equation}
r_{ij,t}(\theta)
=\exp\!\left(\ell_{ij,t}^{\mathrm{prox}}(\theta)
            -\ell_{ij,t}^{\mathrm{prox}}(\theta_{\mathrm{old}})\right).
\label{eq:prox_exp_ratio}
\end{equation}
The original and current proximity scores are computed using $x_t^{(i)}$ and $x_{t,\theta}^{(i)}$, respectively.

\paragraph{Pairwise preference objective.}
We weight each proximity ratio by the group-relative advantage of the reference trajectory. Following GRPO, we apply clipping to each pairwise ratio to limit the incentive for large changes in proximity over successive updates on the same rollout batch. To limit the cost of backpropagation, we sample a subset of denoising steps for each primary trajectory. In our main setting, we independently sample $K=\lfloor\tau(T-1)\rfloor$ transitions for each primary $i$, uniformly and without replacement from the first $T-1$ rollout transitions. We denote the corresponding destination indices by $\mathcal T_i$ and average the objective terms over the selected steps and their eligible references.

For each prompt, we divide the $2m$ primaries into two blocks of size $B=m$ in their original sampling order. At each of the two optimizer steps $b$, we use the corresponding block $\mathcal P_b$ from each prompt, keeping the rollout states and advantages fixed. Let $\mathcal R_{i,t}$ denote the set of eligible references for primary $i$ at step $t$ from the same prompt group (Appendix~\ref{app:appendix_implementation}). With $r=r_{ij,t}(\theta)$ and $\bar r=\mathrm{clip}(r,1-\epsilon,1+\epsilon)$, the loss for block $b$ of a given prompt is defined as
\begin{equation}
\mathcal L_{\mathrm{PTO}}(\theta)
= -\frac{1}{BK}\sum_{i\in\mathcal P_b}\sum_{t\in\mathcal T_i}
\frac{1}{|\mathcal R_{i,t}|}
\sum_{j\in\mathcal R_{i,t}}\min\!\left(A_j r,\,A_j\bar r\right) .
\label{eq:pairgrpo_final}
\end{equation}

For a primary trajectory $i$ at step $t$, let $\bar A$ and $\bar z$ denote the means of $A_j$ and $z_j$ over the $N=|\mathcal R_{i,t}|>0$ eligible references. When the current prediction $y$ coincides with the original prediction $x$, the negative gradient of Eq.~\eqref{eq:pairgrpo_final} with respect to $y$ is proportional to
\[
\frac{1}{N}\sum_{j\in\mathcal R_{i,t}} A_j(z_j-x)
=\frac{1}{N}\sum_{j\in\mathcal R_{i,t}}(A_j-\bar A)(z_j-\bar z)
+\bar A(\bar z-x).
\]
For a fixed set of references, only the empirical covariance term depends on which advantage is paired with each reference state. As the reference states evolve during denoising, their covariance with the same terminal advantages can give rise to different gradient directions.

Figure~\ref{fig:overview} illustrates the workflow, and Algorithm~\ref{alg:pairgrpo} summarizes one rollout iteration for a single prompt group in the main FLUX.1-dev setting. The update schedules for the other backbones are detailed in Appendix~\ref{app:appendix_implementation}.

\begin{algorithm}[H]
\caption{PTO update for one prompt group}
\label{alg:pairgrpo}
\small
\begin{algorithmic}[1]
\Require Prompt set $\mathcal D$, parameters $\theta$, group size $G$, primary count $2m$
\Require Rollout length $T$, transition sampling fraction $\tau$
\State Set $\theta_{\mathrm{old}} \gets \theta$ and sample $c\sim\mathcal D$
\State Draw $G$ correlated initial noises using Eq.~\eqref{eq:correlated_noise}
\State Roll out under $\theta_{\mathrm{old}}$ without gradients and cache the states $\{x_t^{(i)}\}$ and any required solver history
\State Score terminal samples and compute group-relative advantages via Eq.~\eqref{eq:grpo_adv}
\State Form $\mathcal P(c)$ via Eq.~\eqref{eq:primary_set} and let the remaining trajectories be references
\State For each primary $i$, sample $K=\lfloor\tau(T-1)\rfloor$ distinct indices $\mathcal T_i$ from $\{1,\ldots,T-1\}$
\For{each of the two blocks $\mathcal P_b$ of $B=m$ primaries in their original sampling order}
    \State Reset accumulated gradients
    \For{each $i\in\mathcal P_b$ and $t\in\mathcal T_i$}
        \State Recompute the primary state $x_{t,\theta}^{(i)}$ under the current model from $x_{t+1}^{(i)}$
        \State Compute pairwise ratios via Eq.~\eqref{eq:prox_exp_ratio}
        \State Accumulate the $(i,t)$ contribution to the gradient of the clipped loss $\mathcal L_{\mathrm{PTO}}$ in Eq.~\eqref{eq:pairgrpo_final}
    \EndFor
    \State Clip the accumulated gradient norm and take one optimizer step
\EndFor
\end{algorithmic}
\end{algorithm}

%% file: Sections/experiments.tex
\begingroup
\setlength{\intextsep}{7pt plus 1pt minus 2pt}
\setlength{\textfloatsep}{8pt plus 2pt minus 2pt}
\captionsetup[table]{skip=4pt,font=small}
\captionsetup[figure]{skip=4pt,font=small}
\section{Experiments}
\label{sec:experiment}
\subsection{Experimental Setup}

\paragraph{Datasets, Backbone, and Baselines.} We use FLUX.1-dev, a widely adopted flow-based model, as the backbone for all main experiments. We adapt the baselines to a unified low-resource protocol while retaining their respective rollout structures. We use HPDv2 prompts~\citep{wu2023humanv2} for both preference-alignment training and evaluation, with HPS-v2.1 as the optimization target in the main comparison. To focus on low-resource preference optimization, we use only 1{,}200 prompt instances for training and the same 1{,}000 prompts for evaluation across all four methods. We compare PTO with representative GRPO-based methods for visual generation, including DanceGRPO~\citep{xue2025dancegrpo}, GranularGRPO~\citep{zhou2025g2rpo}, and BranchGRPO~\citep{li2025branchgrpo}.

\paragraph{Training Settings.} We train each configuration once. For the main FLUX.1-dev comparison (Table~\ref{tab:main_result}), we train each method on four NVIDIA A100 GPUs for 300 rollout iterations with four prompts per iteration. Both training rollouts and evaluation sampling use eight steps. For each prompt, PTO samples $G=12$ trajectories with noise perturbation strength $\alpha=0.3$ and selects the middle four by reward. We take two optimizer steps per rollout batch, each using two primaries per prompt ($B=2$). For each primary, we sample four of the first seven transitions ($\tau=0.6$) and use a clipping range of $\epsilon=10^{-4}$ in Eq.~\eqref{eq:pairgrpo_final}. Appendices~\ref{app:appendix_implementation} and~\ref{app:qualitative_appendix} provide implementation details and additional qualitative results, respectively.

For joint training on FLUX.1-dev, we again train for 300 rollout iterations and evaluate with eight sampling steps. On Z-Image-Turbo and SD3.5-Medium, we compare PTO with Flow-GRPO~\citep{liu2025flow} and DGPO. Each method uses 48 prompts and two optimizer steps per rollout iteration. On Z-Image-Turbo, we sample 12 images per prompt for 50 iterations. We evaluate all three methods at $1024\times1024$ with nine sampling steps and no classifier-free guidance. On SD3.5-Medium, we sample 24 images per prompt for 40 iterations. We train PTO and DGPO on the same 25-step DPM-Solver++ (2M) schedule with a flow shift of 3 and a guidance scale of 1. We evaluate all three methods with 40 Euler steps at guidance scale 4.5.

\paragraph{Evaluation Metrics.} We evaluate both training efficiency and generation quality. We report average per-iteration wall-clock time and GPU-hours as efficiency metrics, computing GPU-hours from the number of GPUs, iterations, and average iteration time. For generation quality and preference alignment, we report HPS-v2.1, PickScore~\citep{kirstain2023pick}, and ImageReward~\citep{xu2023imagereward}. We also report LAION \mbox{Aesthetic} Score~\citep{schuhmann2022laion} and UniReward~\citep{wang2025unified} for perceptual quality and \mbox{CLIPScore} for image--text alignment. In the main comparison, only HPS-v2.1 is used for optimization. Higher scores indicate better performance, while lower wall-clock time and \mbox{fewer GPU-hours indicate better efficiency}.

\input{Figure/fig1}
\subsection{Main Results}
Table~\ref{tab:main_result} compares PTO with FLUX.1-dev and recent GRPO-based baselines in terms of both generation quality and training efficiency. Under the same low-resource setting, PTO achieves the best HPS-v2.1, ImageReward, Aesthetic, and UniReward scores, while remaining among the most efficient methods in terms of iteration time and GPU-hours. Early in training, PTO's HPS-v2.1 reward rises faster than that of the three baselines (Figure~\ref{fig:Loss}). These results suggest that optimizing HPS-v2.1 alone also improves generation quality as measured by other preference and aesthetic metrics.

\begin{table}[!htbp]
\centering
\caption{
\textbf{Quantitative Results.} We train each method on FLUX.1-dev for 300 rollout iterations on four GPUs. \textbf{Bold} and \underline{underlining} mark first and second place, respectively.
}
\label{tab:main_result}
\small
\renewcommand{\arraystretch}{1.0}
\setlength{\tabcolsep}{2pt}
\resizebox{\linewidth}{!}{%
\begin{tabular}{@{}lrrrrrrrr@{}}
\toprule
& \multicolumn{2}{c}{Training cost $\downarrow$} & \multicolumn{6}{c}{Evaluation scores $\uparrow$} \\
\cmidrule(lr){2-3}\cmidrule(l){4-9}
Method & Sec./iter. & GPU-hours & HPS-v2.1 & PickScore & ImageReward & Aesthetic & CLIPScore & UniReward \\
\midrule
FLUX.1-dev~\citep{flux2024}
& -- &  -- & 0.293 & 22.67 & 1.062 & 6.311 & \textbf{32.45} & 3.530 \\
DanceGRPO~\citep{xue2025dancegrpo}
& \underline{130} & \underline{43.3}  & 0.348 & 23.12 & 1.234 & 6.472 & 30.49 & 3.486 \\
GranularGRPO~\citep{zhou2025g2rpo}
& 240 & 80.0  & \underline{0.361} & \textbf{23.30} & \underline{1.372} & \underline{6.782} & \underline{30.69} & \underline{3.583} \\
BranchGRPO~\citep{li2025branchgrpo}
& \underline{130} & \underline{43.3}  & 0.349 & 22.95 & 1.295 & 6.559 & 29.88 & 3.469 \\
PTO
& \textbf{80} & \textbf{26.7}& \textbf{0.372} & \underline{23.20} & \textbf{1.395} & \textbf{6.795} & 28.50 & \textbf{3.589} \\
\bottomrule
\end{tabular}}
\end{table}

\begin{samepage}
\paragraph{Efficiency.} To compare the training cost of reaching the same HPS-v2.1 reward, we extend the \mbox{DanceGRPO} training schedule, allowing it a larger total prompt budget (Figure~\ref{fig:efficiency_curve}). PTO reaches the peak smoothed HPS-v2.1 reward of this run in about one twelfth of the GPU-hours, as estimated from the iteration times in Table~\ref{tab:main_result}. The full 300-iteration PTO run takes approximately 27 GPU-hours.
\par\end{samepage}

\begin{figure}[!htb]
    \centering
    \captionsetup{justification=raggedright,singlelinecheck=false}
    \begin{minipage}[t]{0.485\linewidth}
        \vspace{0pt}
        \centering
        \includegraphics[width=\linewidth]{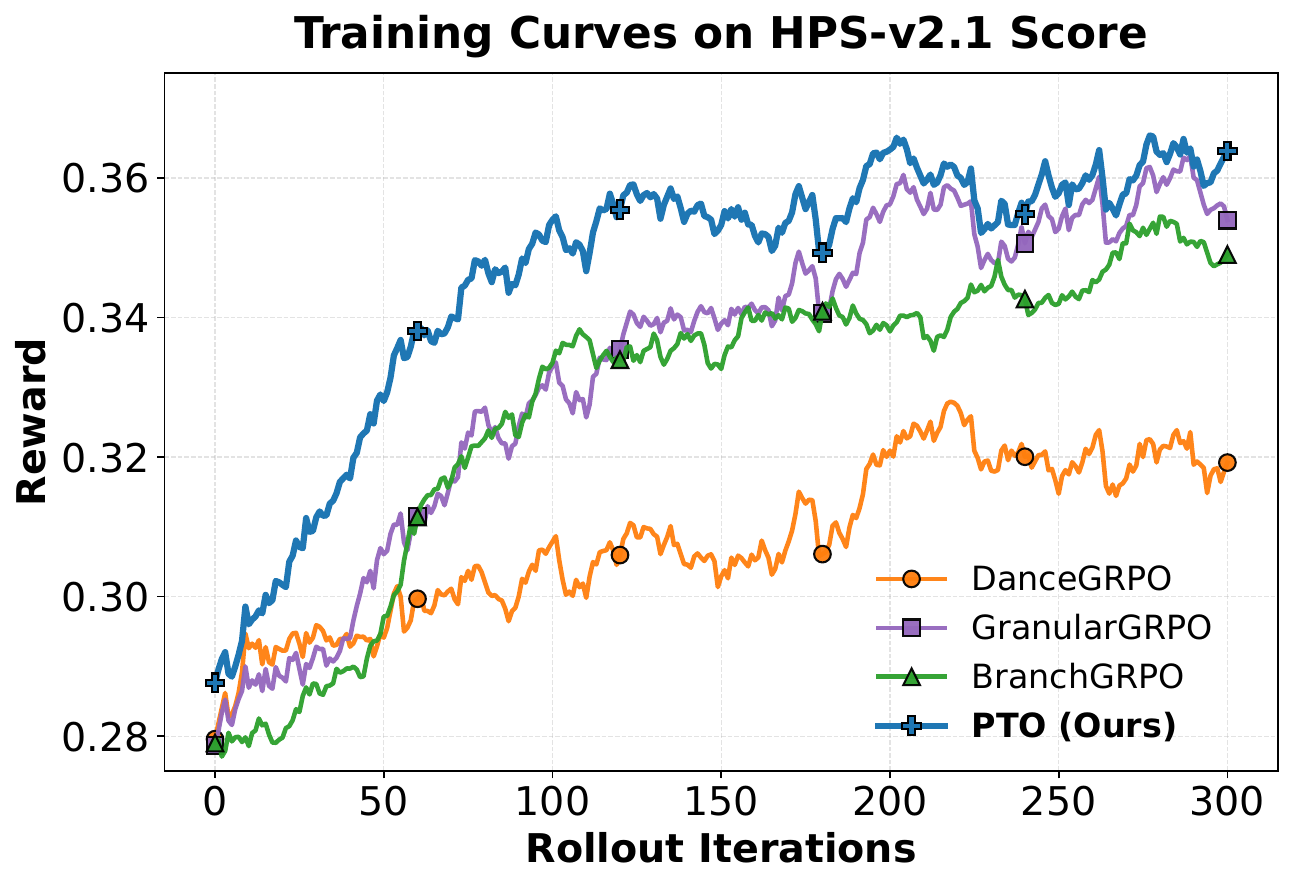}
        \caption{HPS-v2.1 training reward over 300 rollout iterations for PTO and the three baselines in Table~\ref{tab:main_result}.}
        \label{fig:Loss}
    \end{minipage}
    \hfill
    \begin{minipage}[t]{0.485\linewidth}
        \vspace{0pt}
        \centering
        \includegraphics[width=\linewidth]{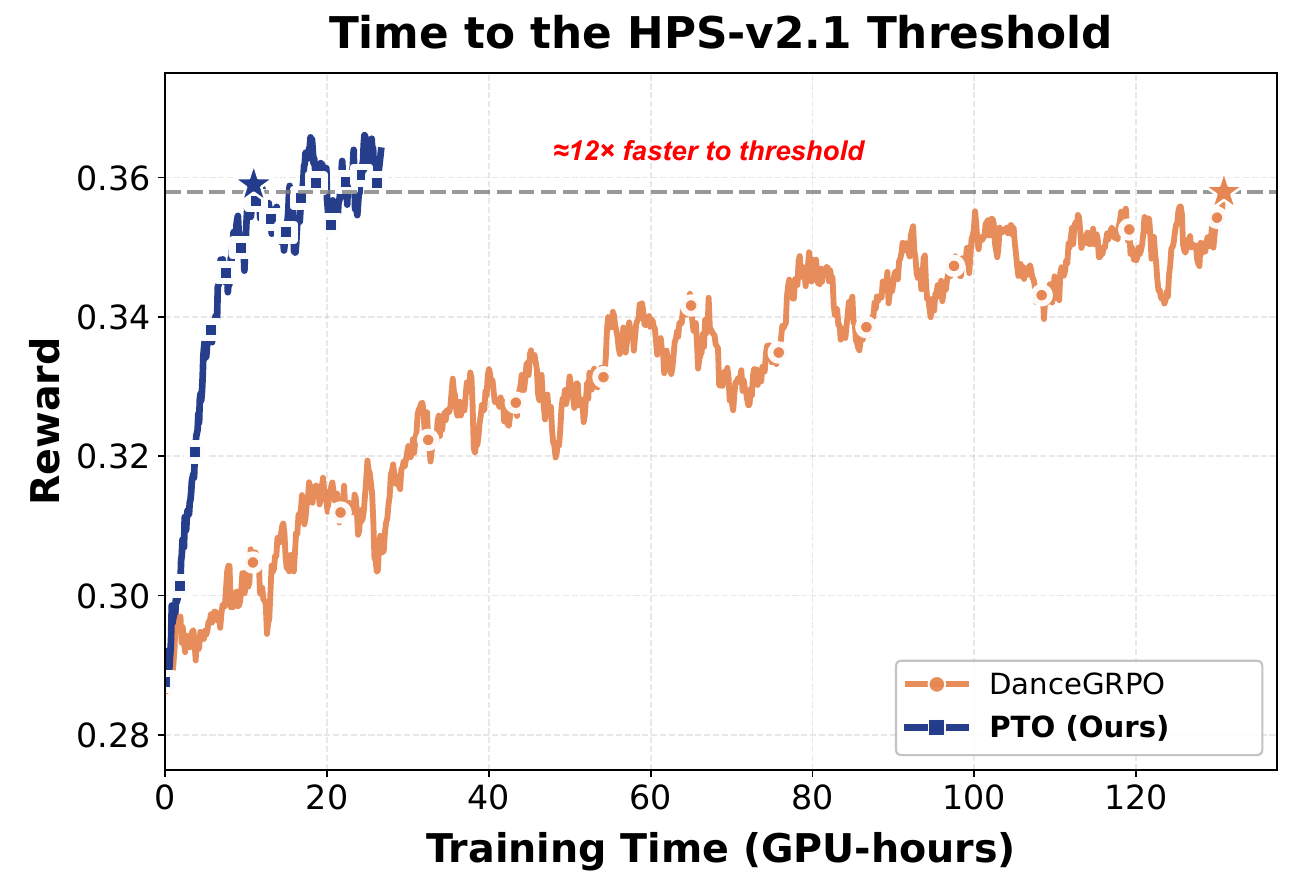}
        \caption{Stars mark when each method first reaches the peak smoothed reward of the~longer~DanceGRPO~run.}
        \label{fig:efficiency_curve}
    \end{minipage}
\end{figure}

\paragraph{Comparison with released checkpoints.} We further compare the PTO checkpoint from Table~\ref{tab:main_result} with the released checkpoints of DanceGRPO and \href{https://huggingface.co/tulvgengenr/MixGRPO/tree/ba3af8d0ba0118225b353b289729b51650135af9}{MixGRPO} on the same prompts. As shown in Table~\ref{tab:dance_reference}, under our low-resource training setting, PTO achieves an HPS-v2.1 score comparable to those of both released models. It also matches DanceGRPO on PickScore and achieves the highest Aesthetic score. Figure~\ref{fig:qualitative_results} presents qualitative comparisons with both the released checkpoints and the baselines trained in our main experiment.

\begin{table}[!htbp]
\centering
\caption{
\textbf{Comparison with released checkpoints.} We compare PTO trained on HPS-v2.1 alone with the released DanceGRPO and MixGRPO checkpoints. \textbf{Bold} and \underline{underlining} mark first and second place, respectively.
}
\label{tab:dance_reference}
\small
\renewcommand{\arraystretch}{1.0}
\setlength{\tabcolsep}{3pt}
\resizebox{\linewidth}{!}{%
\begin{tabular}{@{}lrrrrrr@{}}
\toprule
Method
& HPS-v2.1$\uparrow$
& PickScore$\uparrow$
& ImageReward$\uparrow$
& Aesthetic$\uparrow$
& CLIPScore$\uparrow$
& UniReward$\uparrow$ \\
\midrule
FLUX.1-dev~\citep{flux2024} &
0.293 & 22.67 & 1.062 & 6.311 & \textbf{32.45} & 3.530 \\

DanceGRPO (released)~\citep{xue2025dancegrpo} &
\textbf{0.374} & \underline{23.20} & 1.283 & 6.691 & 28.71 & 3.486 \\

MixGRPO (released)~\citep{li2025mixgrpo} &
0.368 & \textbf{23.63} & \textbf{1.644} & \underline{6.778} & \underline{30.32} & \textbf{3.681} \\

PTO (Ours) &
\underline{0.372} & \underline{23.20} & \underline{1.395} & \textbf{6.795} & 28.50 & \underline{3.589} \\
\bottomrule
\end{tabular}}
\end{table}

\subsection{Additional Backbones and Reward Objectives}

\paragraph{Joint optimization of three rewards.}
\label{sec:joint_rewards}
To examine whether PTO can improve several rewards simultaneously, we jointly optimize HPS-v2.1, PickScore, and ImageReward on FLUX.1-dev, Z-Image-Turbo, and SD3.5-Medium. Within each prompt group, we standardize the three rewards separately and average their advantages. We compare PTO with Flow-GRPO and DGPO on both Z-Image-Turbo and SD3.5-Medium.

\begin{table}[H]
\centering
\caption{Joint optimization of HPS-v2.1, PickScore, and ImageReward. All models are evaluated on the same 1,000 held-out prompts, with matched initial noise across methods within each backbone. For each backbone, we mark the best score in \textbf{bold} and \underline{the second best} when at least three methods are compared.}
\label{tab:joint_rewards}
\small
\renewcommand{\arraystretch}{0.96}
\setlength{\tabcolsep}{3pt}
\begin{tabular*}{\linewidth}{@{\extracolsep{\fill}}lrrrrrr@{}}
\toprule
Method & HPS-v2.1$\uparrow$ & PickScore$\uparrow$ & ImageReward$\uparrow$ & Aesthetic$\uparrow$ & CLIPScore$\uparrow$ & UniReward$\uparrow$ \\
\midrule
\multicolumn{7}{@{}l}{\textbf{FLUX.1-dev}} \\
Base & 0.293 & 22.67 & 1.062 & 6.311 & \textbf{32.45} & 3.530 \\
PTO & \textbf{0.373} & \textbf{23.52} & \textbf{1.574} & \textbf{6.627} & 30.68 & \textbf{3.642} \\
\midrule
\multicolumn{7}{@{}l}{\textbf{Z-Image-Turbo}} \\
Base & 0.303 & 22.55 & 1.117 & 5.930 & 32.54 & 3.646 \\
Flow-GRPO~\citep{liu2025flow} & 0.318 & 22.87 & 1.185 & 6.022 & \underline{32.71} & 3.733 \\
DGPO~\citep{luo2026dgpo} & \underline{0.319} & \underline{22.99} & \underline{1.286} & \underline{6.093} & \textbf{32.83} & \underline{3.757} \\
PTO & \textbf{0.361} & \textbf{23.86} & \textbf{1.462} & \textbf{6.402} & 30.12 & \textbf{3.870} \\
\midrule
\multicolumn{7}{@{}l}{\textbf{SD3.5-Medium}} \\
Base & 0.303 & 22.69 & 1.170 & 6.081 & \textbf{34.50} & 3.563 \\
Flow-GRPO~\citep{liu2025flow} & 0.337 & \underline{23.11} & 1.423 & \underline{6.262} & 33.23 & \underline{3.675} \\
DGPO~\citep{luo2026dgpo} & \underline{0.340} & \textbf{23.29} & \textbf{1.509} & 6.250 & \underline{34.03} & \textbf{3.724} \\
PTO & \textbf{0.341} & 22.84 & \underline{1.446} & \textbf{6.270} & 31.75 & 3.563 \\
\bottomrule
\end{tabular*}
\end{table}

As shown in Table~\ref{tab:joint_rewards}, PTO improves all three target rewards over the base models across the three backbones. In particular, jointly optimizing PickScore and \mbox{ImageReward} on FLUX.1-dev further improves both metrics while preserving the HPS-v2.1 gain achieved with single-reward training (Table~\ref{tab:main_result}). The advantage of PTO is most pronounced on Z-Image-Turbo, where it outperforms both Flow-GRPO and DGPO on all three rewards. On SD3.5-Medium, PTO achieves comparable HPS-v2.1 performance to both baselines and surpasses Flow-GRPO on ImageReward, although DGPO performs better on PickScore and ImageReward.

\subsection{Ablation Study}
We vary the number and selection of primary trajectories while keeping two optimizer steps per rollout batch (Figure~\ref{fig:ablation}). In the left panel, we vary the number of middle-ranked trajectories selected as primaries. Using only two primaries leads to an early decline in reward. At the other extreme, treating all trajectories as primaries results in a sharp drop in reward toward the end of training. Although six primaries yield the highest peak reward, four yield the highest final reward and require backpropagation through fewer trajectories. We therefore use four primaries in our main experiments.

With the number of primaries fixed at four, we next examine different selection strategies (Figure~\ref{fig:ablation}, right). Selecting the trajectories at ranks $\{5,6,7,8\}$ yields higher rewards than random selection for most of training and the highest final reward. In contrast, selecting the two highest- and two lowest-ranked trajectories leads to a sharp decline in reward late in training.

\begin{figure}[!htb]
    \centering
    \includegraphics[width=0.90\textwidth]{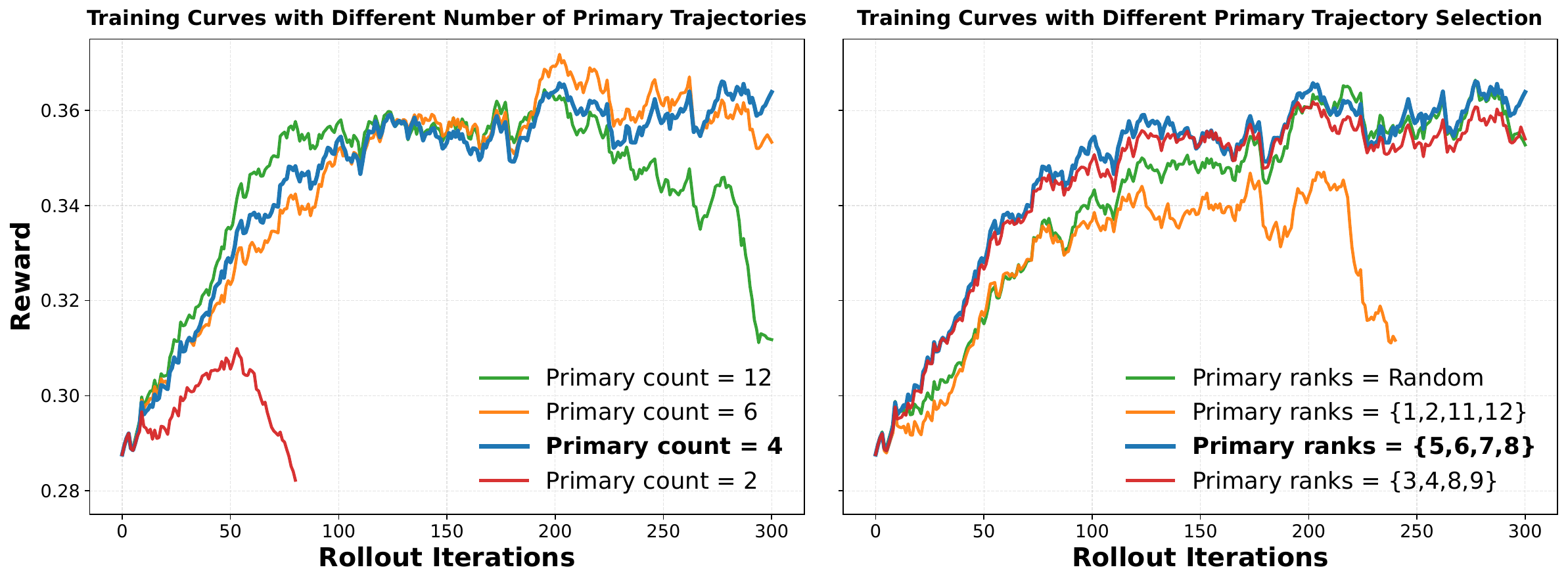}
    \caption{\textbf{Effect of primary trajectory selection on training stability.} Smoothed HPS-v2.1 training rewards for a rollout group of size $G=12$. \textbf{Left}: Different numbers of middle-ranked primaries and an all-to-all setting in which each trajectory is paired with the other 11. \textbf{Right}: Different selection strategies with four primaries.}
    \label{fig:ablation}

\end{figure}

\paragraph{Noise perturbation and clipping.} We vary the initial noise perturbation scale $\alpha$ to study how much initial noise the trajectories for a prompt should share. Among the four scales in Figure~\ref{fig:alpha_ablation} (left), $\alpha=0.3$ gives the highest smoothed reward near the end of training. With $\alpha$ fixed, the wider clipping range initially yields higher rewards, but the tighter range performs better later in training (right). Without clipping, the reward falls sharply after an initial rise, highlighting the importance of clipping for stable optimization.

\begin{figure}[!htb]
    \centering
    \includegraphics[width=0.90\textwidth]{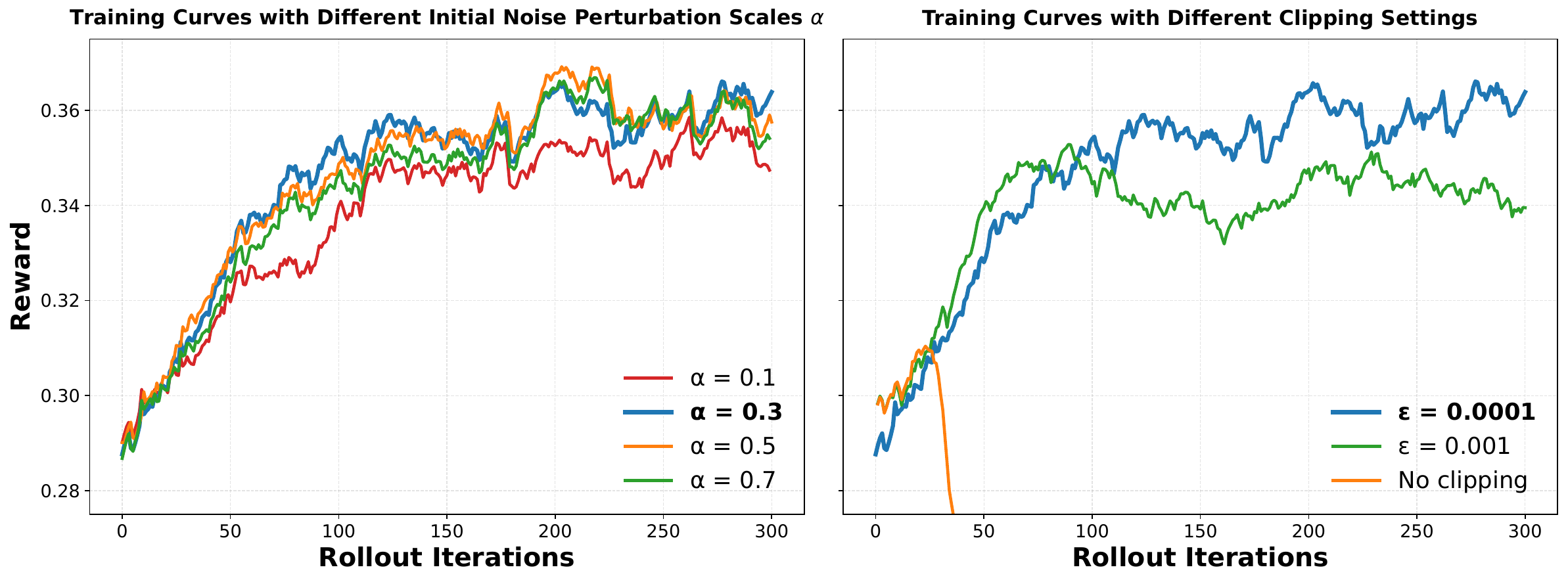}
    \caption{HPS-v2.1 training reward on FLUX.1-dev as we vary the initial noise perturbation scale (left) and the clipping setting (right). Curves show exponential moving averages with weight 0.08 on the current reward. The $\epsilon=10^{-4}$ curve uses the run in Figure~\ref{fig:Loss}. The unclipped curve ends at iteration 36, when the reward falls below the plotted range.}
    \label{fig:alpha_ablation}
\end{figure}

\subsection{Discussion of Varying Inference Steps}
We further study how well the learned preference alignment generalizes to inference schedules that differ from those used during training. We evaluate the FLUX.1-dev checkpoints from Table~\ref{tab:main_result}, trained with eight rollout steps, using six and sixteen inference steps (Table~\ref{tab:16steps_result}). PTO achieves the highest HPS-v2.1, ImageReward, and Aesthetic scores under both schedules. Its HPS-v2.1 score changes little across all three inference schedules.

\begin{table}[H]
\centering
\caption{
Evaluation with 6 and 16 inference steps after training with 8 rollout steps. \textbf{Bold} and \underline{underlining} mark first and second place, respectively.
}
\label{tab:16steps_result}
\small
\renewcommand{\arraystretch}{1.0}
\setlength{\tabcolsep}{3pt}
\begin{tabular*}{\linewidth}{@{\extracolsep{\fill}}llrrrrrr@{}}
\toprule
Inference steps & Method & HPS-v2.1$\uparrow$ & PickScore$\uparrow$ & ImageReward$\uparrow$ & Aesthetic$\uparrow$ & CLIPScore$\uparrow$ & UniReward$\uparrow$
\\
\midrule
\multirow{5}{*}{6 Steps}
& FLUX.1-dev
& 0.277 & 22.34 & 0.922 & 6.227 & \textbf{32.04} & 3.394 \\
& DanceGRPO
 & 0.317 & 22.97 & 1.178 & 6.438 & 30.47 & 3.441 \\
& GranularGRPO
& \underline{0.358} & \textbf{23.27} & \underline{1.386} & \underline{6.752} & \underline{30.97} & \underline{3.562} \\
& BranchGRPO
& 0.340 & 22.85 & 1.263 & 6.542 & 30.70 & 3.427 \\
& PTO
& \textbf{0.370} & \underline{23.19} & \textbf{1.398} & \textbf{6.802} & 28.88 & \textbf{3.569} \\
\midrule
\multirow{5}{*}{16 Steps}
& FLUX.1-dev
& 0.305 & 22.86 & 1.115 & 6.343 & \textbf{32.46} & \textbf{3.597} \\
& DanceGRPO
 & 0.349 & 23.14 & 1.264 & 6.467 & \underline{30.55} & 3.558 \\
& GranularGRPO
& \underline{0.357} & \textbf{23.22} & \underline{1.354} & \underline{6.799} & 30.43 & 3.558 \\
& BranchGRPO
& 0.351 & 22.86 & 1.286 & 6.575 & 29.81 & 3.536 \\
& PTO
& \textbf{0.371} & \underline{23.19} & \textbf{1.363} & \textbf{6.875} & 27.82 & \underline{3.561} \\
\bottomrule
\end{tabular*}
\end{table}
\endgroup

%% file: Figure/fig1.tex
\begin{figure}[!t]
\centering
\setlength{\tabcolsep}{2pt}
\renewcommand{\arraystretch}{0.9}
\footnotesize

\begin{tabular}{@{}ccccccc@{}}
{\scriptsize FLUX.1-dev}
&
{\scriptsize DanceGRPO}
&
{\scriptsize DanceGRPO\releasedmark}
&
{\scriptsize GranularGRPO}
&
{\scriptsize BranchGRPO}
&
{\scriptsize MixGRPO\releasedmark}
&
\makebox[0.126\textwidth][c]{\scriptsize \textbf{PTO (Ours)}} \\

\includegraphics[width=0.126\textwidth]{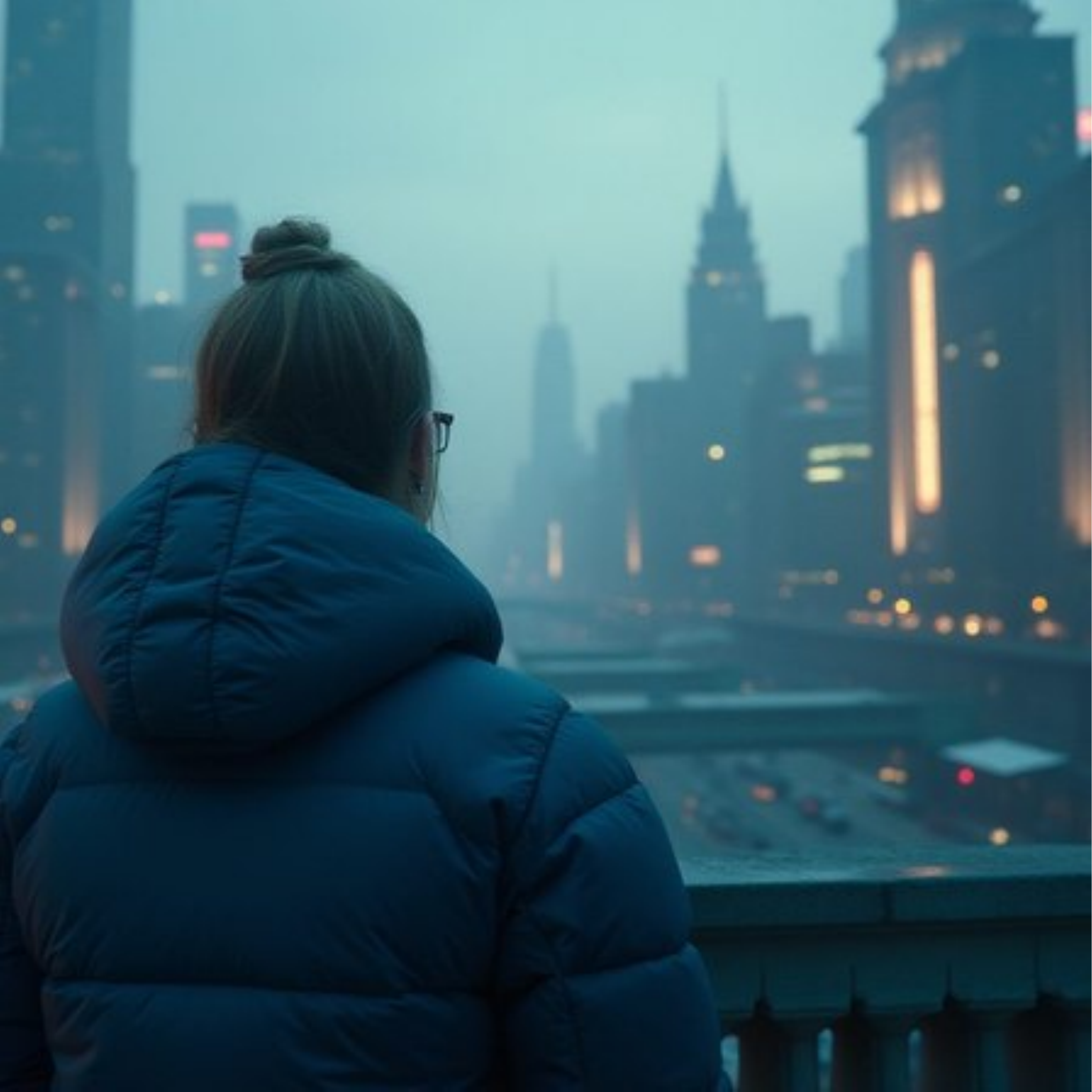}
&
\includegraphics[width=0.126\textwidth]{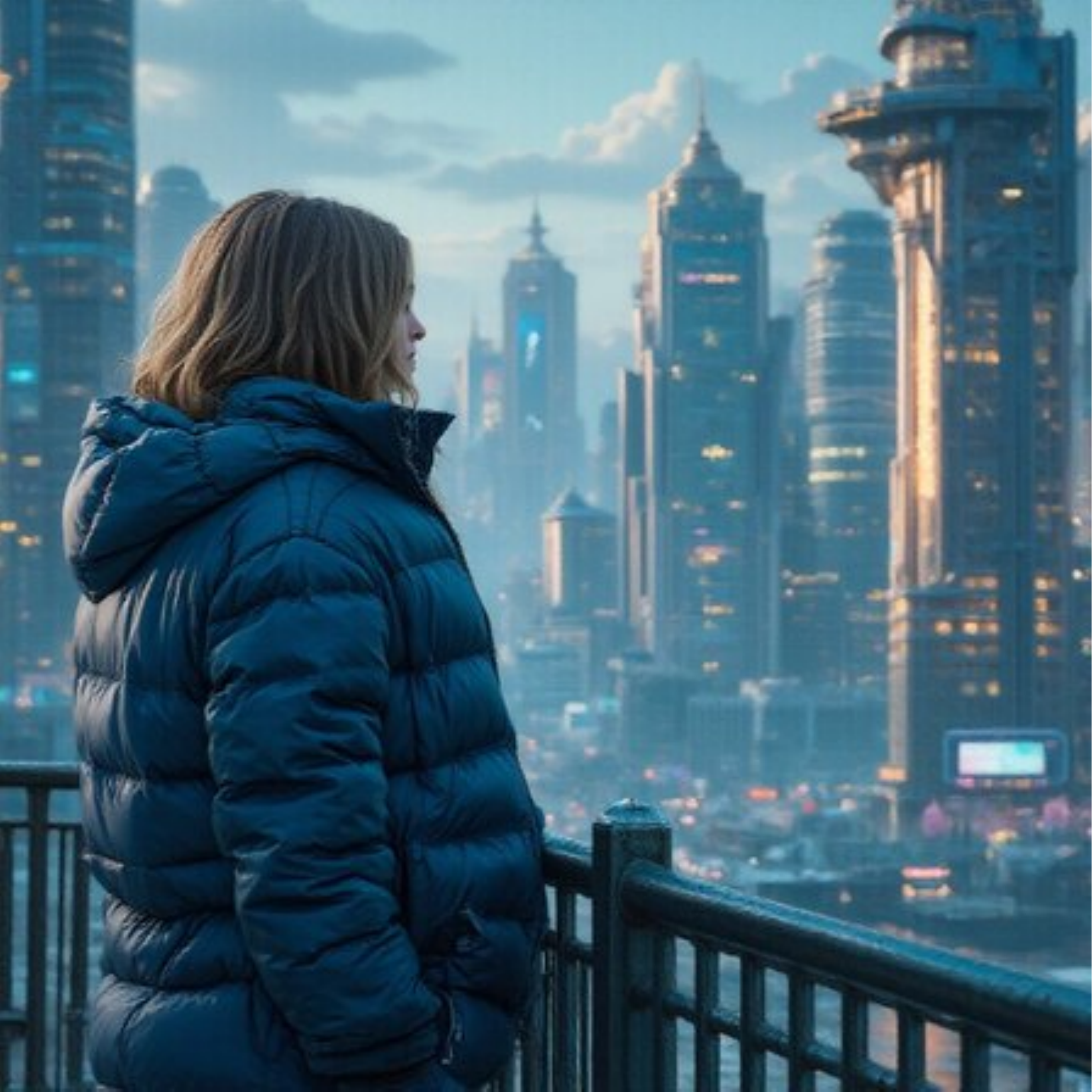}
&
\includegraphics[width=0.126\textwidth]{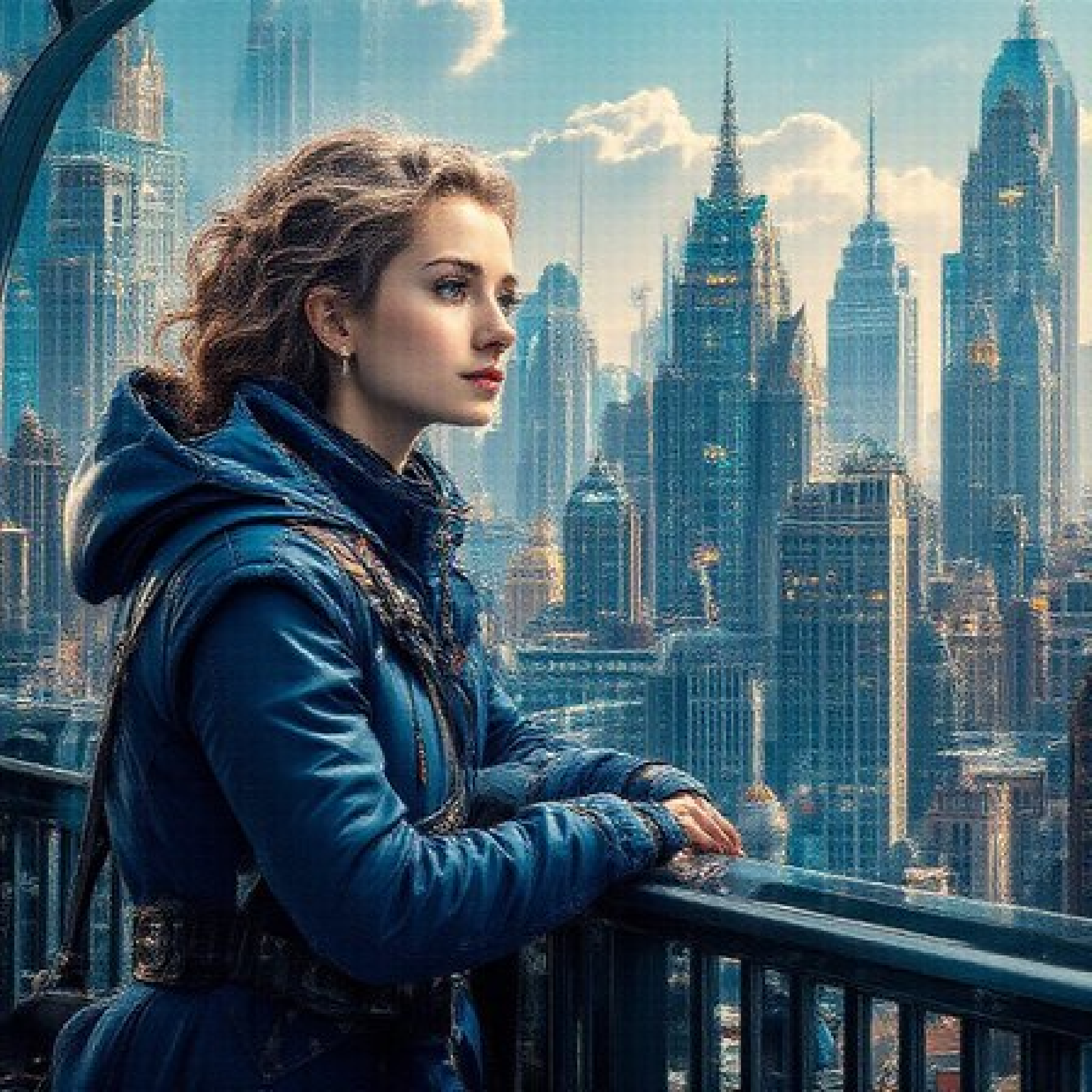}
&
\includegraphics[width=0.126\textwidth]{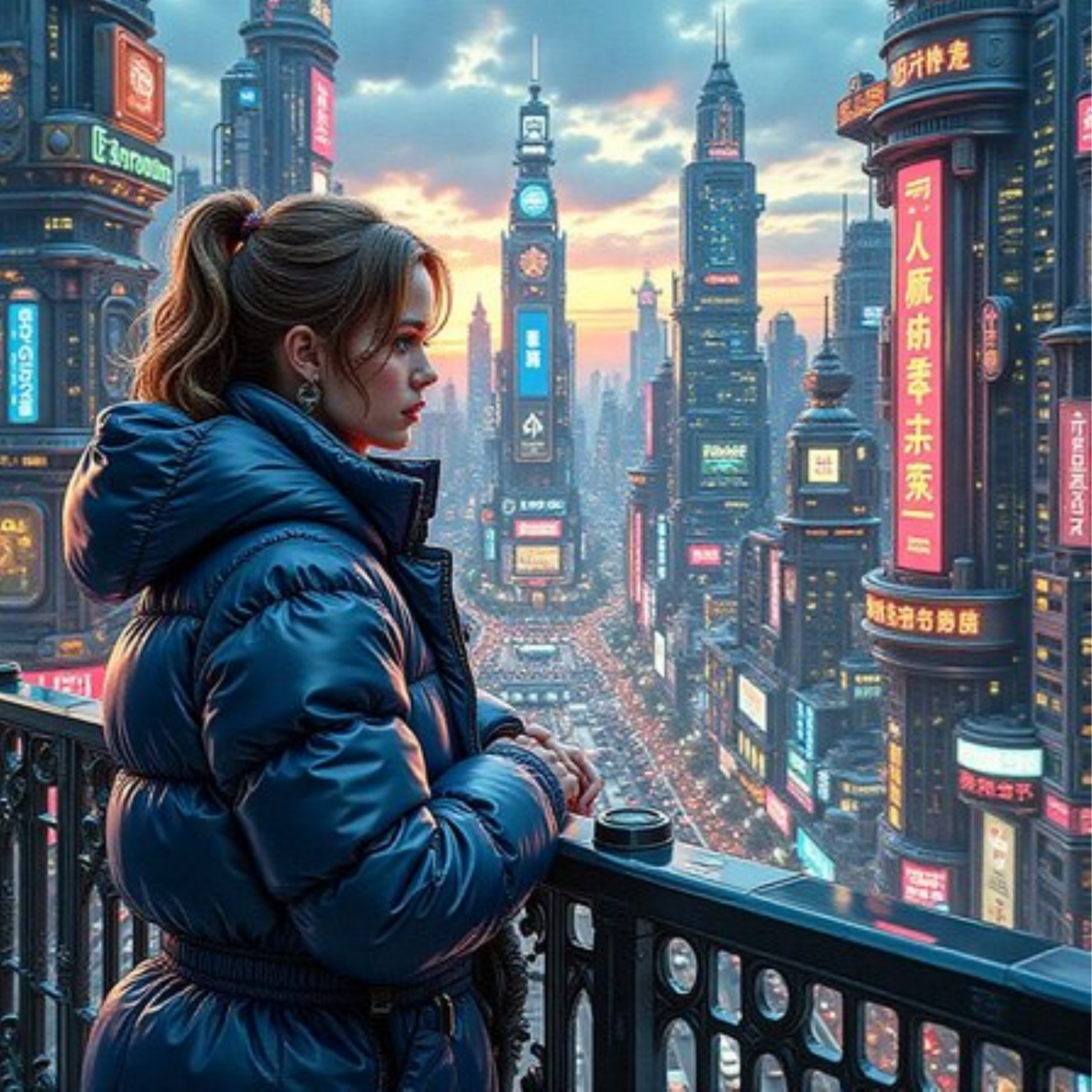}
&
\includegraphics[width=0.126\textwidth]{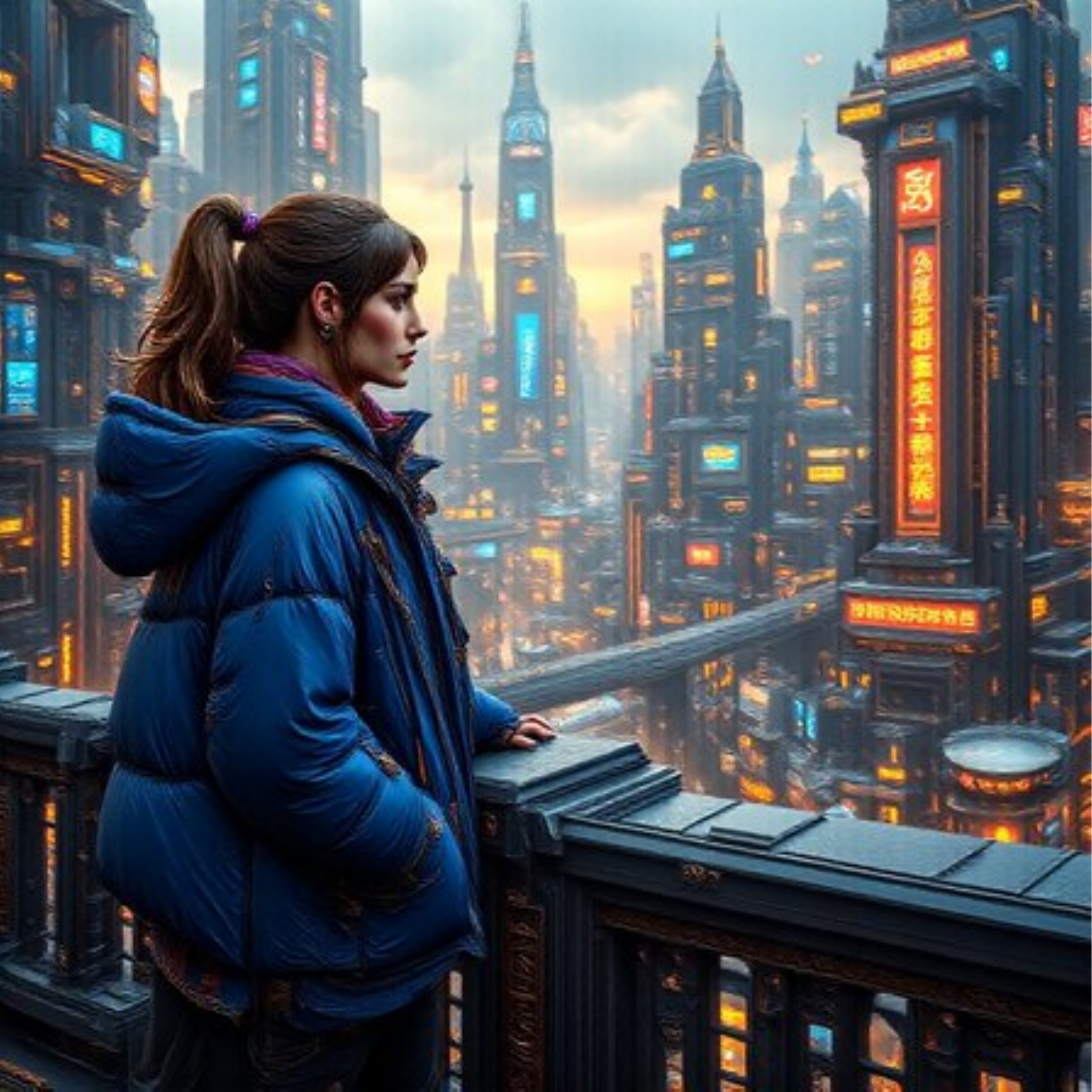}
&
\includegraphics[width=0.126\textwidth]{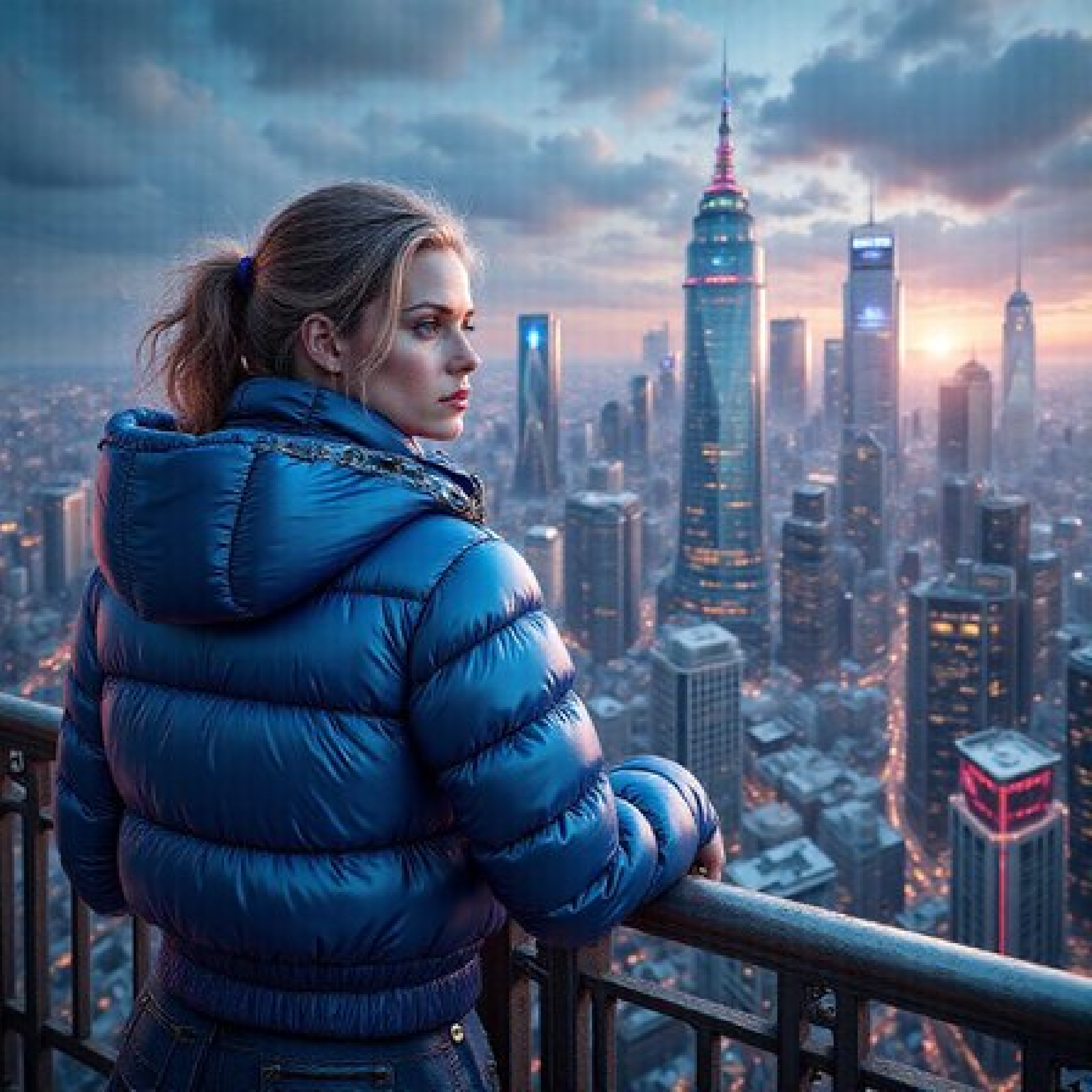}
&
\includegraphics[width=0.126\textwidth]{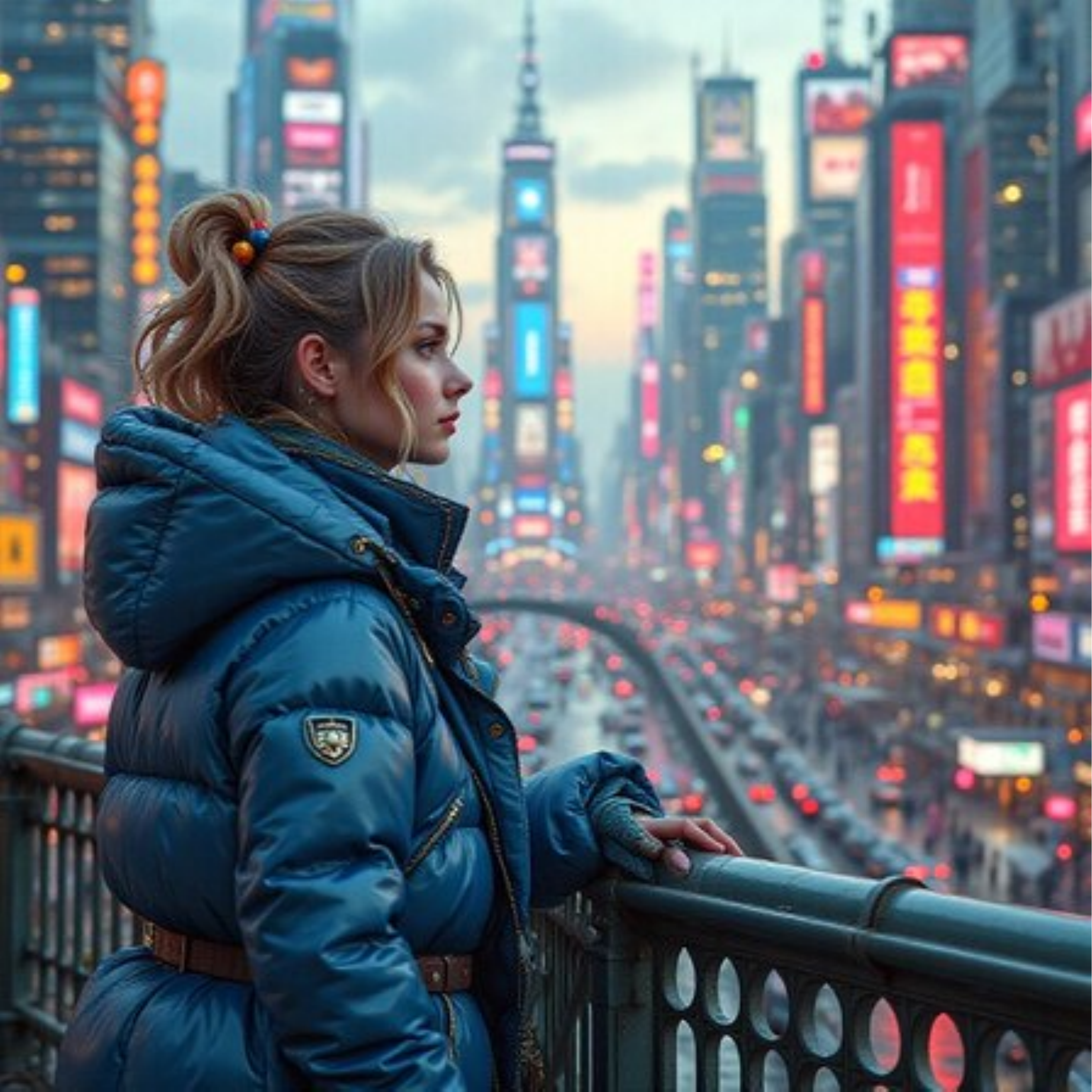} \\

\multicolumn{7}{c}{
\scriptsize\emph{``A girl in a puffy blue jacket looks out at a futuristic cityscape in a still from the 2018 Blade Runner movie.''}
} \\[0.3em]

\includegraphics[width=0.126\textwidth]{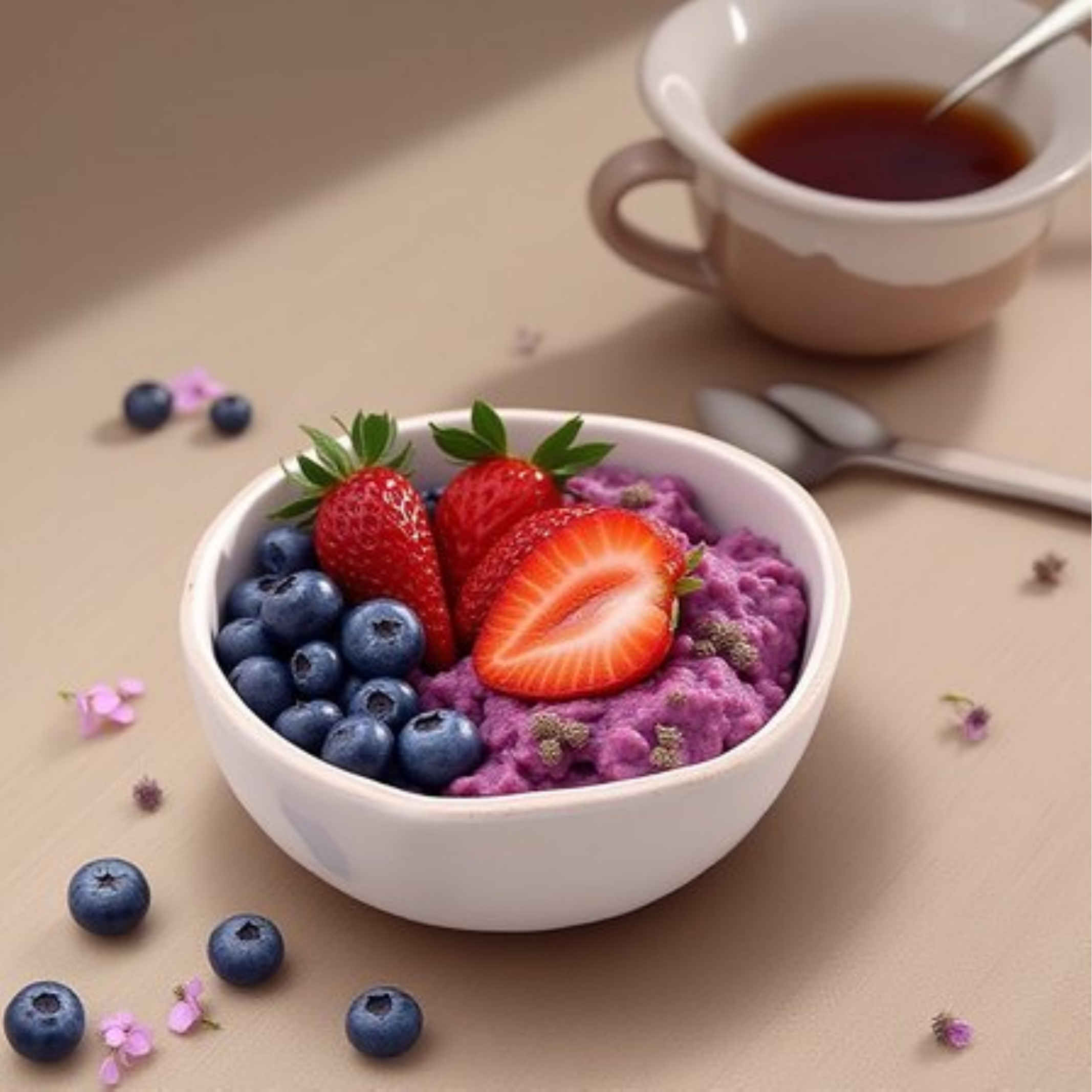}
&
\includegraphics[width=0.126\textwidth]{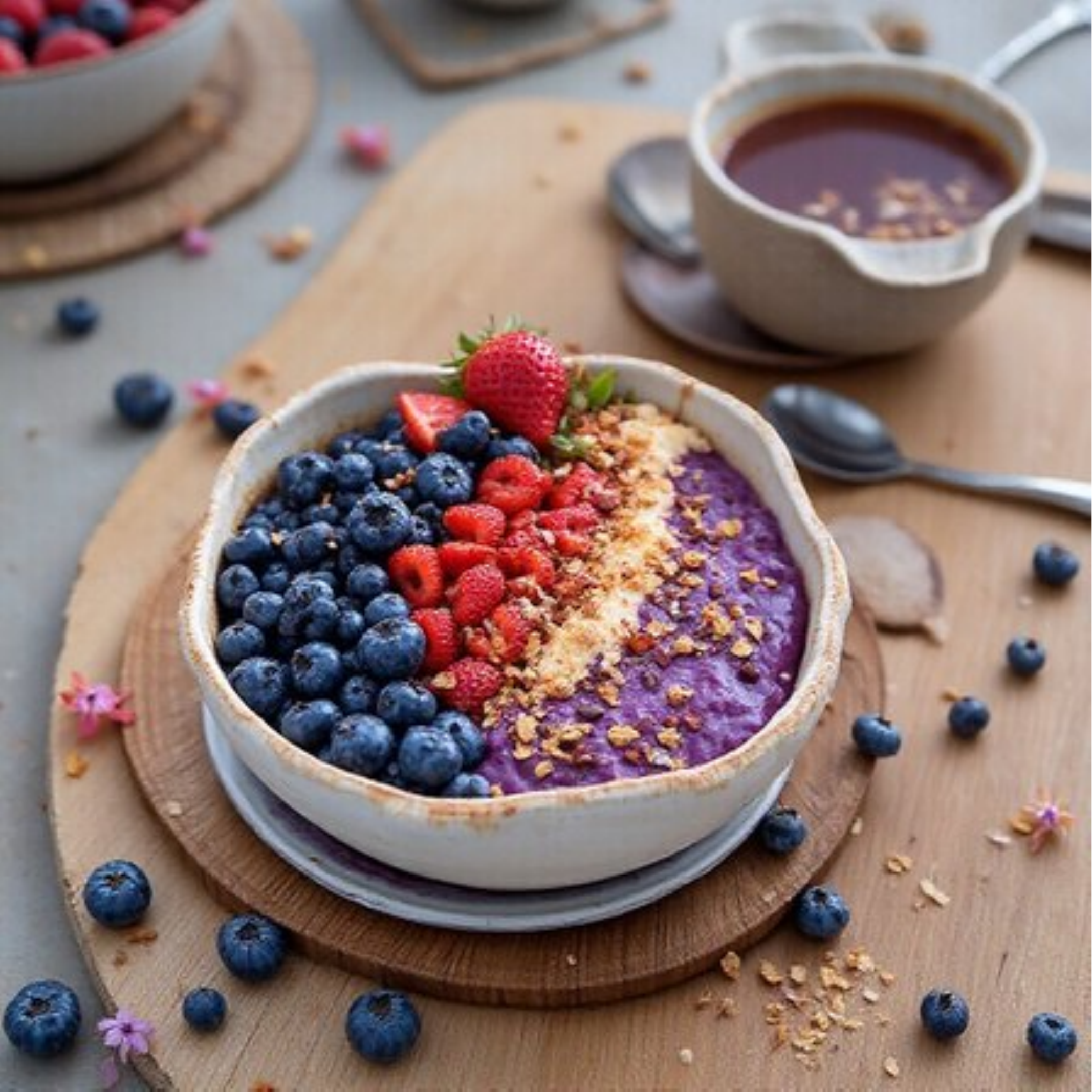}
&
\includegraphics[width=0.126\textwidth]{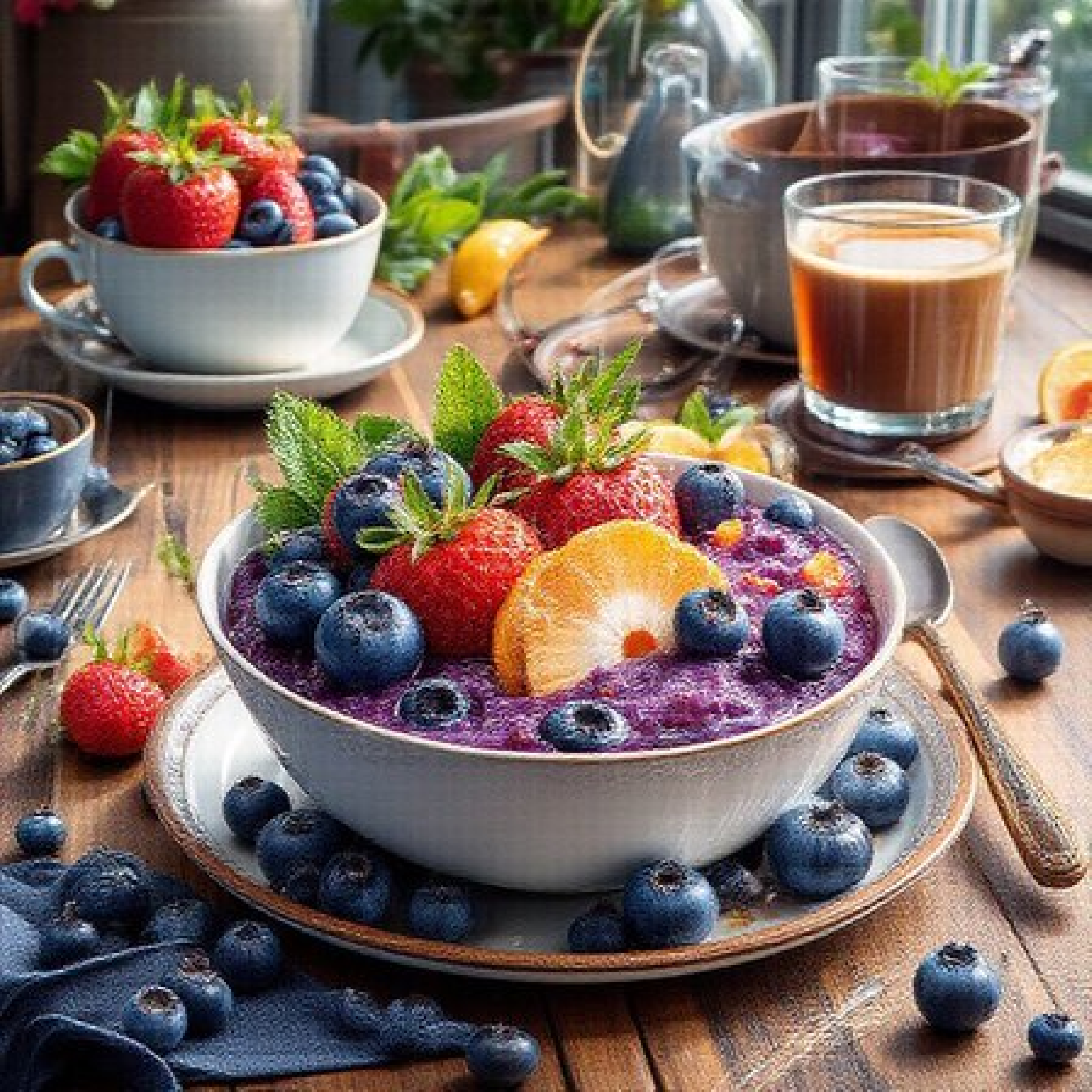}
&
\includegraphics[width=0.126\textwidth]{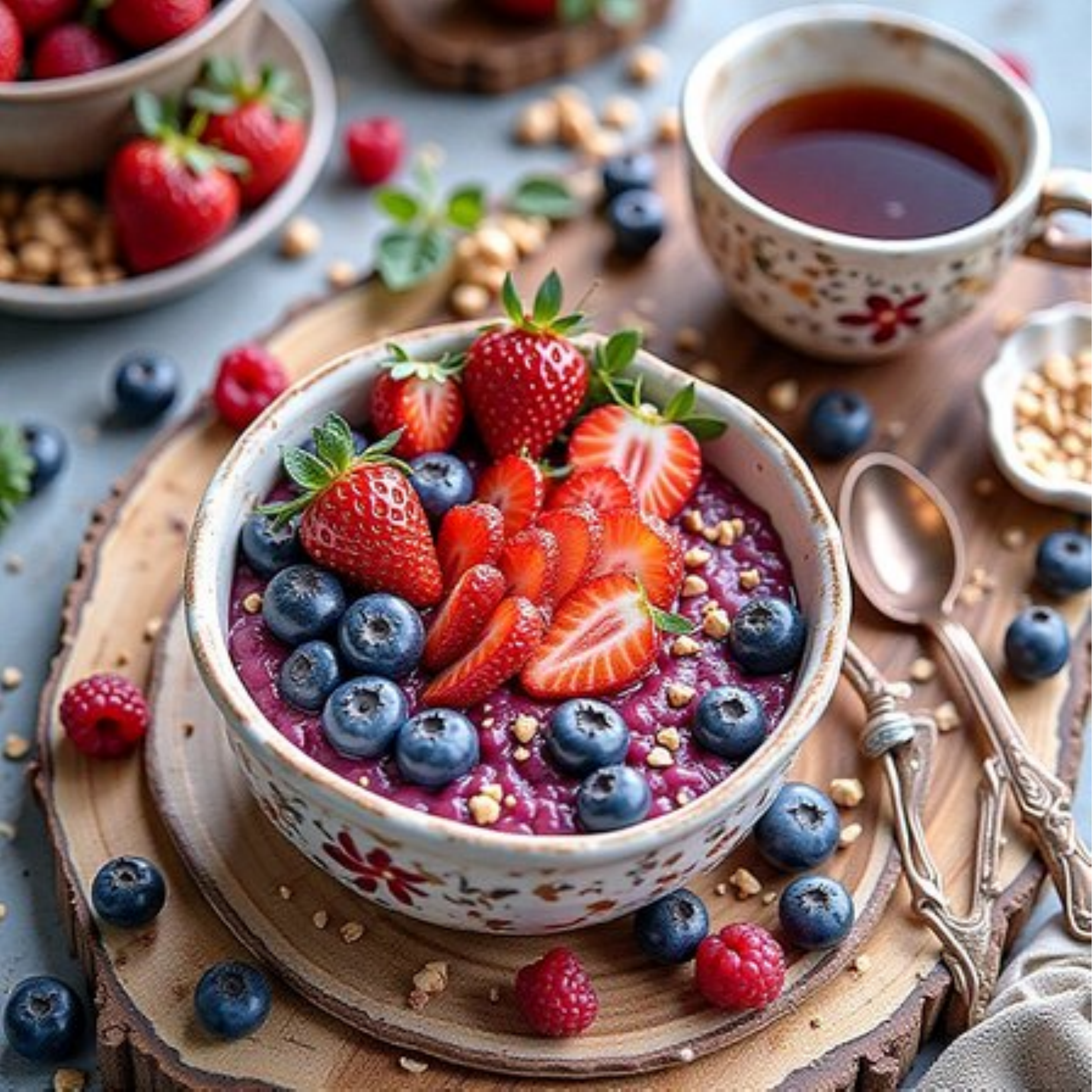}
&
\includegraphics[width=0.126\textwidth]{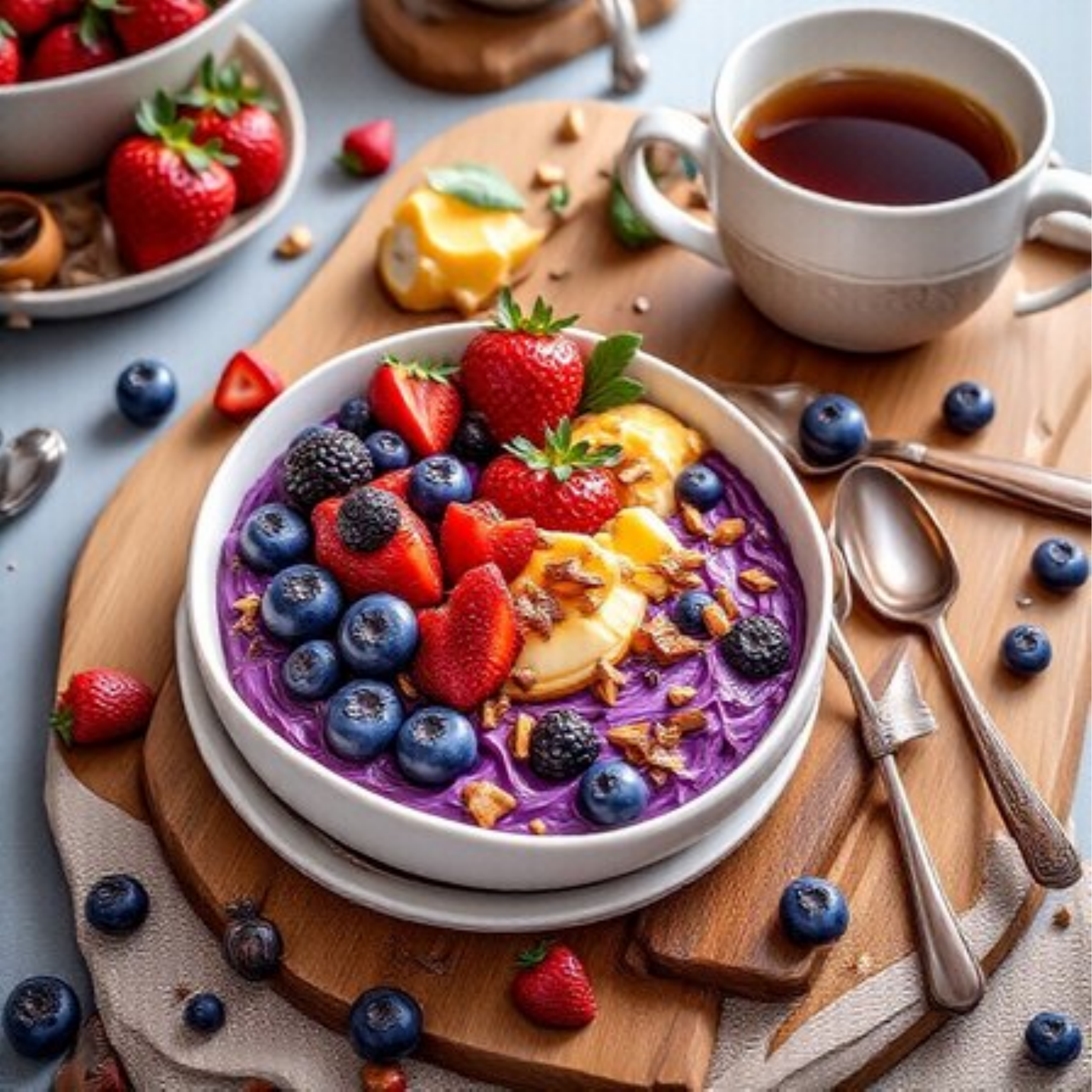}
&
\includegraphics[width=0.126\textwidth]{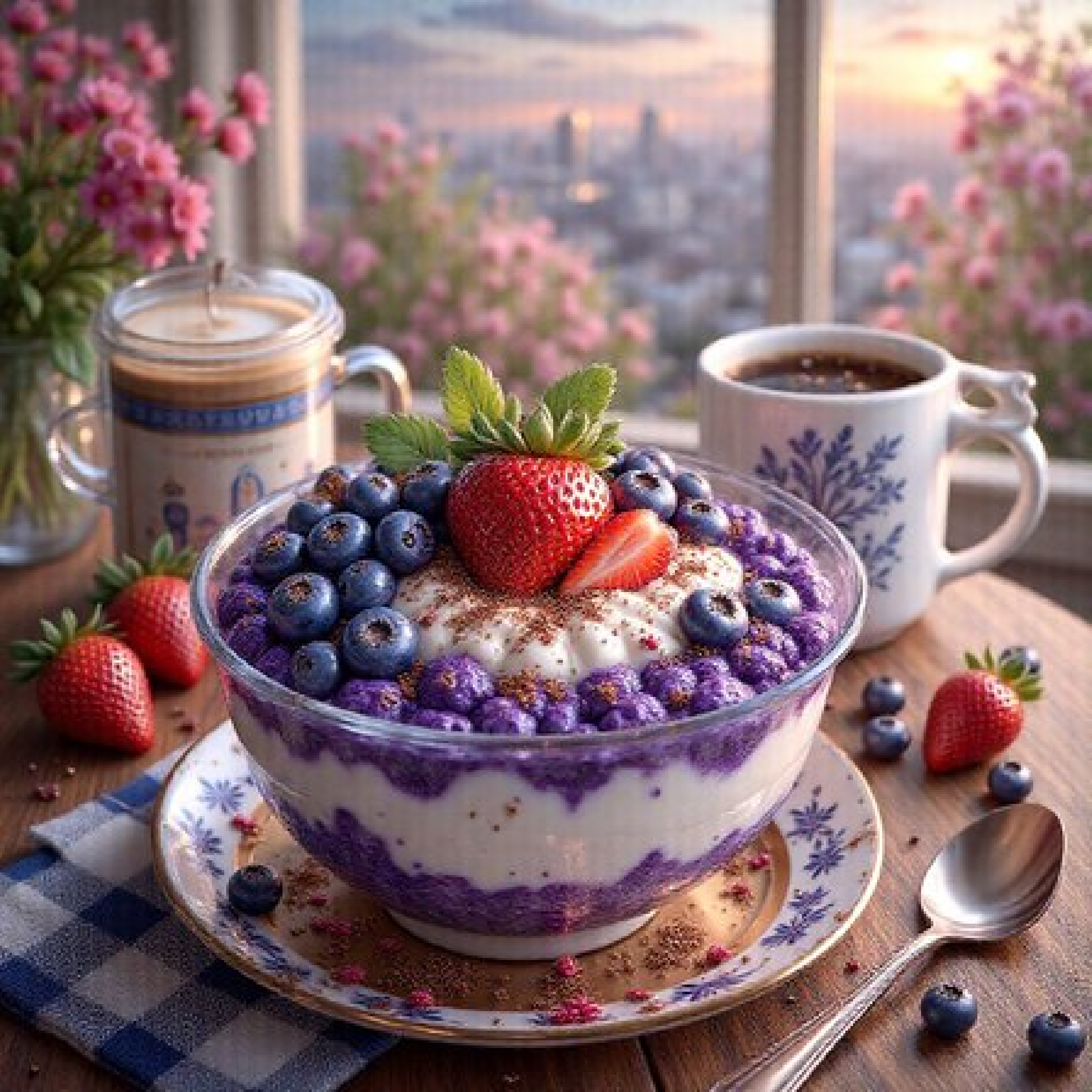}
&
\includegraphics[width=0.126\textwidth]{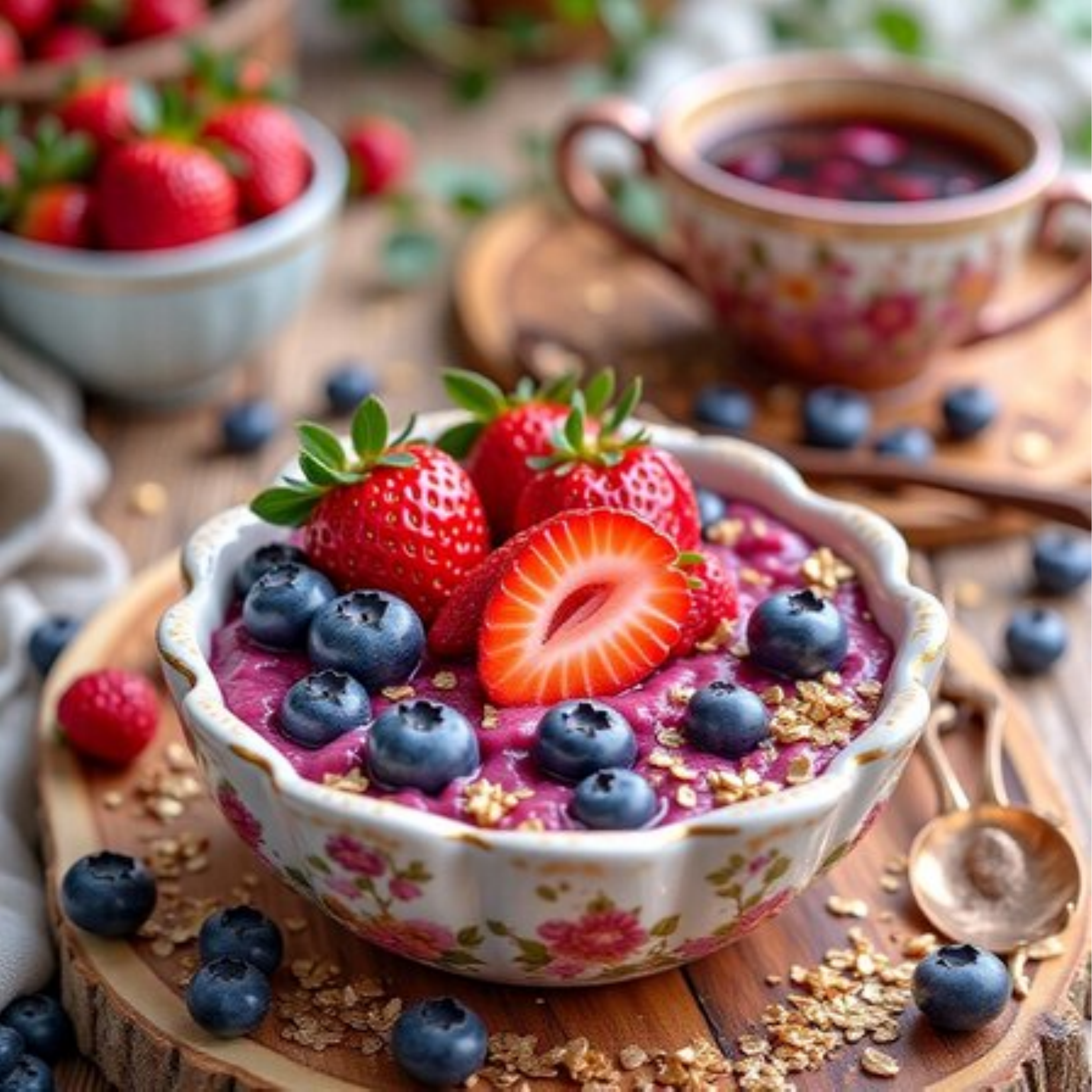} \\

\multicolumn{7}{c}{
\scriptsize\emph{``A breakfast bowl consisting of blueberry scone and strawberry with side of coffee.''}
} \\[0.3em]

\includegraphics[width=0.126\textwidth]{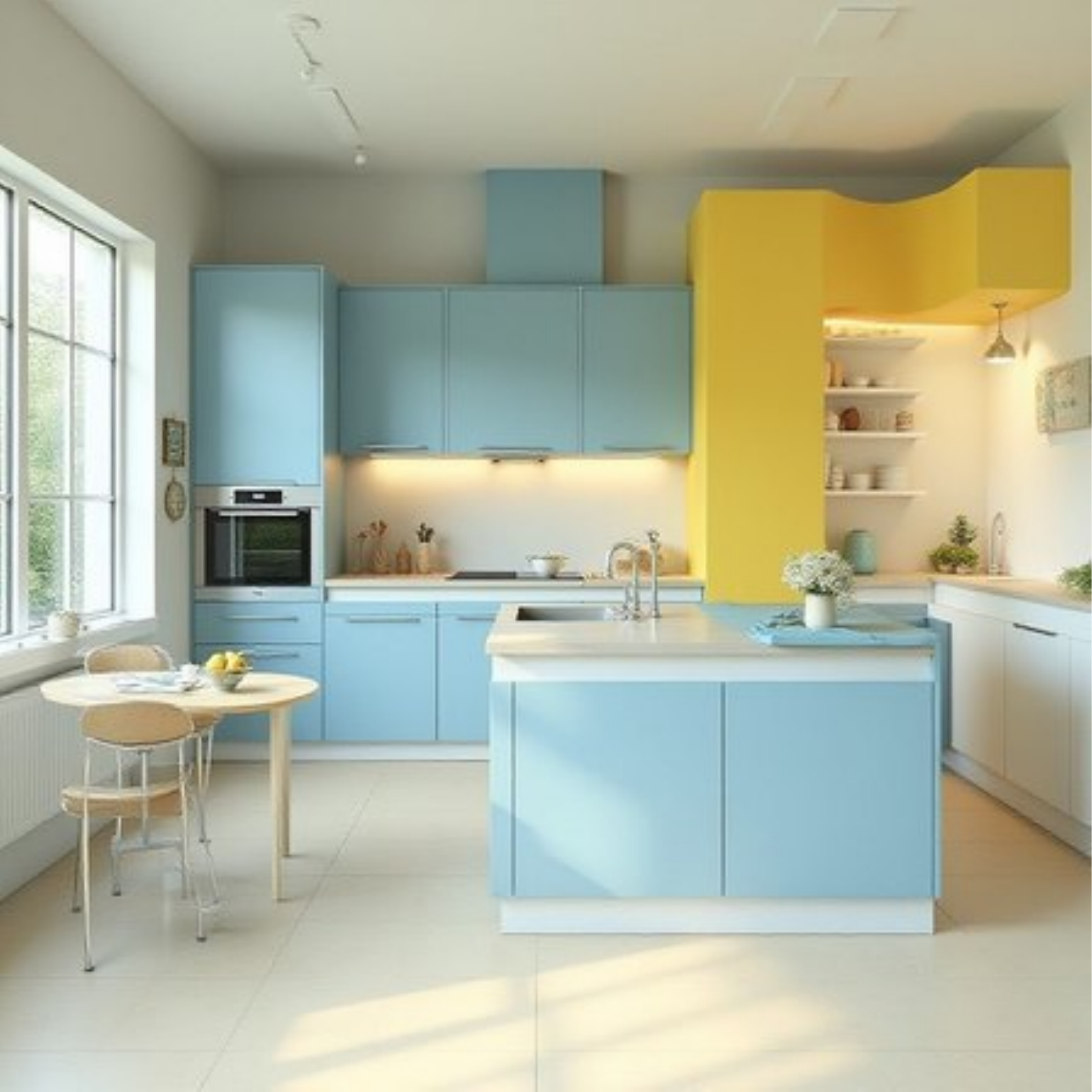}
&
\includegraphics[width=0.126\textwidth]{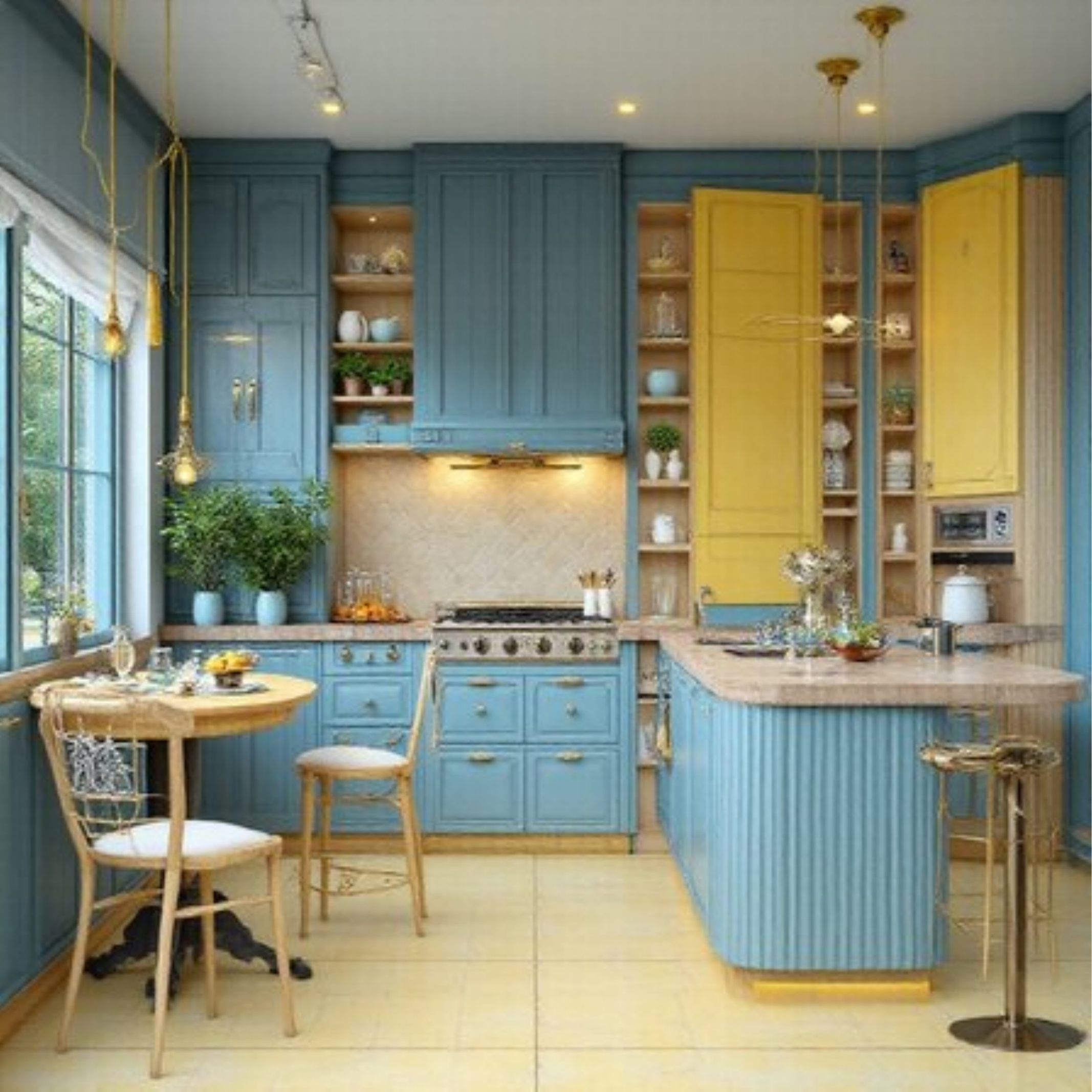}
&
\includegraphics[width=0.126\textwidth]{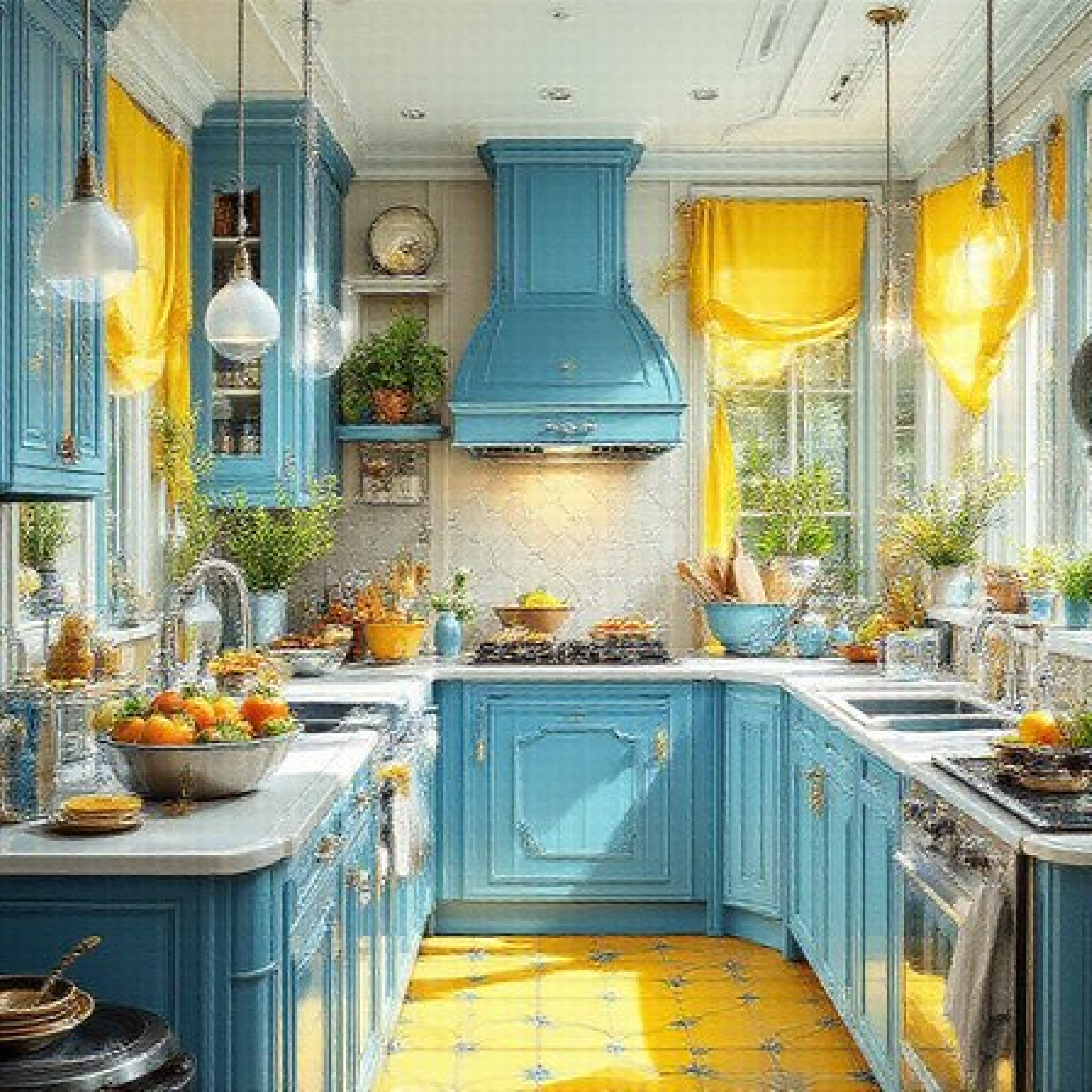}
&
\includegraphics[width=0.126\textwidth]{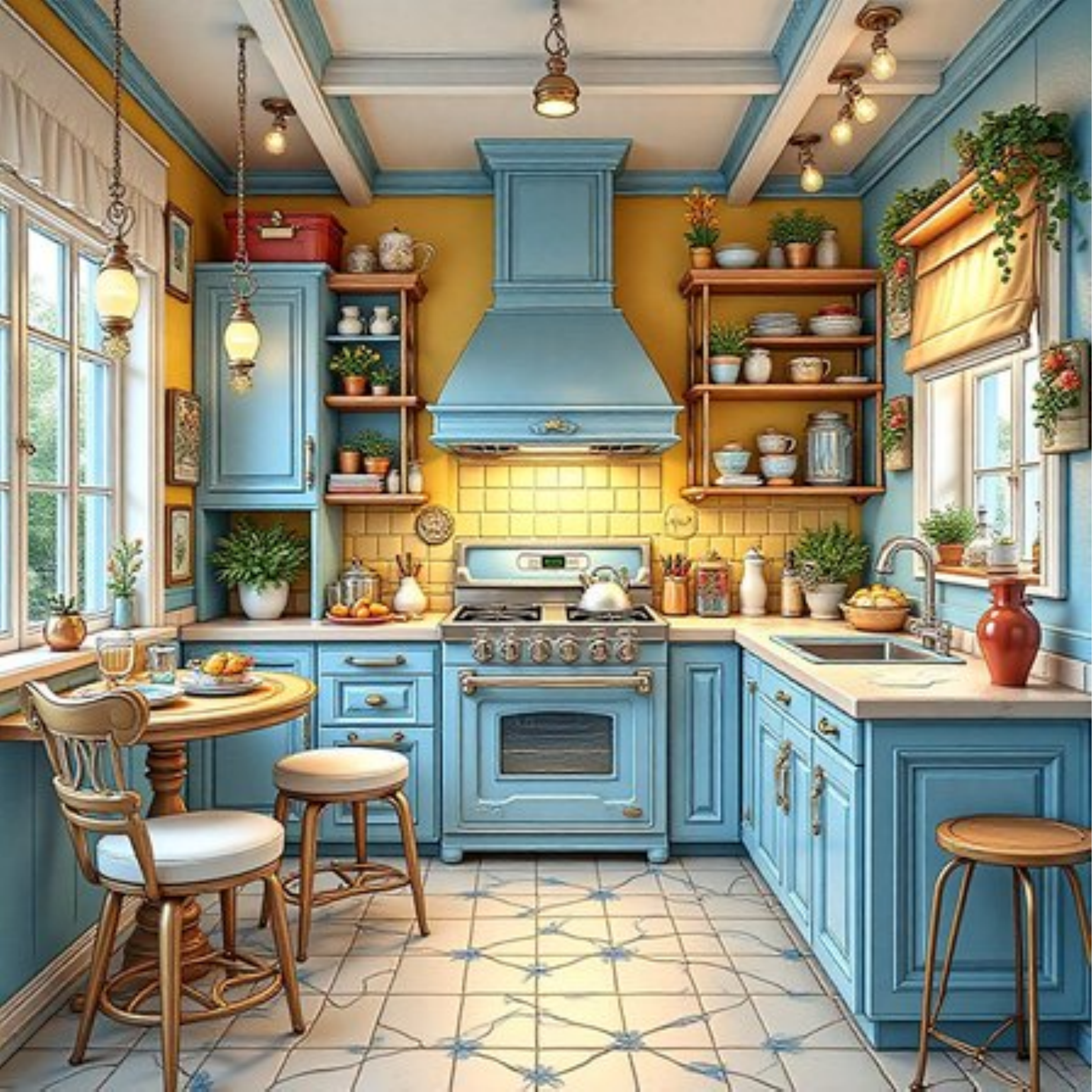}
&
\includegraphics[width=0.126\textwidth]{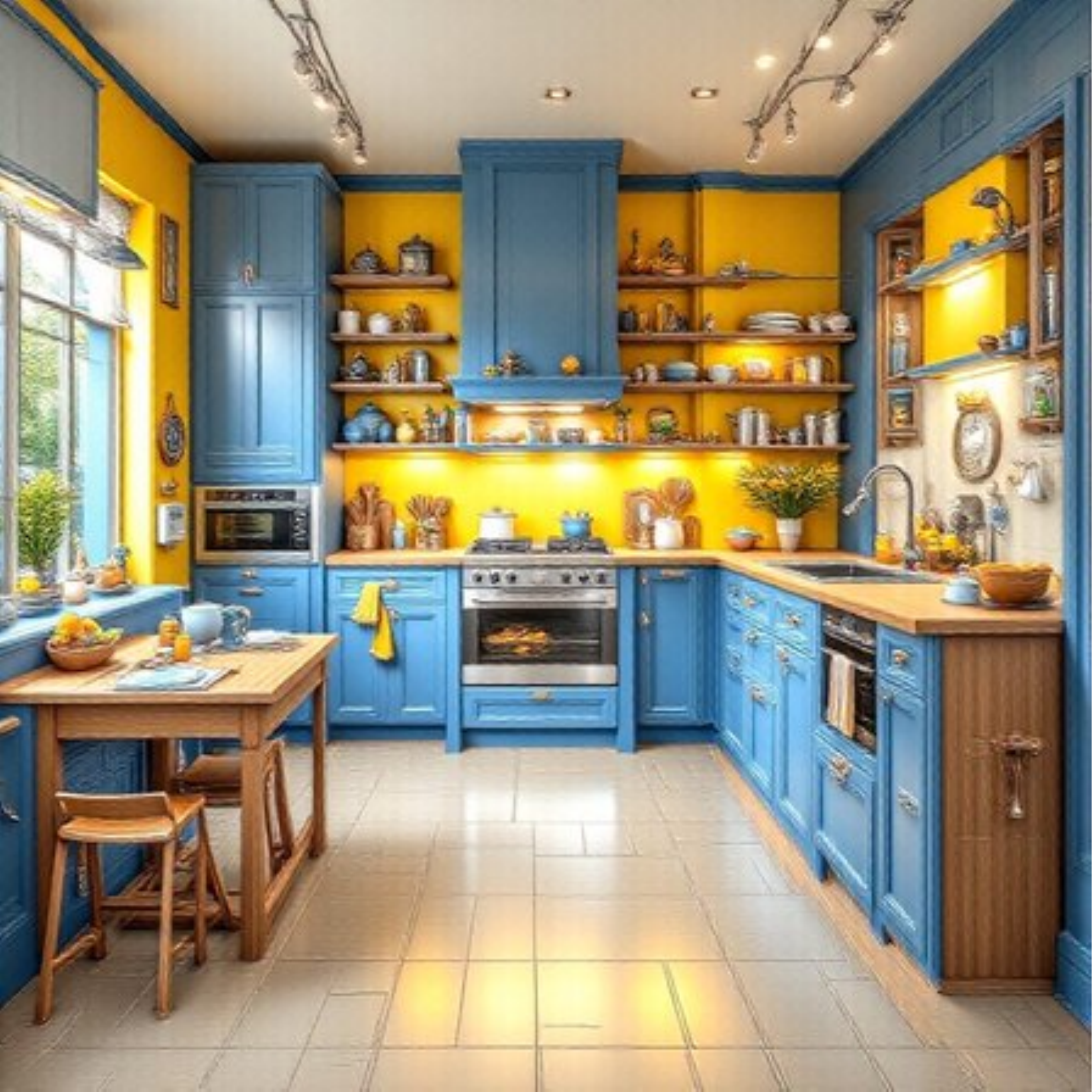}
&
\includegraphics[width=0.126\textwidth]{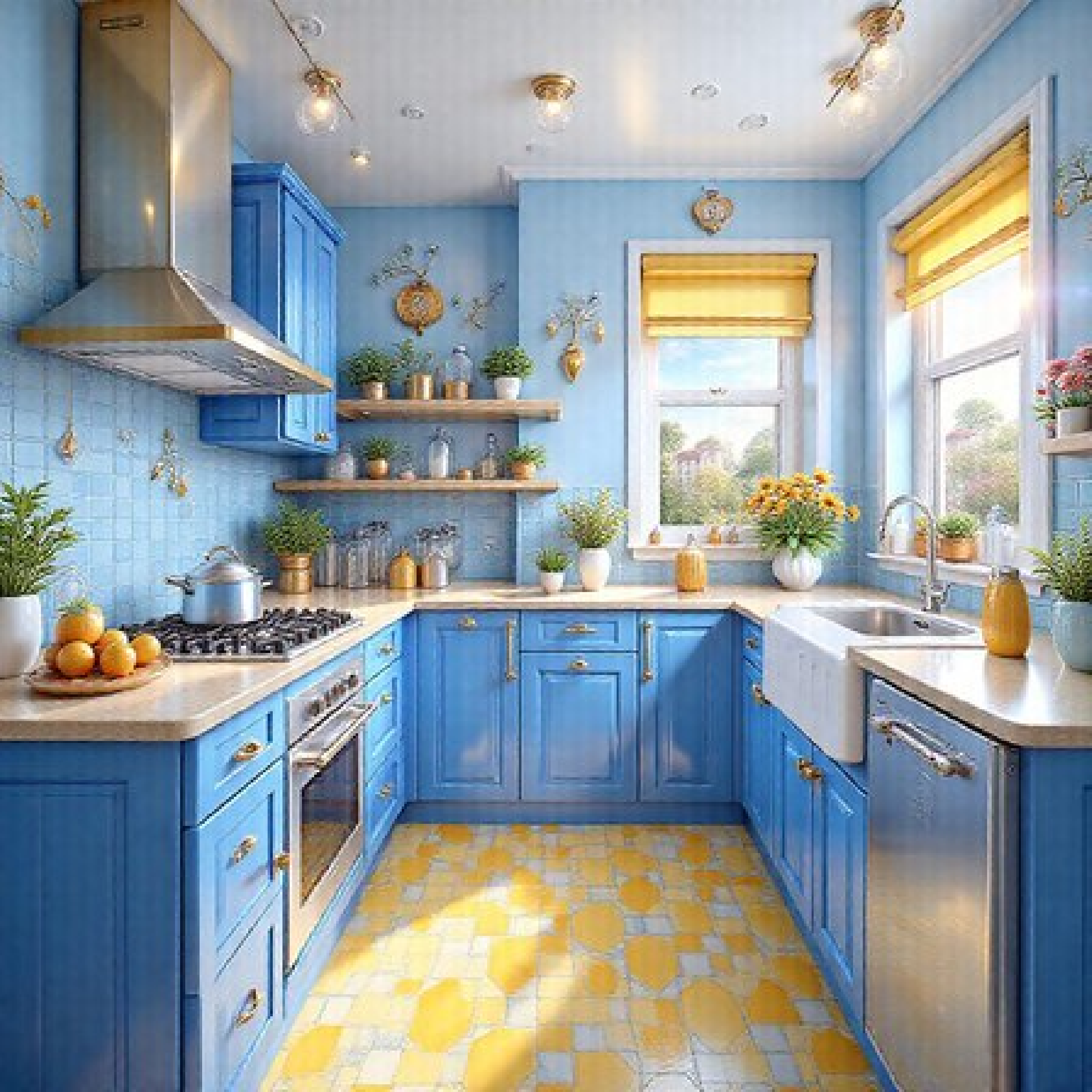}
&
\includegraphics[width=0.126\textwidth]{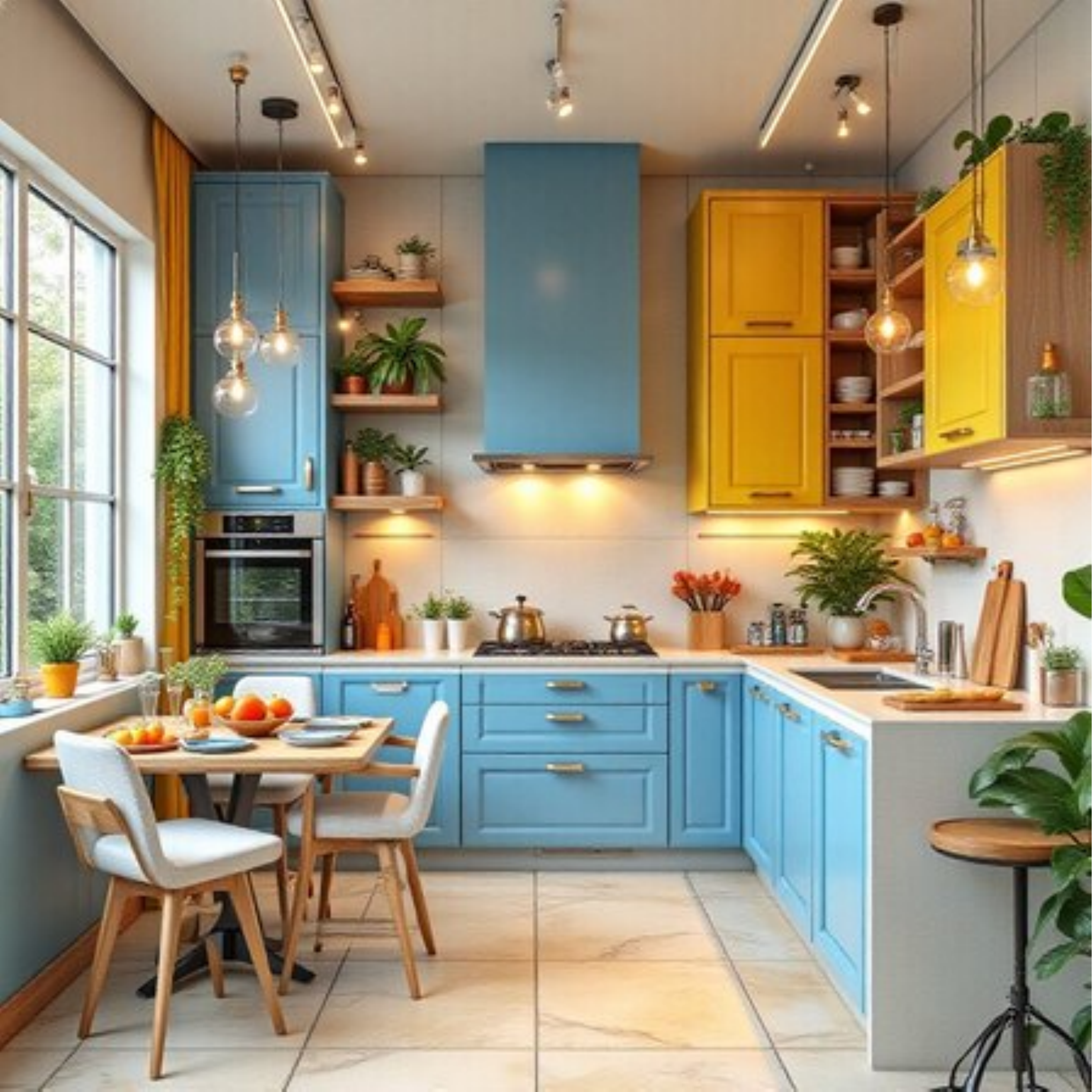} \\

\multicolumn{7}{c}{
\scriptsize\emph{``A modern kitchen that is bright and painted blue and yellow.''}
} \\[0.3em]

\includegraphics[width=0.126\textwidth]{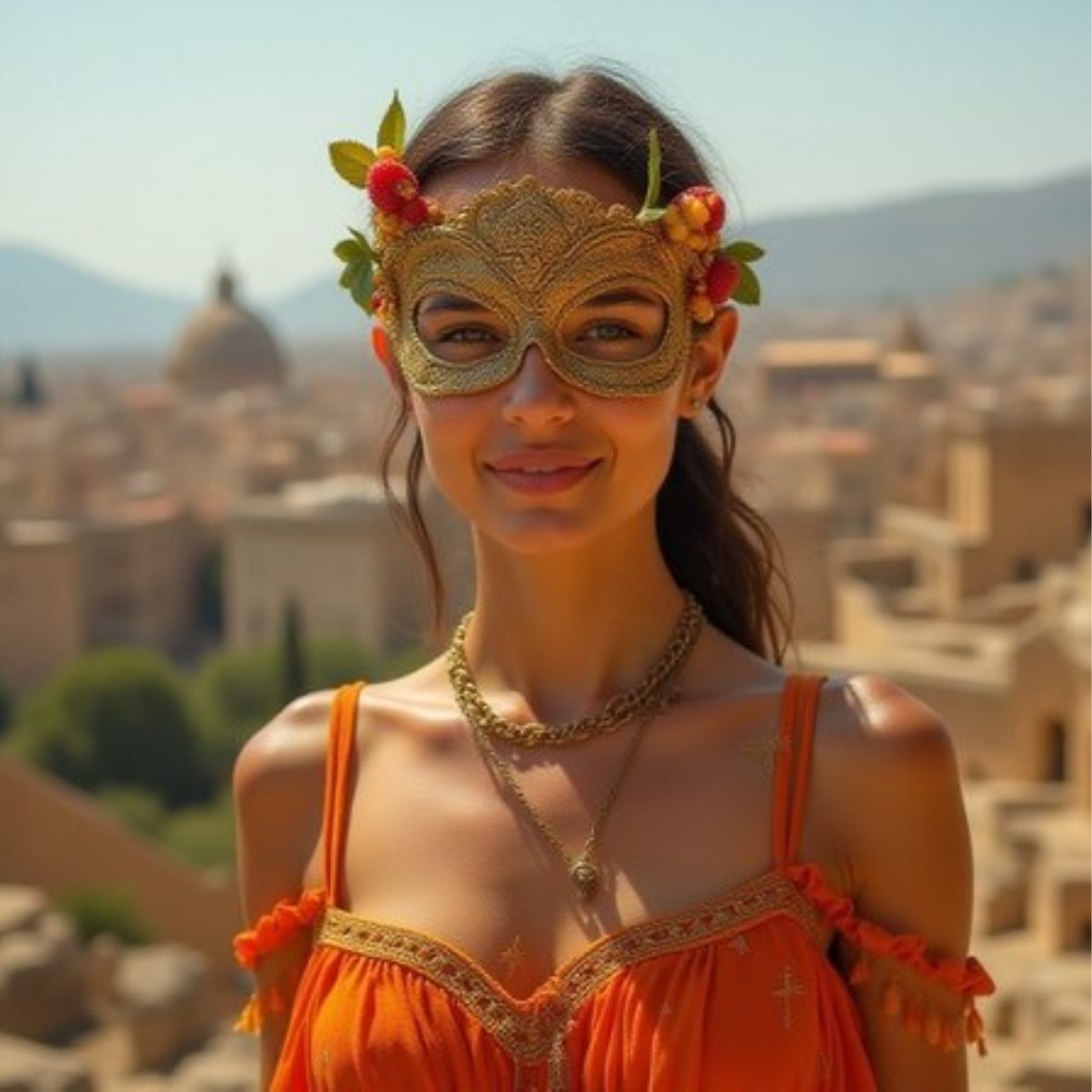}
&
\includegraphics[width=0.126\textwidth]{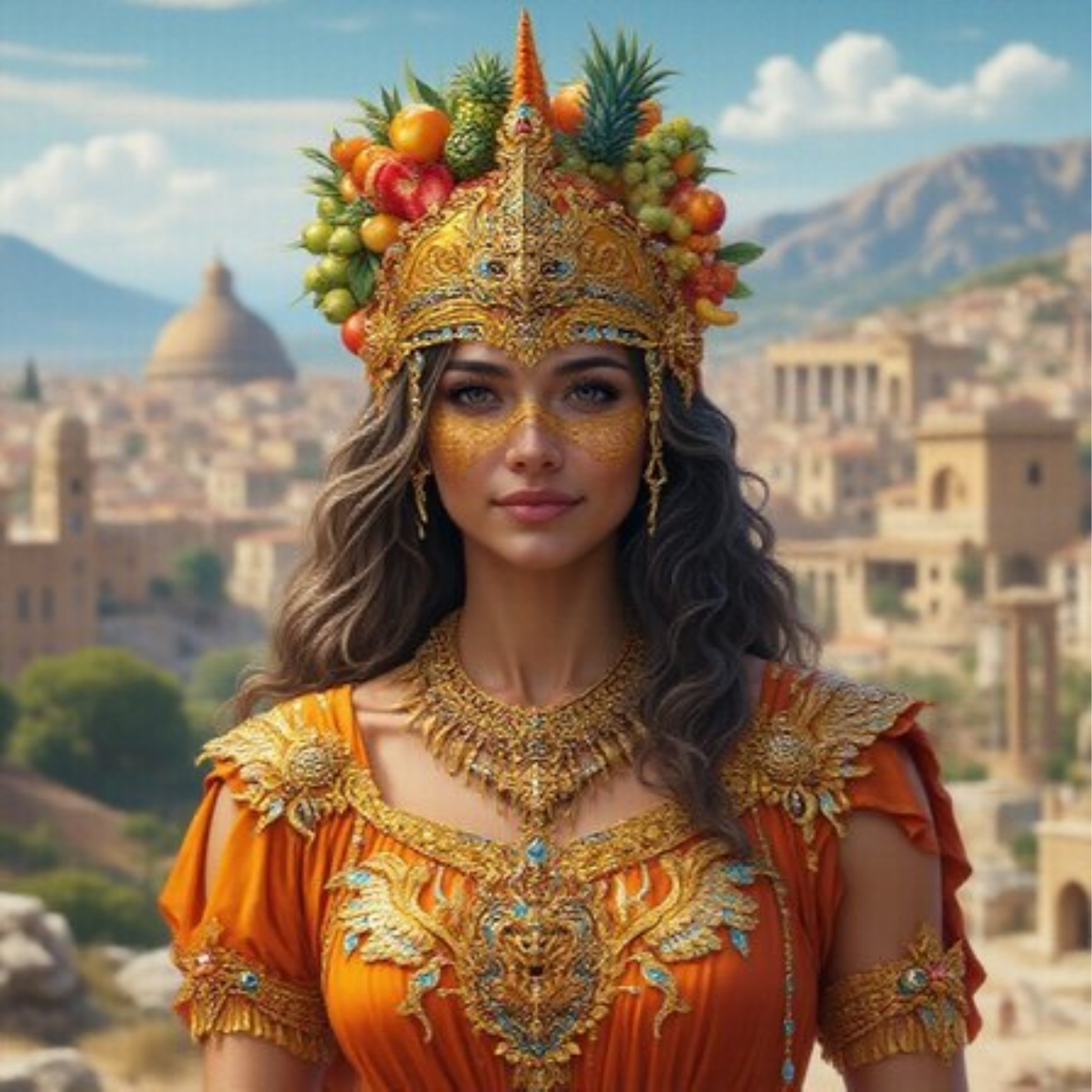}
&
\includegraphics[width=0.126\textwidth]{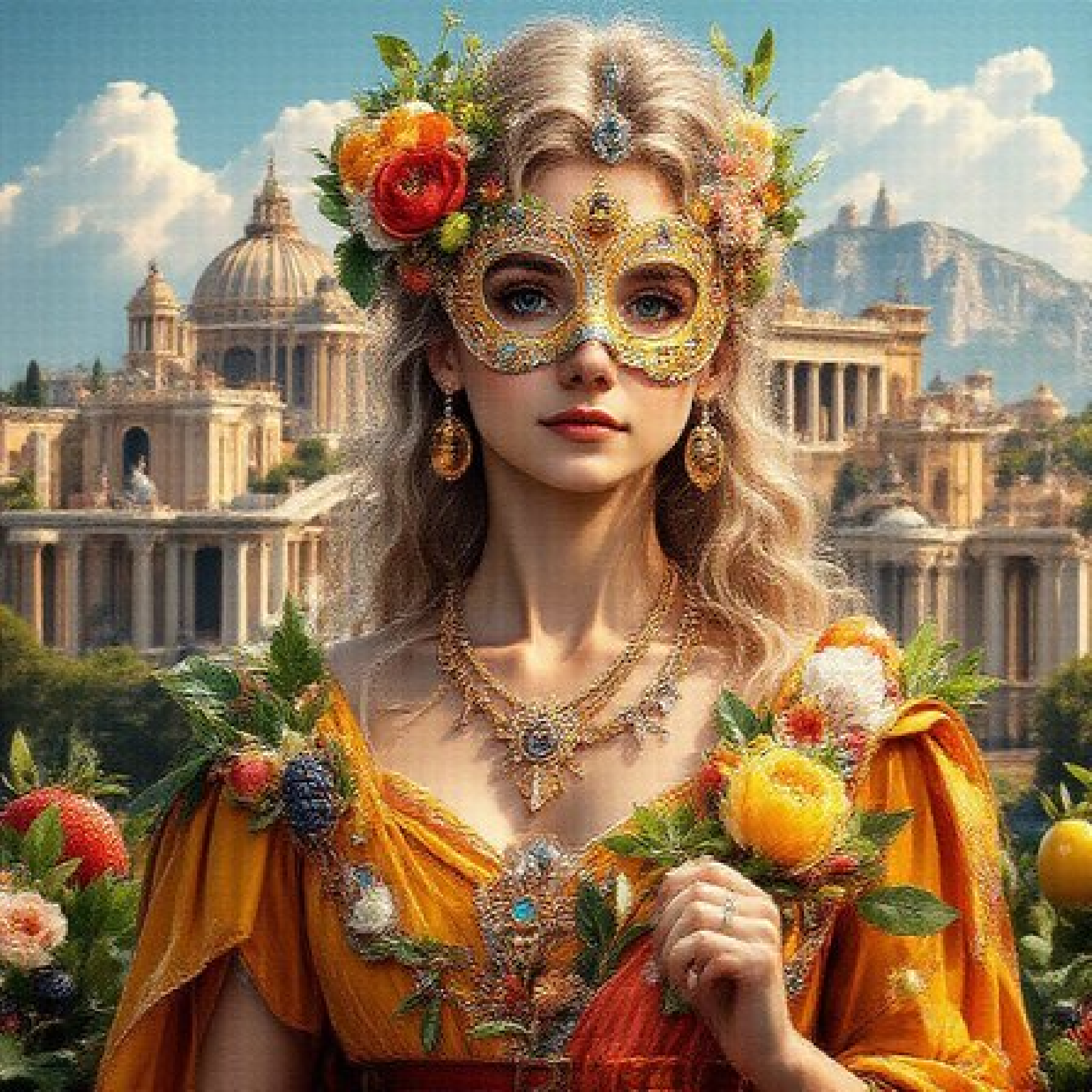}
&
\includegraphics[width=0.126\textwidth]{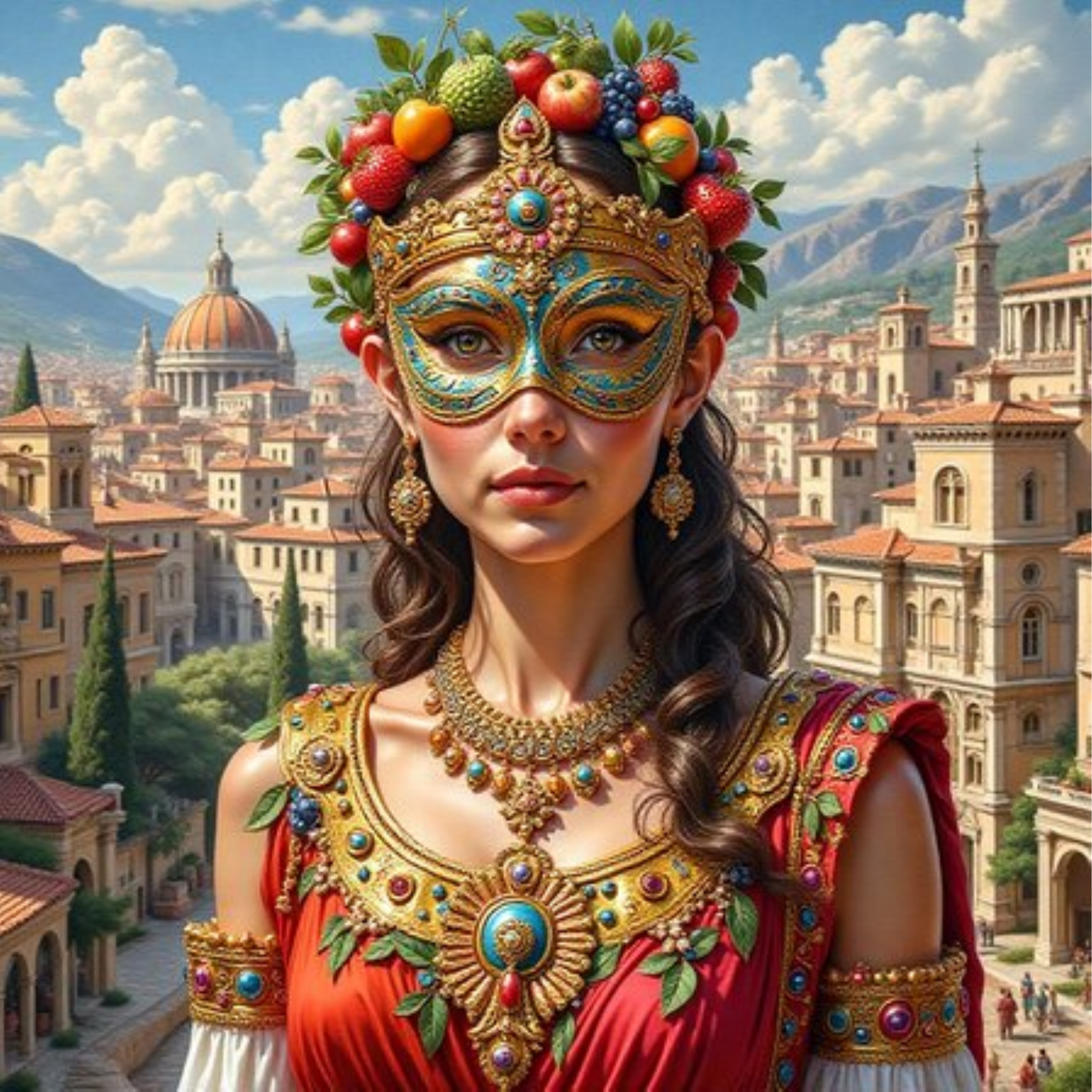}
&
\includegraphics[width=0.126\textwidth]{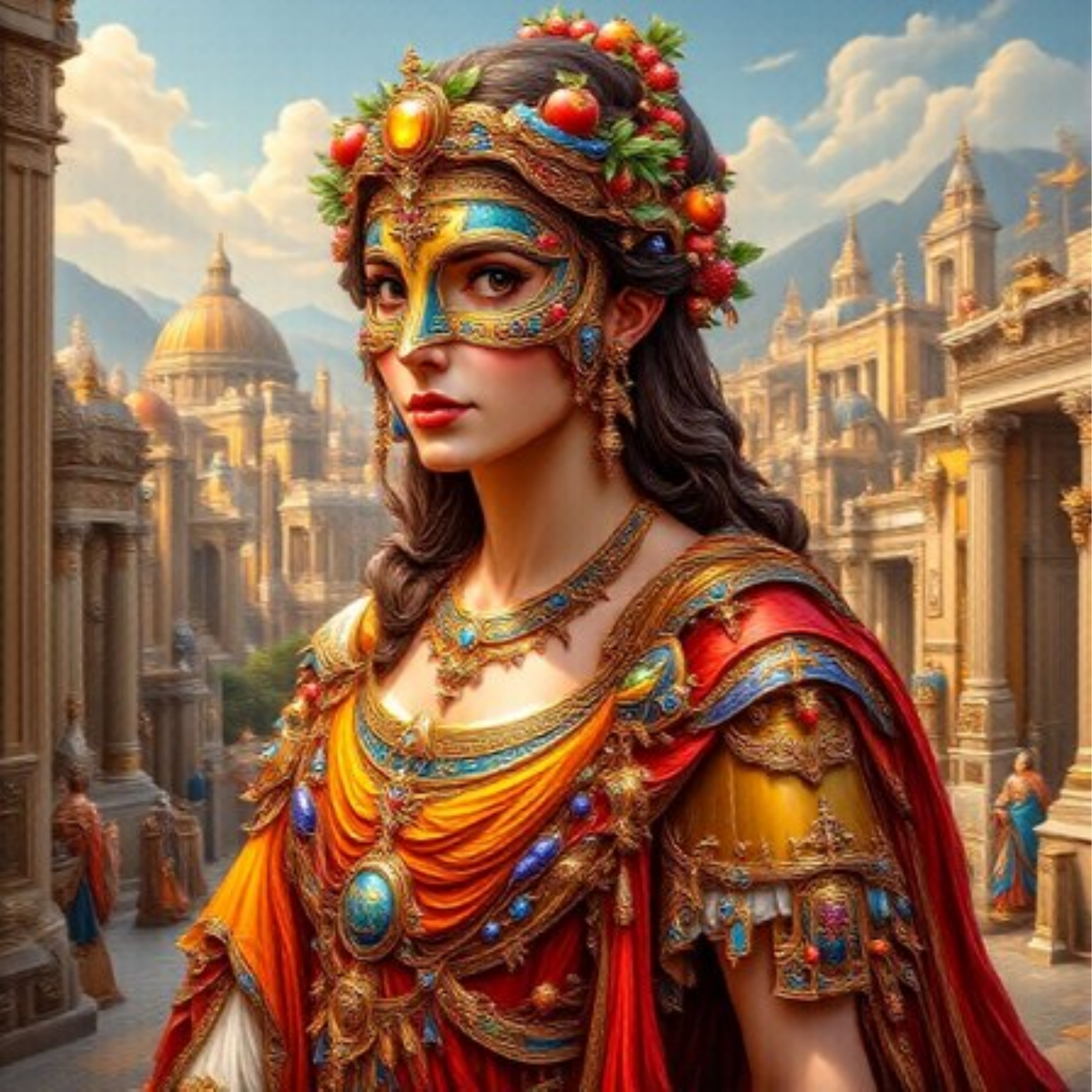}
&
\includegraphics[width=0.126\textwidth]{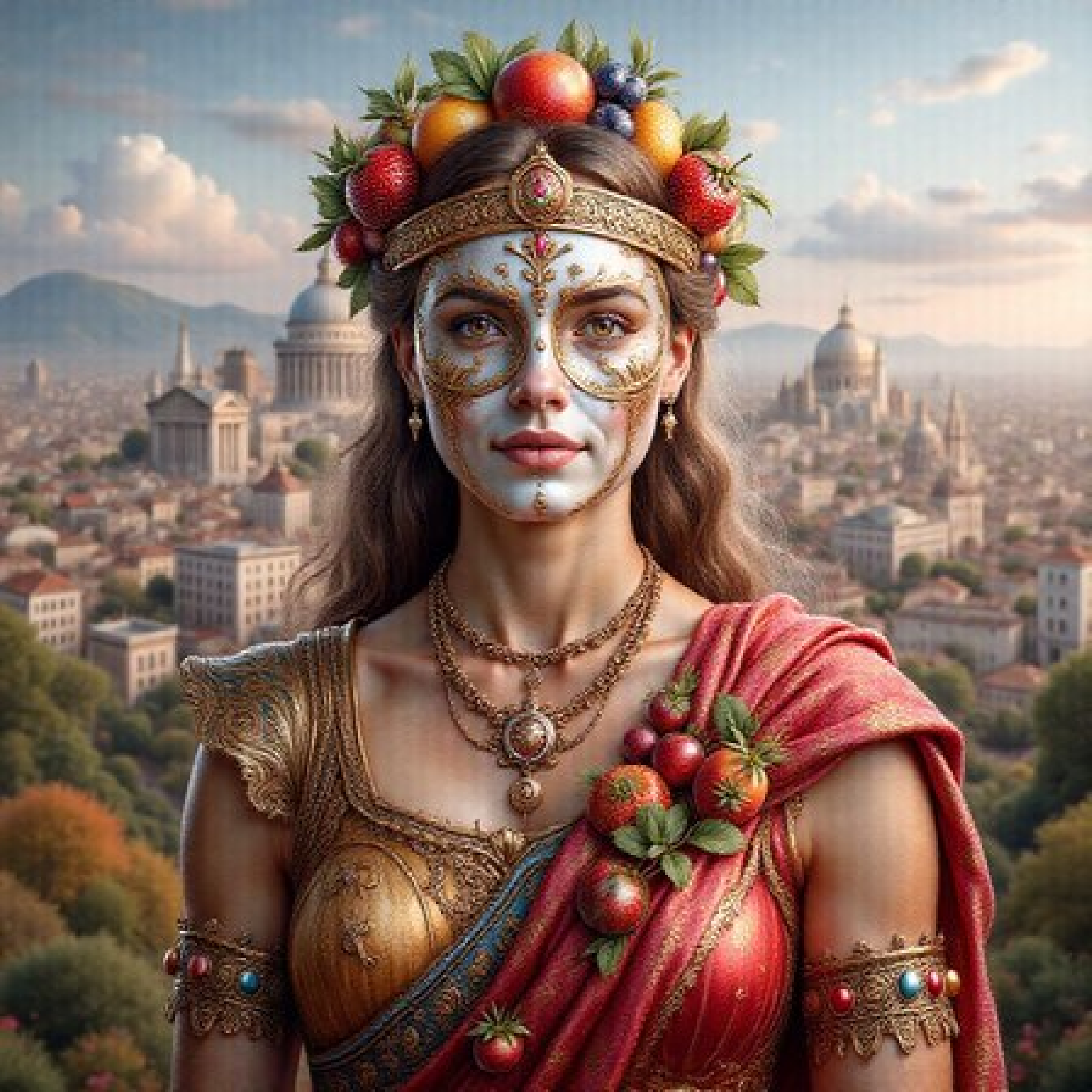}
&
\includegraphics[width=0.126\textwidth]{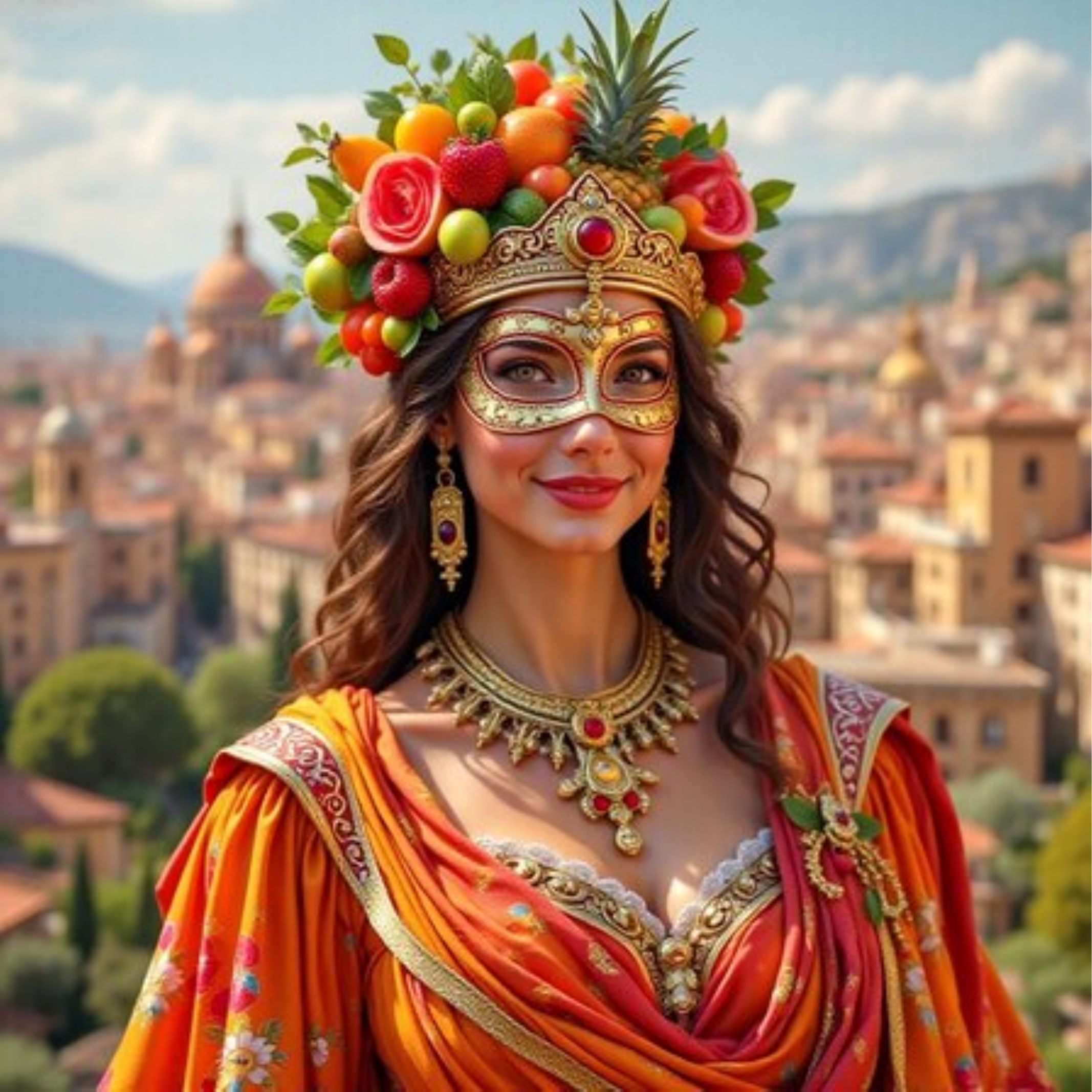} \\

\multicolumn{7}{c}{
\scriptsize\emph{``A young Latin woman wearing a Greek mask and a fruit-based dress in front of an ancient city.''}
} \\[0.3em]

\includegraphics[width=0.126\textwidth]{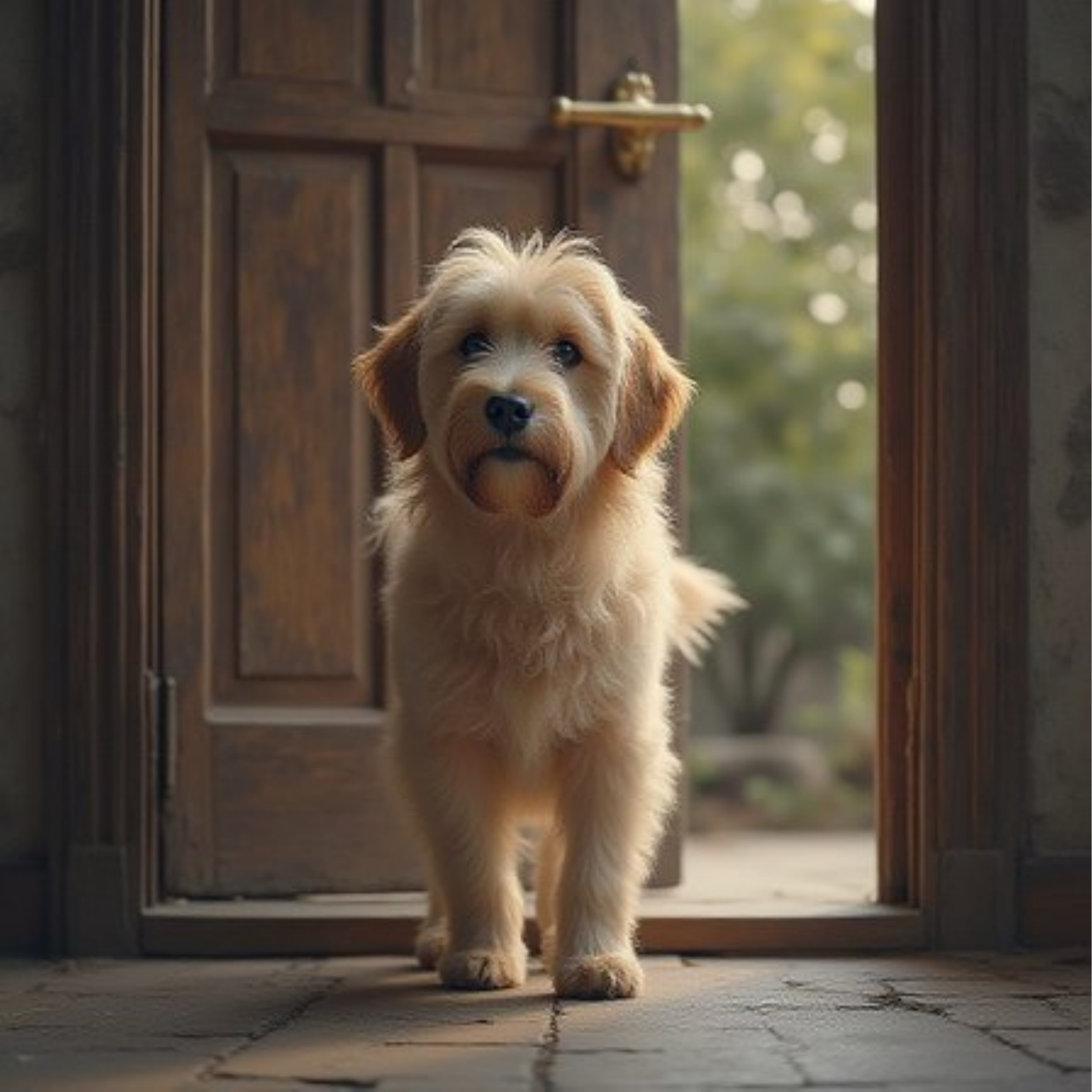}
&
\includegraphics[width=0.126\textwidth]{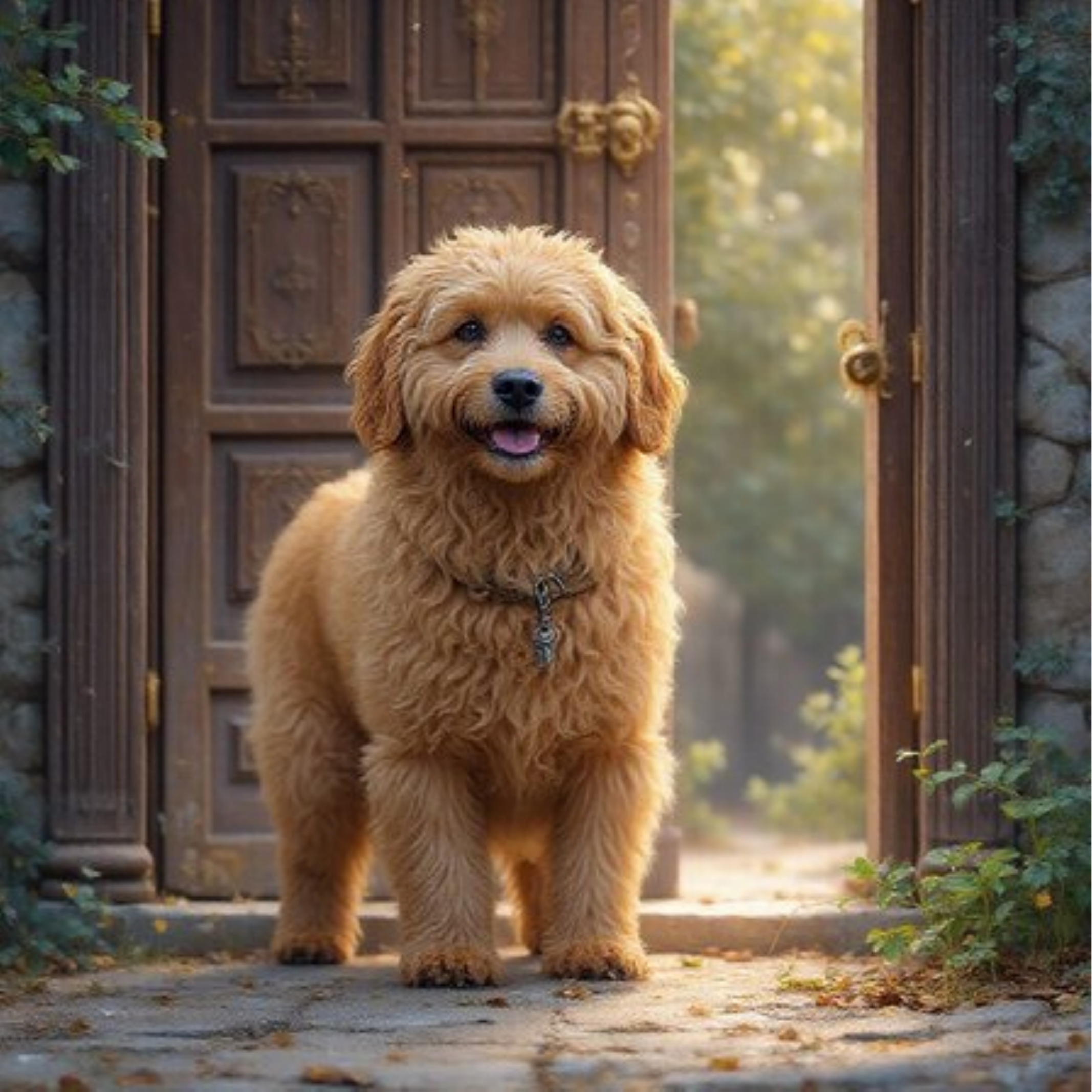}
&
\includegraphics[width=0.126\textwidth]{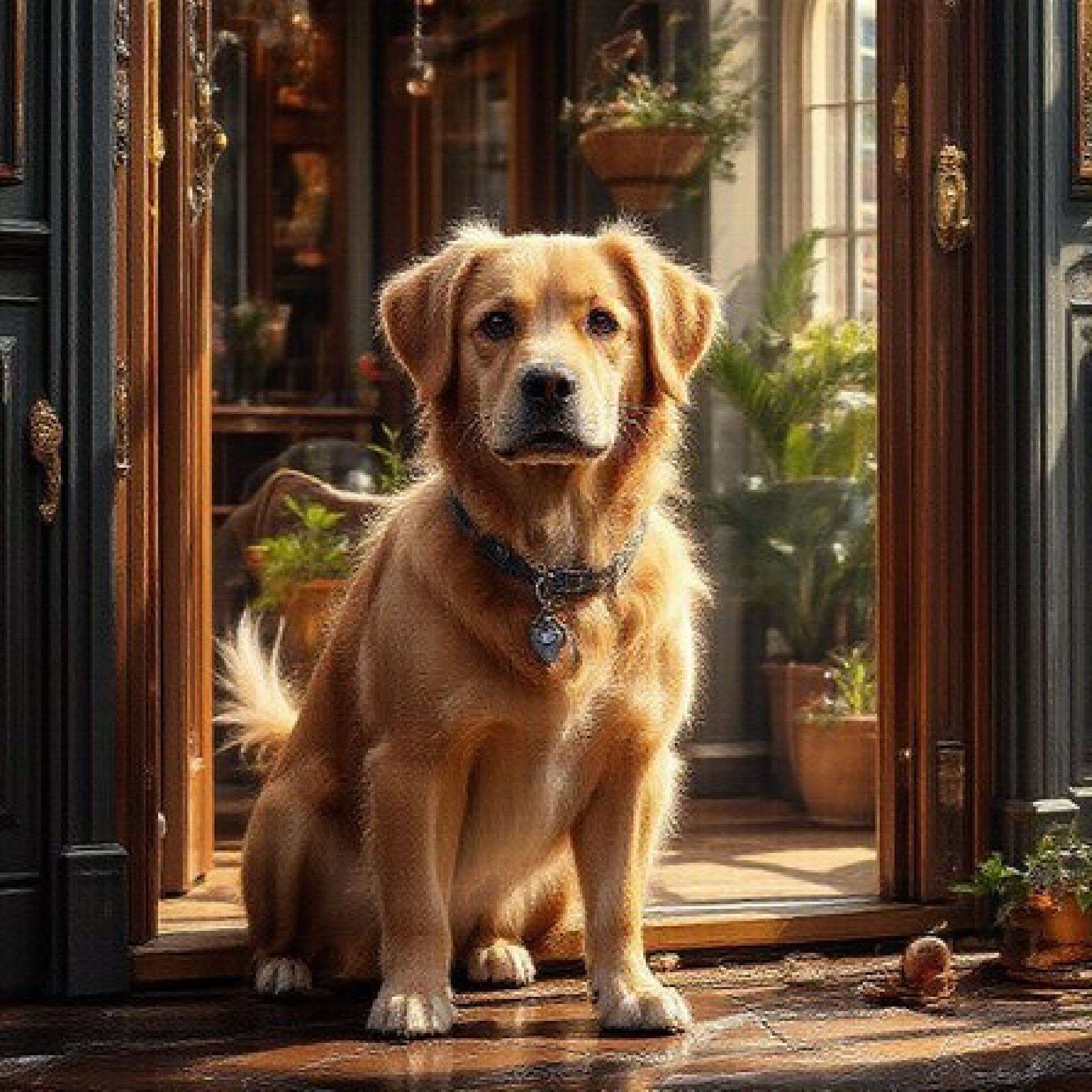}
&
\includegraphics[width=0.126\textwidth]{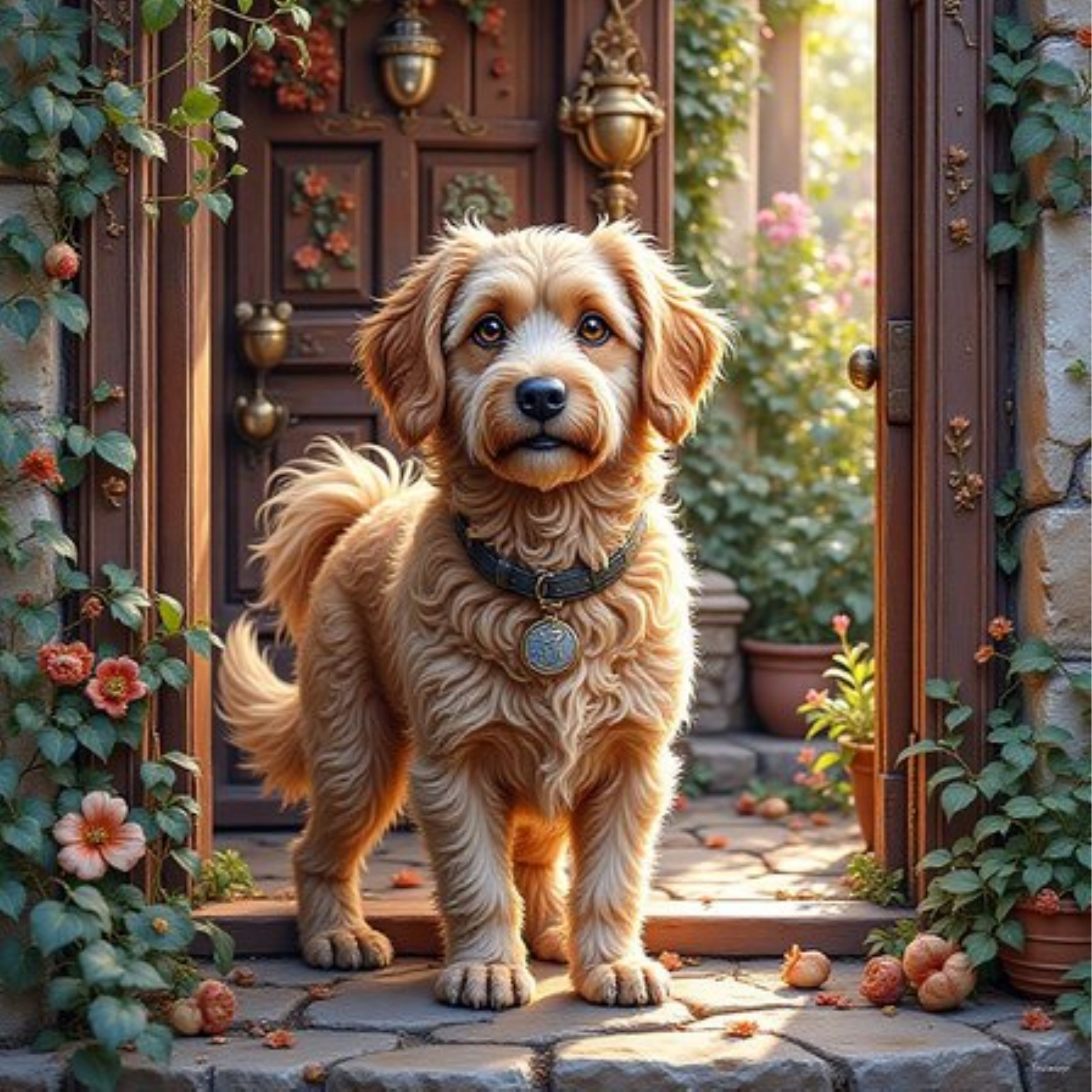}
&
\includegraphics[width=0.126\textwidth]{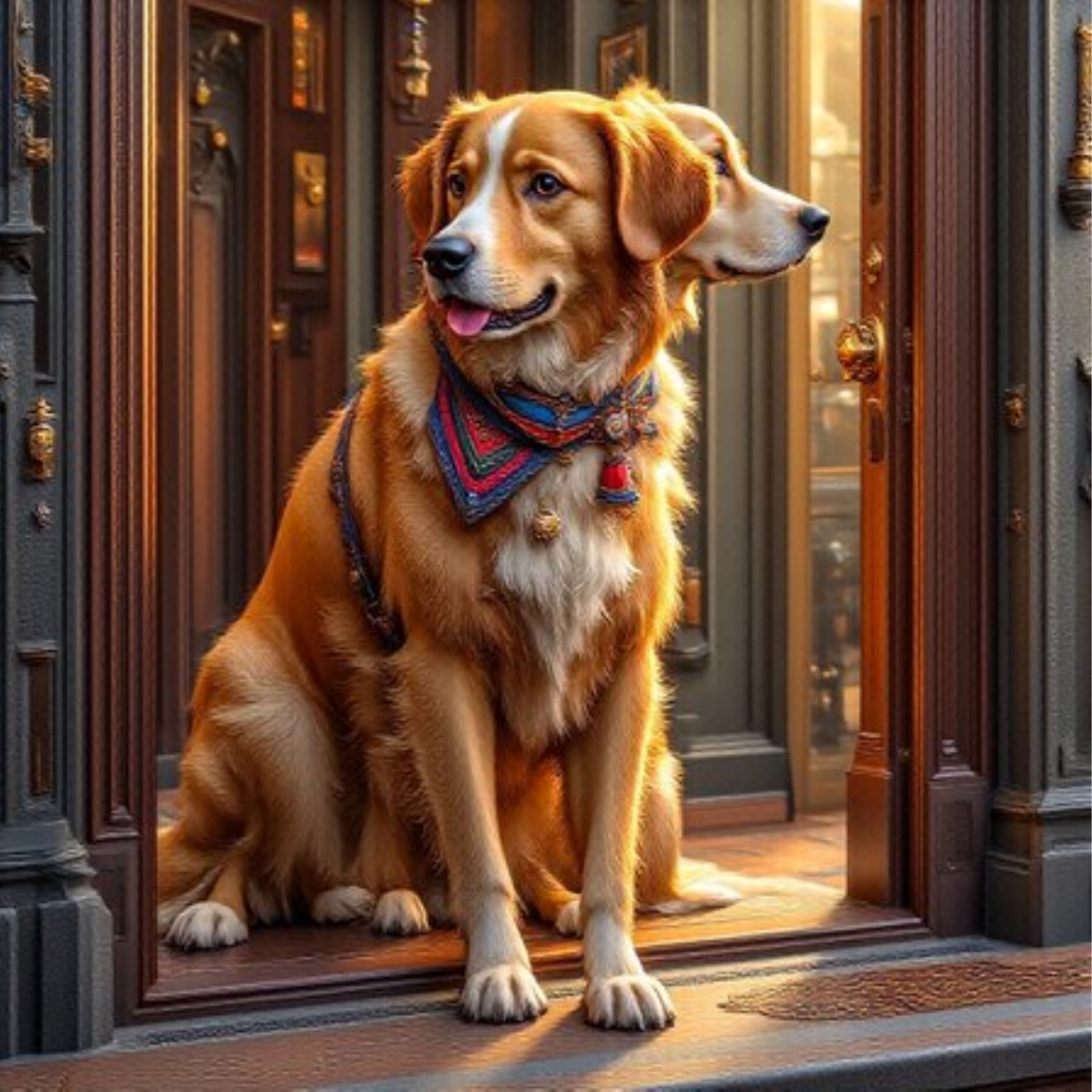}
&
\includegraphics[width=0.126\textwidth]{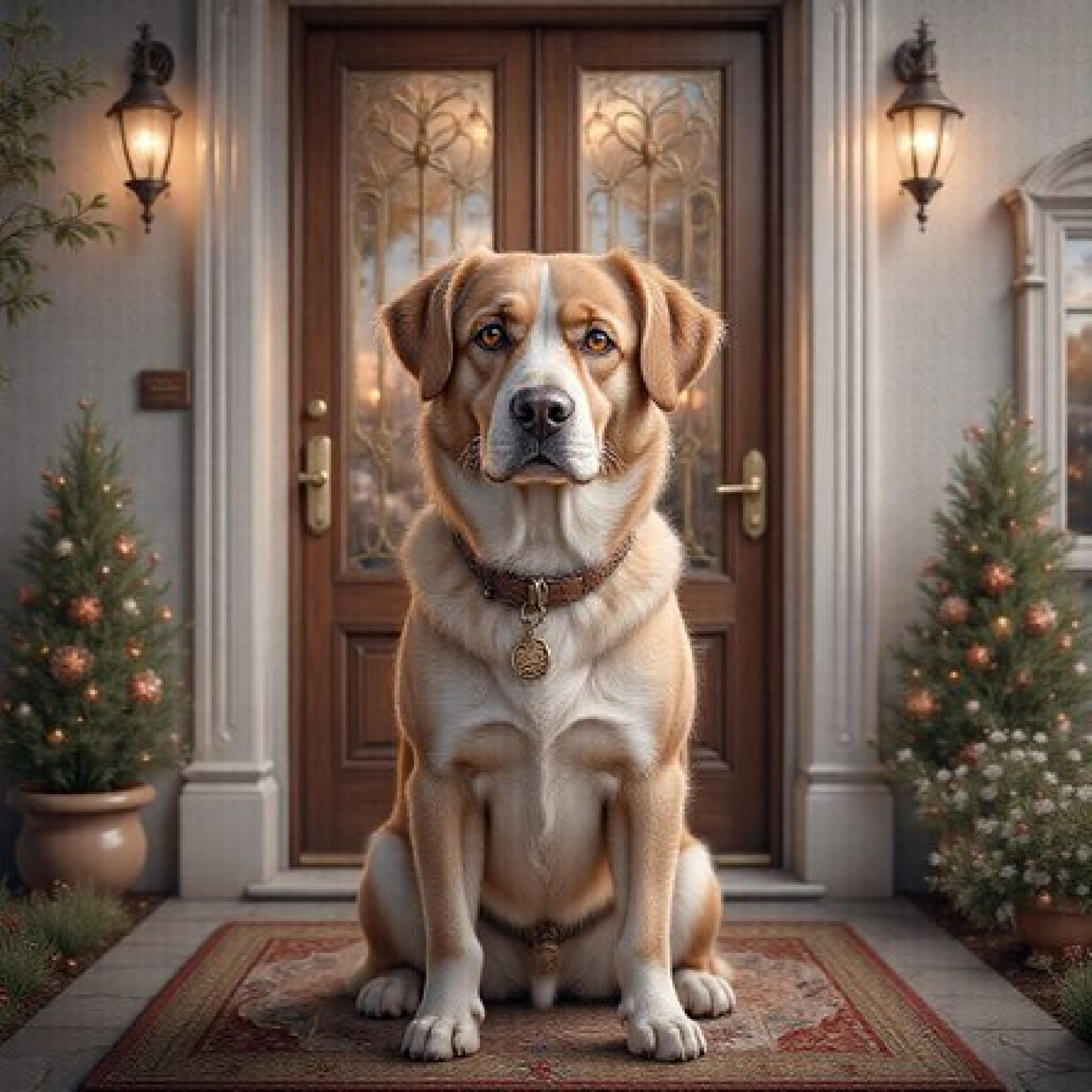}
&
\includegraphics[width=0.126\textwidth]{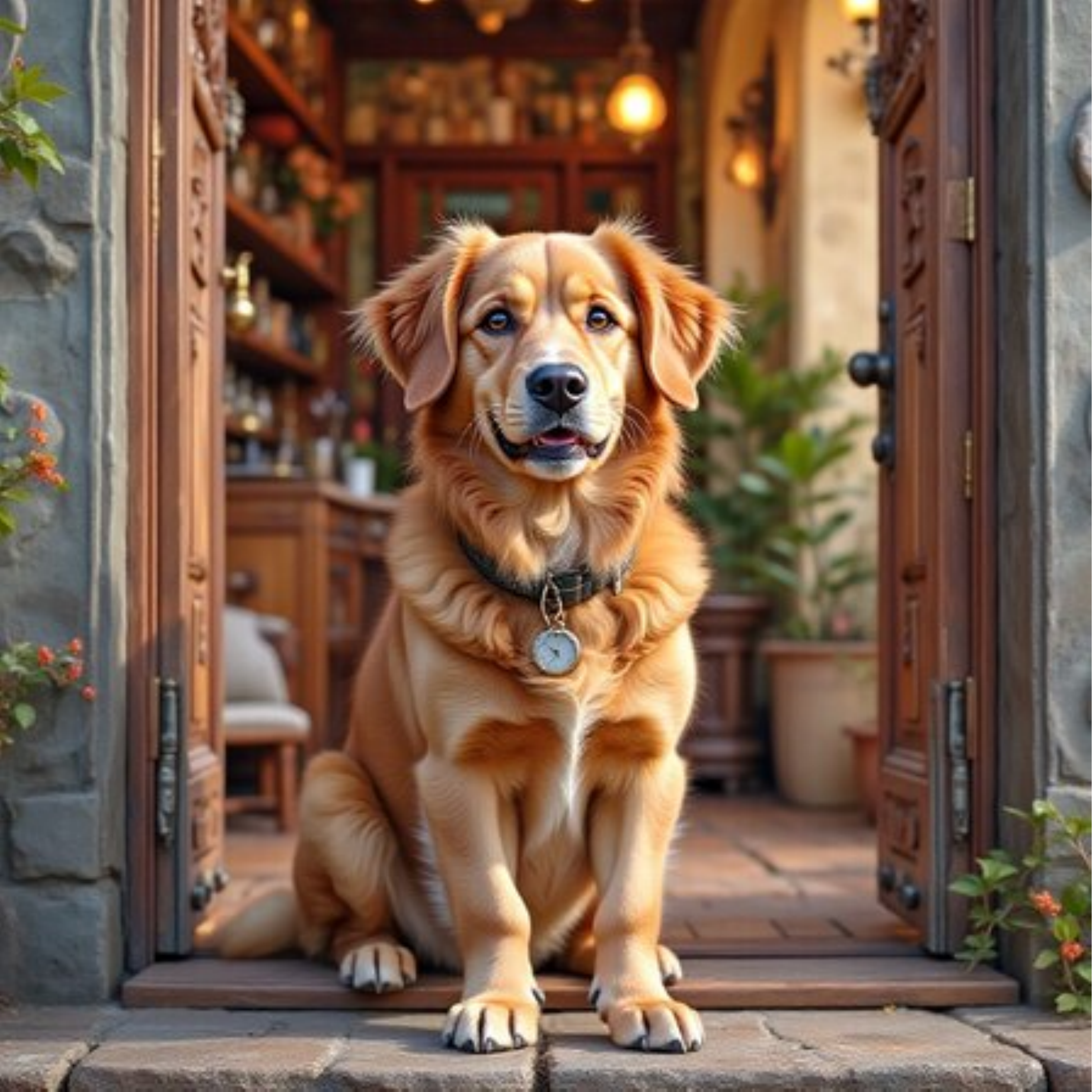} \\

\multicolumn{7}{c}{
\scriptsize\emph{``A dog standing in front of a doorway.''}
}
\end{tabular}

\caption{Qualitative comparison on shared prompts using FLUX.1-dev. $\dagger$ denotes checkpoints released by the original authors.}
\label{fig:qualitative_results}
\end{figure}

%% file: Sections/conclusion.tex
\section{Limitations}

PTO relies on the heuristic assumption that a reference trajectory's terminal reward can guide updates at intermediate denoising steps. A theoretical justification for this assumption remains an open problem.

Across all three backbones, joint training with PTO improves all three target rewards but lowers CLIPScore relative to the base model (Table~\ref{tab:joint_rewards}). On FLUX.1-dev, we also observe a decrease in CLIPScore across all evaluated inference schedules when training on HPS-v2.1 alone (Tables~\ref{tab:main_result} and~\ref{tab:16steps_result}).

Our experiments focus on text-to-image generation with limited data and compute. How well PTO scales to larger training budgets or transfers to video and audio generation remains to be explored.

\section{Conclusion}
\label{sec:conclusion}

We present \textbf{Pairwise Trajectory Optimization (PTO)}, an ODE-native framework for efficient preference alignment of flow-based generative models. PTO performs trajectory-level exploration through correlated initial noise and directly compares the resulting deterministic trajectories within each prompt group. By weighting these comparisons with the advantages of the reference trajectories, our method propagates preference feedback from the final images to intermediate ODE states. With 1,200 training prompts and eight-step rollouts, PTO achieves the highest HPS-v2.1 score in our main FLUX.1-dev comparison. PTO uses approximately 27 GPU-hours of training, fewer than any of the three GRPO-based baselines. Across FLUX.1-dev, Z-Image-Turbo, and SD3.5-Medium, joint training with PTO improves all three target rewards relative to the corresponding base model.

%% file: Sections/appendix.tex
\section{Training Configuration}
\label{app:appendix_implementation}

\begingroup
\setlength{\intextsep}{5pt plus 1pt minus 1pt}
\setlength{\parskip}{2pt}
\setlength{\belowcaptionskip}{3pt}

\begin{table}[h]
\centering
\caption{PTO training settings on FLUX.1-dev.}
\label{tab:hyperparams}
\small
\setlength{\tabcolsep}{4pt}
\renewcommand{\arraystretch}{1.0}
\begin{tabular*}{\linewidth}{@{\extracolsep{\fill}}lclc@{}}
\toprule
\textbf{Training configuration} & \textbf{Value} & \textbf{PTO hyperparameters} & \textbf{Value} \\
\midrule
Training resolution & $720\times720$ & Group size $G$ & 12 \\
Training iterations & 300 & Primaries per prompt $2m$ & 4 \\
Prompts per iteration & 4 & Primaries per prompt per optimizer step $B$ & 2 \\
Sampling steps $T$ & 8 & Noise perturbation $\alpha$ & 0.3 \\
Learning rate & $5\times10^{-6}$ & Transition sampling fraction $\tau$ & 0.6 \\
Optimizer & AdamW & Ratio clipping range $\epsilon$ & $10^{-4}$ \\
Weight decay & $10^{-4}$ & Optimizer steps per iteration & 2 \\
Mixed precision & bfloat16 & Max gradient norm & 1.0 \\
GPUs & $4\times$ NVIDIA A100 & Sampler seed & 1223627 \\
\bottomrule
\end{tabular*}
\end{table}

\begin{table}[H]
\centering
\caption{Multi-reward training settings. Each method uses 48 prompts and two optimizer steps per iteration.}
\label{tab:joint_samplers}
\small
\setlength{\tabcolsep}{3pt}
\begin{tabular*}{\linewidth}{@{\extracolsep{\fill}}lccccccc@{}}
\toprule
& \multicolumn{4}{c}{Rollout settings} & \multicolumn{3}{c}{Training sampler} \\
\cmidrule(lr){2-5}\cmidrule(l){6-8}
Backbone & Group size $G$ & Iterations & Steps $T$ & Guidance & Flow-GRPO & DGPO & PTO \\
\midrule
Z-Image-Turbo & 12 & 50 & 9 & Off & Flow SDE & Euler & Euler \\
SD3.5-Medium & 24 & 40 & 25 & 1.0 & Flow SDE & DPM++ 2M & DPM++ 2M \\
\bottomrule
\end{tabular*}
\end{table}

\paragraph{Multi-reward training.}
All three methods in Table~\ref{tab:joint_samplers} standardize HPS-v2.1, PickScore, and ImageReward within each prompt group and average the resulting advantages. On Z-Image-Turbo, DGPO uses the frozen base model as its reference with $\beta=100$. We evaluate Flow-GRPO with exponential moving average (EMA) weights and DGPO and PTO with final weights on this backbone. On SD3.5-Medium, we use EMA weights for all three methods.

\paragraph{PTO updates.}
On both backbones, we use rank-32 LoRA adapters~\citep{hu2021lora} with a scaling parameter of 64, a learning rate of $3\times10^{-4}$, $\alpha=0.3$, and $\epsilon=10^{-4}$. We split each prompt's primaries into two equal blocks in their original sampling order and use one block per optimizer step. On Z-Image-Turbo ($1024\times1024$), we use two of four primaries per step and sample four of the eight nonzero transitions per primary. On SD3.5-Medium ($512\times512$), we use four of eight primaries per step and the first 24 DPM++ 2M transitions. After the first transition, we combine the current clean prediction with the previous rollout prediction and differentiate only through the current prediction.

\paragraph{Evaluation.}
For Table~\ref{tab:dance_reference}, we sample PTO and MixGRPO at $1024\times1024$ with guidance scale 3.5. We use the released MixGRPO weights throughout sampling in Table~\ref{tab:dance_reference} and Figure~\ref{fig:qualitative_results}. CLIPScore is 100 times the mean cosine similarity of paired image and text embeddings from OpenCLIP ViT-g-14 (\texttt{laion2b\_s34b\_b88k}).

\paragraph{Pairwise objective.}
We compute distances, ratios, and clipping in FP32. On FLUX.1-dev, we add $10^{-8}$ to the standard deviation in Eq.~\eqref{eq:grpo_adv}. We omit pairs whose original mean squared distance is at most $10^{-8}$. An empty reference set contributes zero to the loss.
On SD3.5-Medium, clipping affected an average of 6.5\% of valid pairs during the second optimizer step of each rollout iteration.

\paragraph{Training cost.}
Table~\ref{tab:main_result} compares end-to-end training costs over 300 iterations. The numbers of model calls, reward evaluations, and optimizer steps per iteration vary by method. On the eight-step schedule, we use \texttt{--eta\_step\_list 0 1 2 3} for GranularGRPO~\citep{zhou2025g2rpo} and \texttt{TREE\_SPLIT\_POINTS="0,2,4,6"} for BranchGRPO~\citep{li2025branchgrpo}.

Figure~\ref{fig:efficiency_curve} compares the training cost required to reach the peak smoothed HPS-v2.1 reward of DanceGRPO. We smooth both reward curves using an exponential moving average with weight $0.08$ on each new reward. PTO reaches this threshold after 123 iterations, compared with 906 for DanceGRPO, corresponding to an approximately $12\times$ speedup based on the per-iteration training times in Table~\ref{tab:main_result}.

\endgroup
\clearpage
\raggedbottom
\setlength{\intextsep}{5pt}
\section{Additional Qualitative Comparisons}
\label{app:qualitative_appendix}
\input{Figure/otherfig/otherfig1}

\input{Figure/otherfig/otherfig2}

\input{Figure/otherfig/otherfig3}

\input{Figure/otherfig/otherfig4}

%% file: Figure/otherfig/otherfig1.tex
\begin{figure}[H]
\centering
\setlength{\tabcolsep}{2pt}
\renewcommand{\arraystretch}{0.9}
\footnotesize

\begin{tabular}{@{}ccccccc@{}}
{\scriptsize FLUX.1-dev}
&
{\scriptsize DanceGRPO}
&
{\scriptsize DanceGRPO\releasedmark}
&
{\scriptsize GranularGRPO}
&
{\scriptsize BranchGRPO}
&
{\scriptsize MixGRPO\releasedmark}
&
\makebox[0.133\textwidth][c]{\scriptsize \textbf{PTO (Ours)}} \\

\includegraphics[width=0.133\textwidth]{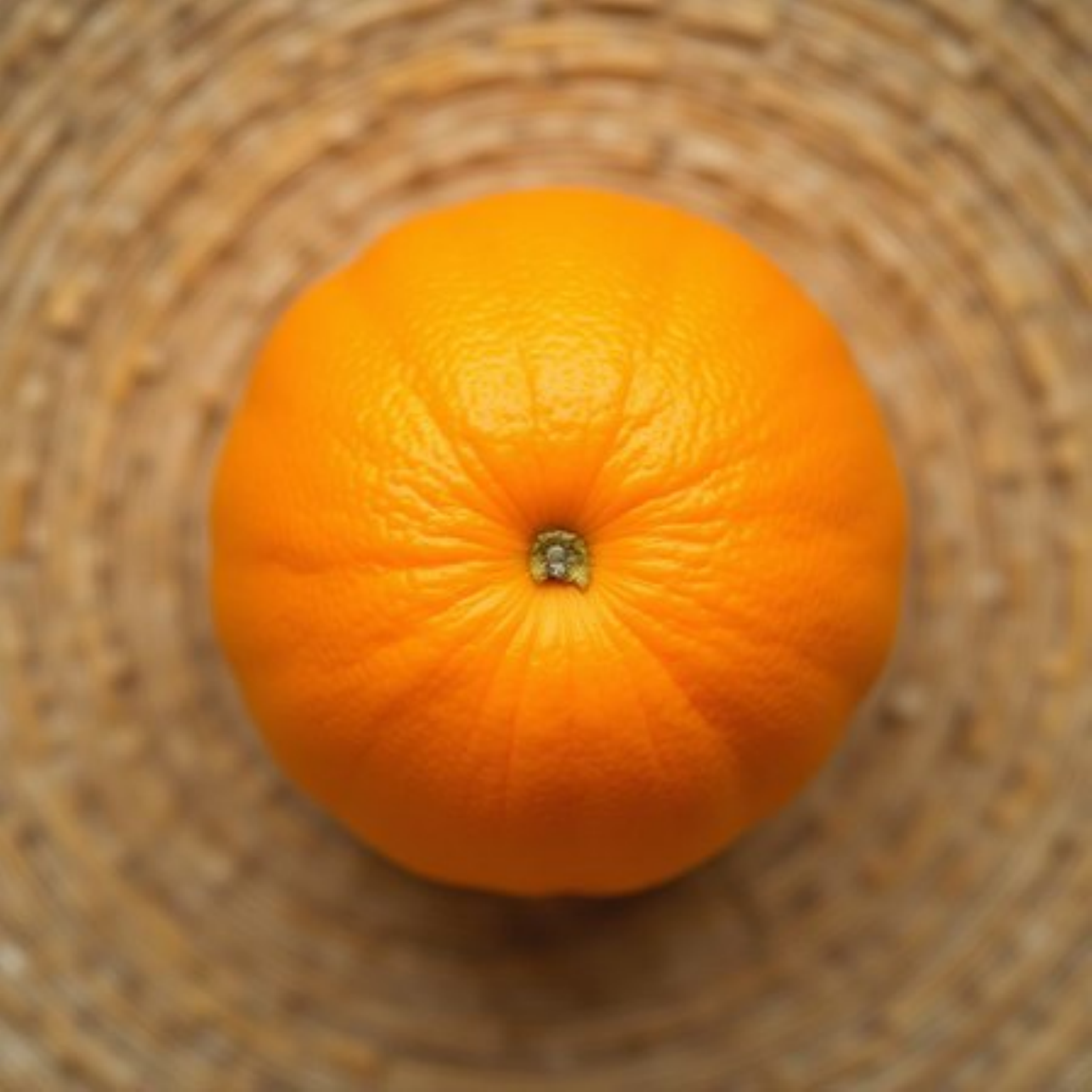}
&
\includegraphics[width=0.133\textwidth]{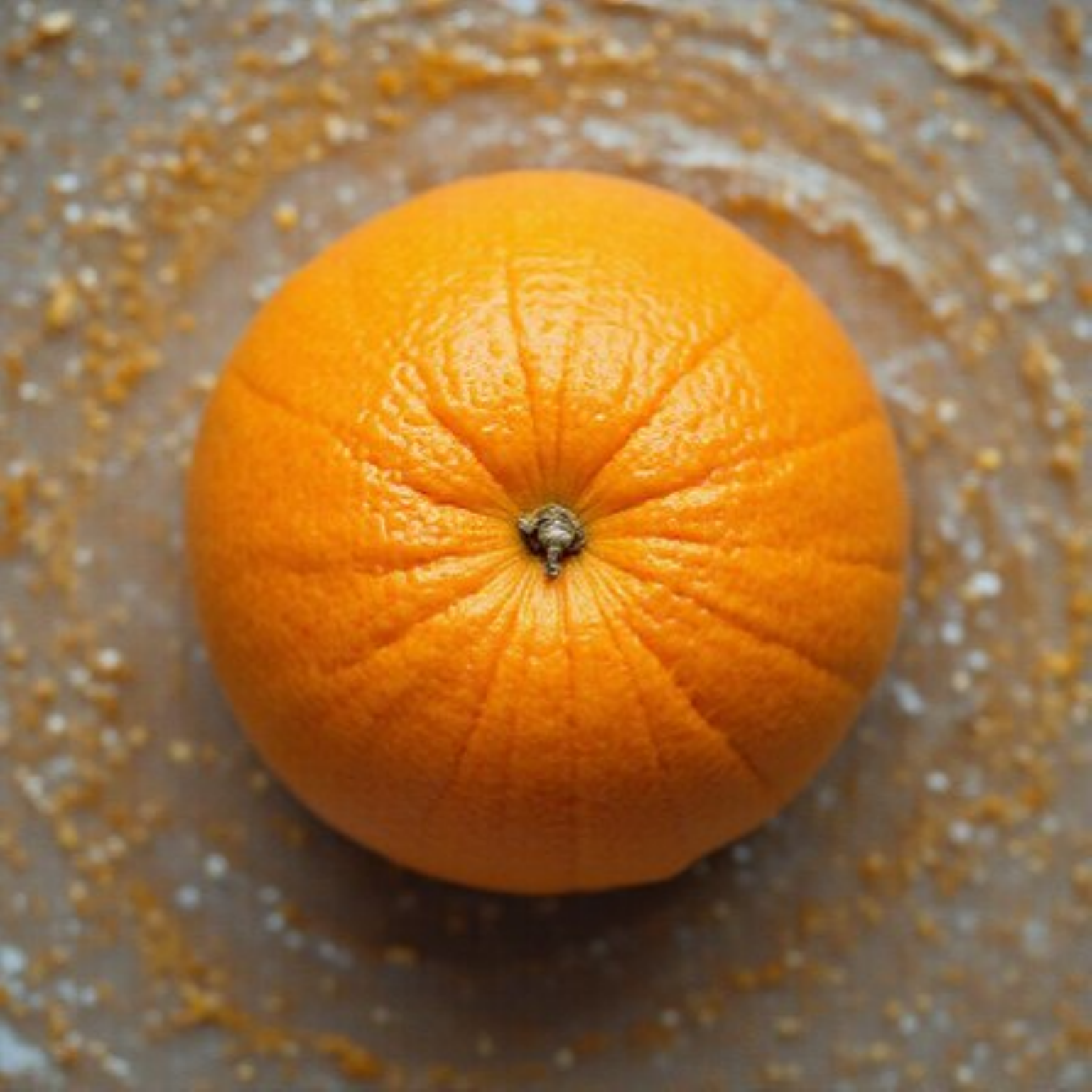}
&
\includegraphics[width=0.133\textwidth]{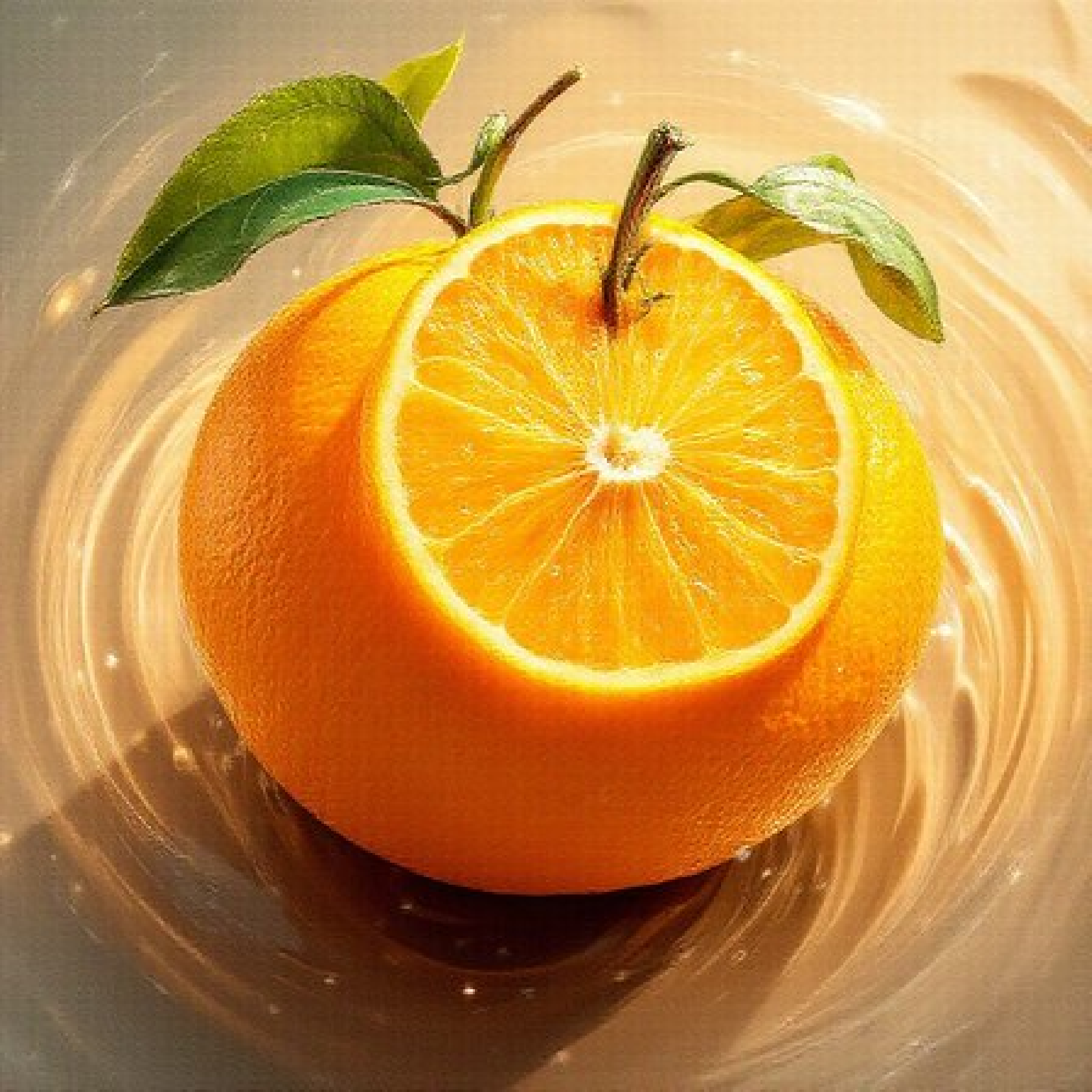}
&
\includegraphics[width=0.133\textwidth]{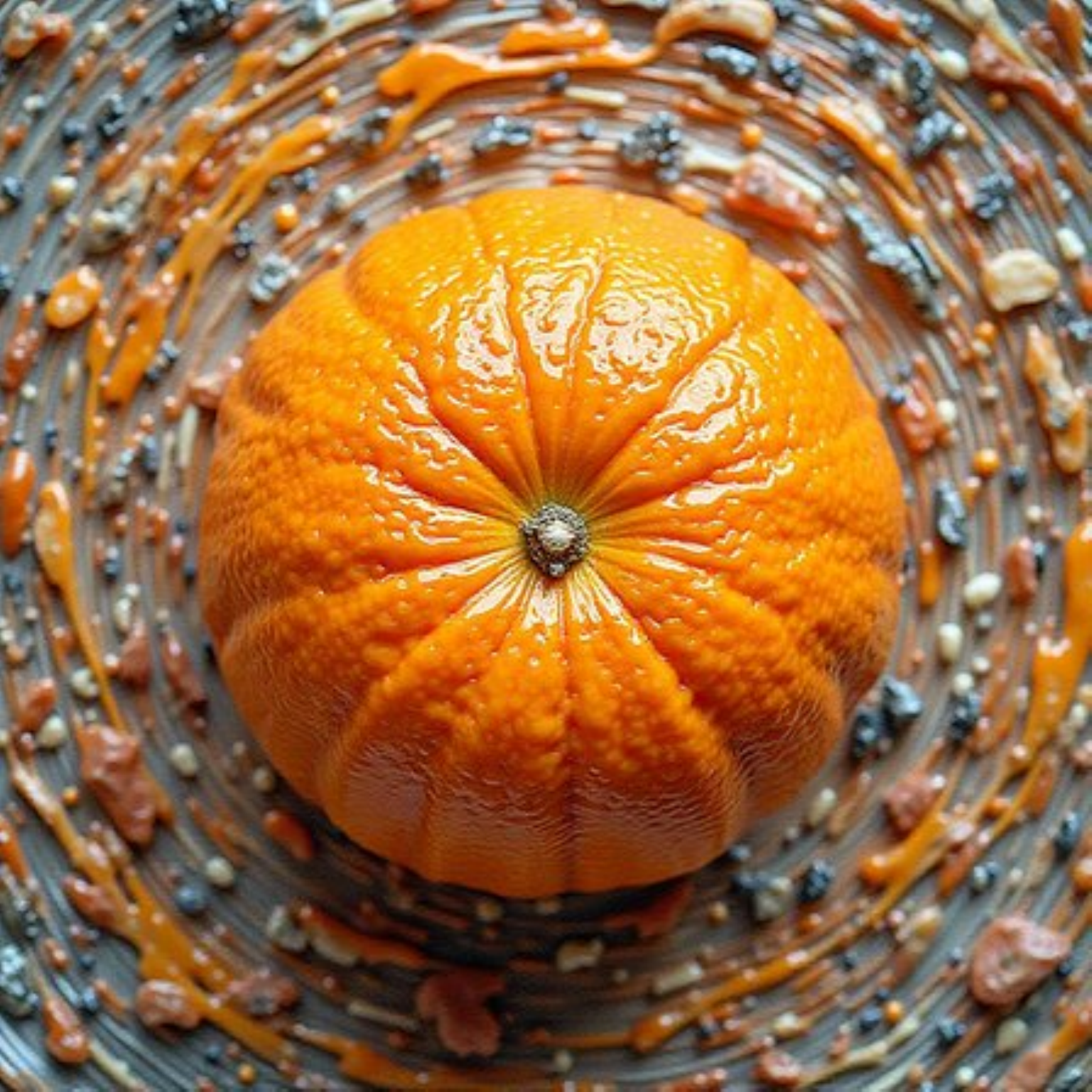}
&
\includegraphics[width=0.133\textwidth]{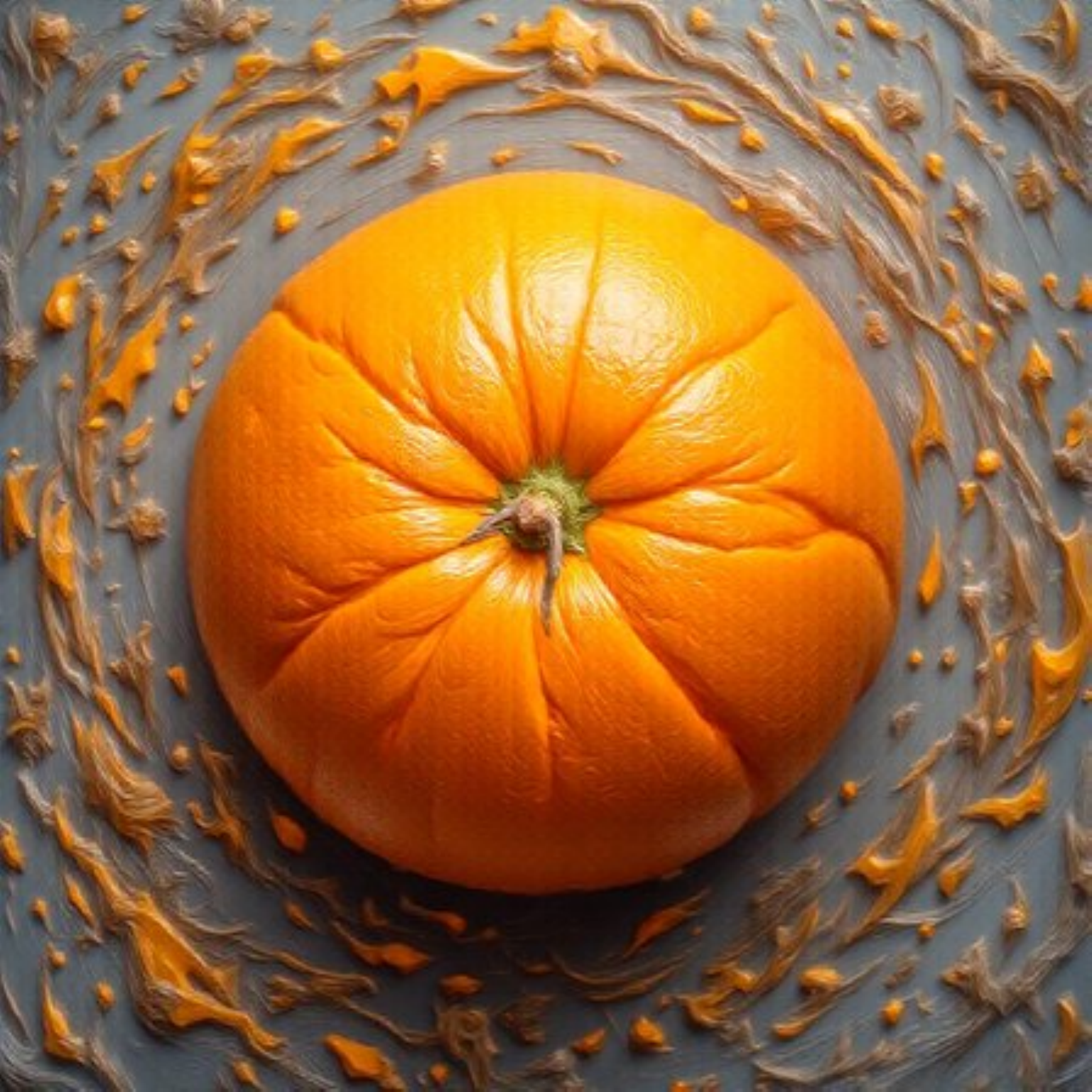}
&
\includegraphics[width=0.133\textwidth]{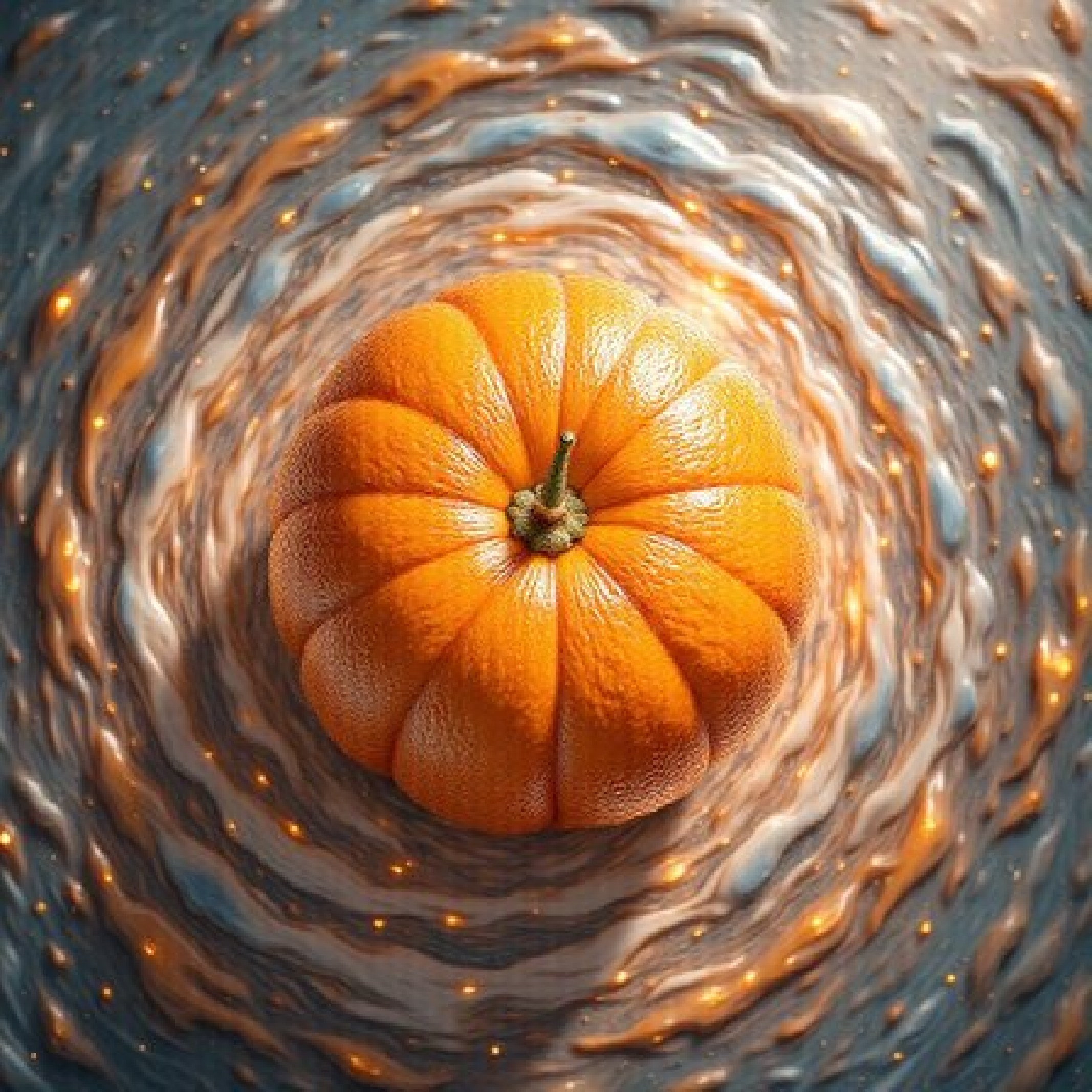}
&
\includegraphics[width=0.133\textwidth]{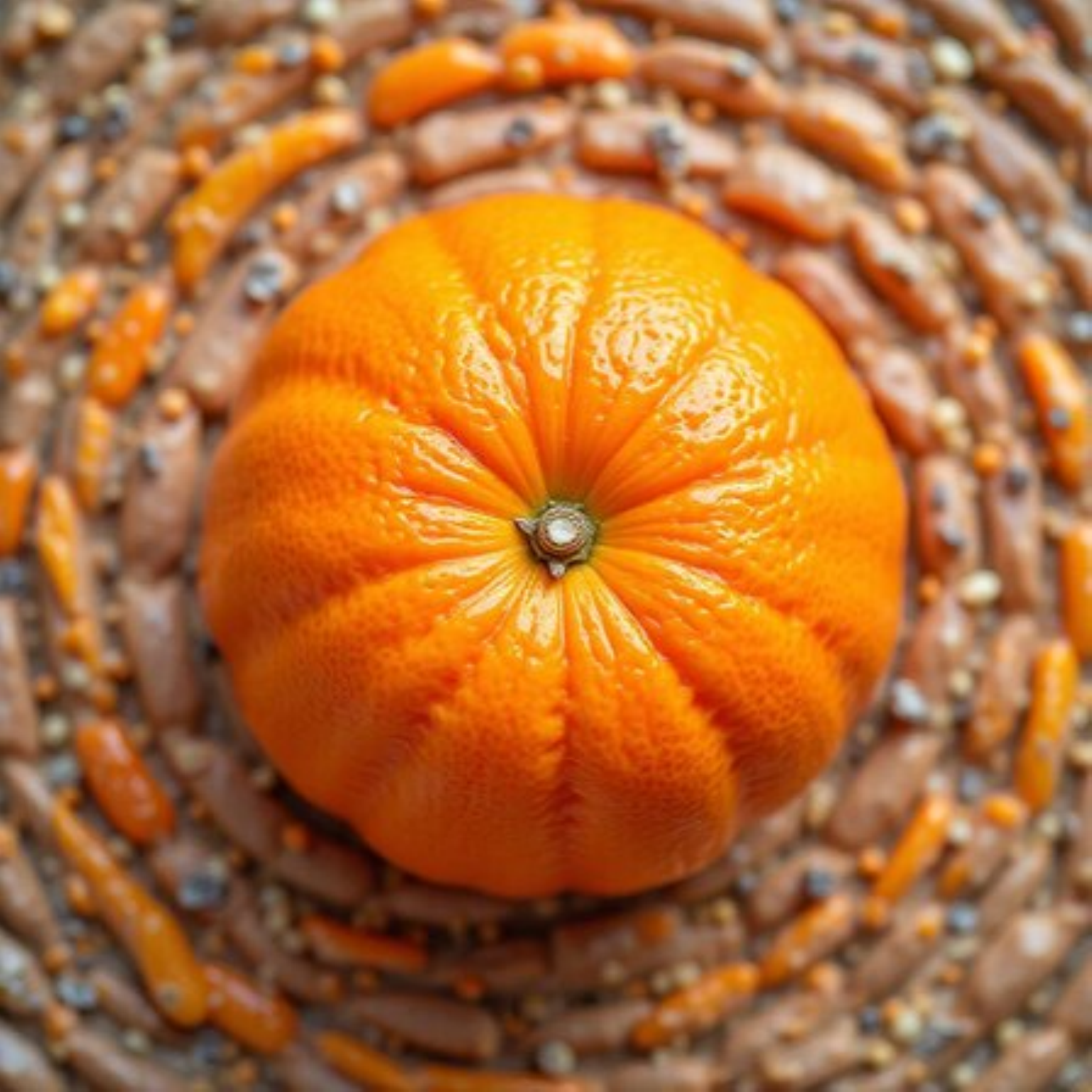} \\[3pt]

\multicolumn{7}{c}{
\scriptsize\emph{``A photo of an orange from above, looking down on it sitting on a swirled background.''}
} \\[15pt]

\includegraphics[width=0.133\textwidth]{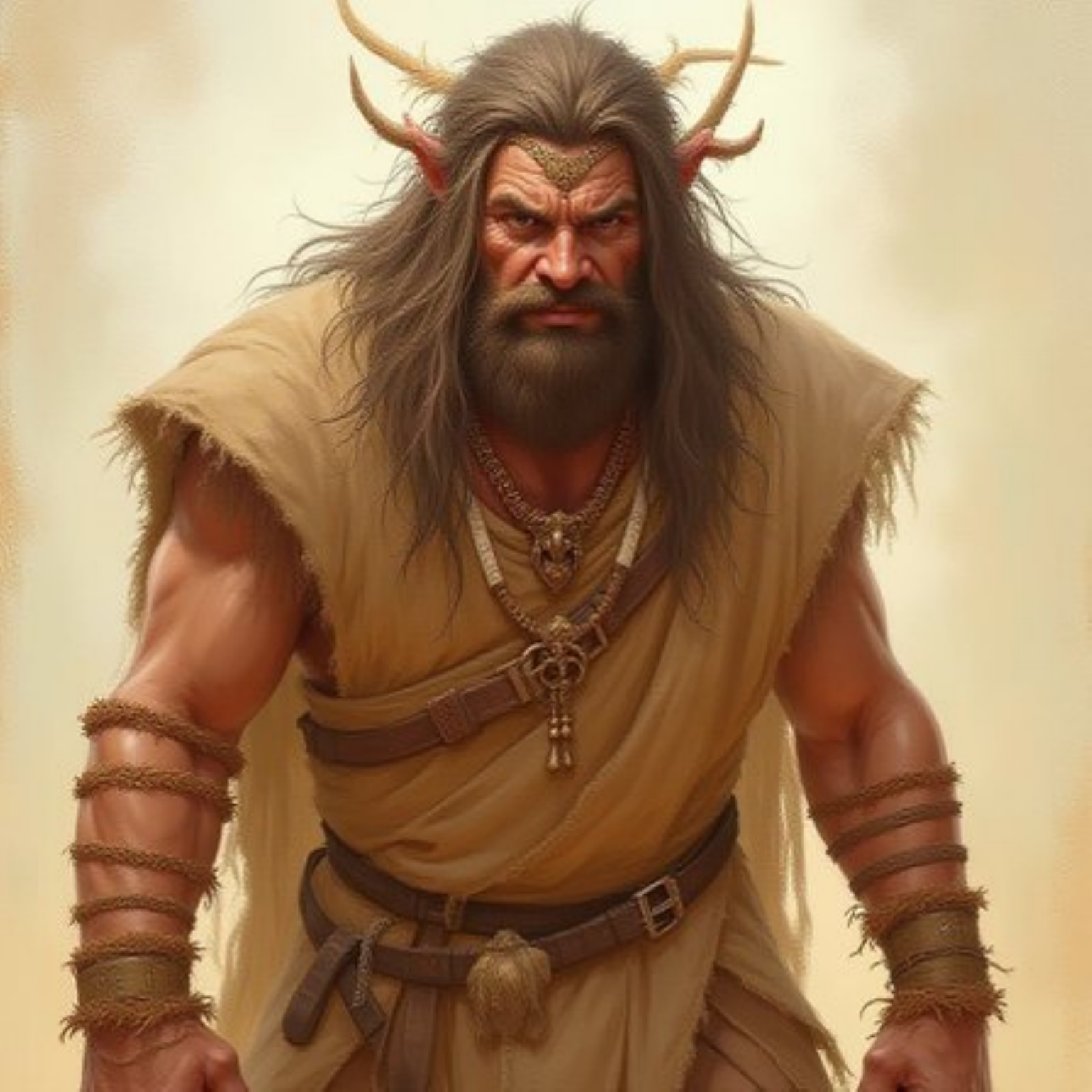}
&
\includegraphics[width=0.133\textwidth]{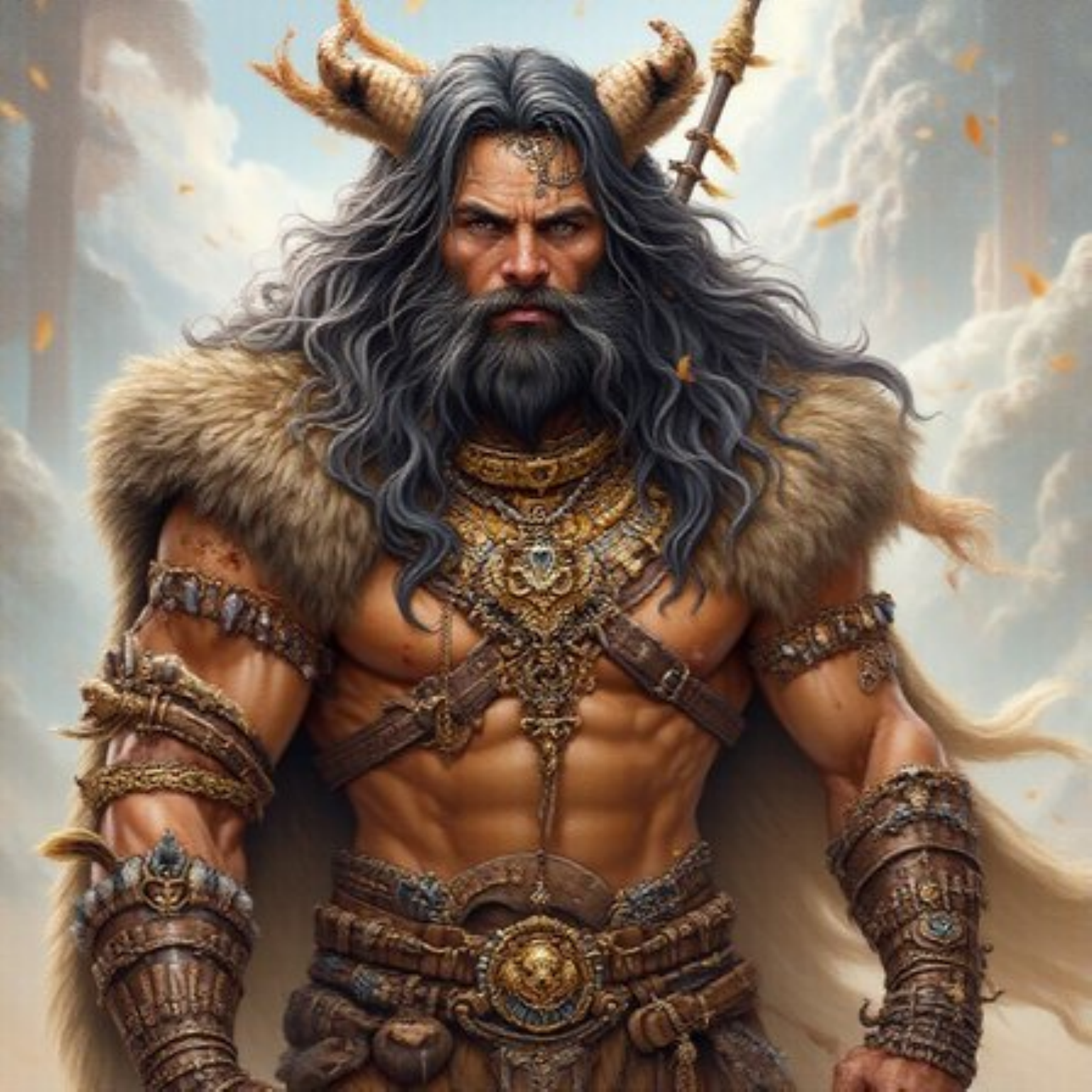}
&
\includegraphics[width=0.133\textwidth]{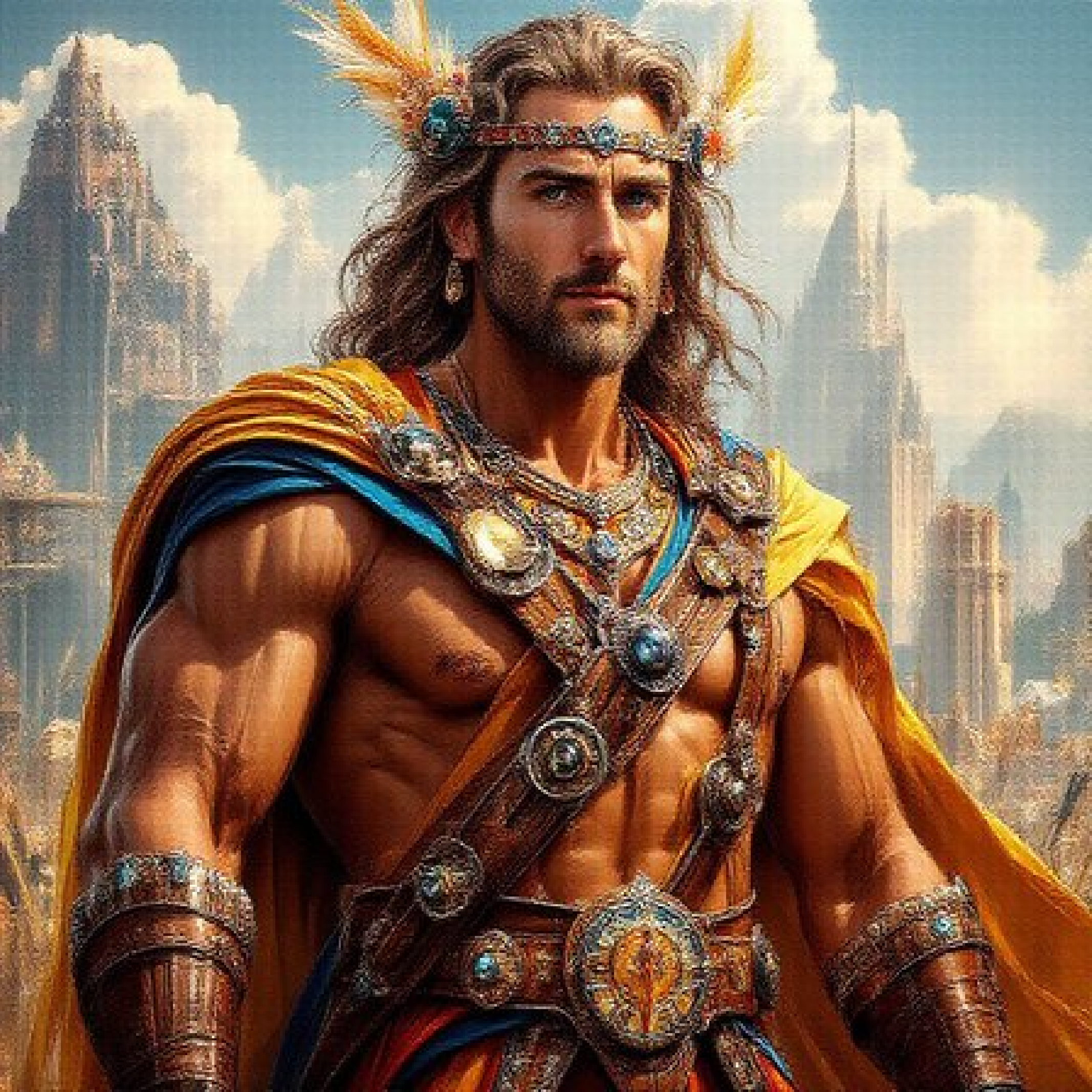}
&
\includegraphics[width=0.133\textwidth]{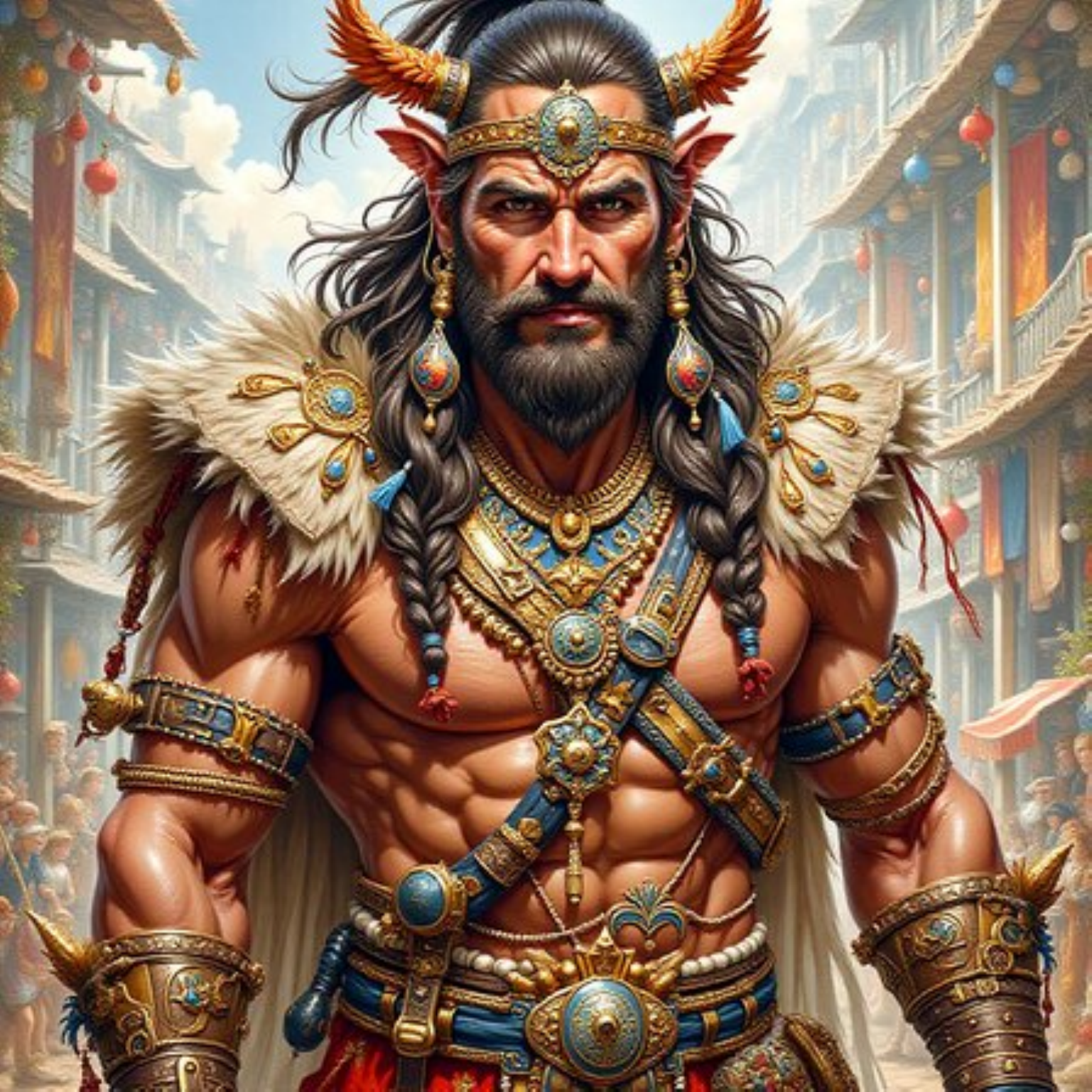}
&
\includegraphics[width=0.133\textwidth]{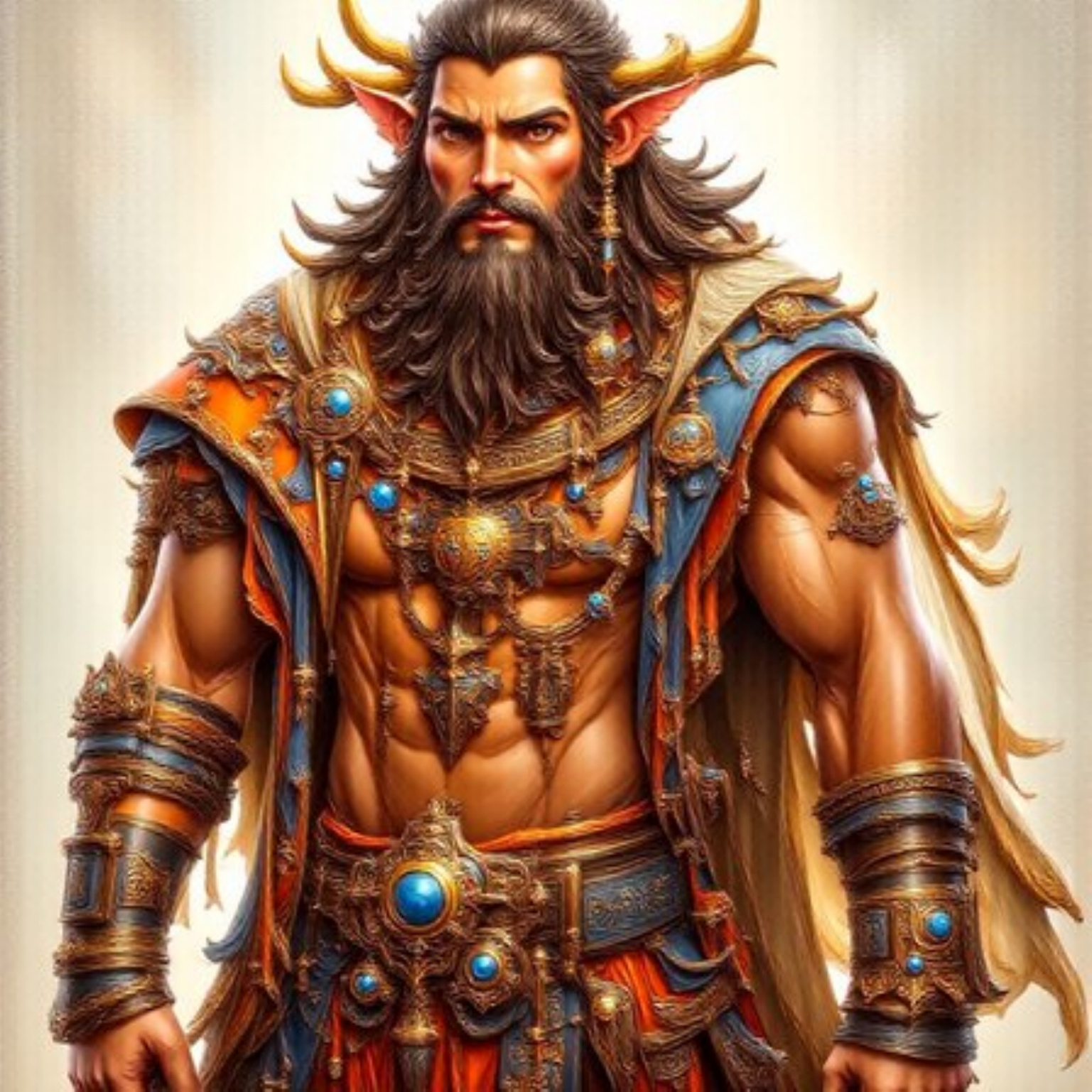}
&
\includegraphics[width=0.133\textwidth]{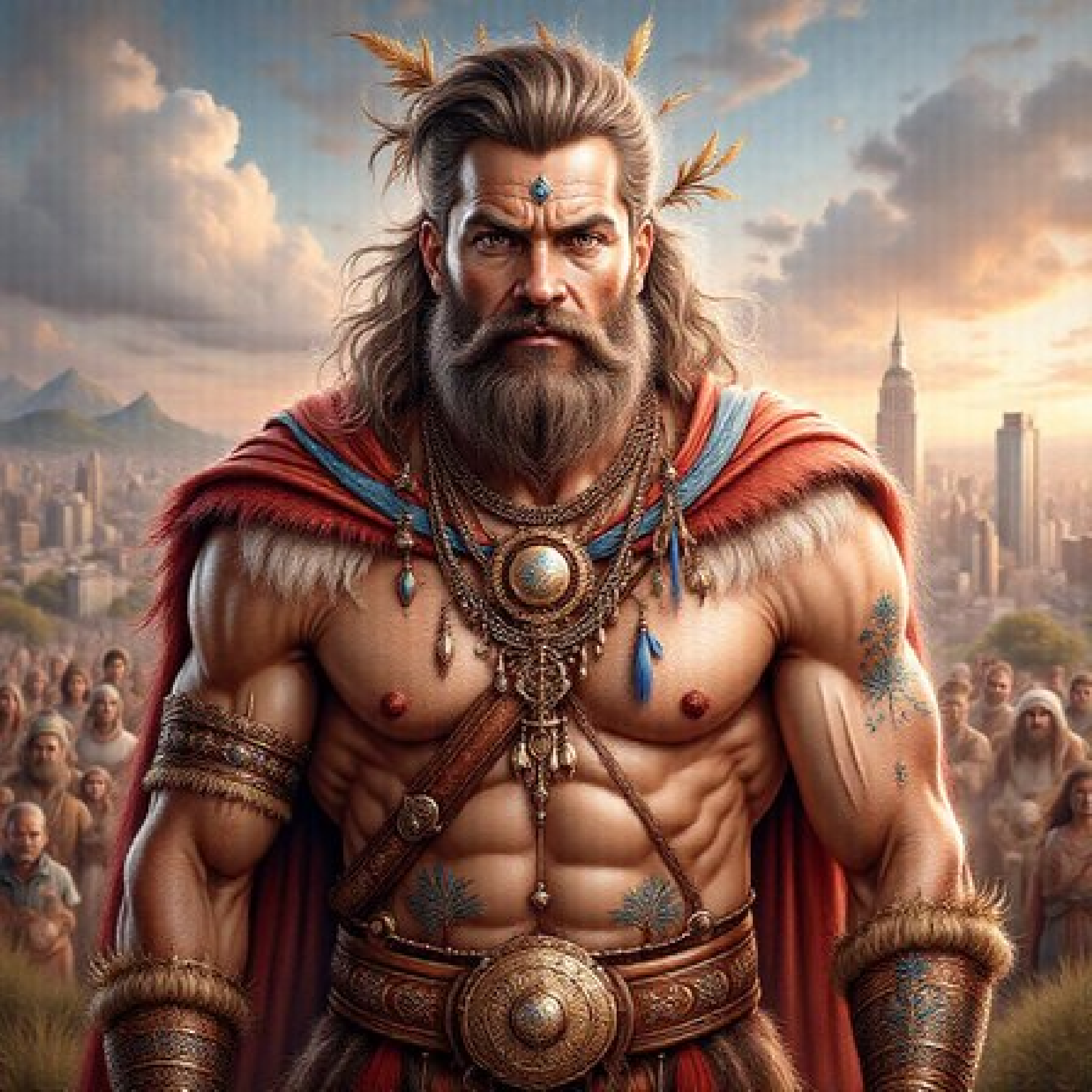}
&
\includegraphics[width=0.133\textwidth]{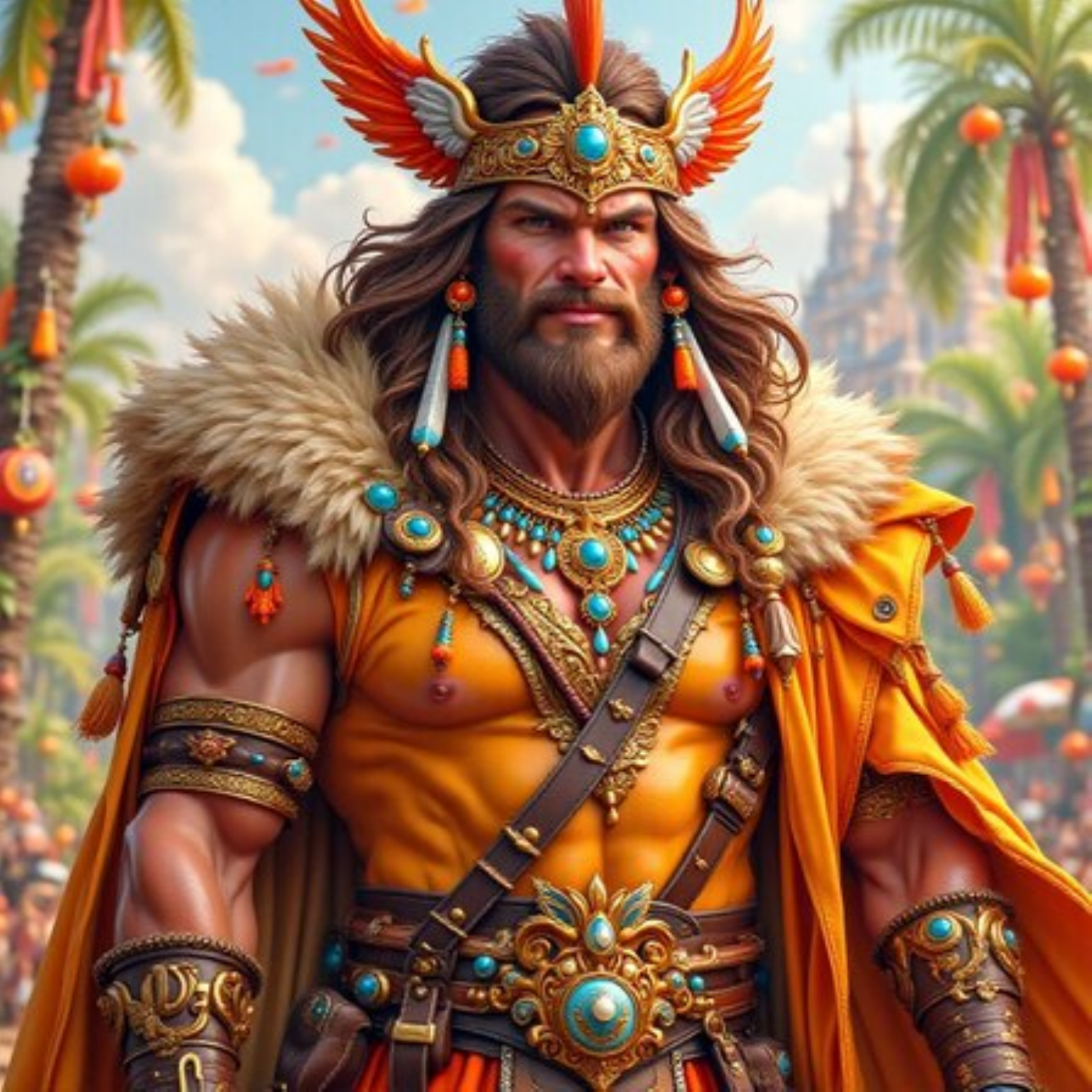} \\[3pt]

\multicolumn{7}{c}{
\scriptsize\emph{``The image depicts a proud and fierce character in primitive clothing in a painterly style.''}
} \\[15pt]

\includegraphics[width=0.133\textwidth]{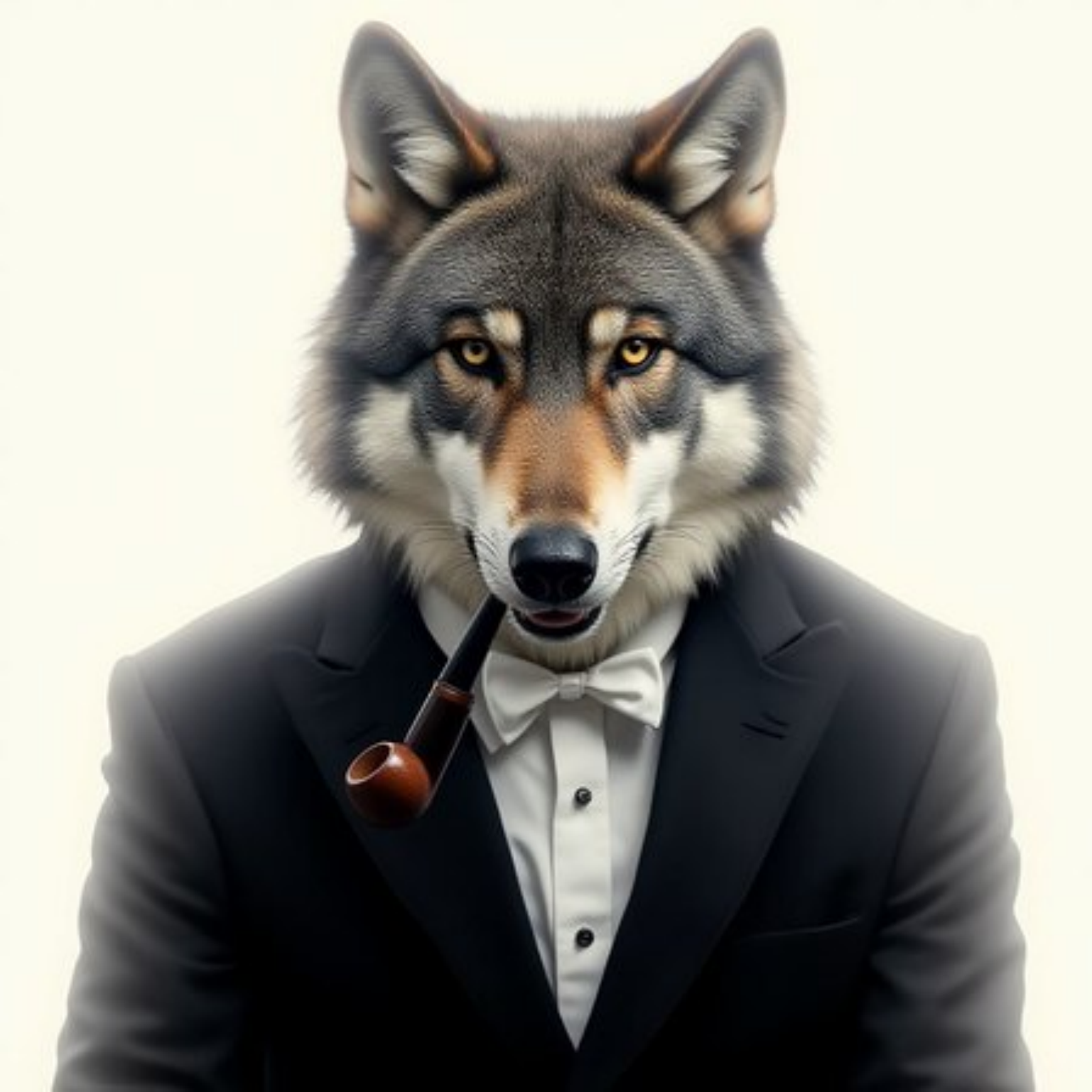}
&
\includegraphics[width=0.133\textwidth]{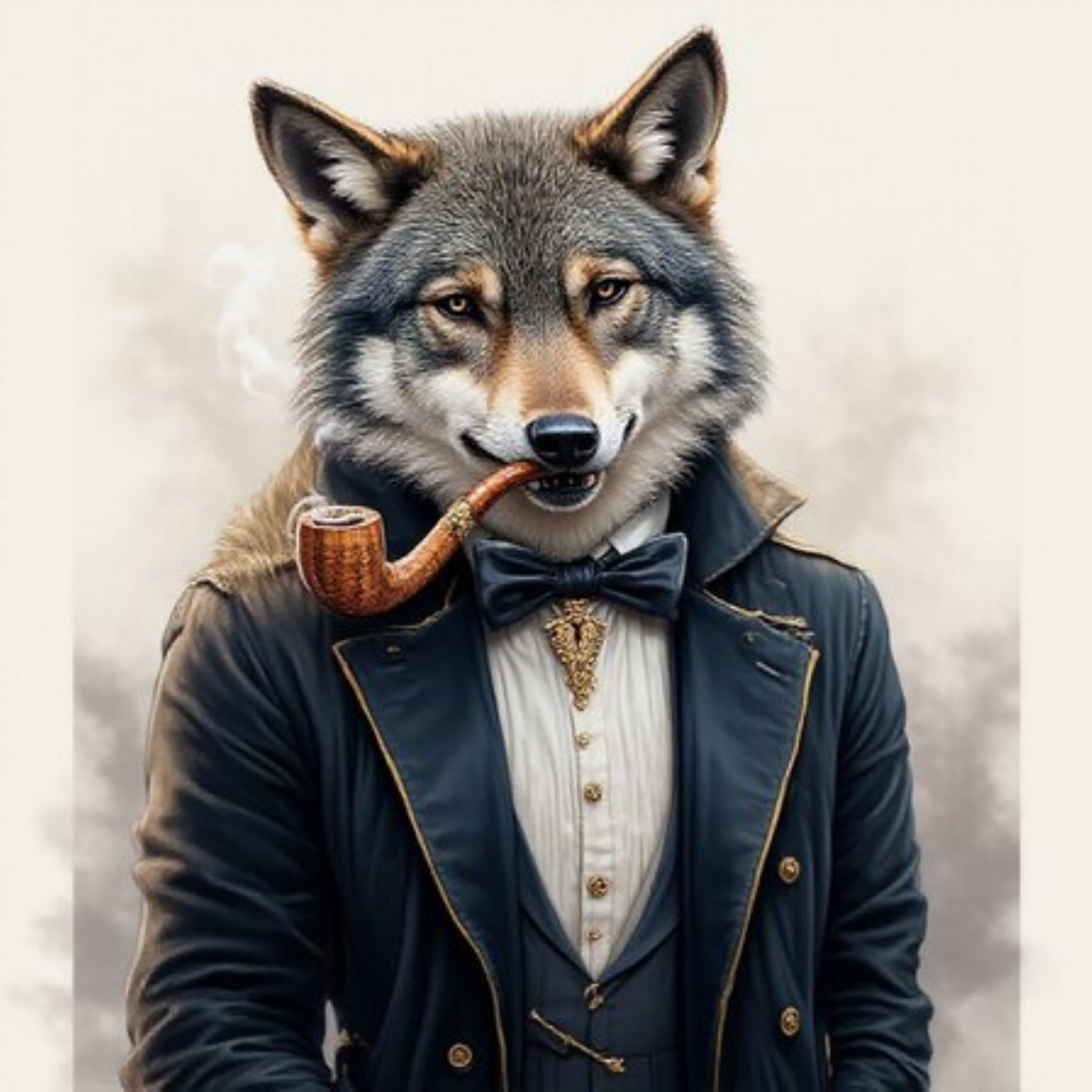}
&
\includegraphics[width=0.133\textwidth]{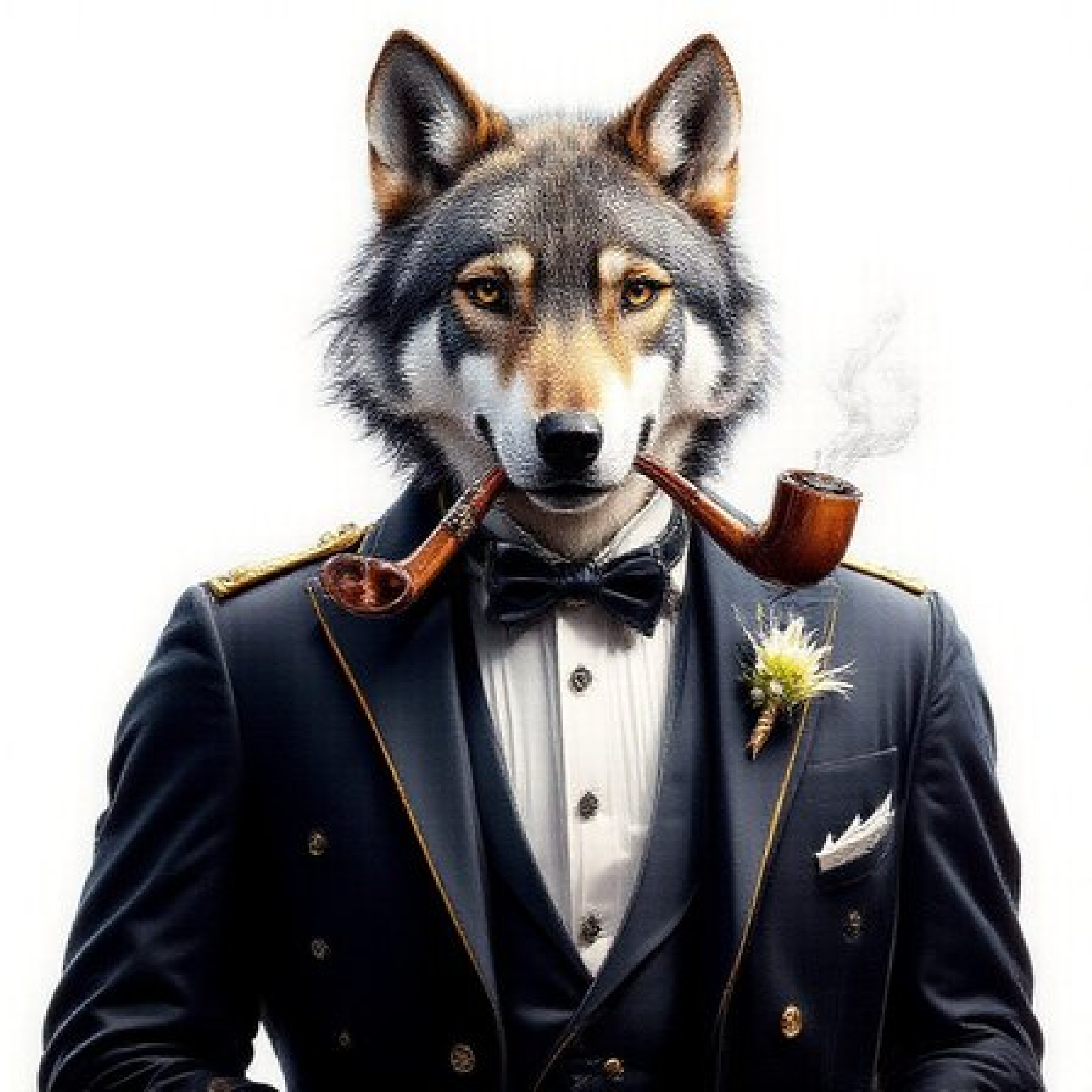}
&
\includegraphics[width=0.133\textwidth]{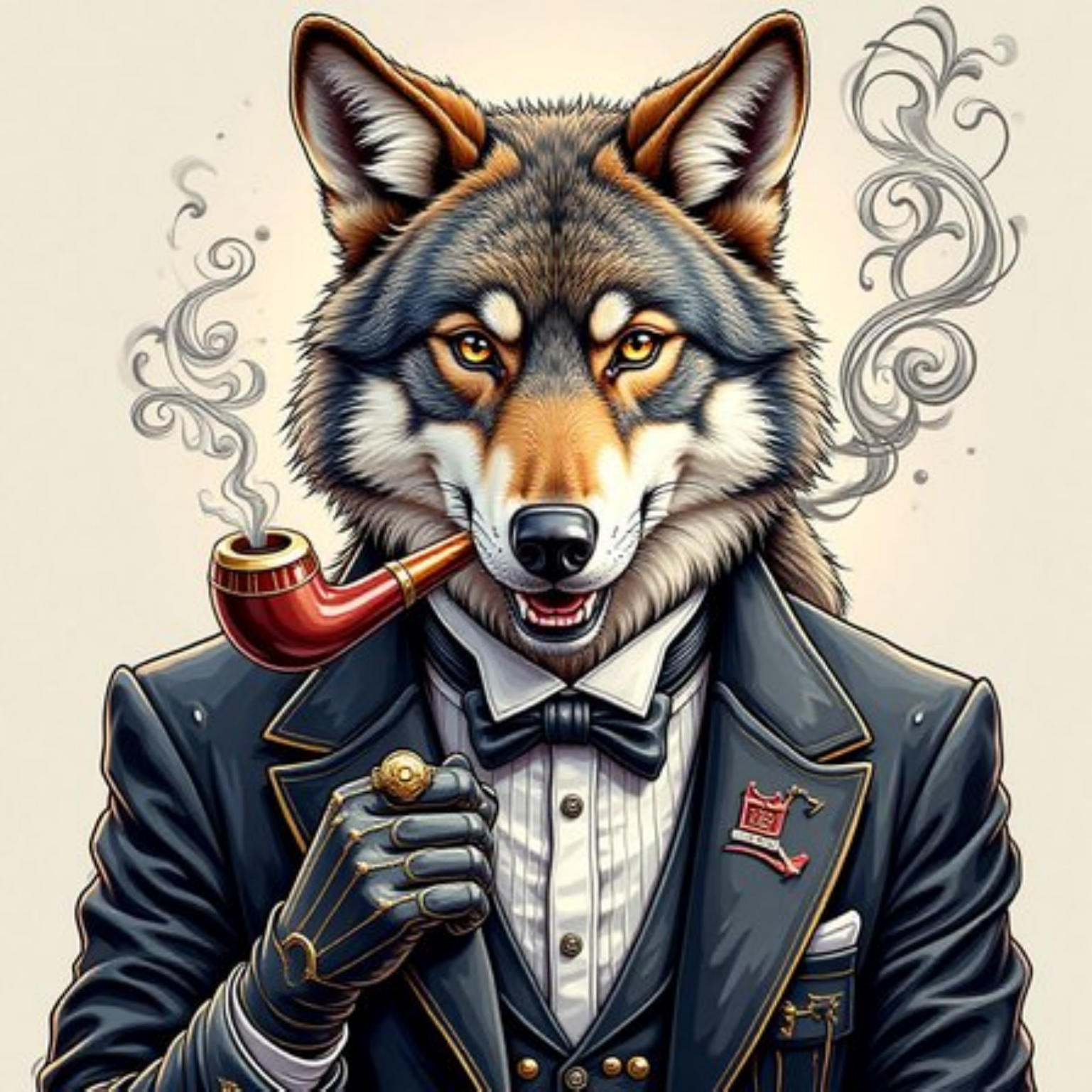}
&
\includegraphics[width=0.133\textwidth]{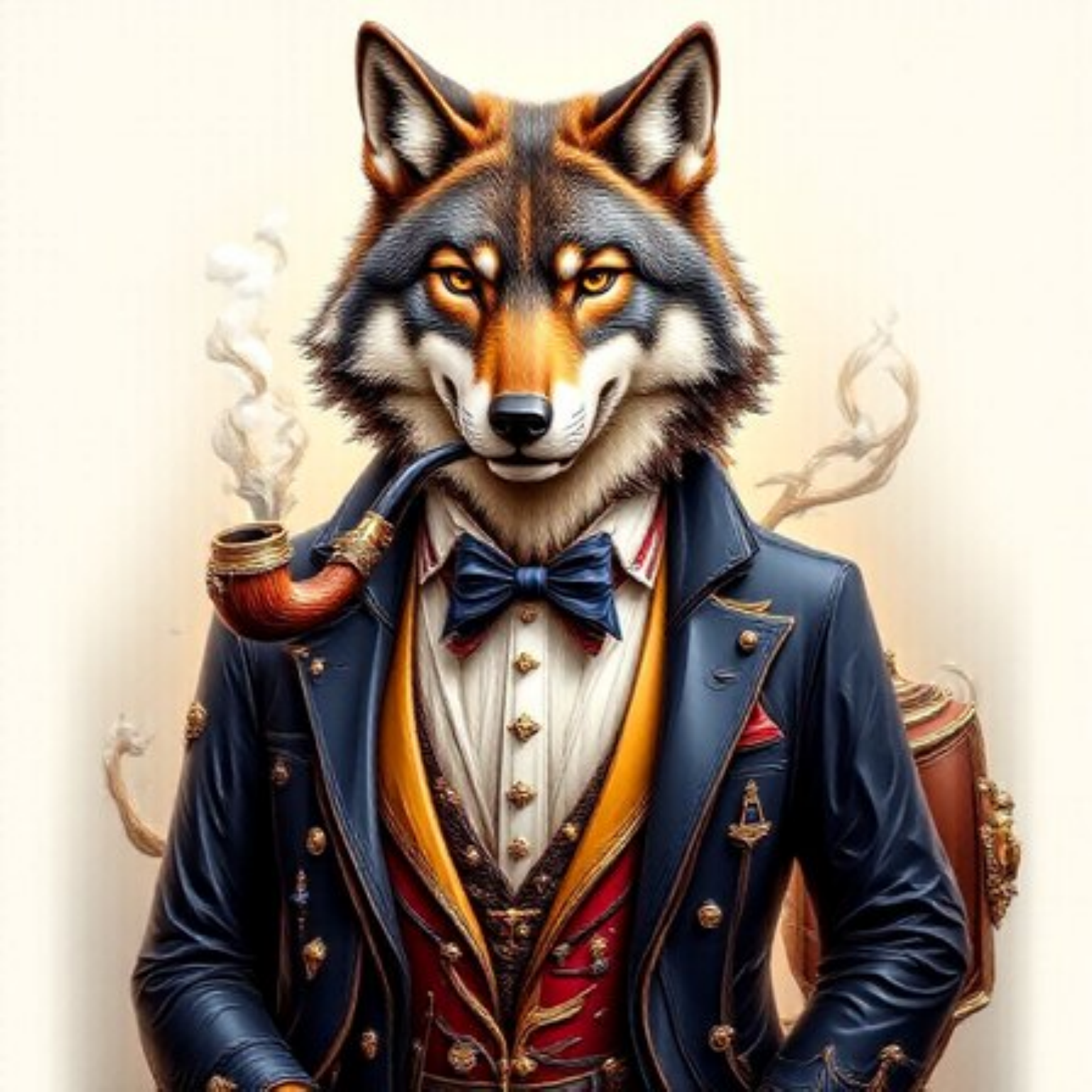}
&
\includegraphics[width=0.133\textwidth]{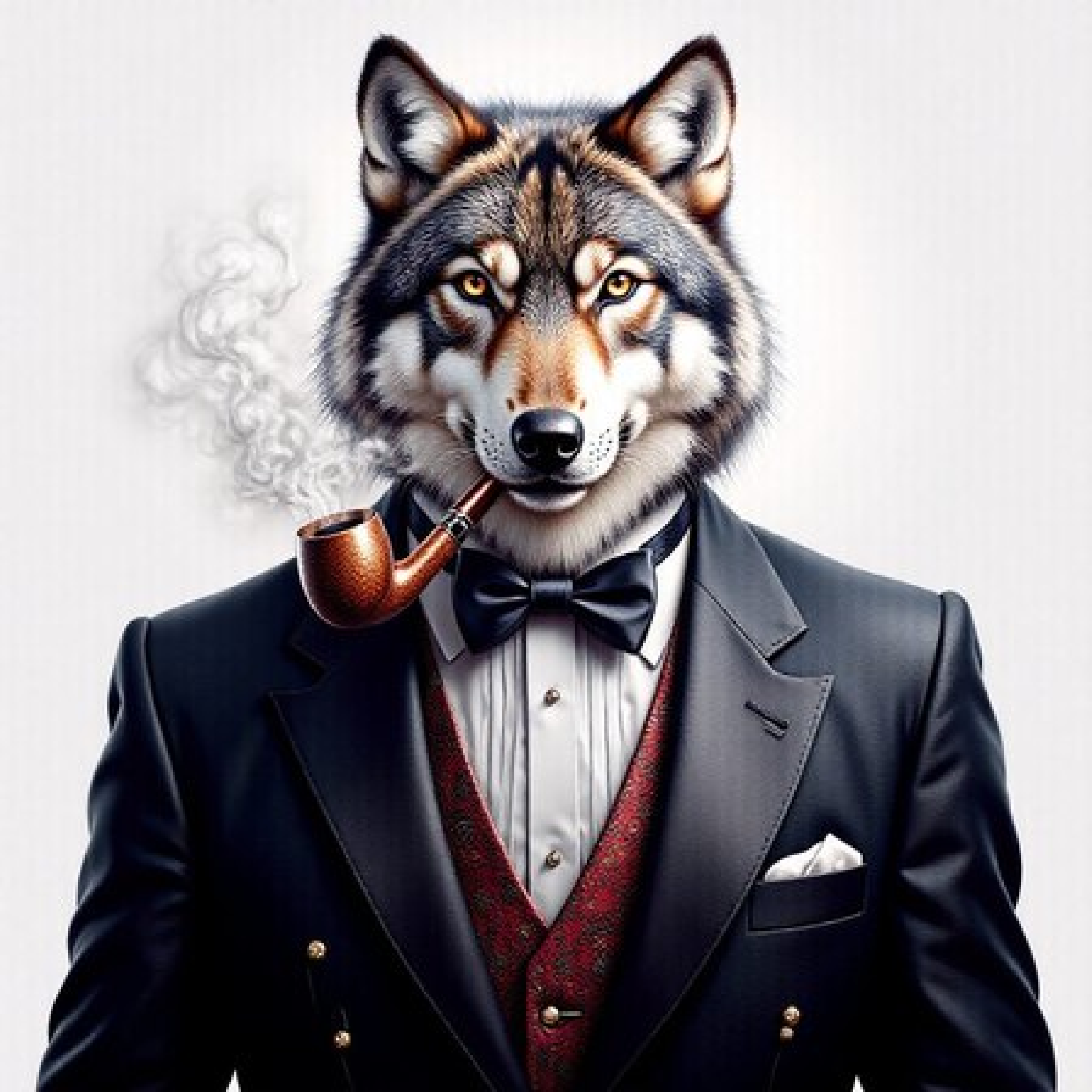}
&
\includegraphics[width=0.133\textwidth]{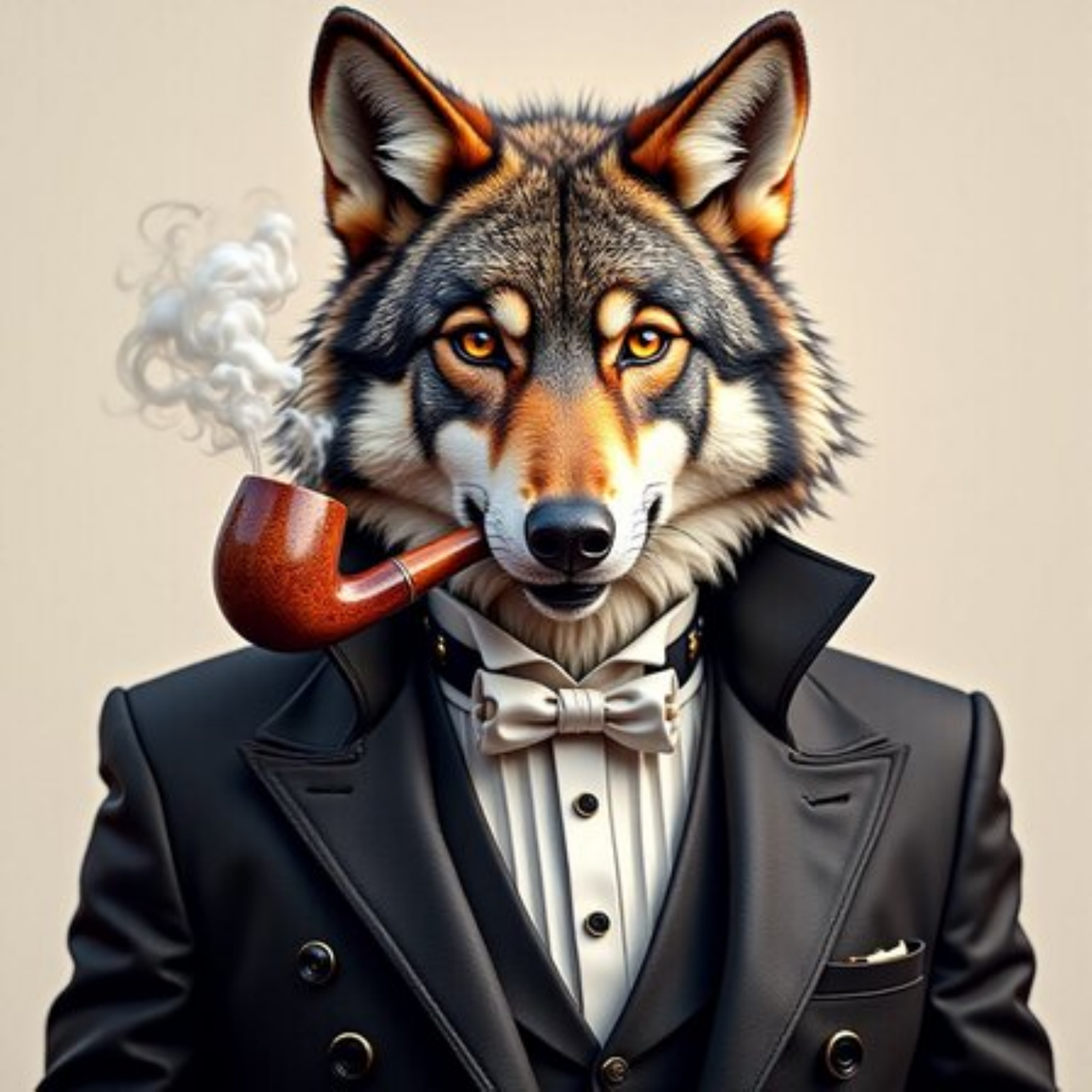} \\[3pt]

\multicolumn{7}{c}{
\scriptsize\emph{``A wolf in a tuxedo smoking a pipe, closely cropped and isolated on a plain background.''}
} \\[15pt]

\includegraphics[width=0.133\textwidth]{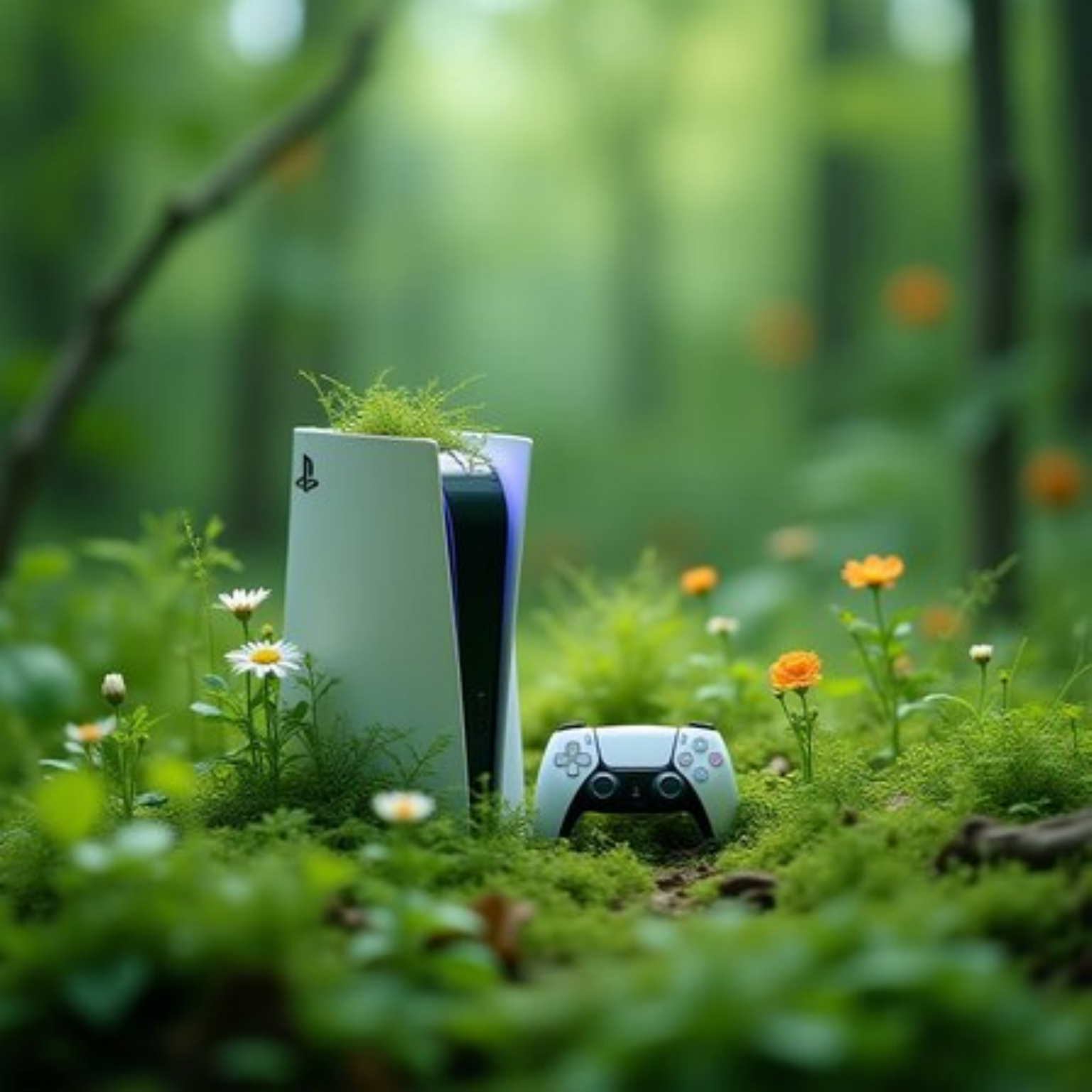}
&
\includegraphics[width=0.133\textwidth]{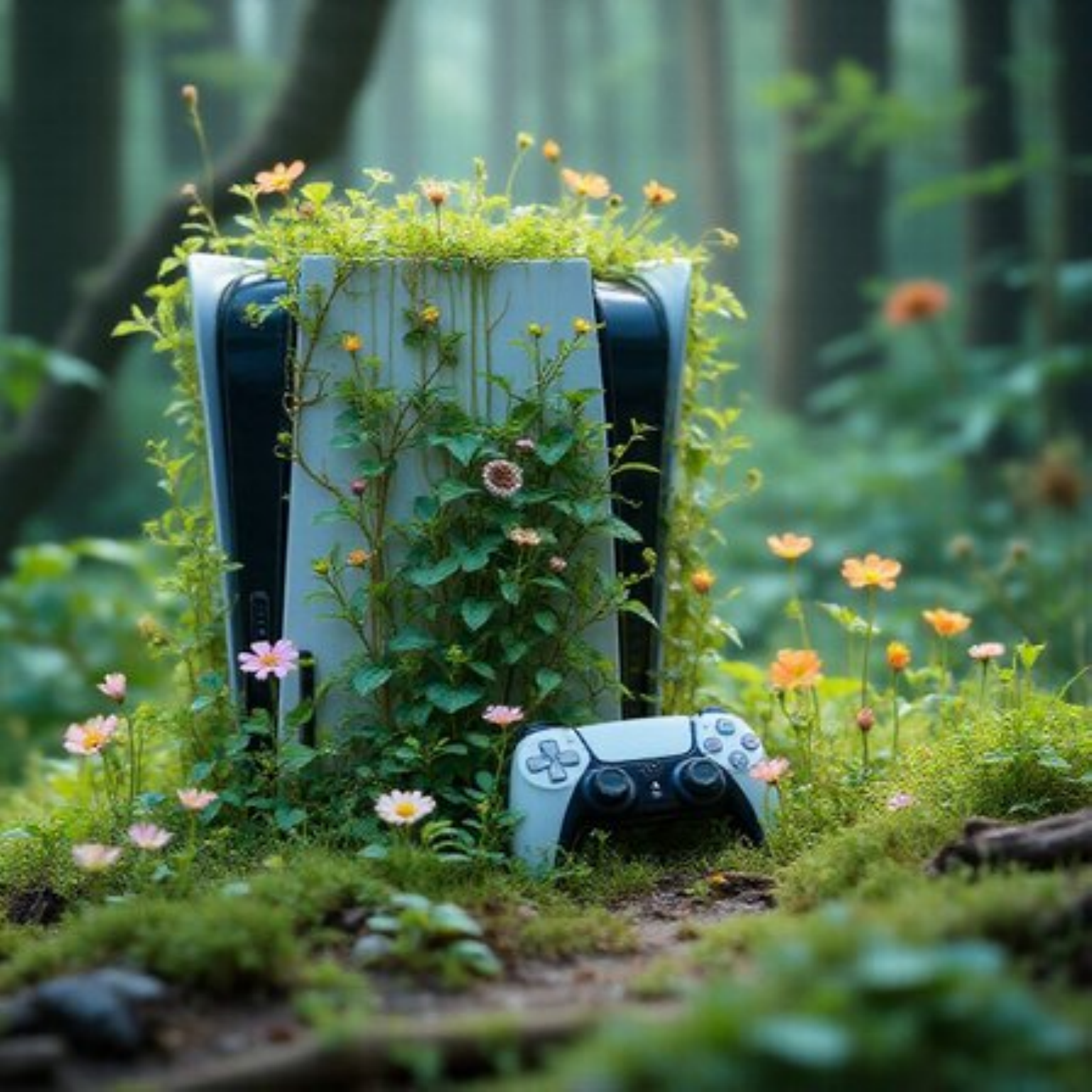}
&
\includegraphics[width=0.133\textwidth]{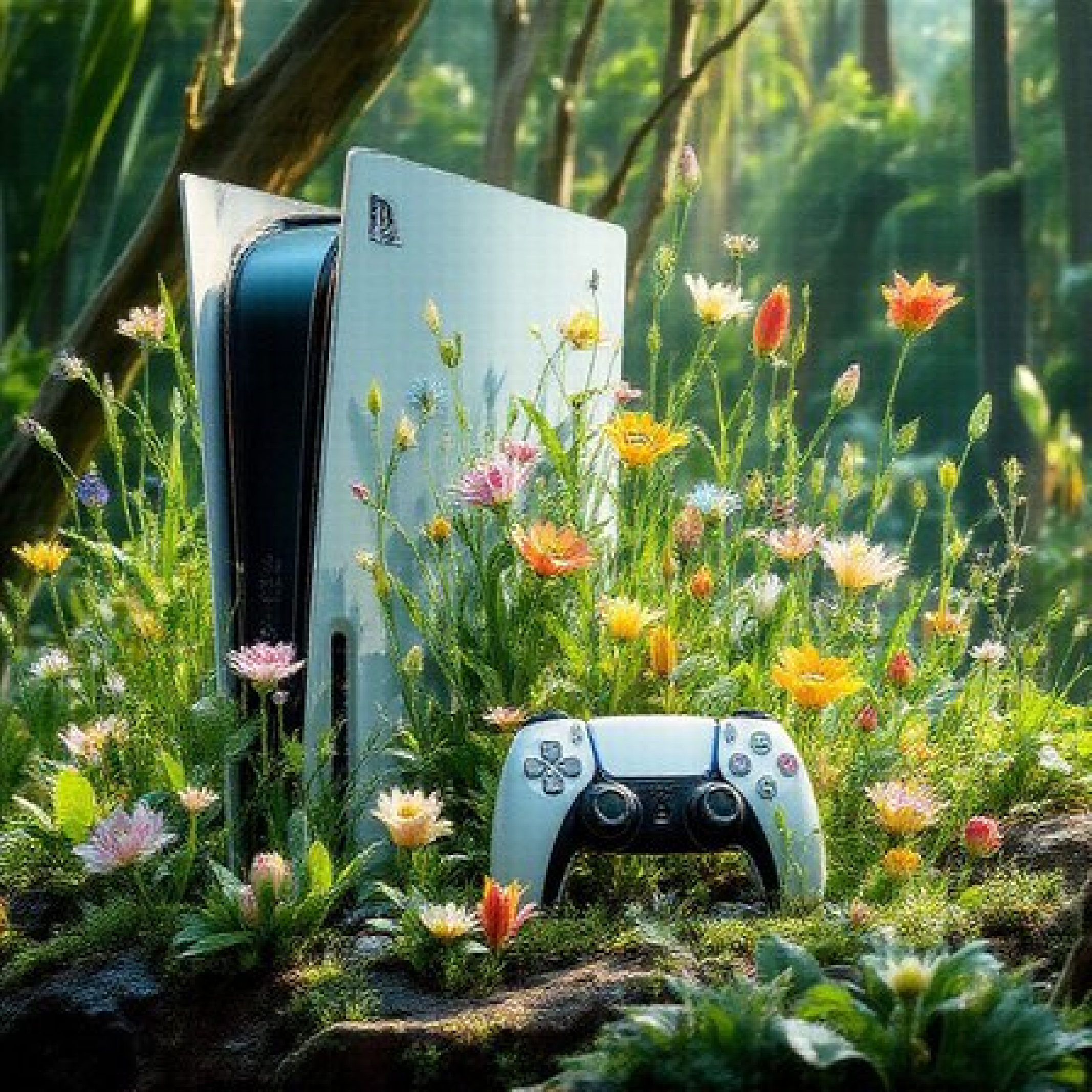}
&
\includegraphics[width=0.133\textwidth]{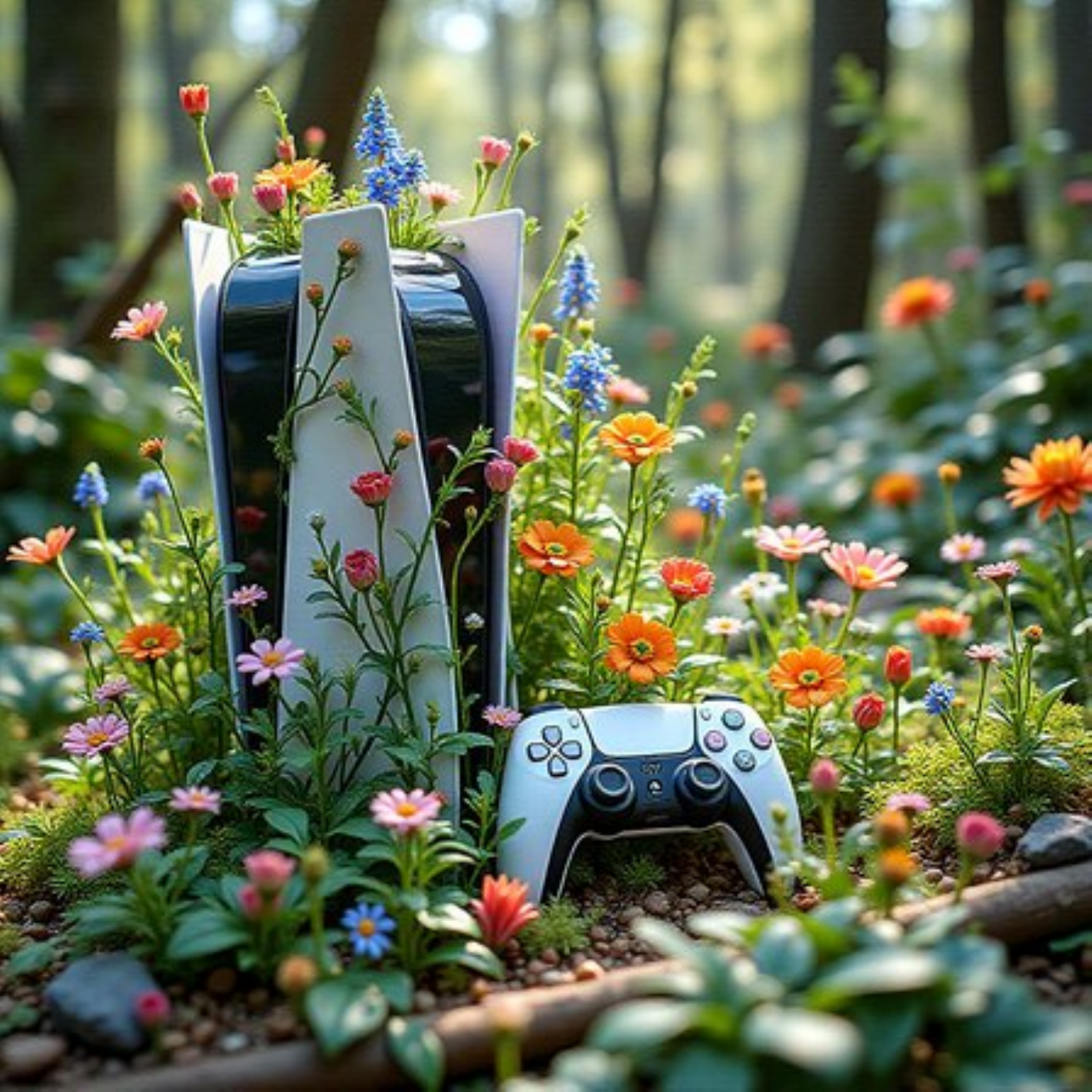}
&
\includegraphics[width=0.133\textwidth]{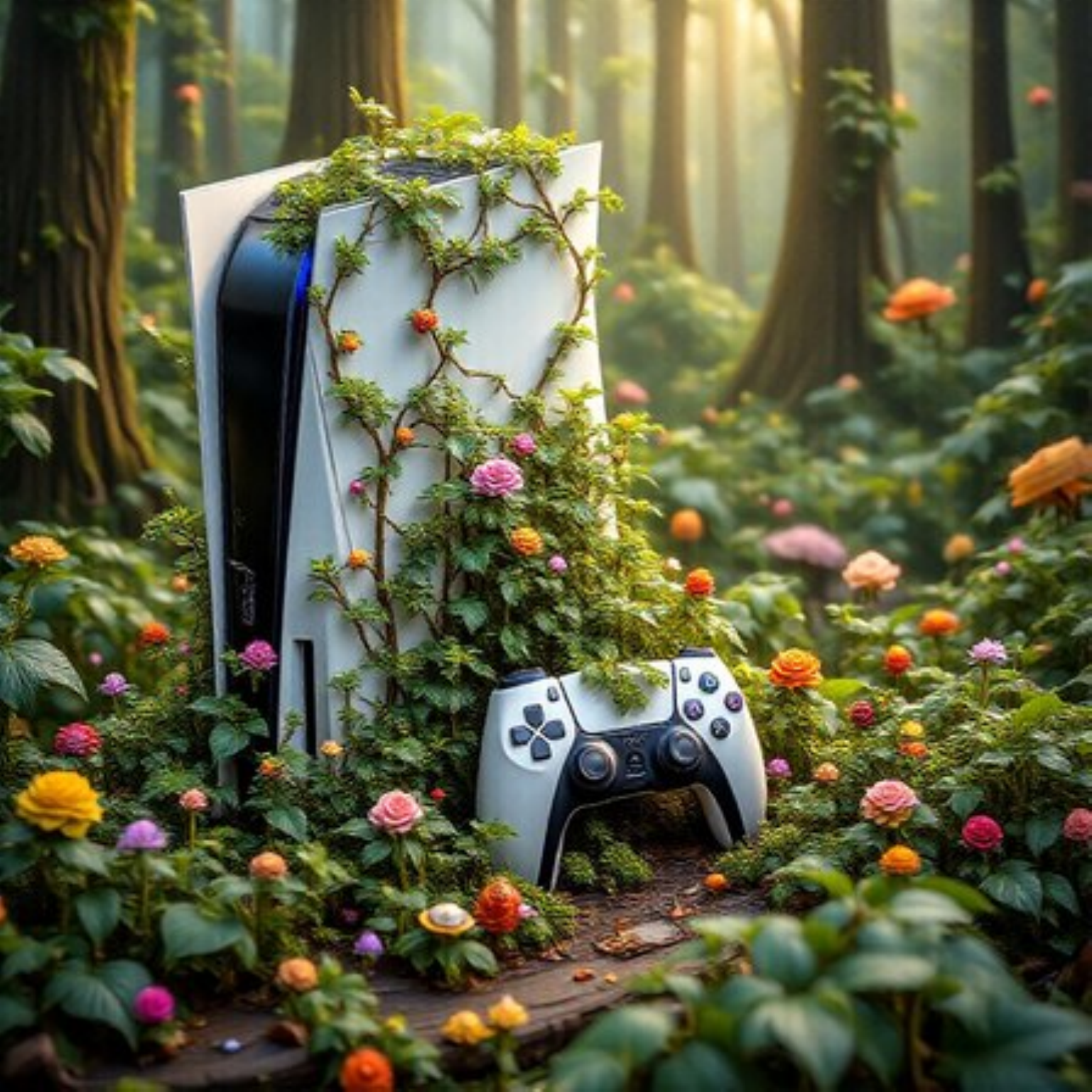}
&
\includegraphics[width=0.133\textwidth]{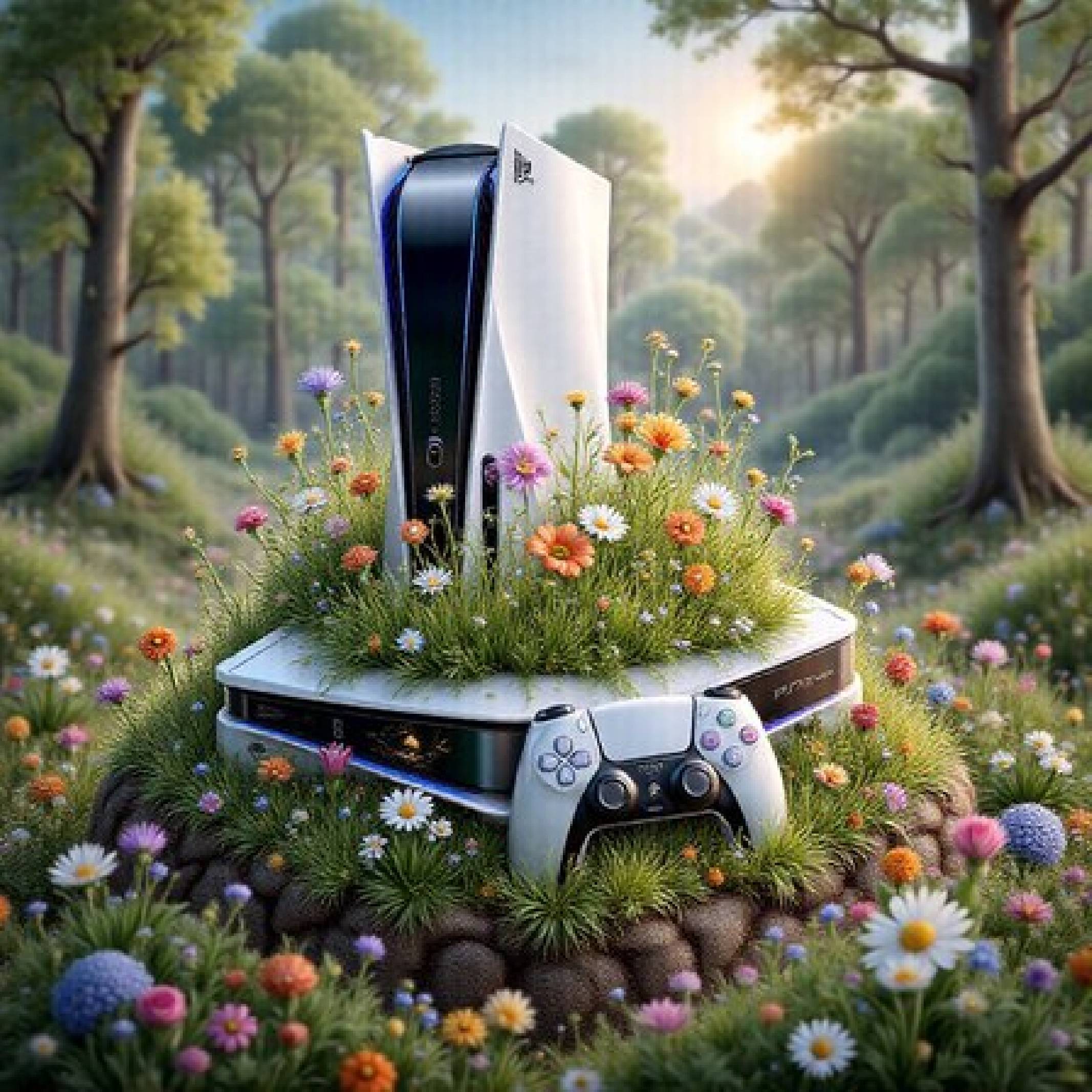}
&
\includegraphics[width=0.133\textwidth]{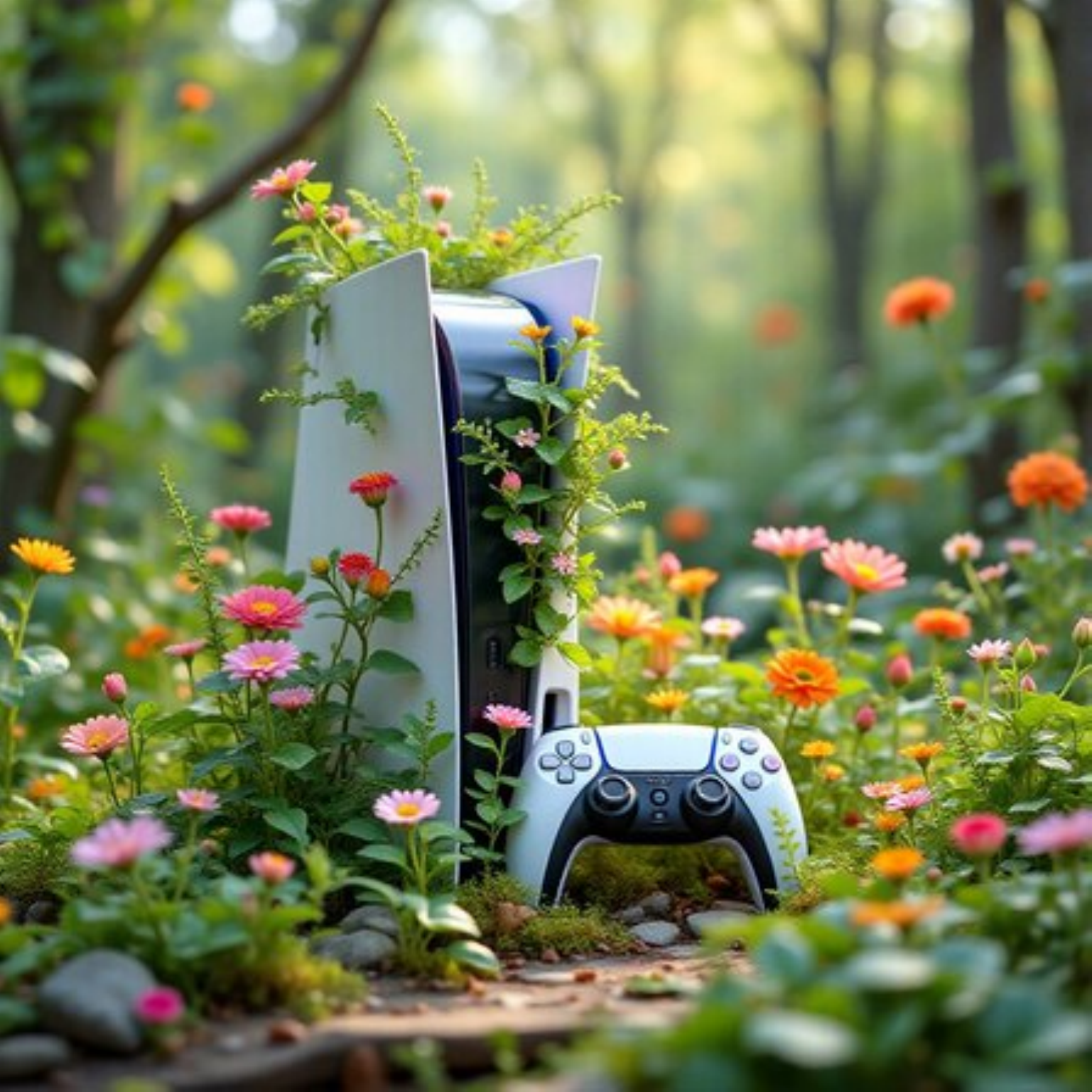} \\[3pt]

\multicolumn{7}{c}{
\scriptsize\emph{``Plastic diorama of a Playstation 5 console with grass and flowers growing from it in a lush forest.''}
} \\[15pt]

\includegraphics[width=0.133\textwidth]{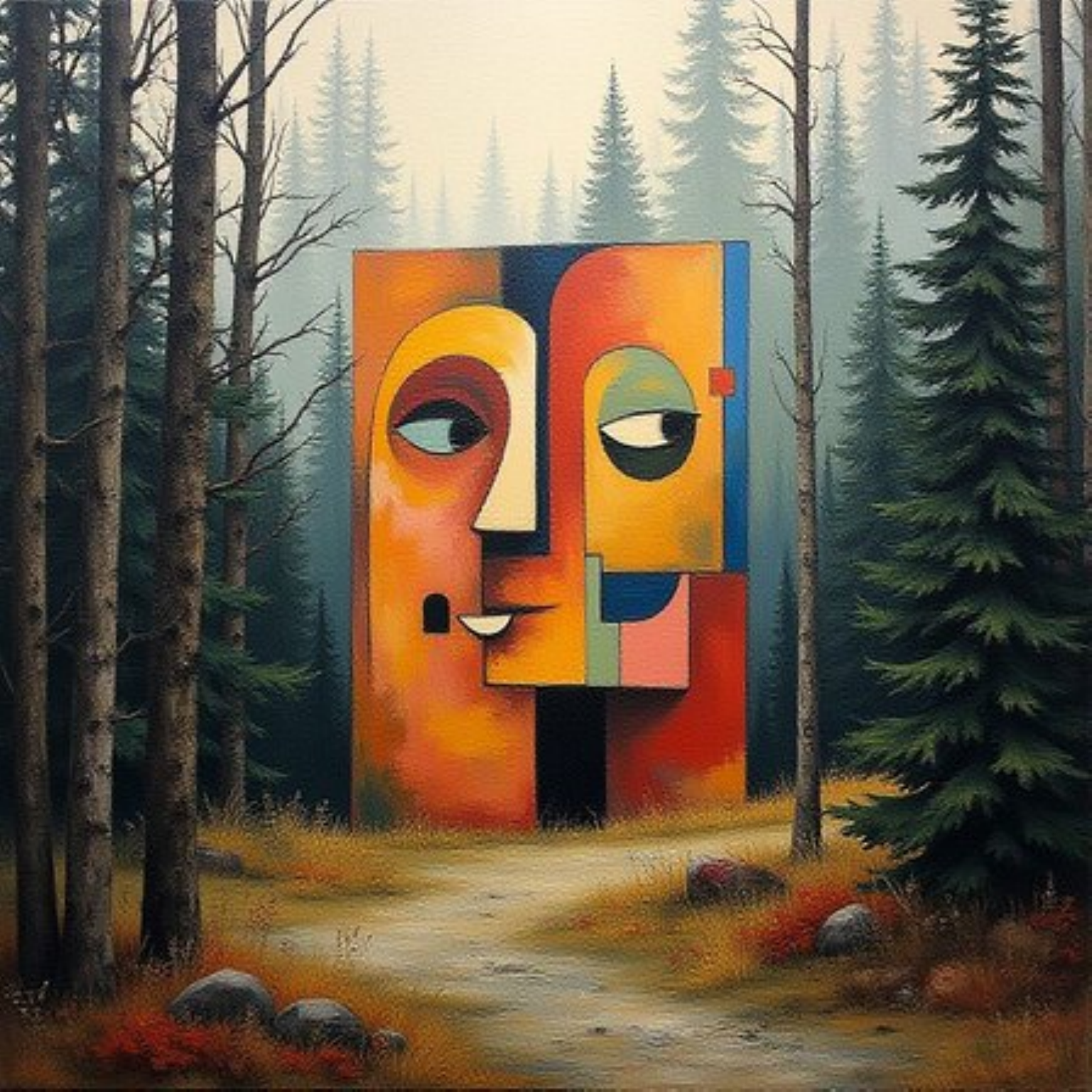}
&
\includegraphics[width=0.133\textwidth]{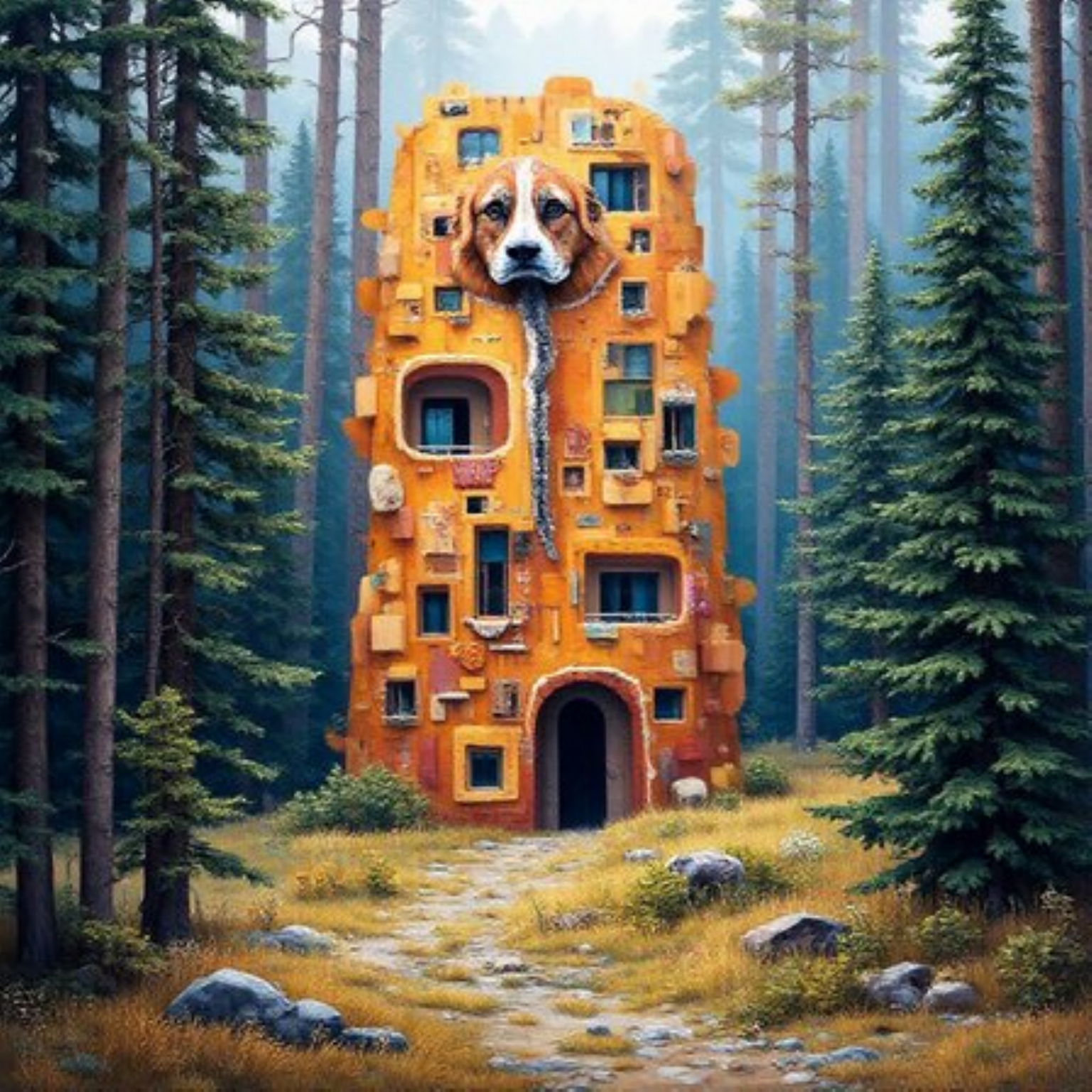}
&
\includegraphics[width=0.133\textwidth]{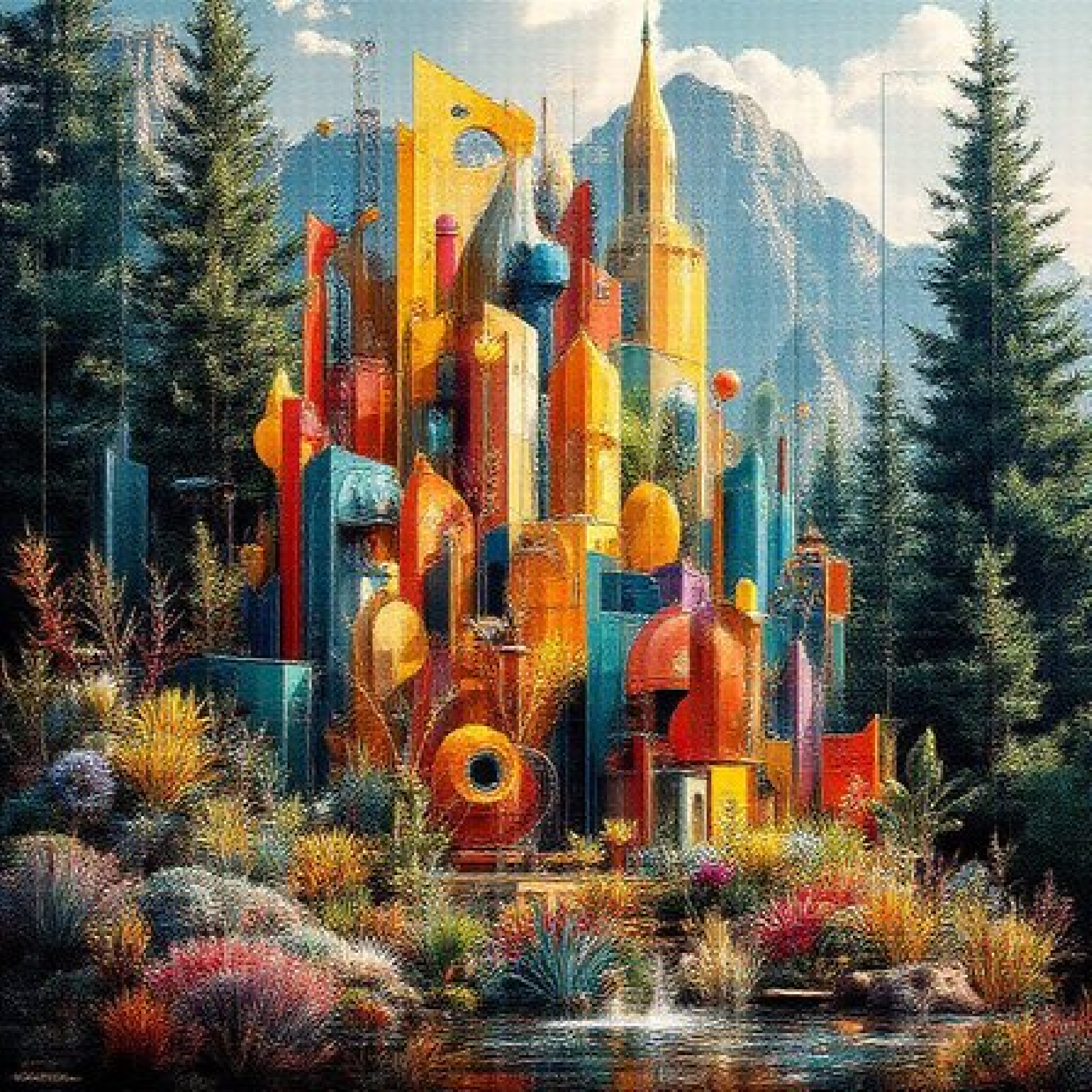}
&
\includegraphics[width=0.133\textwidth]{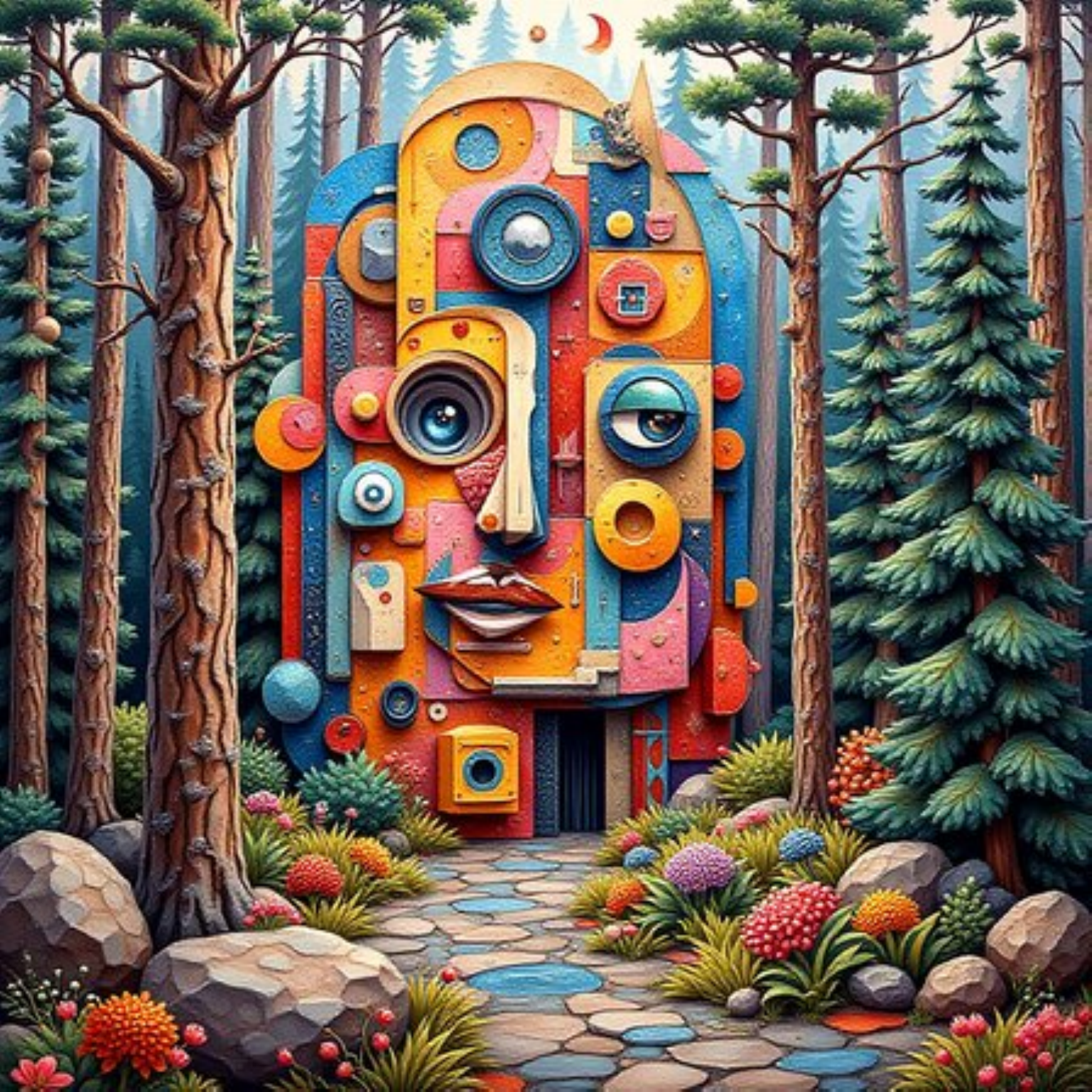}
&
\includegraphics[width=0.133\textwidth]{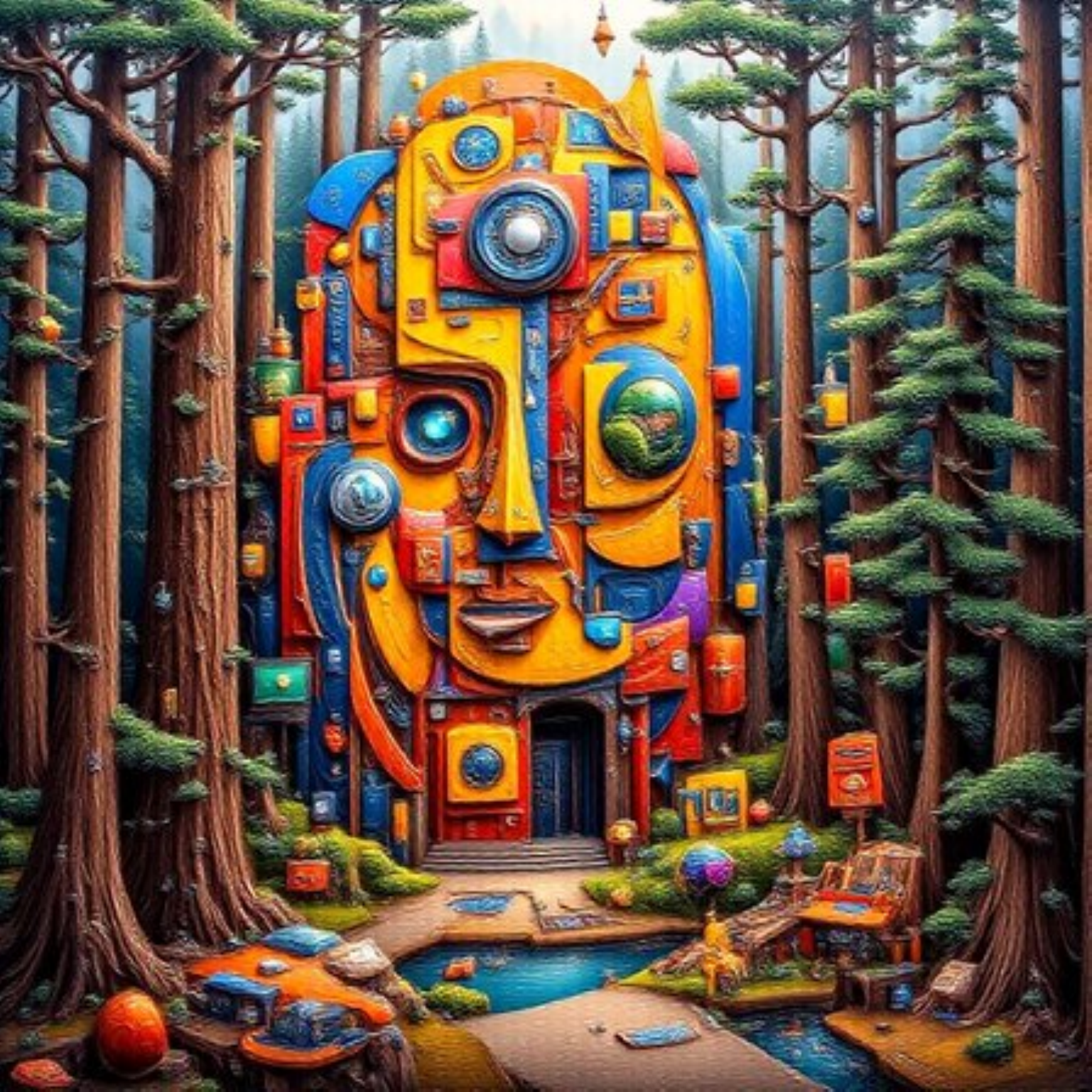}
&
\includegraphics[width=0.133\textwidth]{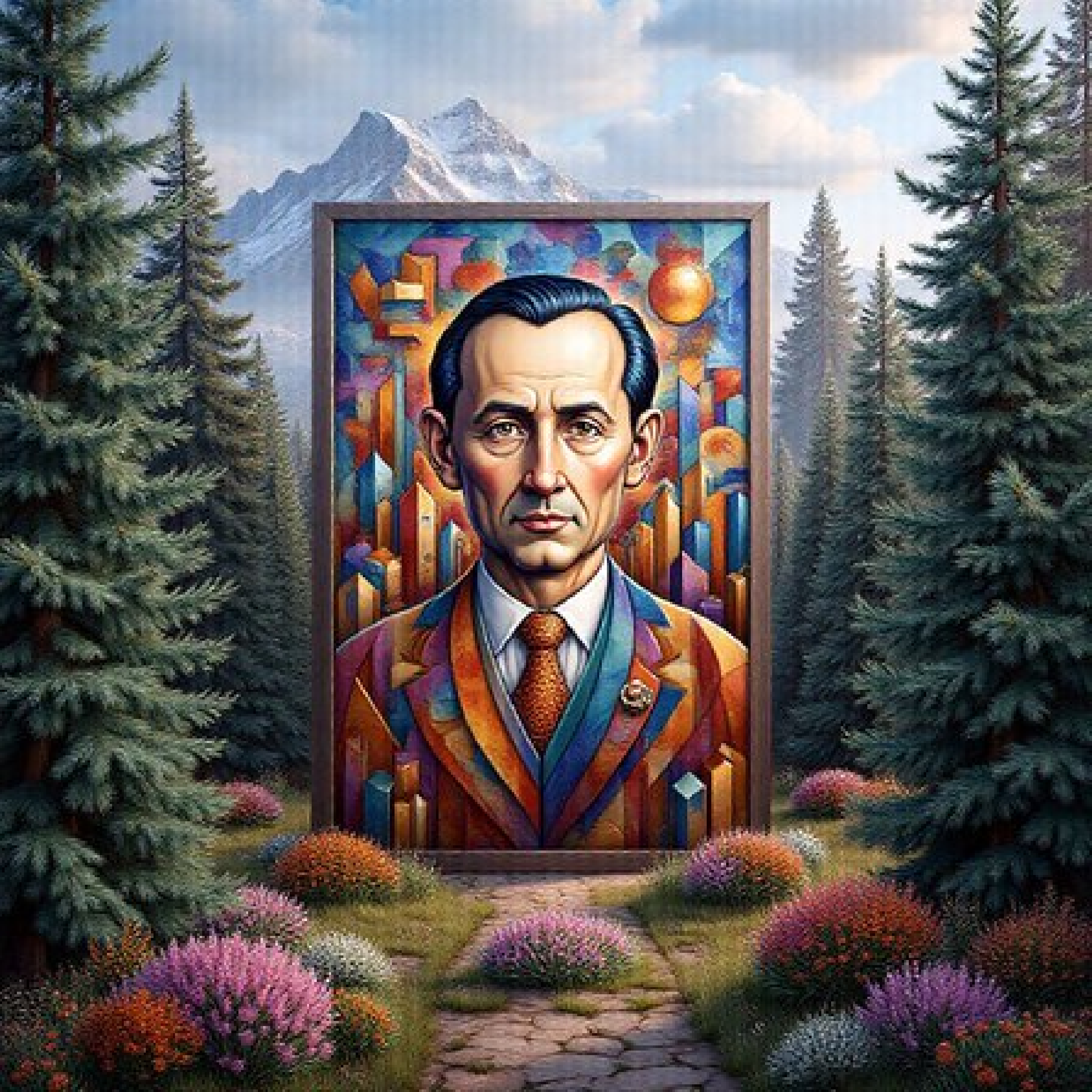}
&
\includegraphics[width=0.133\textwidth]{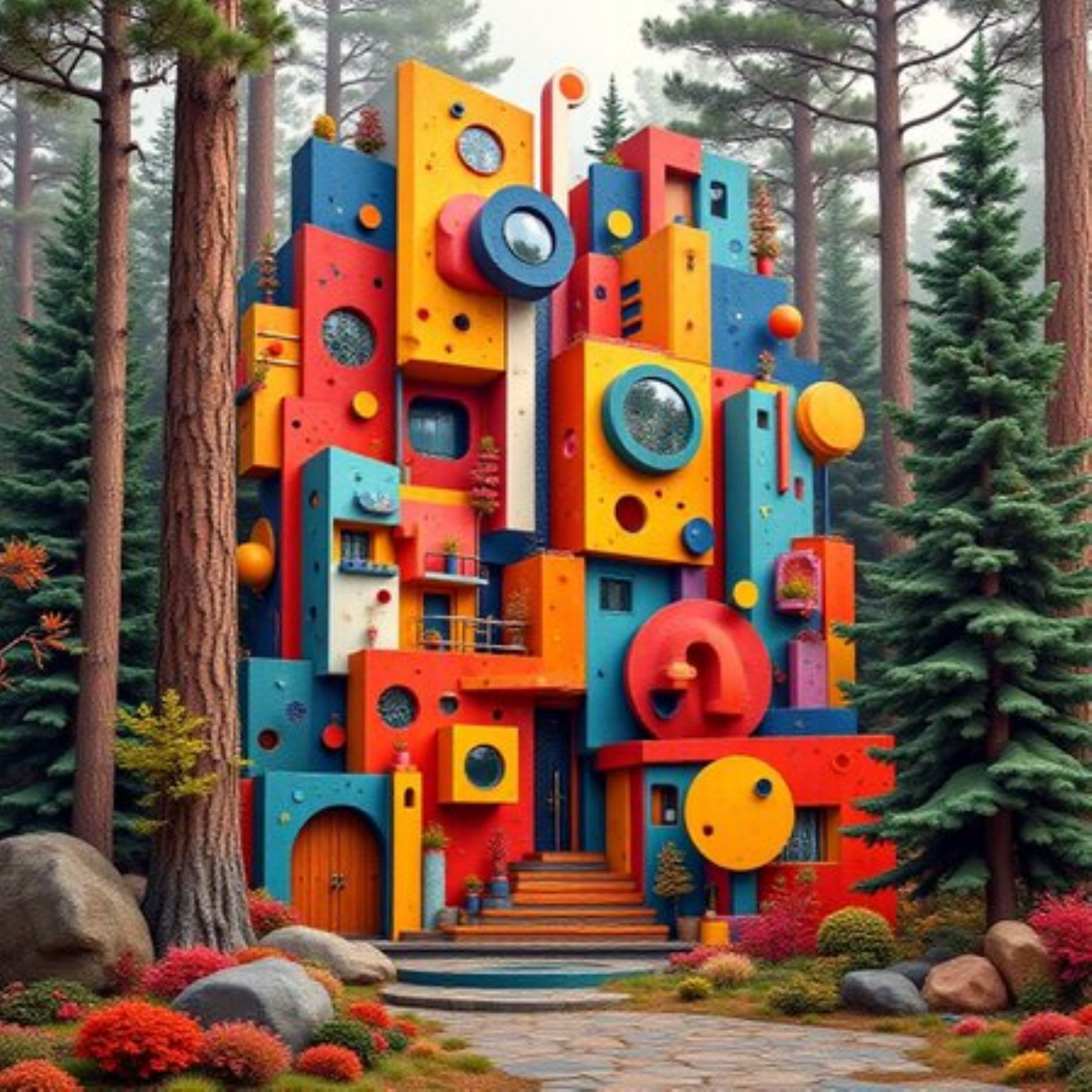} \\[3pt]

\multicolumn{7}{c}{
\scriptsize\emph{``An abstract artwork resembling cubism in style surrounded by tall douglas fir trees.''}
} \\[15pt]

\includegraphics[width=0.133\textwidth]{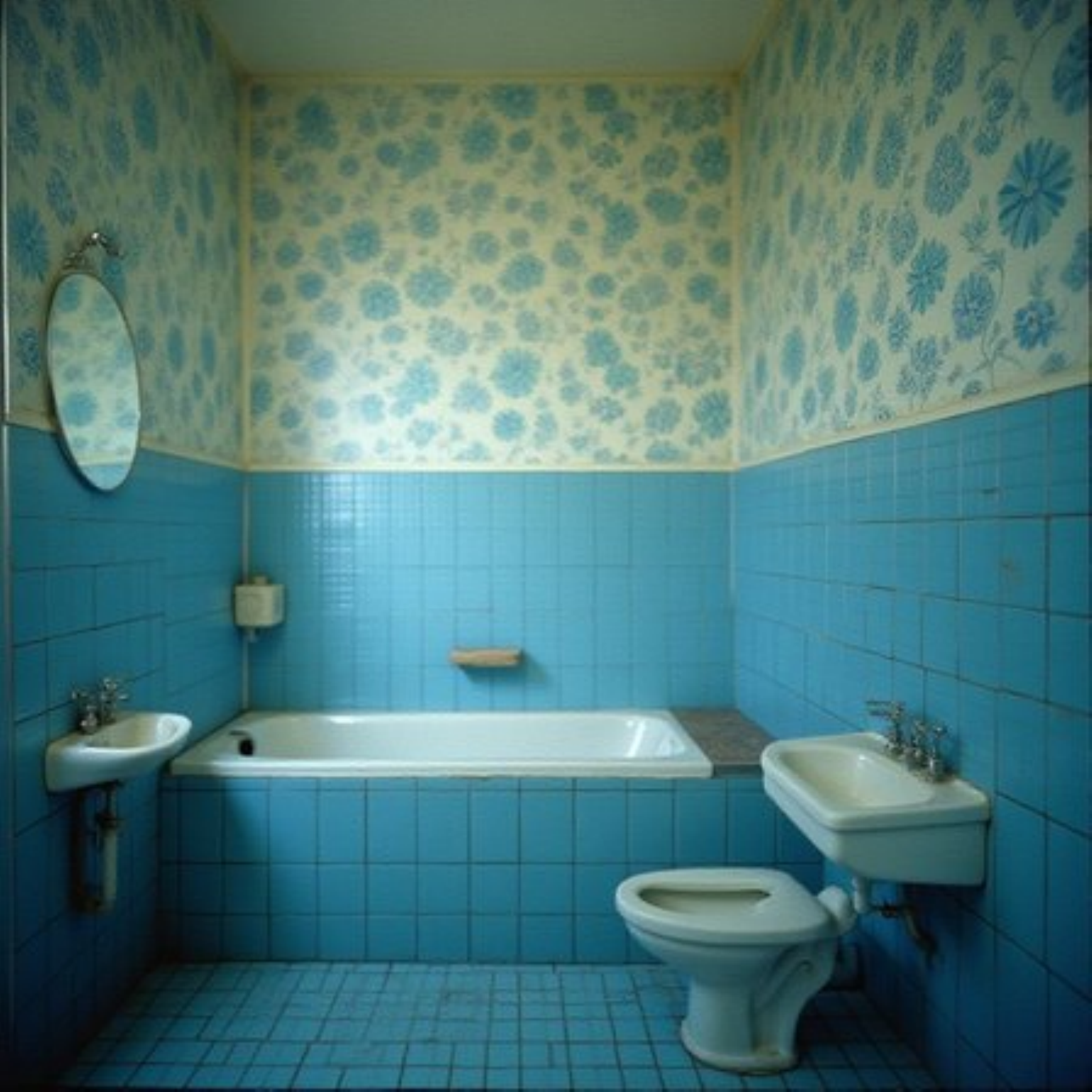}
&
\includegraphics[width=0.133\textwidth]{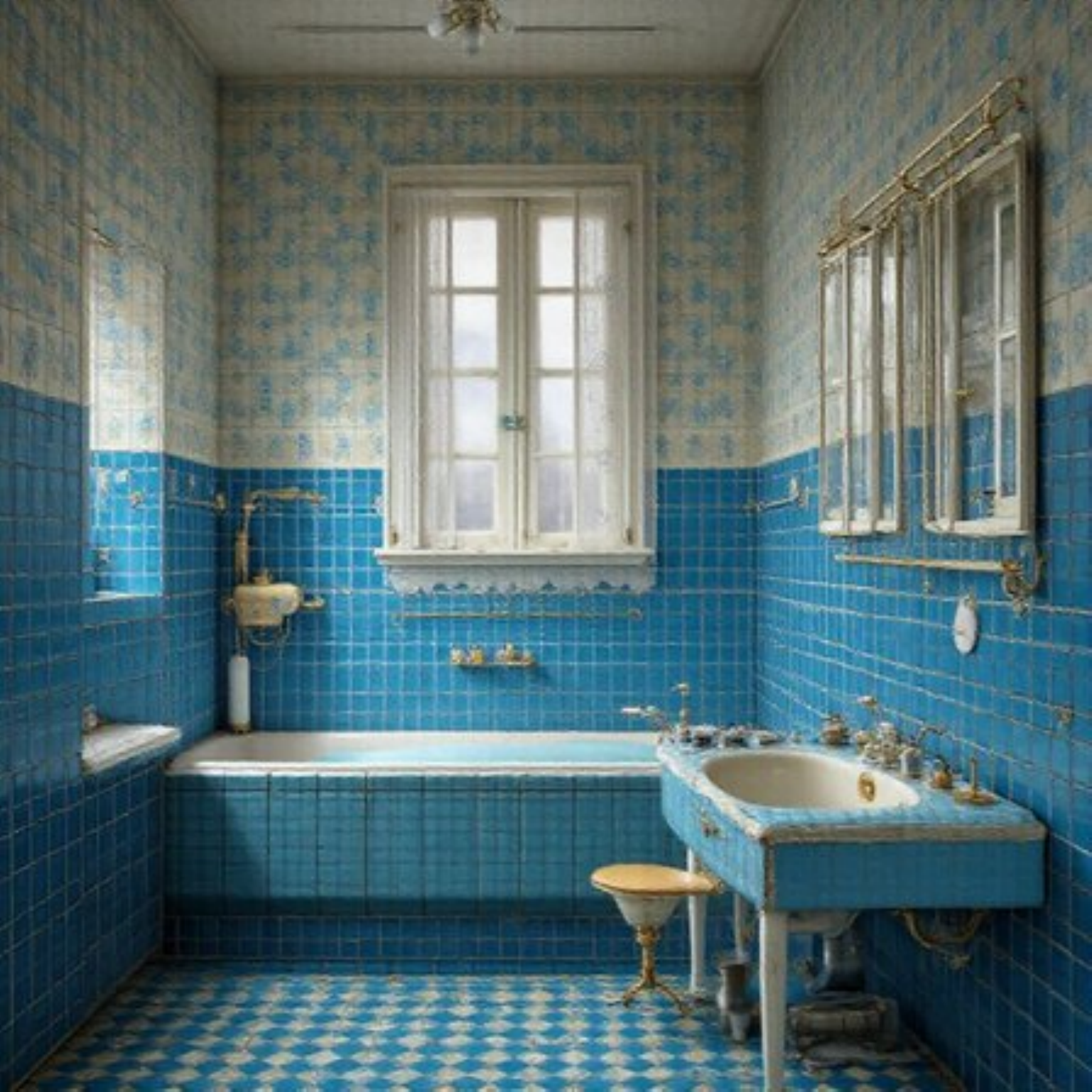}
&
\includegraphics[width=0.133\textwidth]{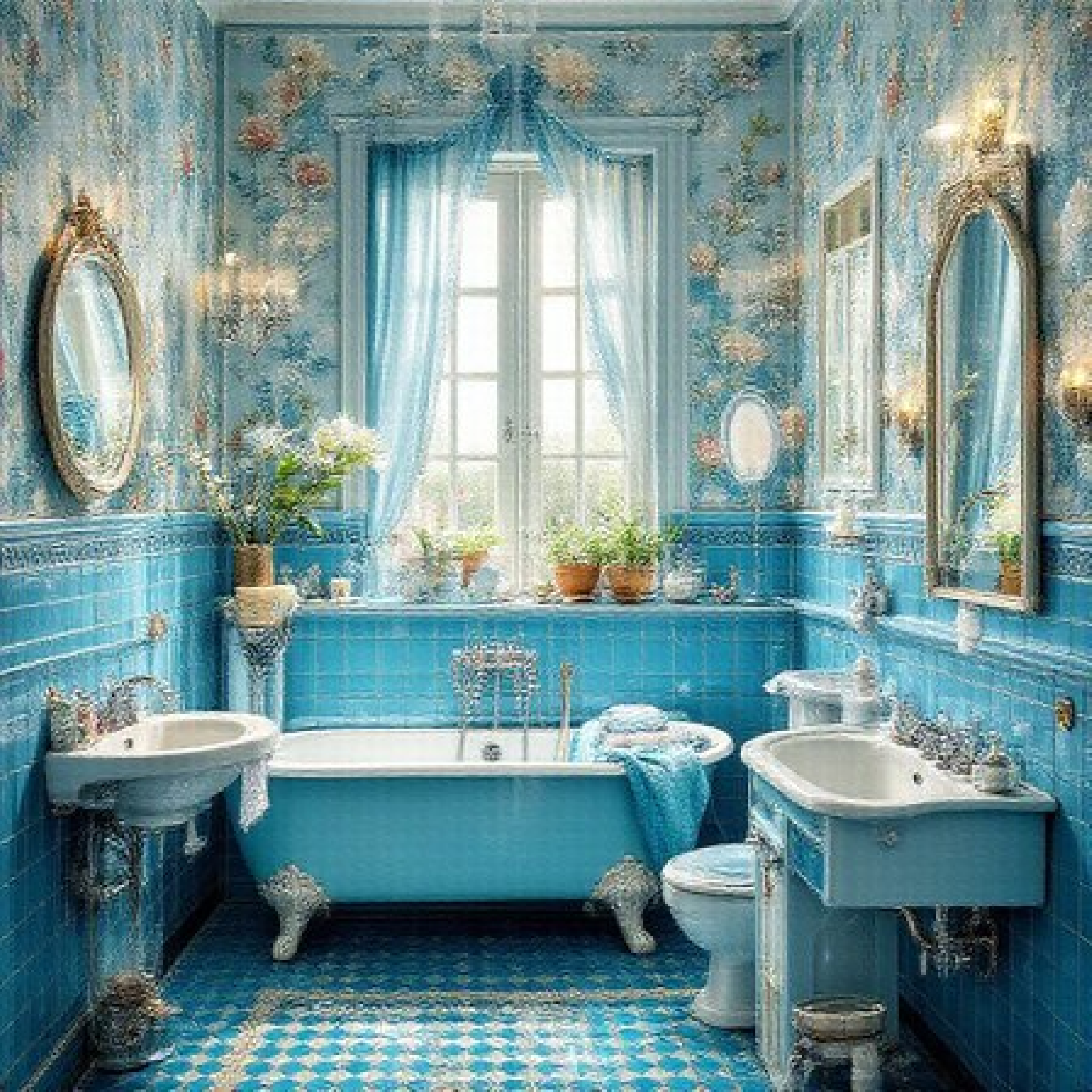}
&
\includegraphics[width=0.133\textwidth]{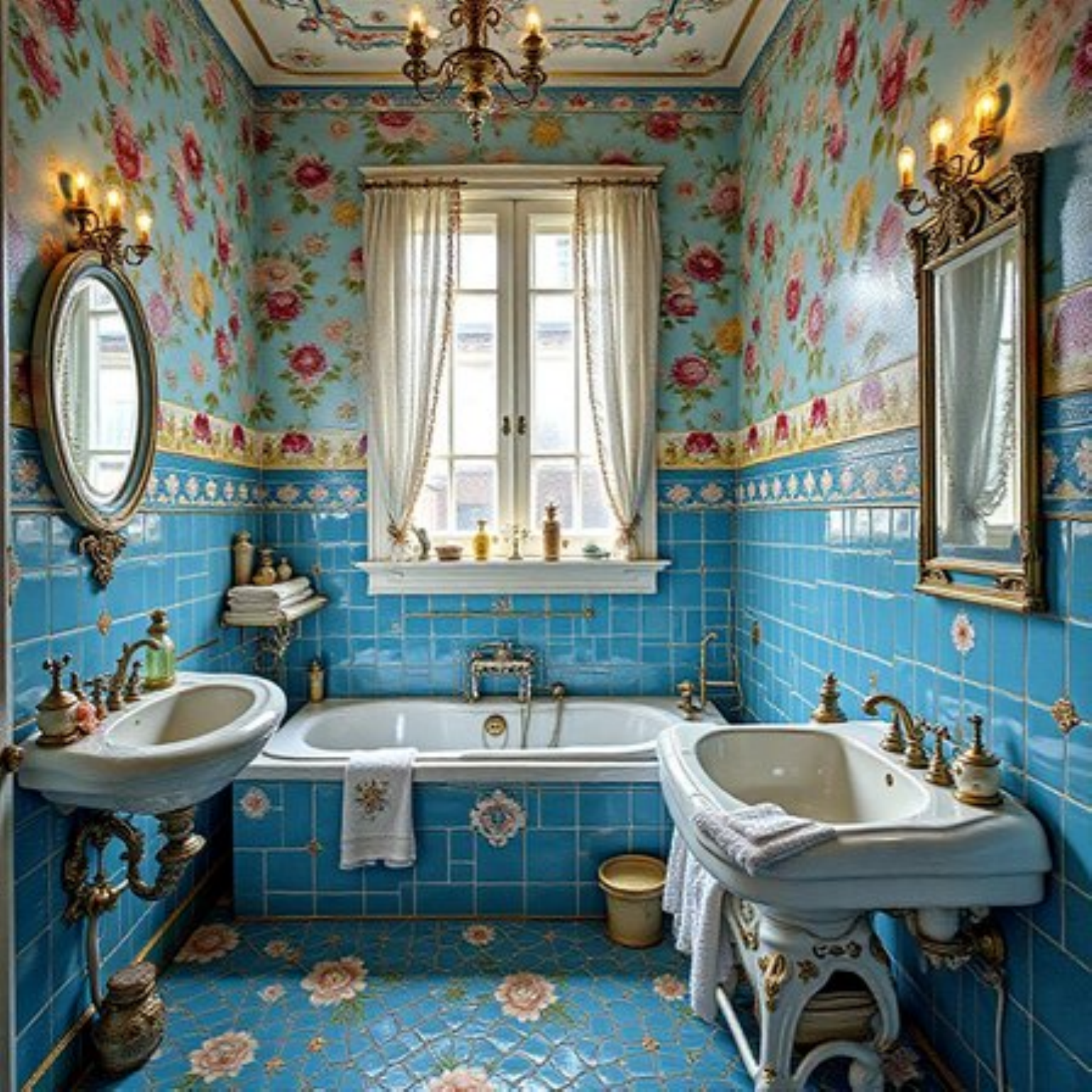}
&
\includegraphics[width=0.133\textwidth]{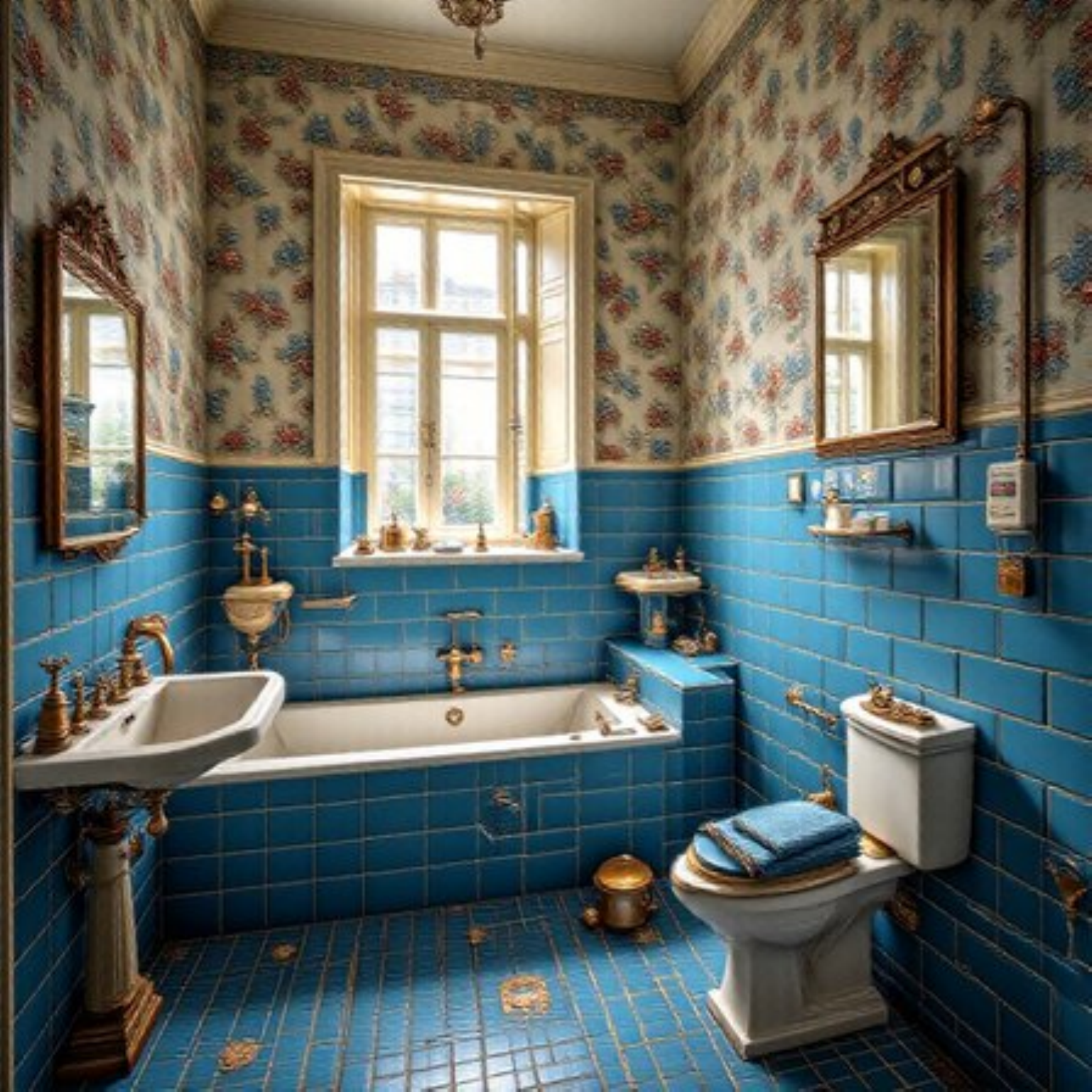}
&
\includegraphics[width=0.133\textwidth]{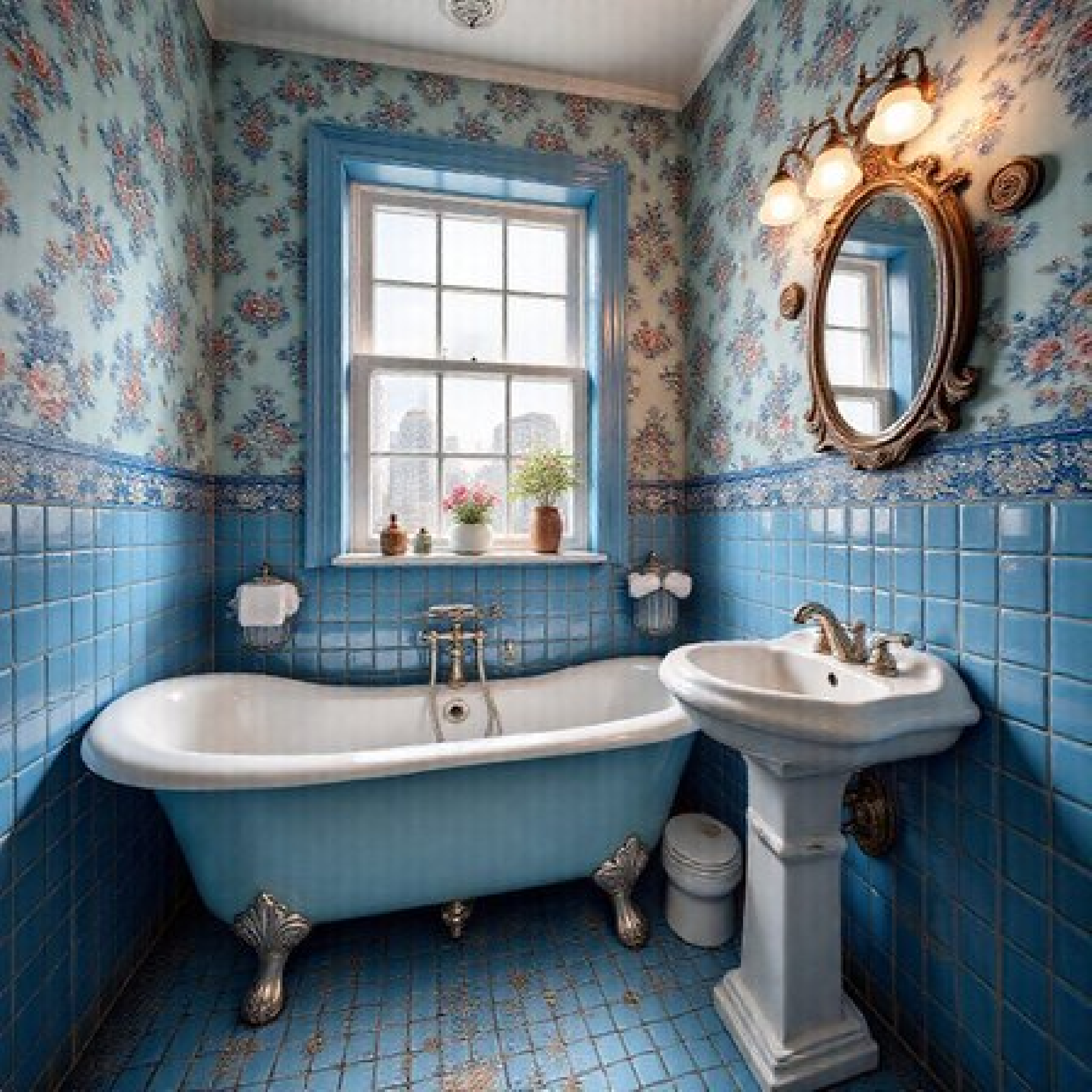}
&
\includegraphics[width=0.133\textwidth]{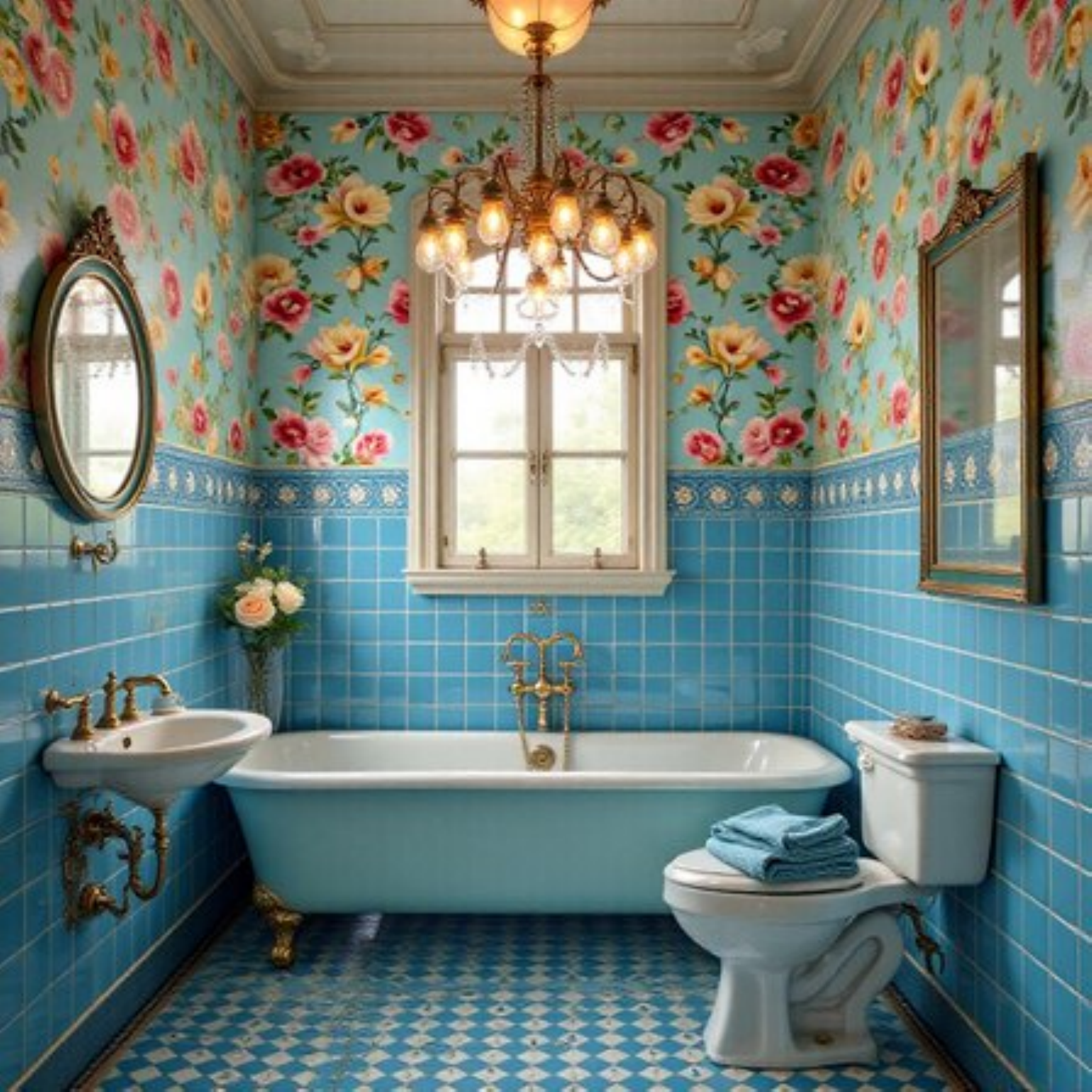} \\[3pt]

\multicolumn{7}{c}{
\scriptsize\emph{``An outdated bathroom with blue tiles and floral blue wallpaper, a bathtub and sink.''}
}
\end{tabular}

\caption{Additional qualitative comparisons on shared prompts. $\dagger$ denotes checkpoints released by the original authors.}
\label{fig:other_results1}
\end{figure}

%% file: Figure/otherfig/otherfig2.tex
\begin{figure}[H]
\centering
\setlength{\tabcolsep}{2pt}
\renewcommand{\arraystretch}{0.9}
\footnotesize

\begin{tabular}{@{}ccccccc@{}}
{\scriptsize FLUX.1-dev}
&
{\scriptsize DanceGRPO}
&
{\scriptsize DanceGRPO\releasedmark}
&
{\scriptsize GranularGRPO}
&
{\scriptsize BranchGRPO}
&
{\scriptsize MixGRPO\releasedmark}
&
\makebox[0.133\textwidth][c]{\scriptsize \textbf{PTO (Ours)}} \\

\includegraphics[width=0.133\textwidth]{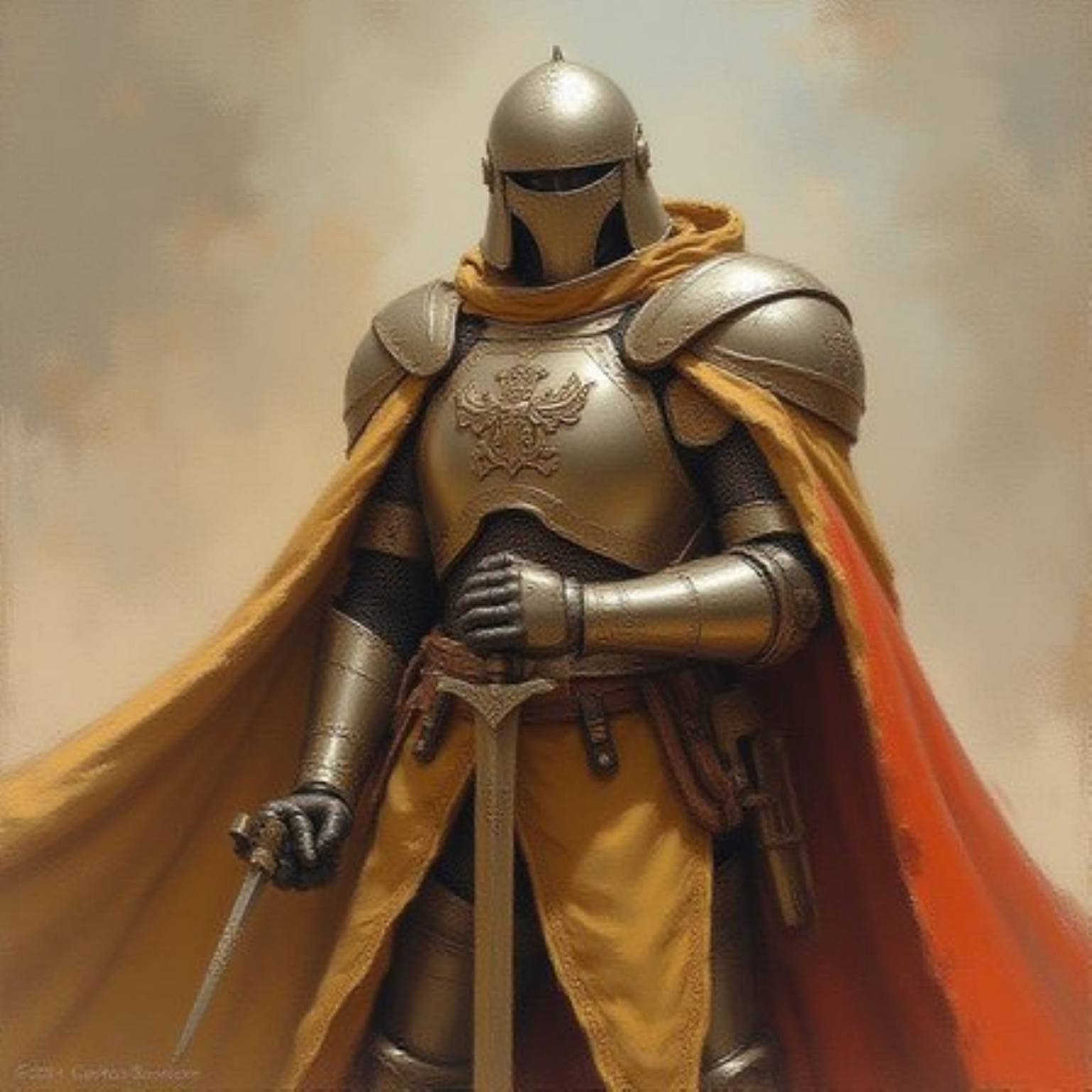}
&
\includegraphics[width=0.133\textwidth]{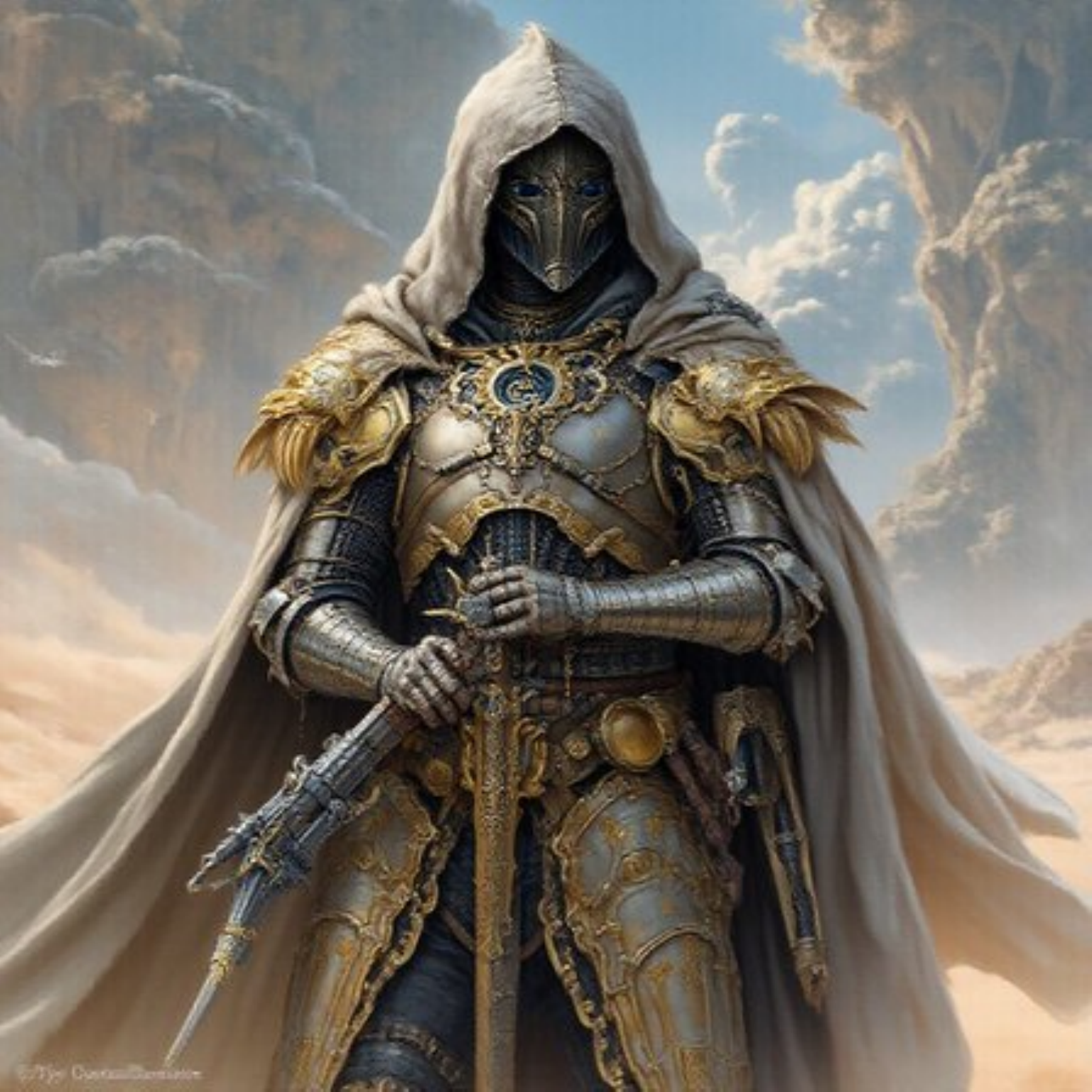}
&
\includegraphics[width=0.133\textwidth]{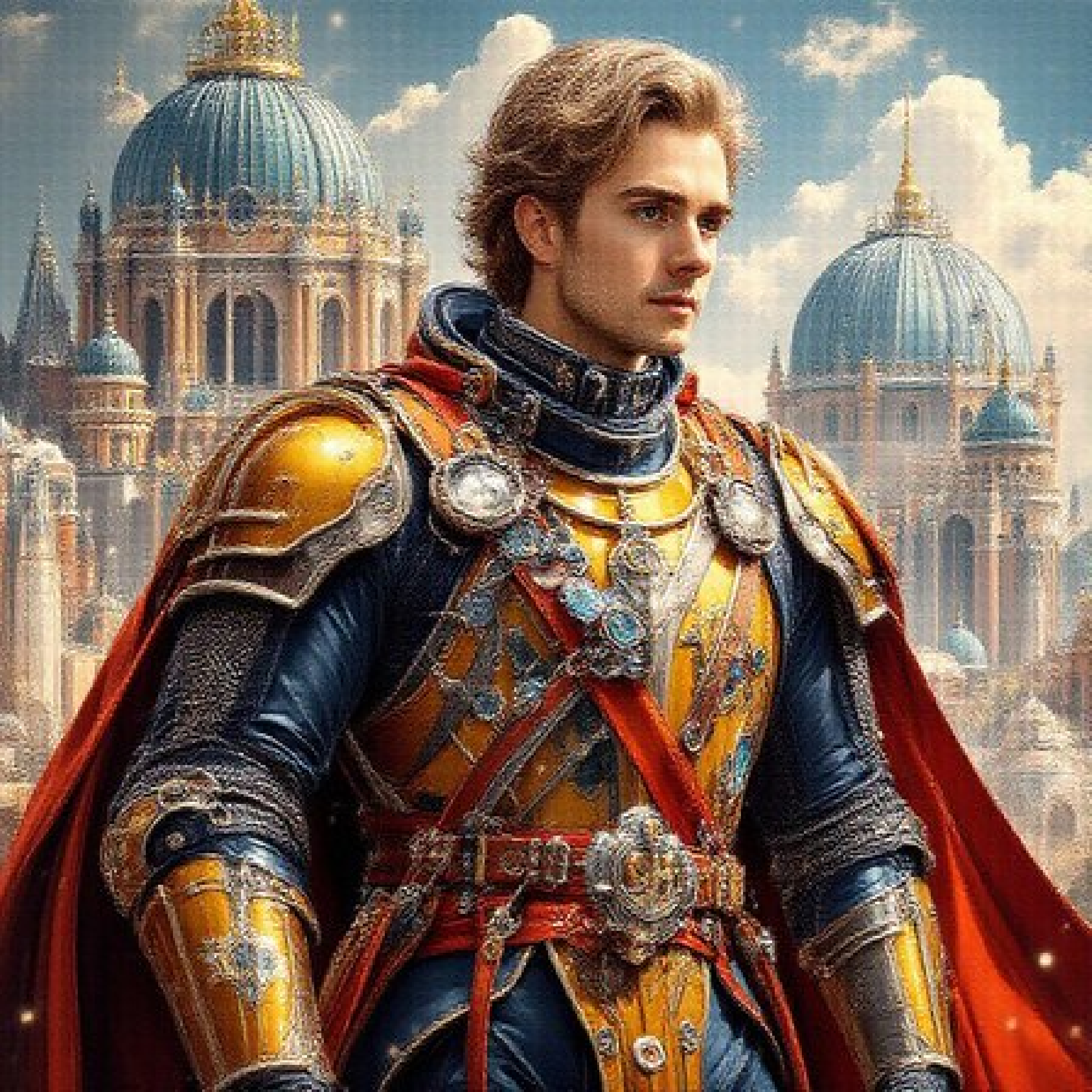}
&
\includegraphics[width=0.133\textwidth]{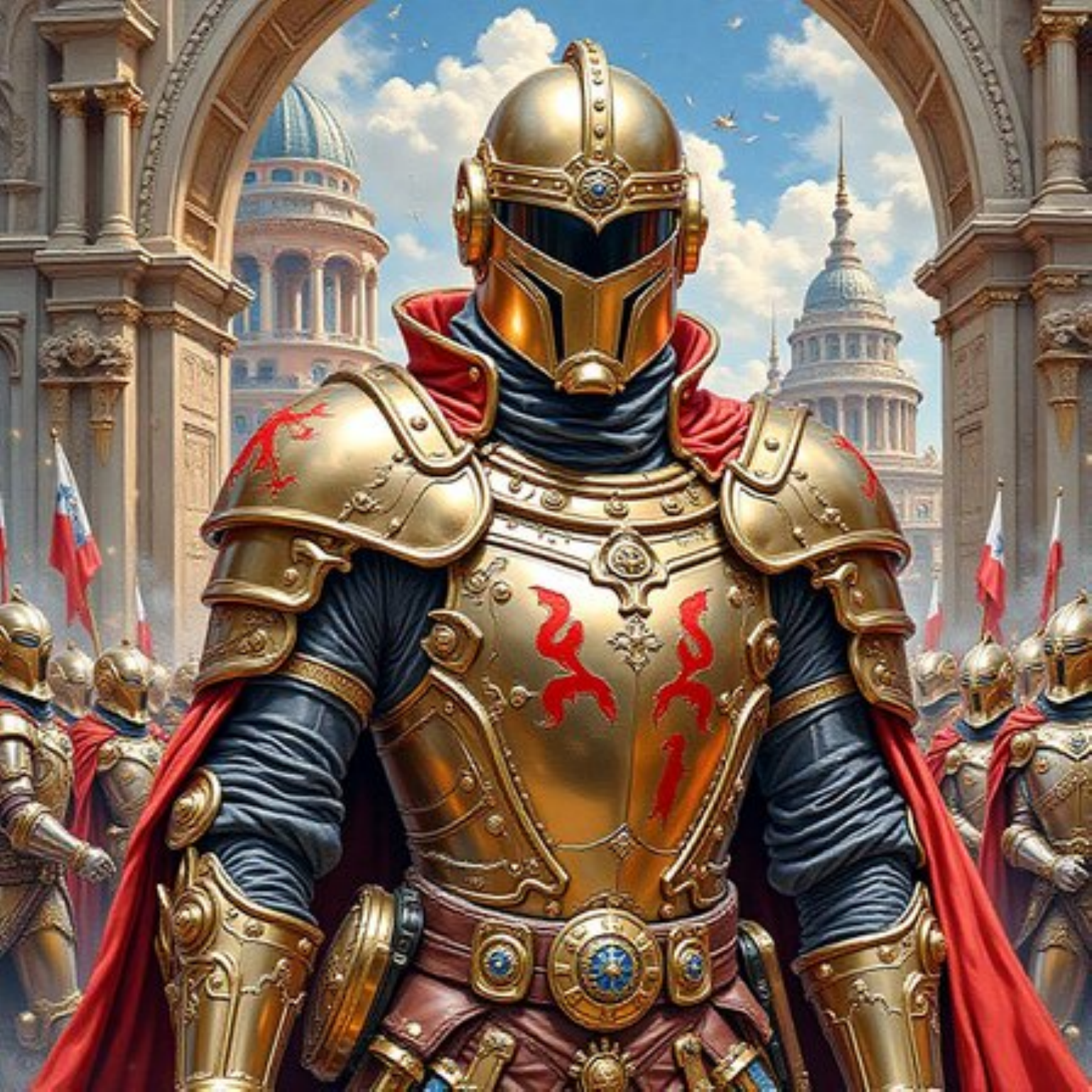}
&
\includegraphics[width=0.133\textwidth]{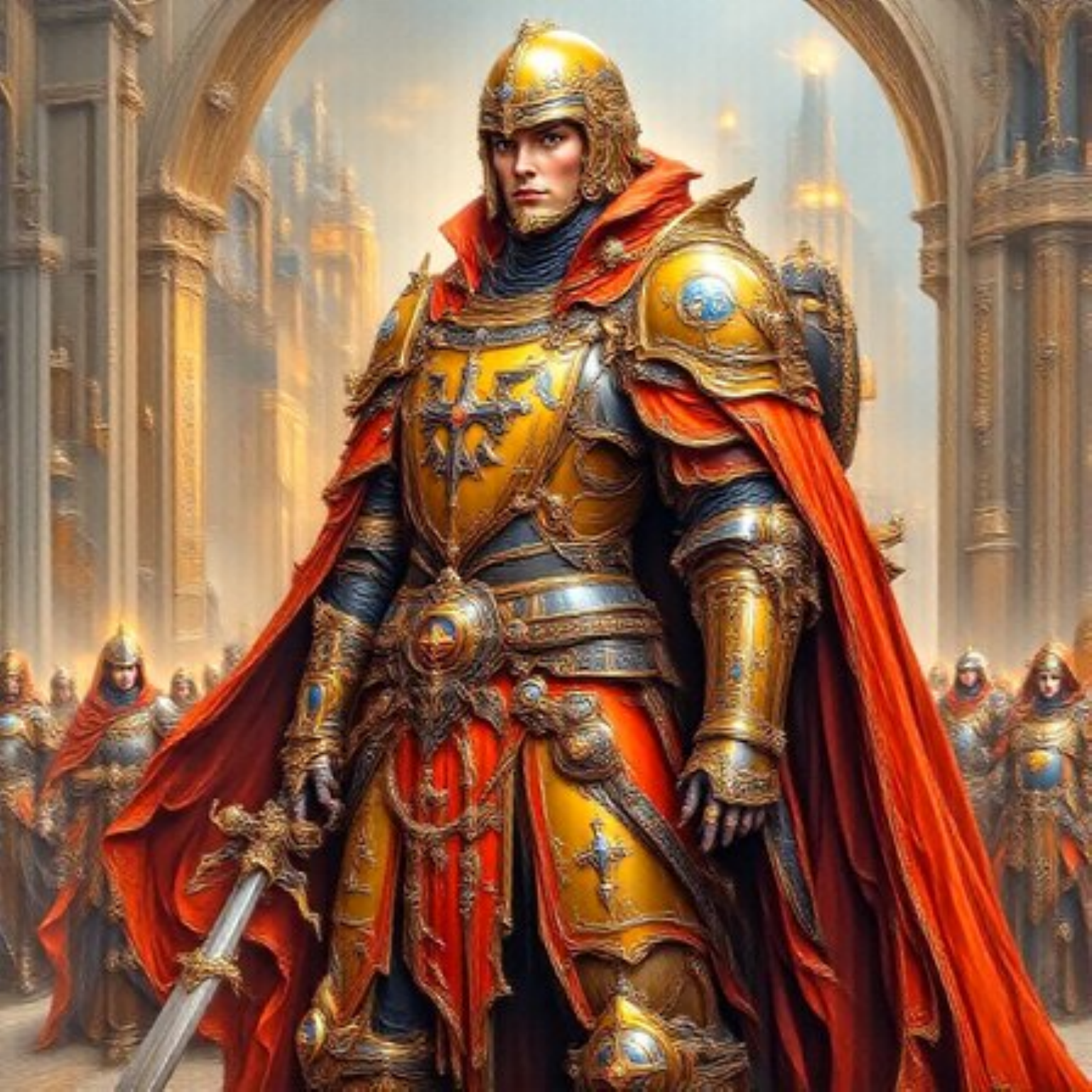}
&
\includegraphics[width=0.133\textwidth]{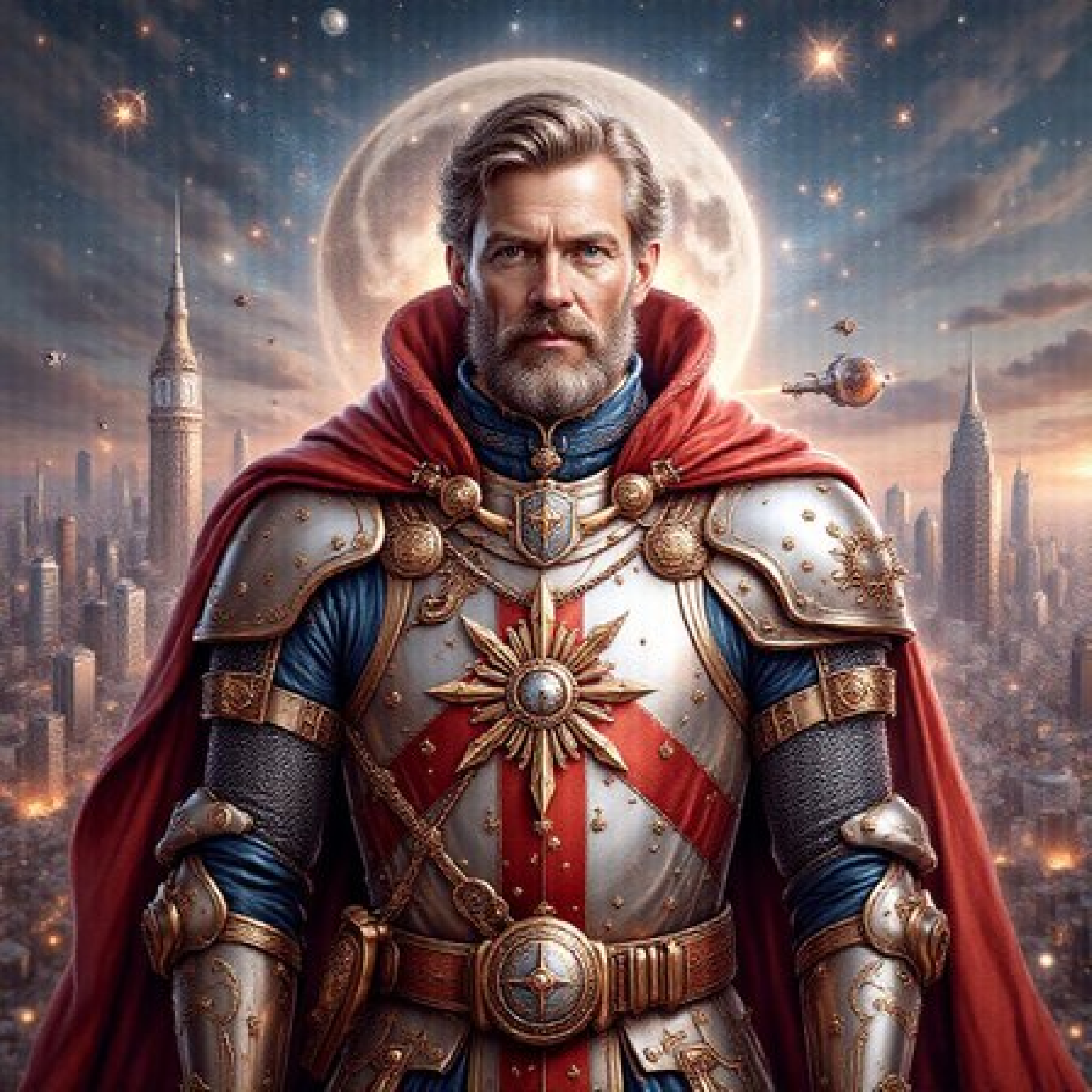}
&
\includegraphics[width=0.133\textwidth]{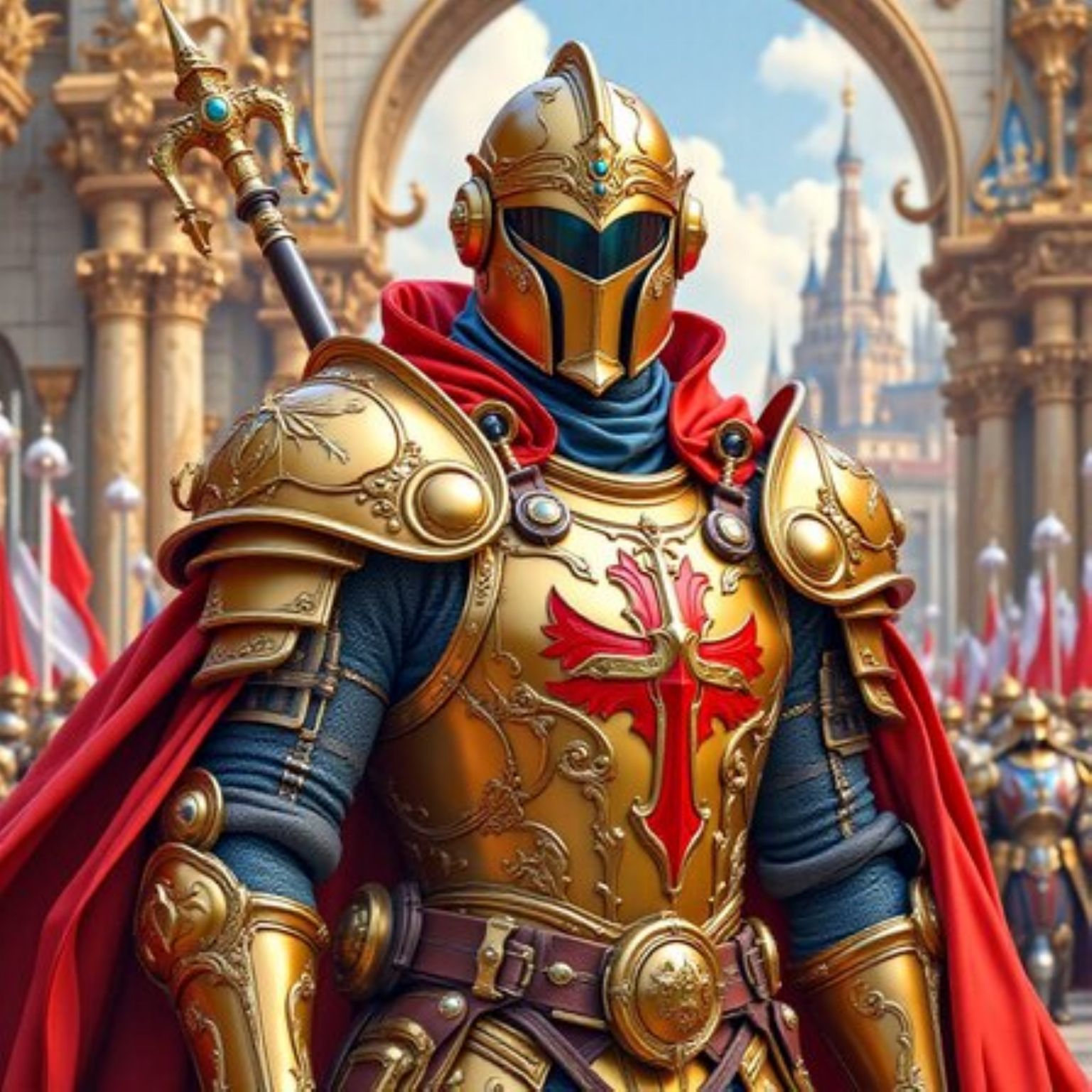} \\[3pt]

\multicolumn{7}{c}{
\scriptsize\emph{``Knights Templar in a futuristic space suit with a cape, depicted in a painting by Gaston Bussiere.''}
} \\[15pt]

\includegraphics[width=0.133\textwidth]{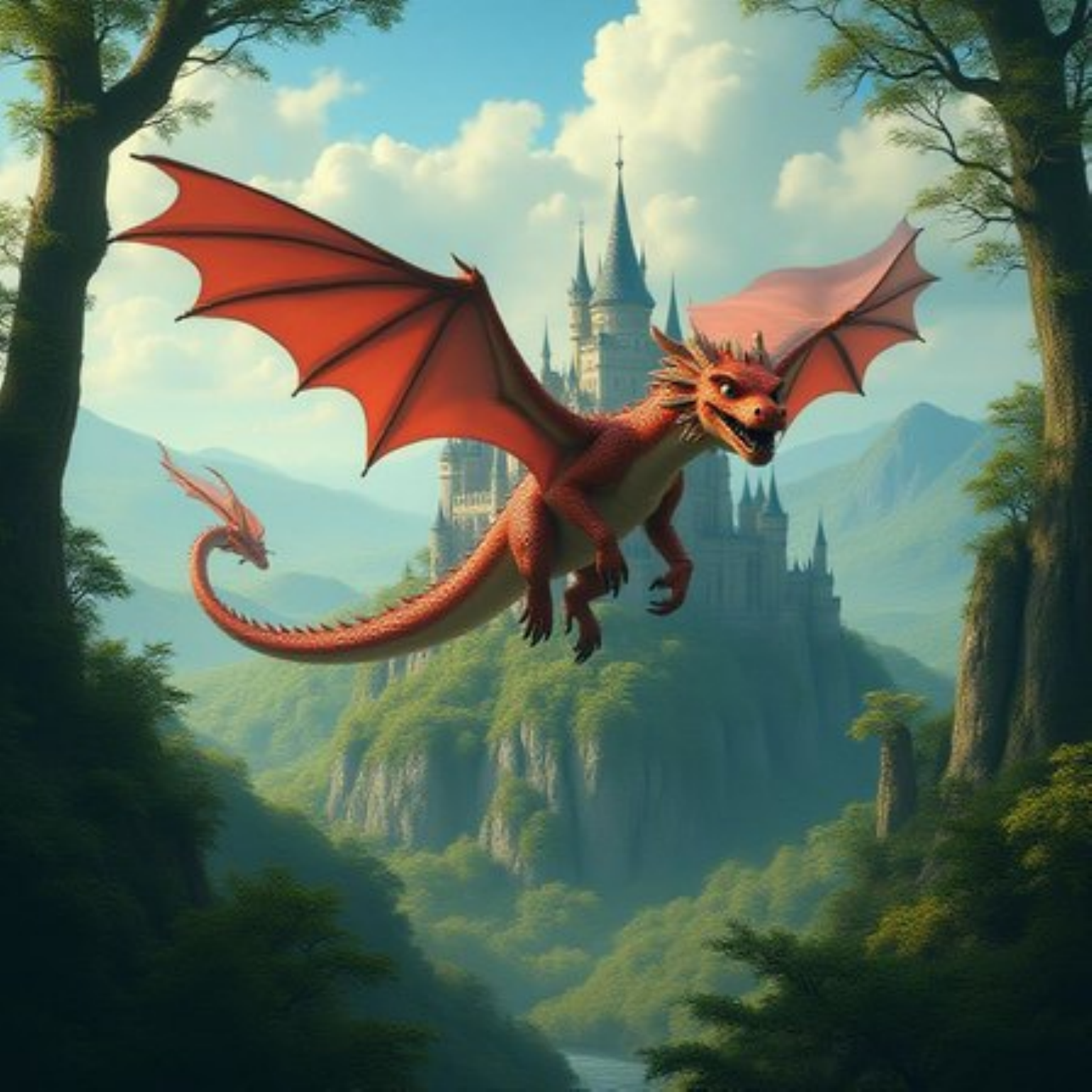}
&
\includegraphics[width=0.133\textwidth]{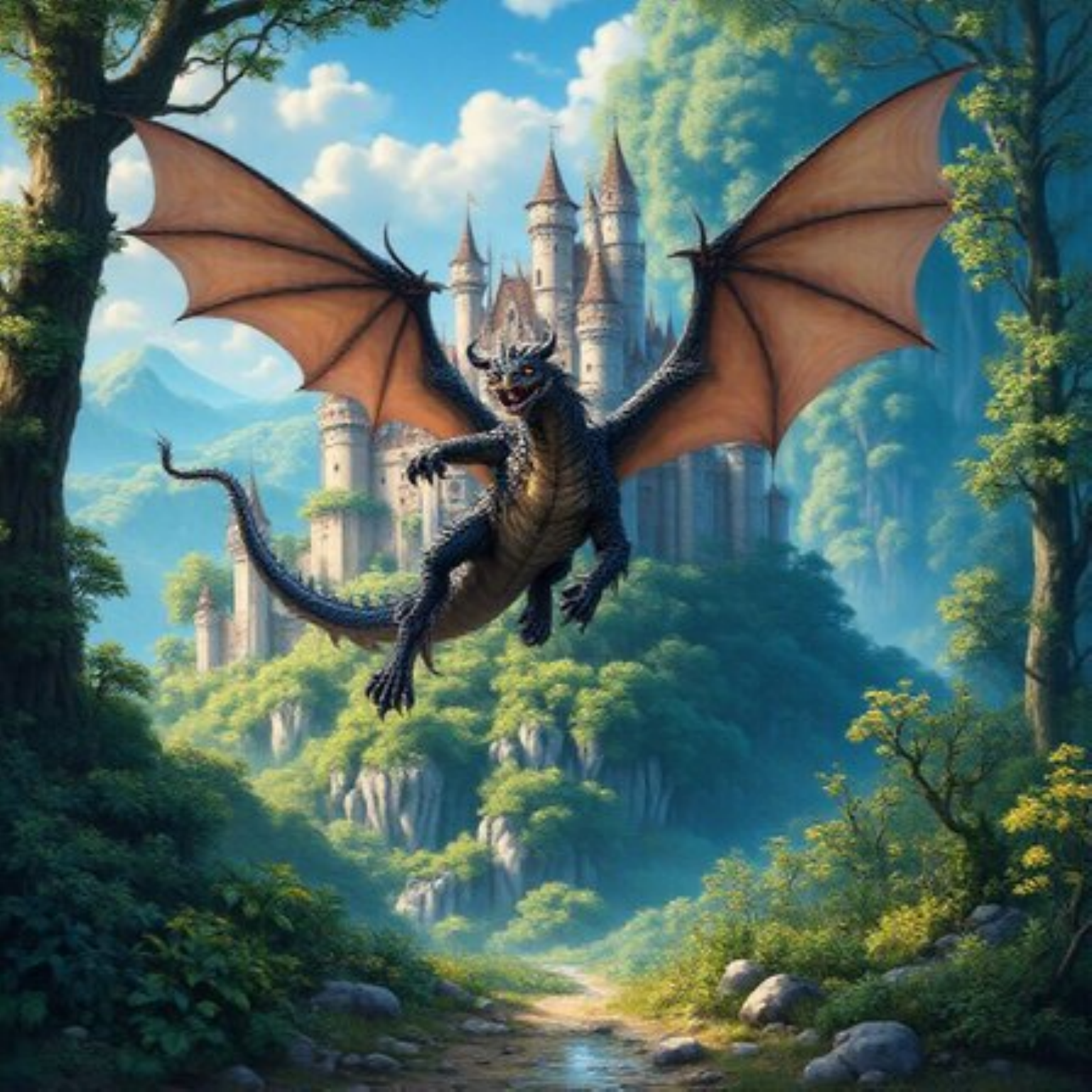}
&
\includegraphics[width=0.133\textwidth]{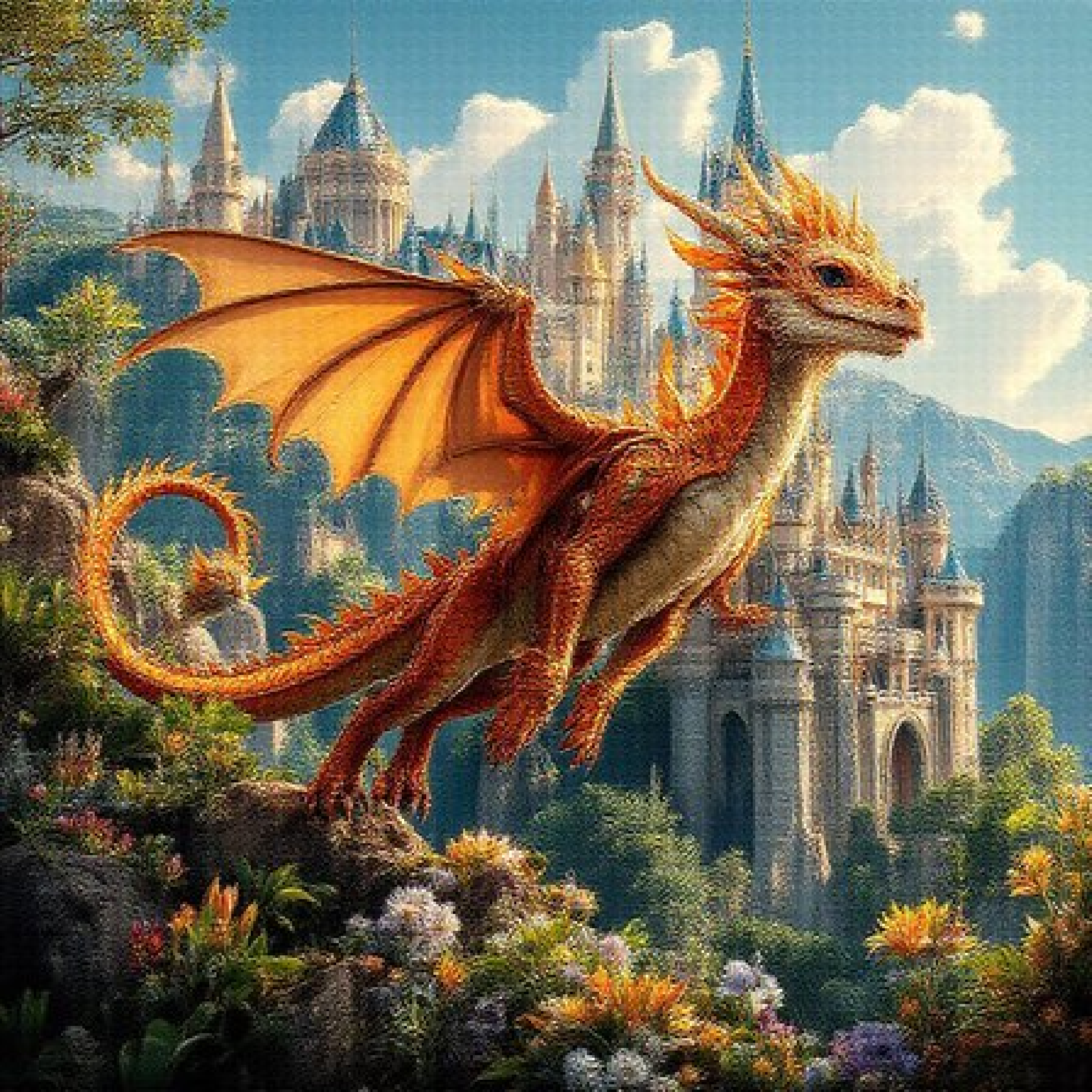}
&
\includegraphics[width=0.133\textwidth]{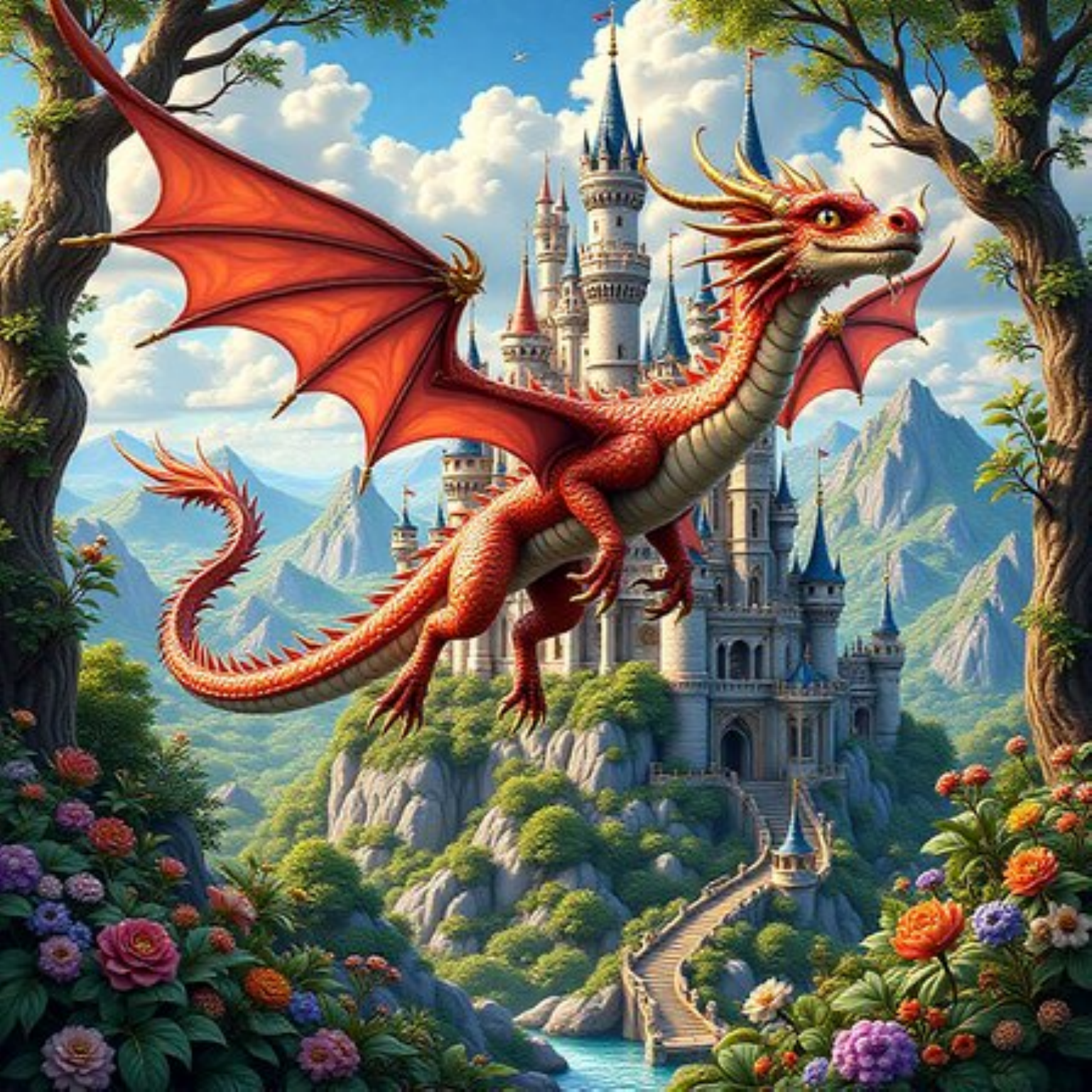}
&
\includegraphics[width=0.133\textwidth]{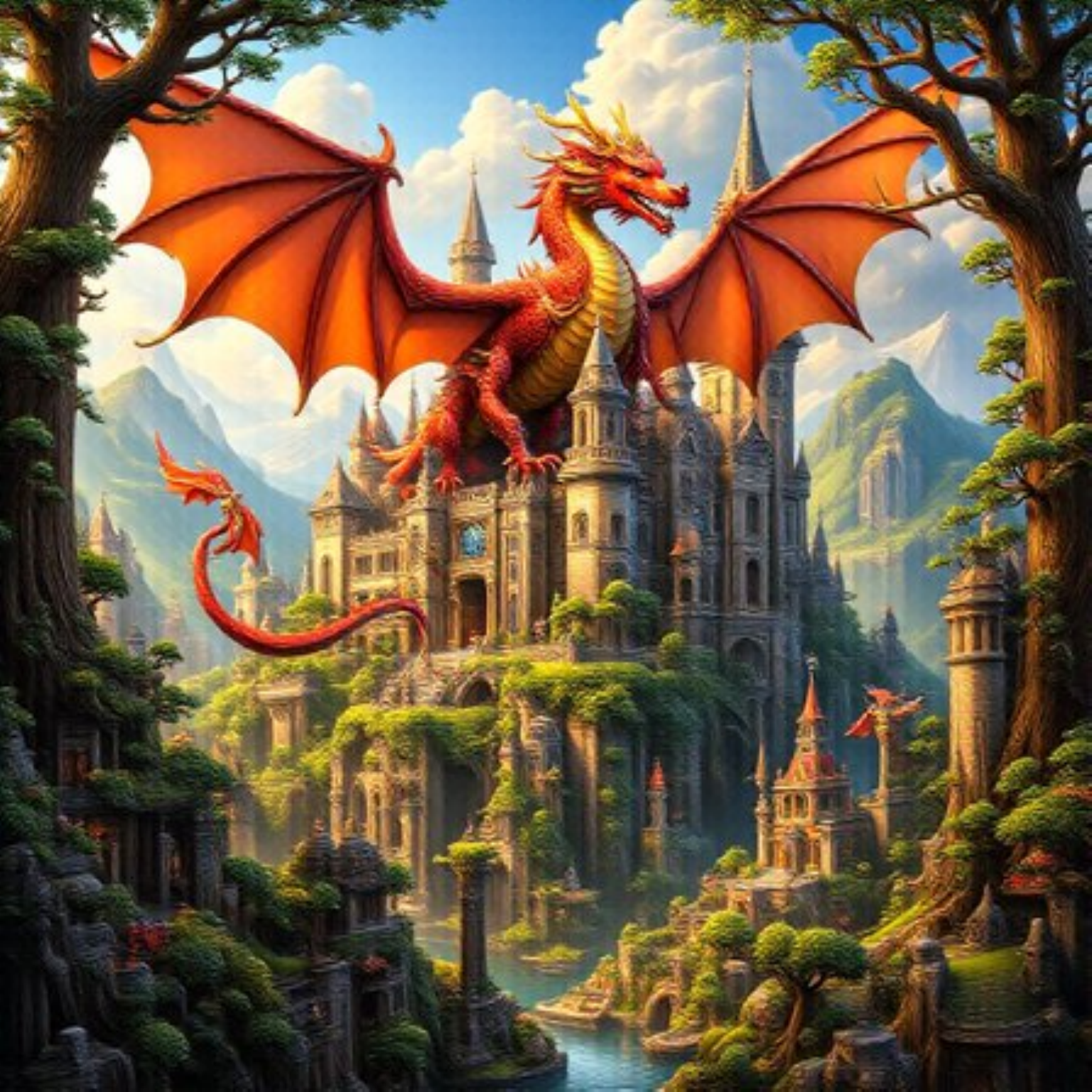}
&
\includegraphics[width=0.133\textwidth]{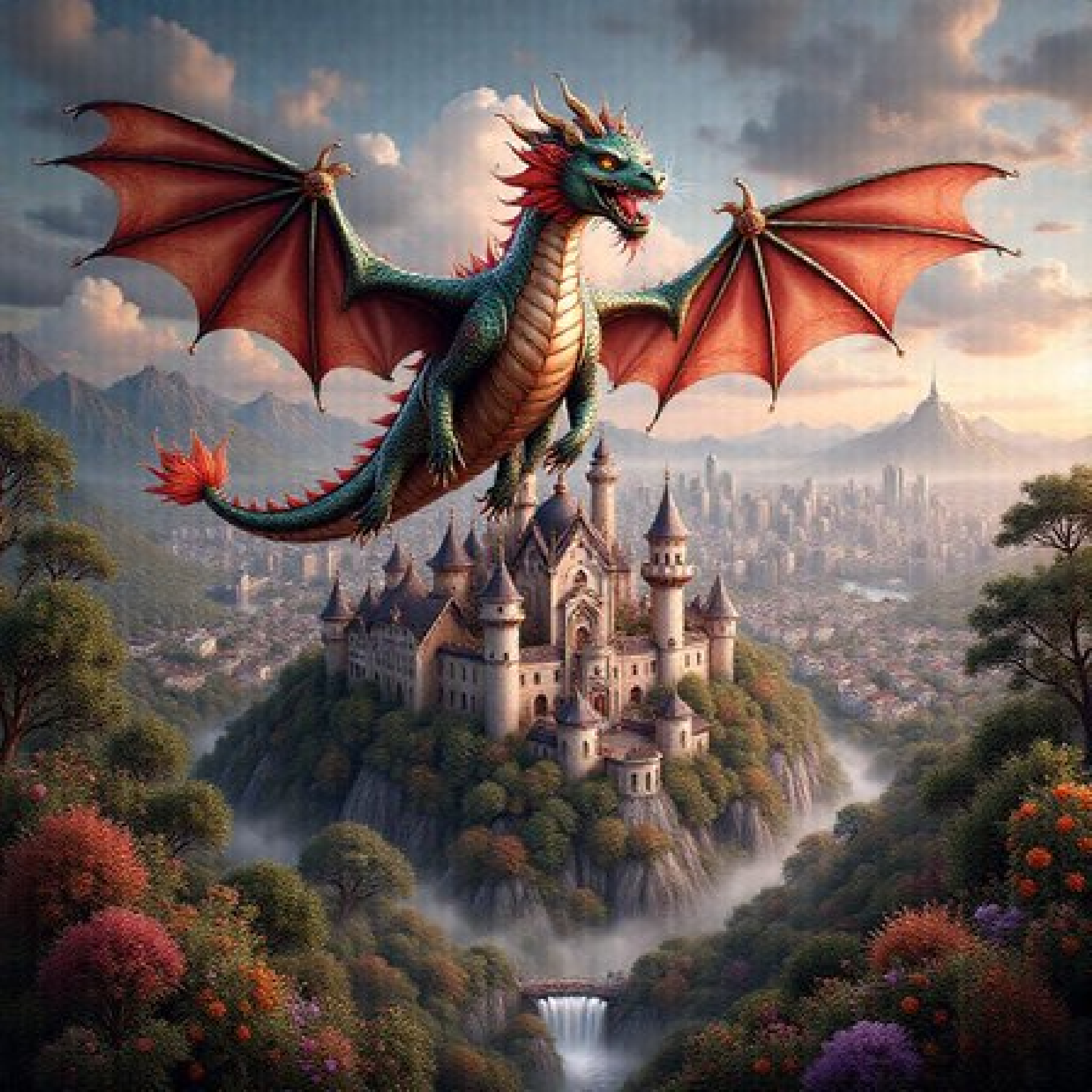}
&
\includegraphics[width=0.133\textwidth]{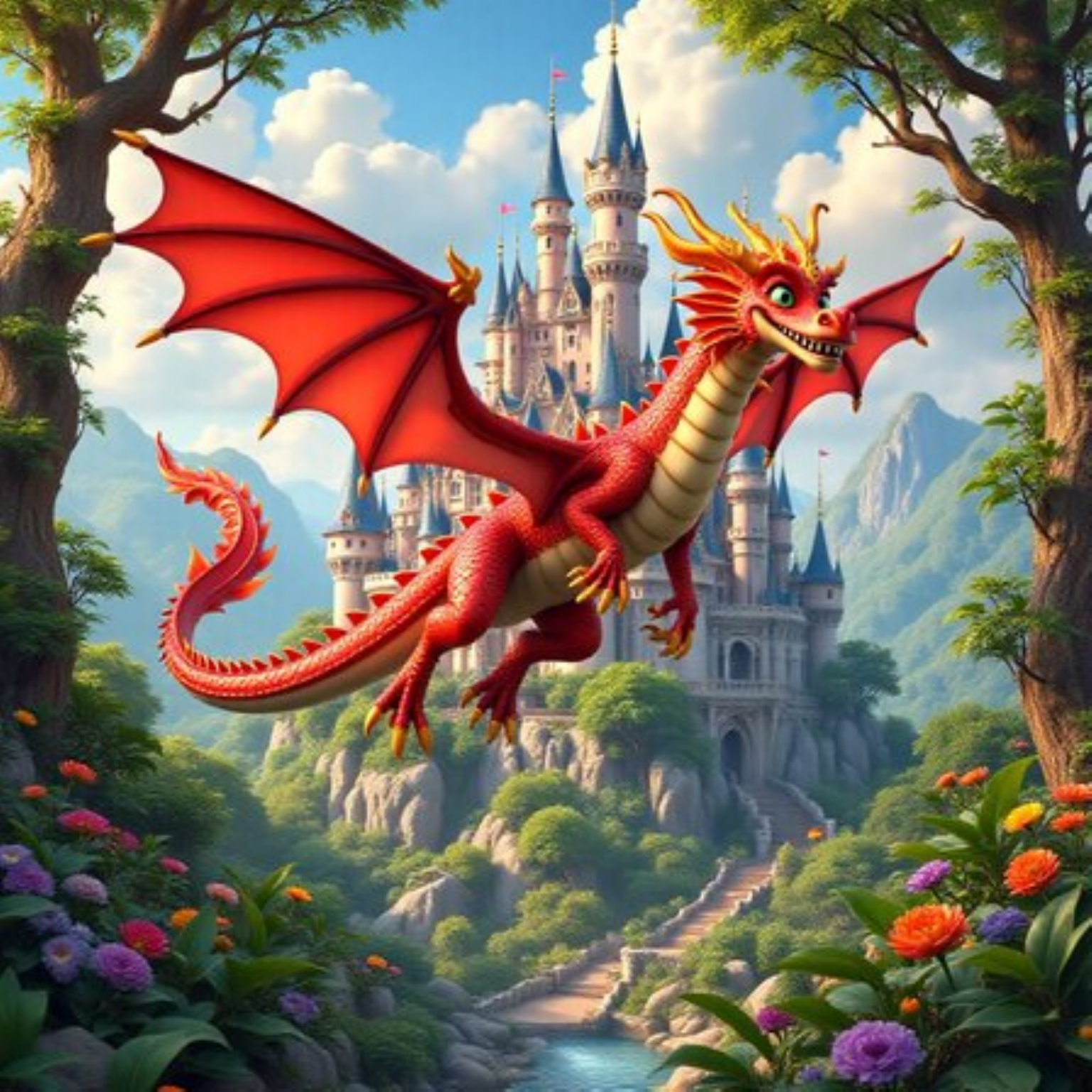} \\[3pt]

\multicolumn{7}{c}{
\scriptsize\emph{``Dragon 3D render flying over a castle in a jungle environment, in Studio Ghibli and Rembrandt style.''}
} \\[15pt]

\includegraphics[width=0.133\textwidth]{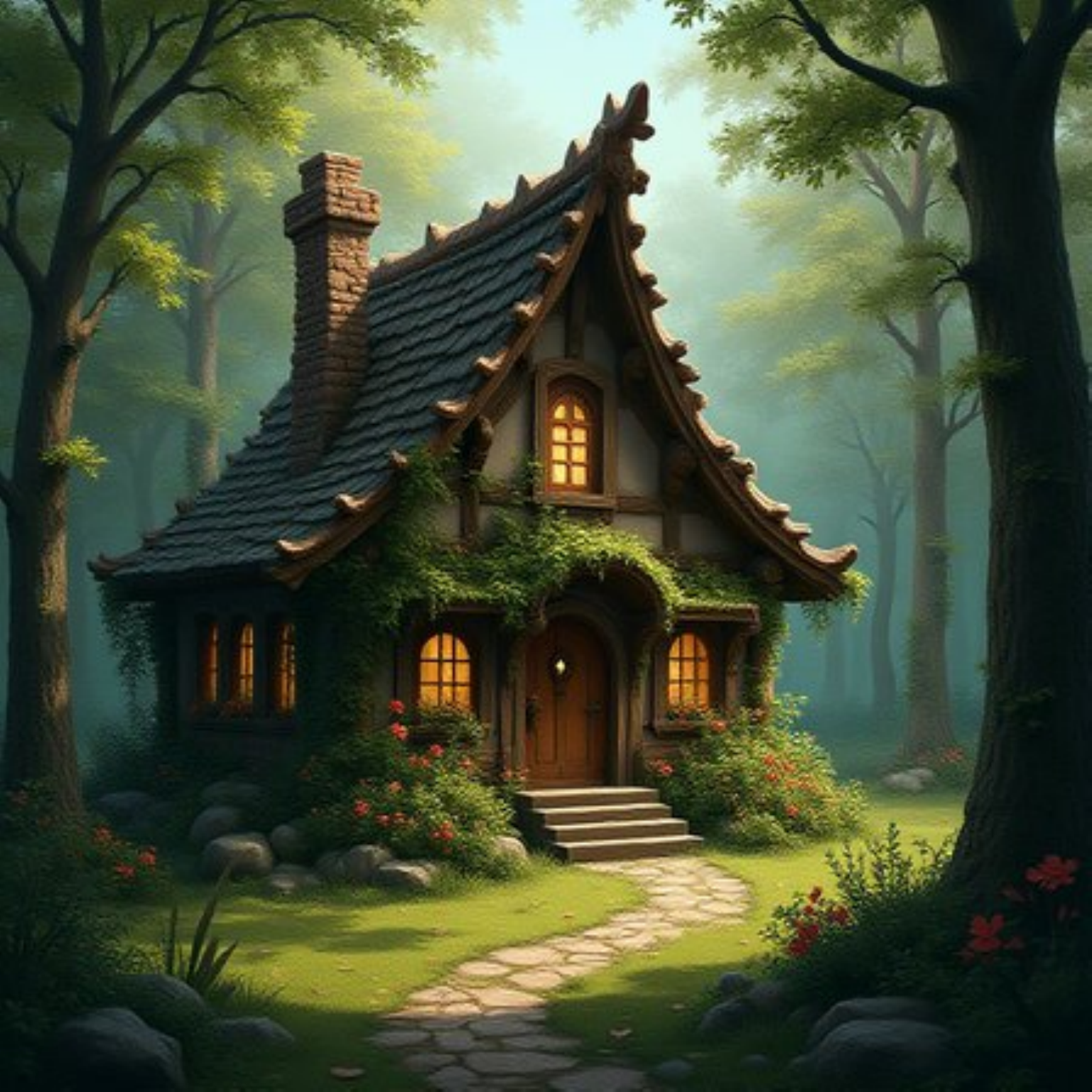}
&
\includegraphics[width=0.133\textwidth]{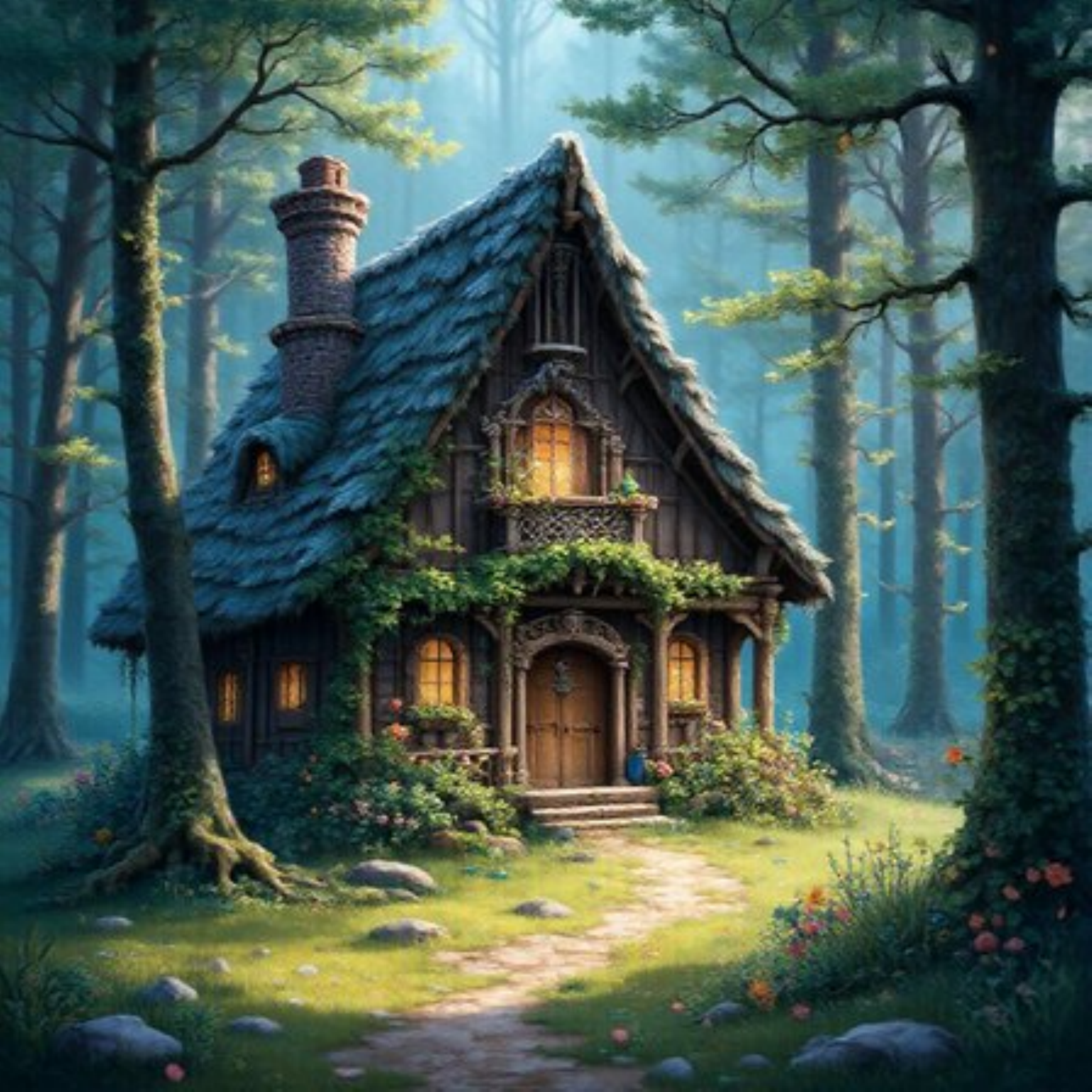}
&
\includegraphics[width=0.133\textwidth]{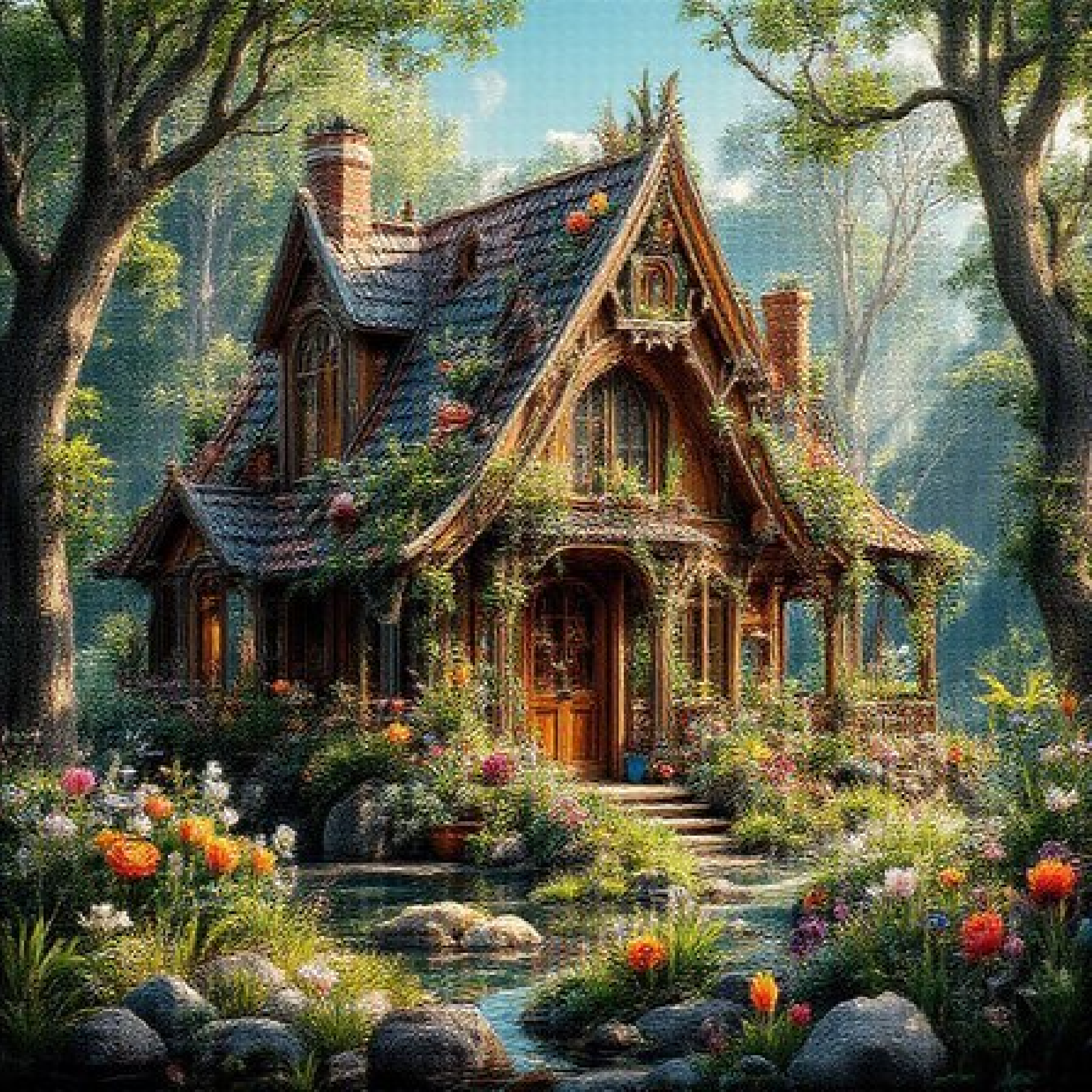}
&
\includegraphics[width=0.133\textwidth]{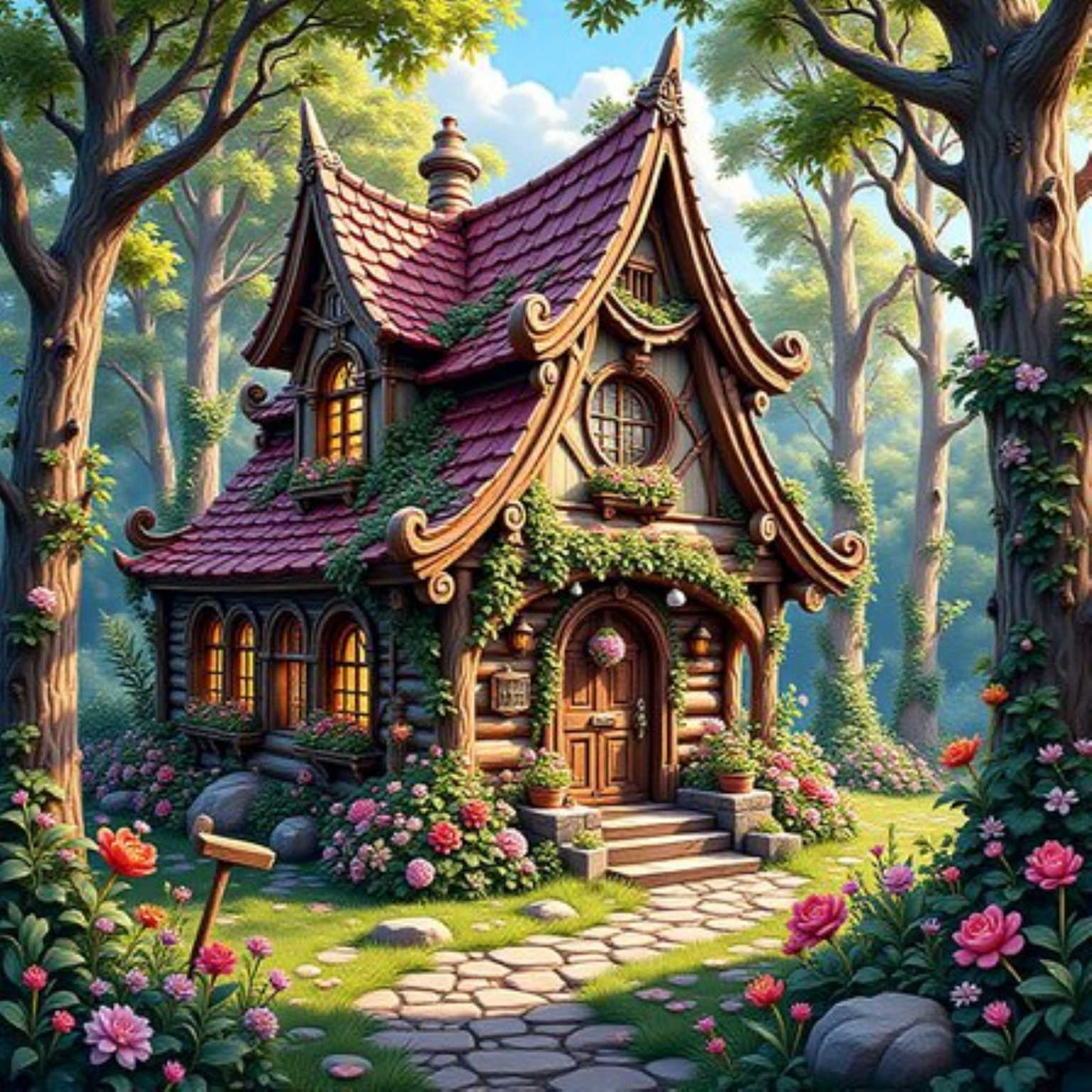}
&
\includegraphics[width=0.133\textwidth]{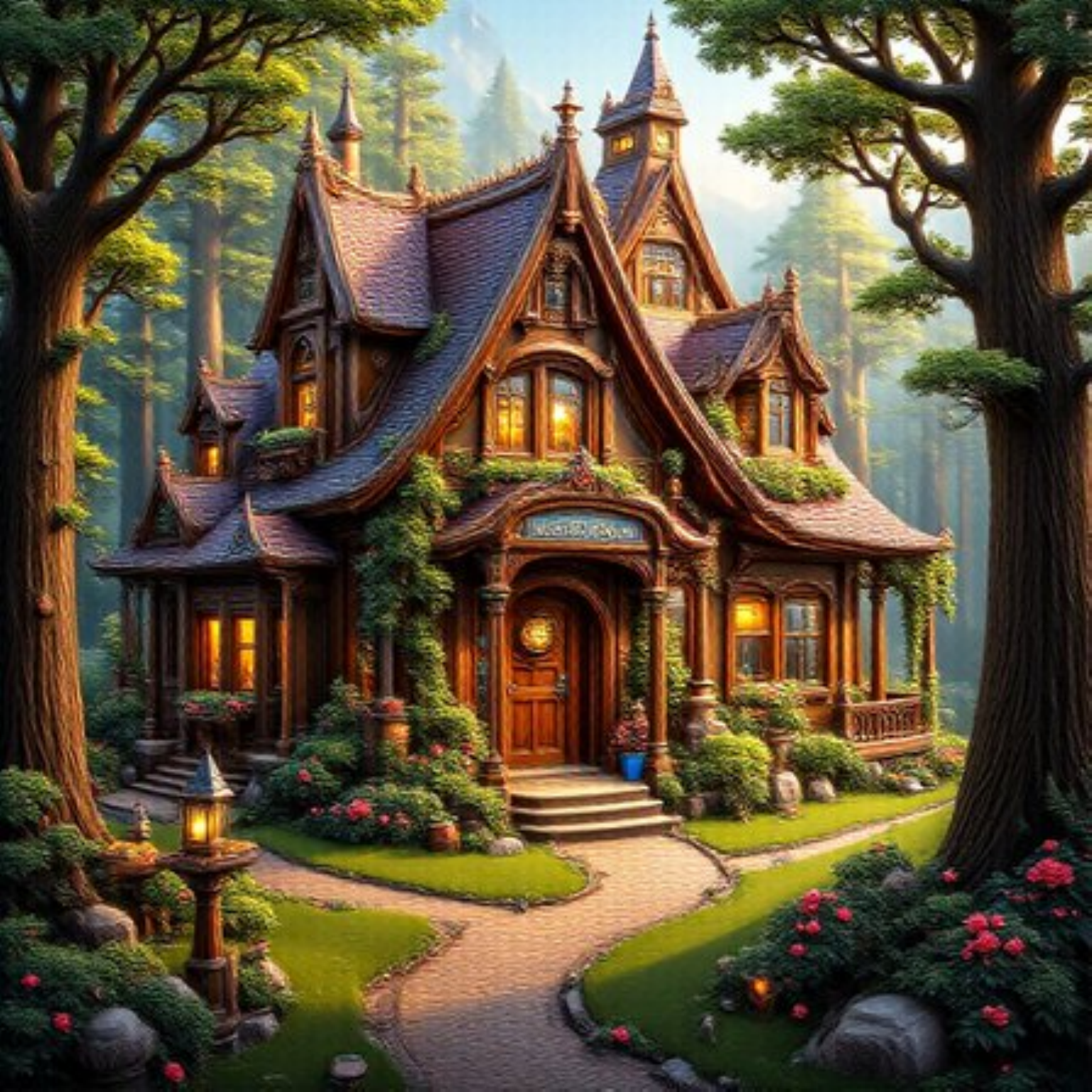}
&
\includegraphics[width=0.133\textwidth]{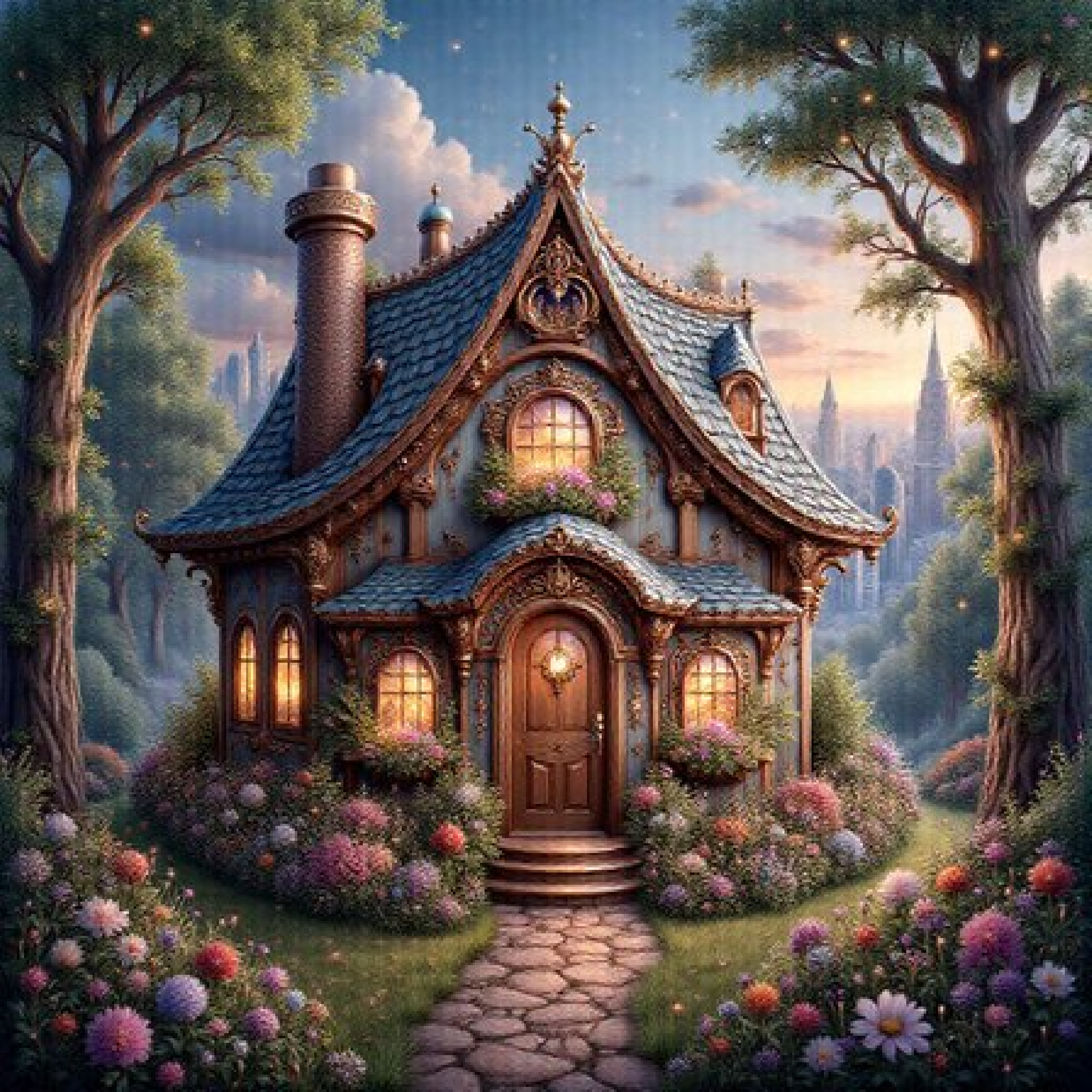}
&
\includegraphics[width=0.133\textwidth]{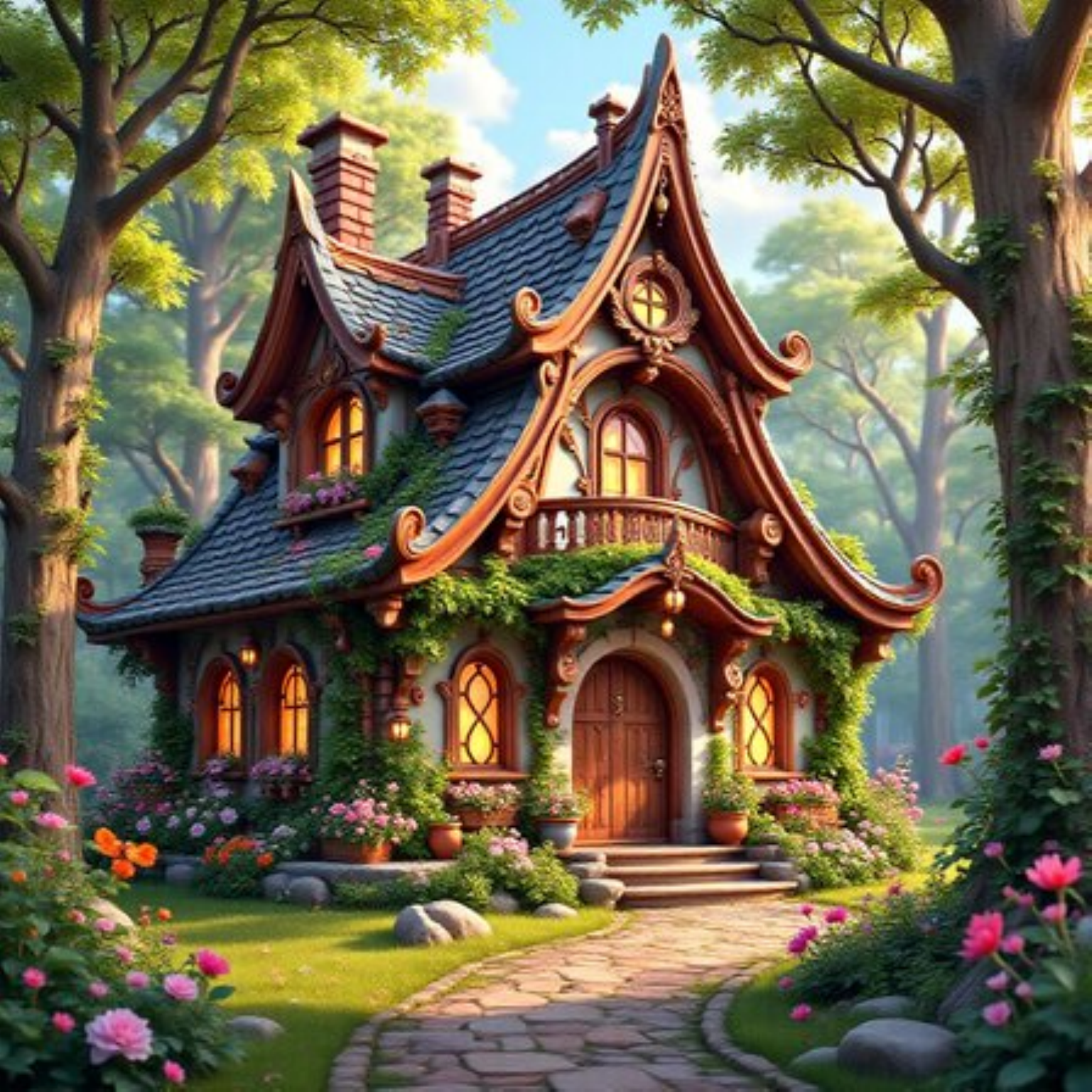} \\[3pt]

\multicolumn{7}{c}{
\scriptsize\emph{``A fairytale-like hut in the forest, with intricate details and a highly detailed digital painting style.''}
} \\[15pt]

\includegraphics[width=0.133\textwidth]{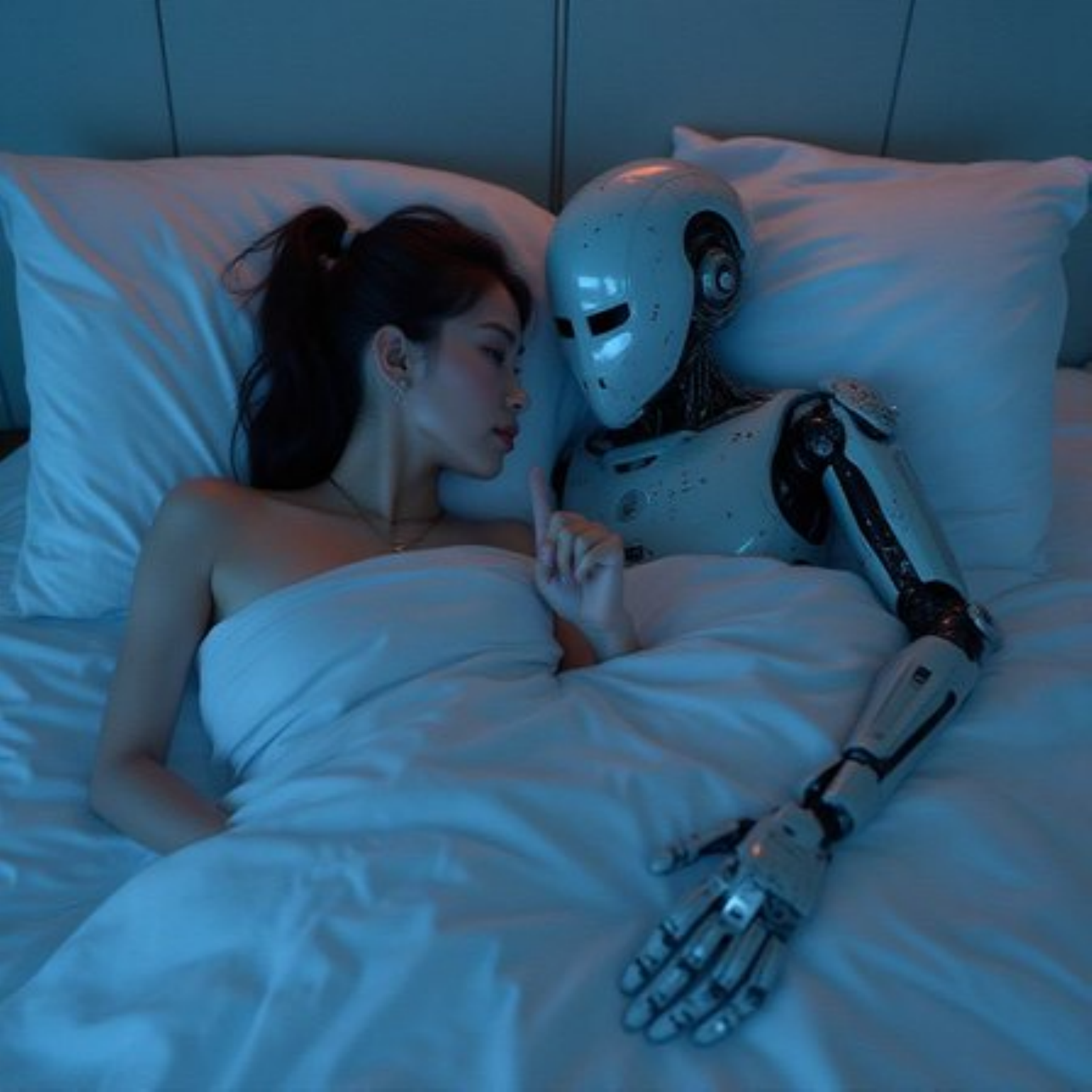}
&
\includegraphics[width=0.133\textwidth]{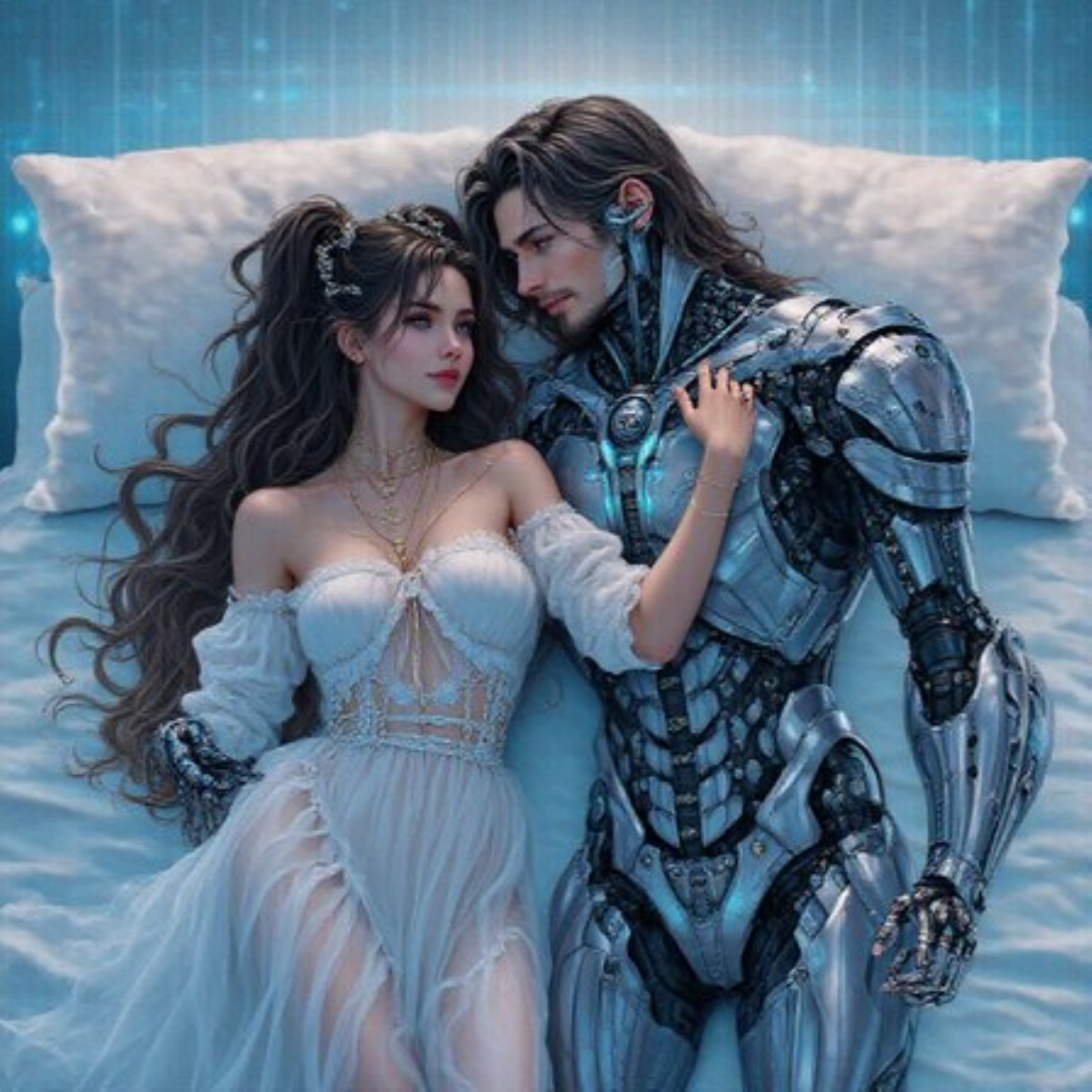}
&
\includegraphics[width=0.133\textwidth]{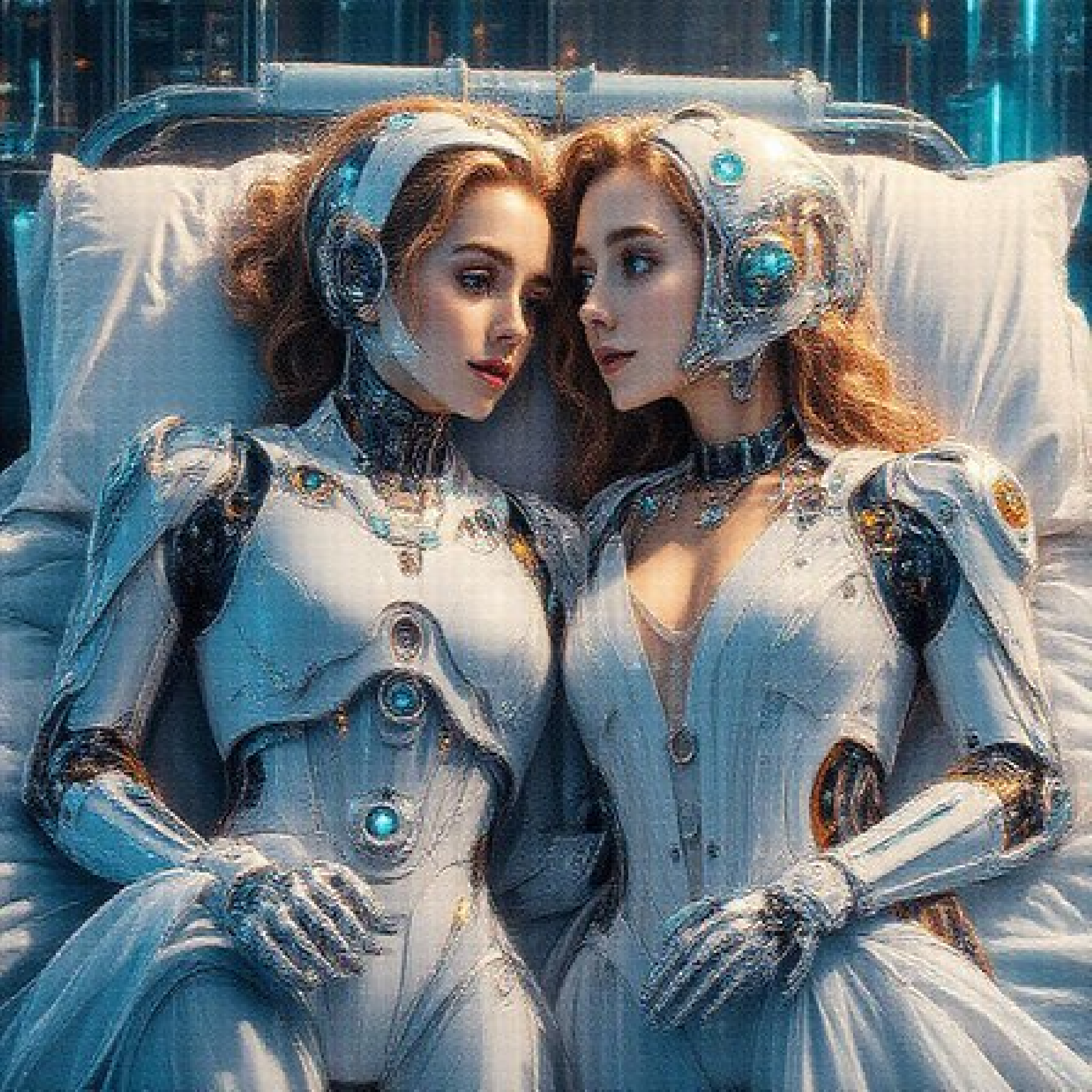}
&
\includegraphics[width=0.133\textwidth]{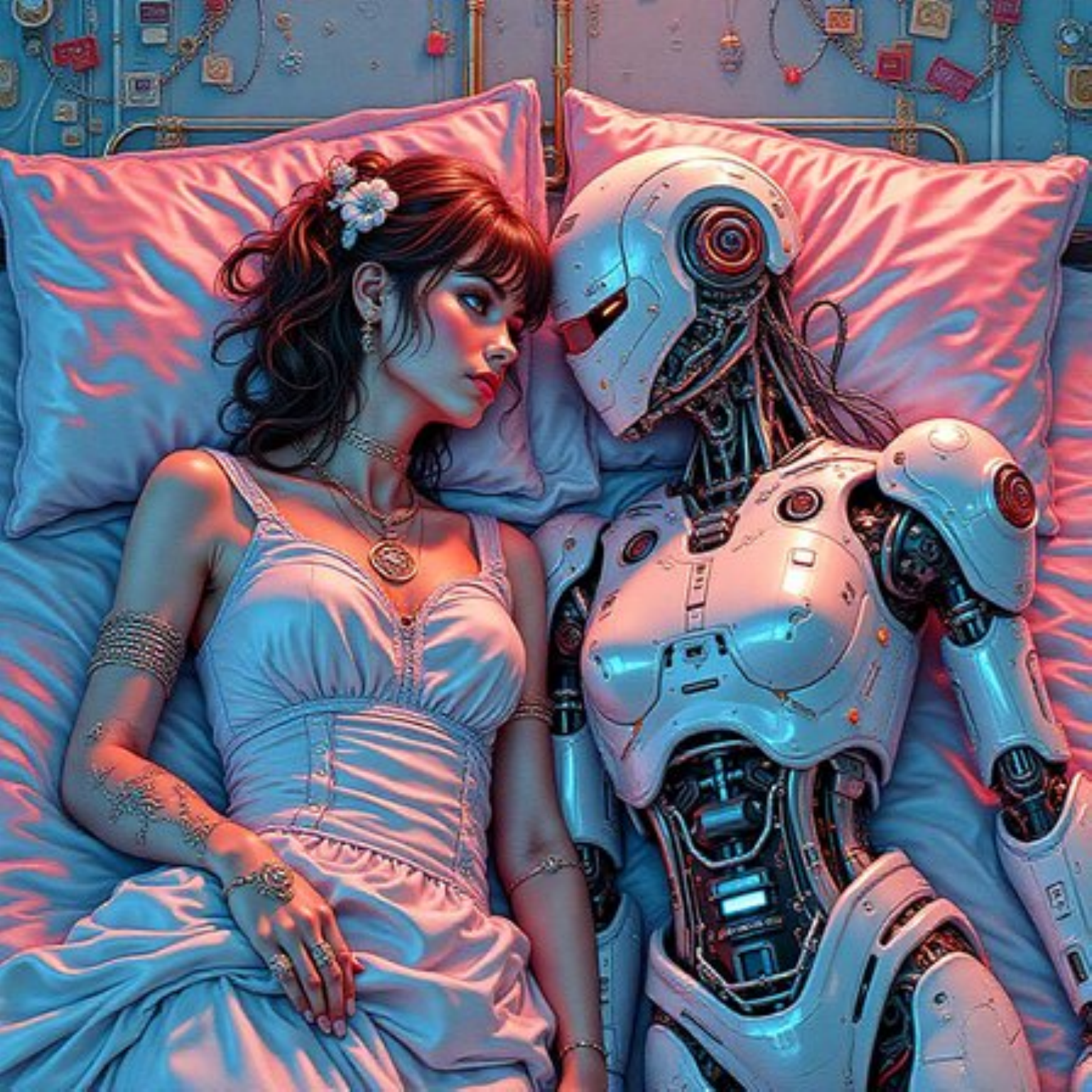}
&
\includegraphics[width=0.133\textwidth]{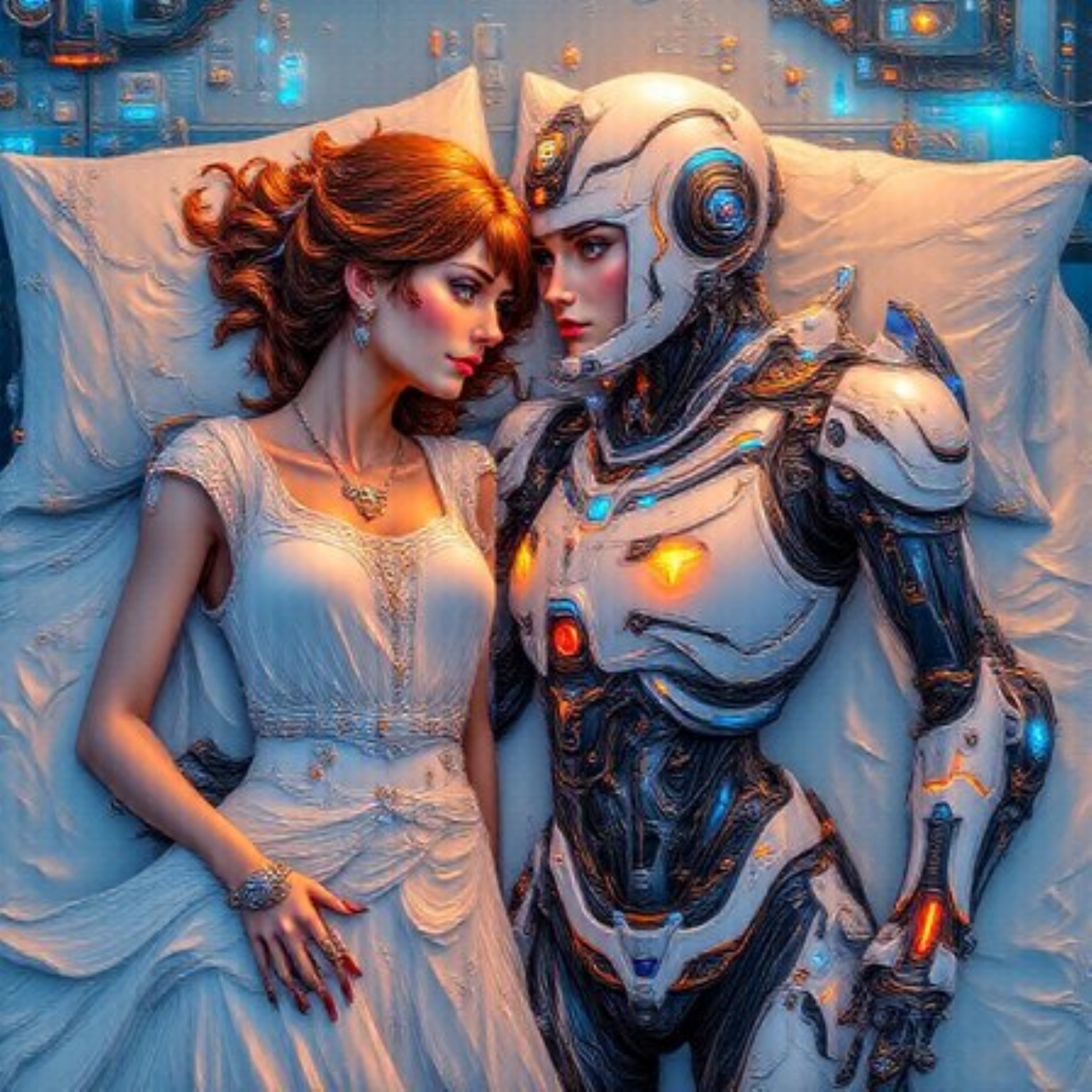}
&
\includegraphics[width=0.133\textwidth]{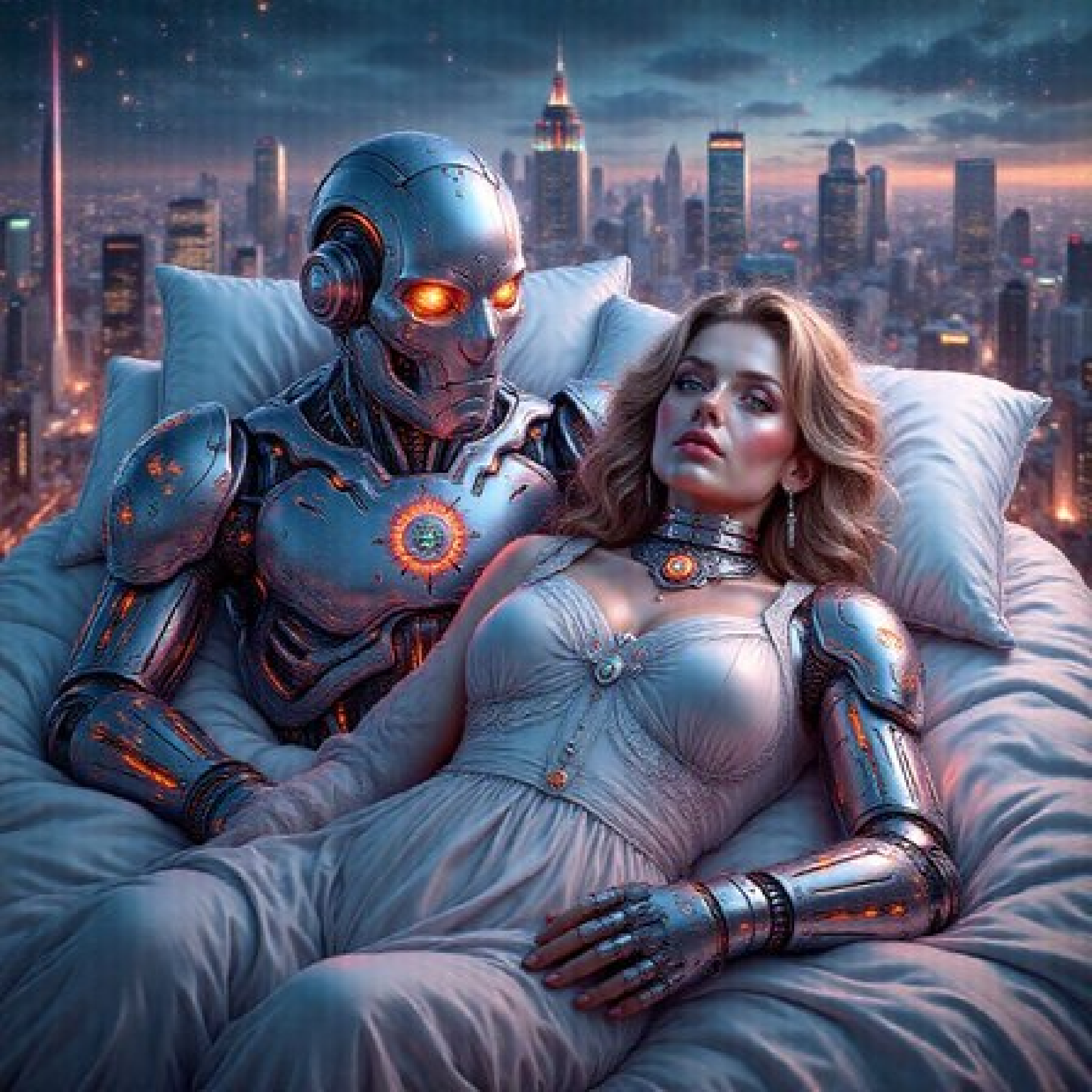}
&
\includegraphics[width=0.133\textwidth]{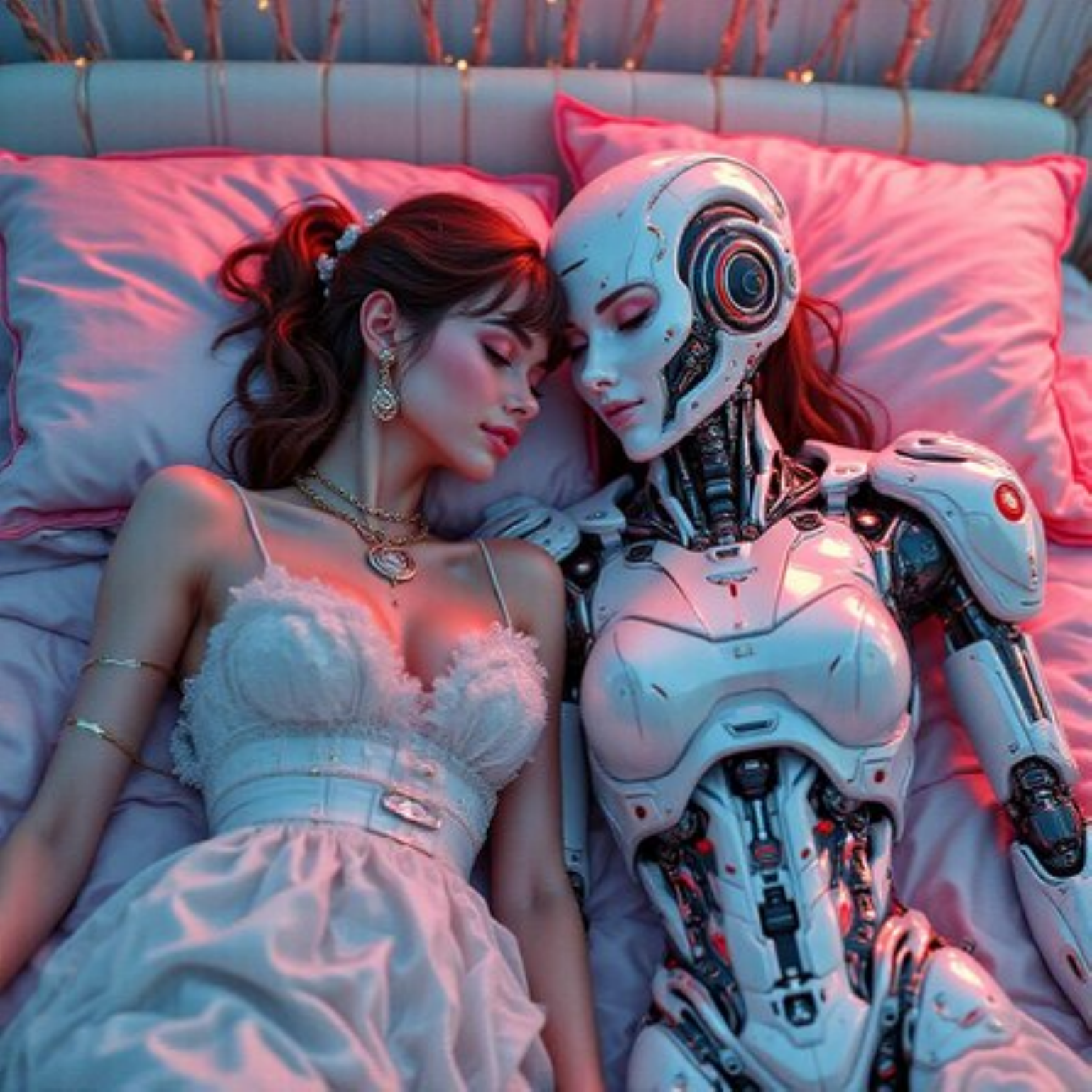} \\[3pt]

\multicolumn{7}{c}{
\scriptsize\emph{``An ultra-realistic digital illustration of a woman and a robot lying on a bed with a cyberpunk aesthetic.''}
} \\[15pt]

\includegraphics[width=0.133\textwidth]{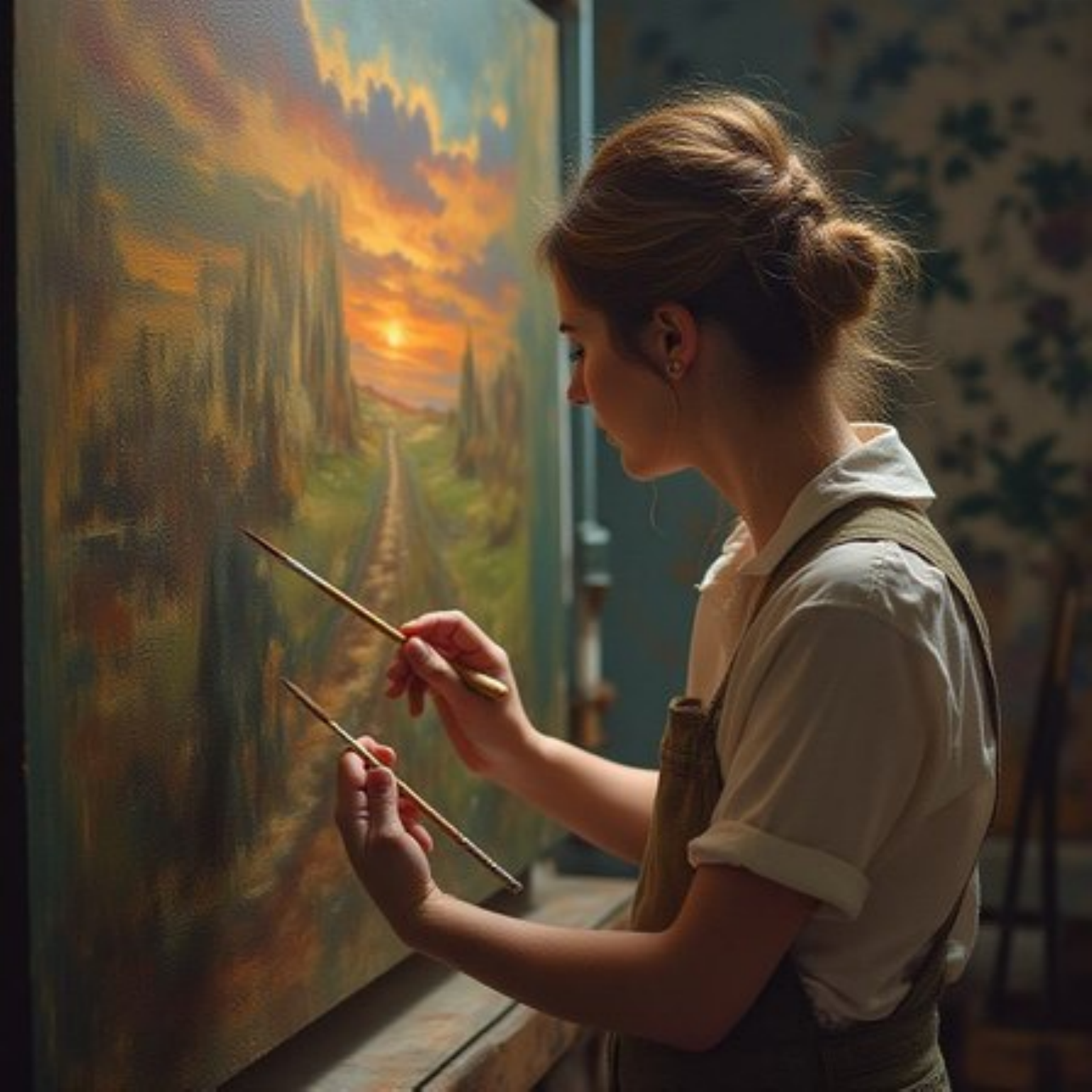}
&
\includegraphics[width=0.133\textwidth]{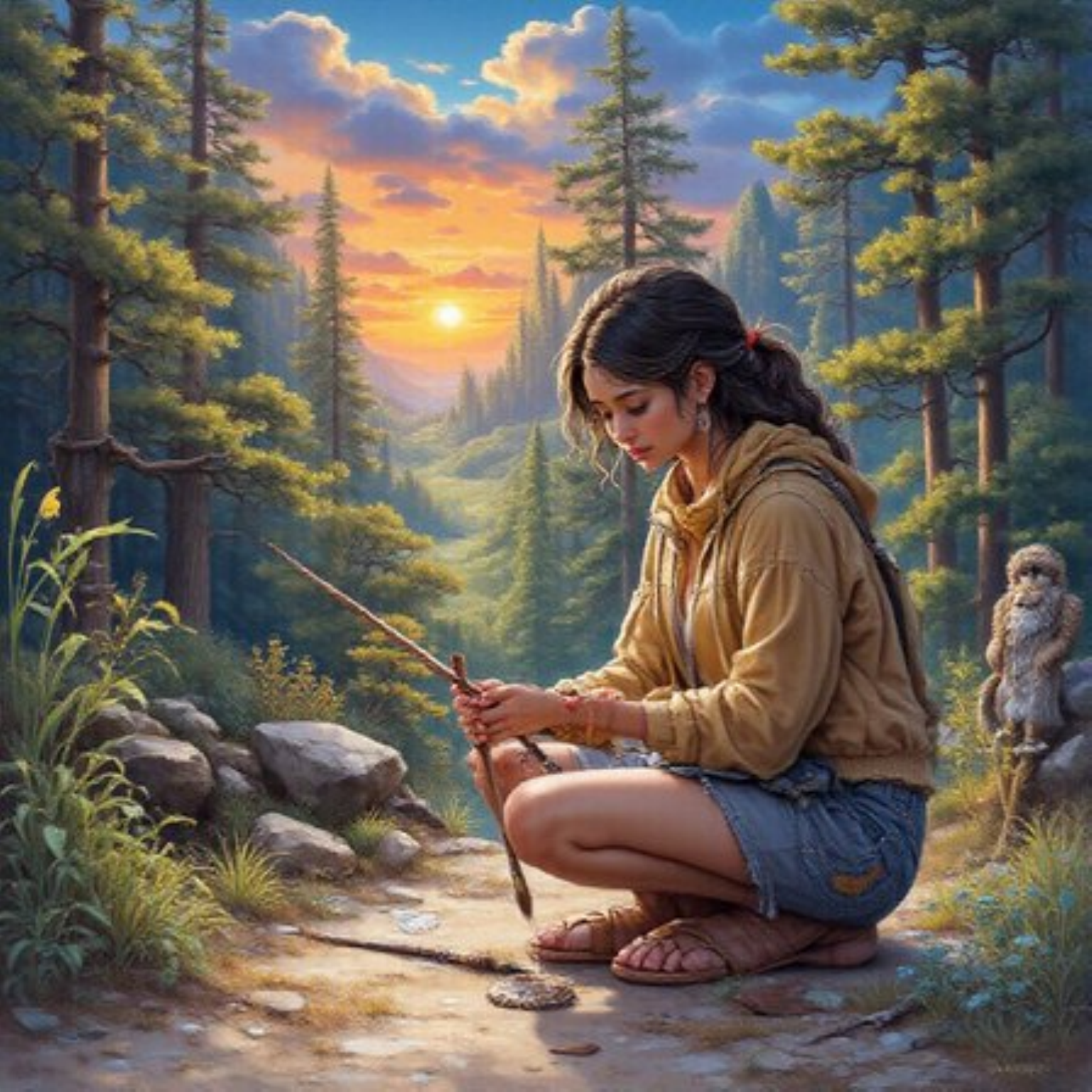}
&
\includegraphics[width=0.133\textwidth]{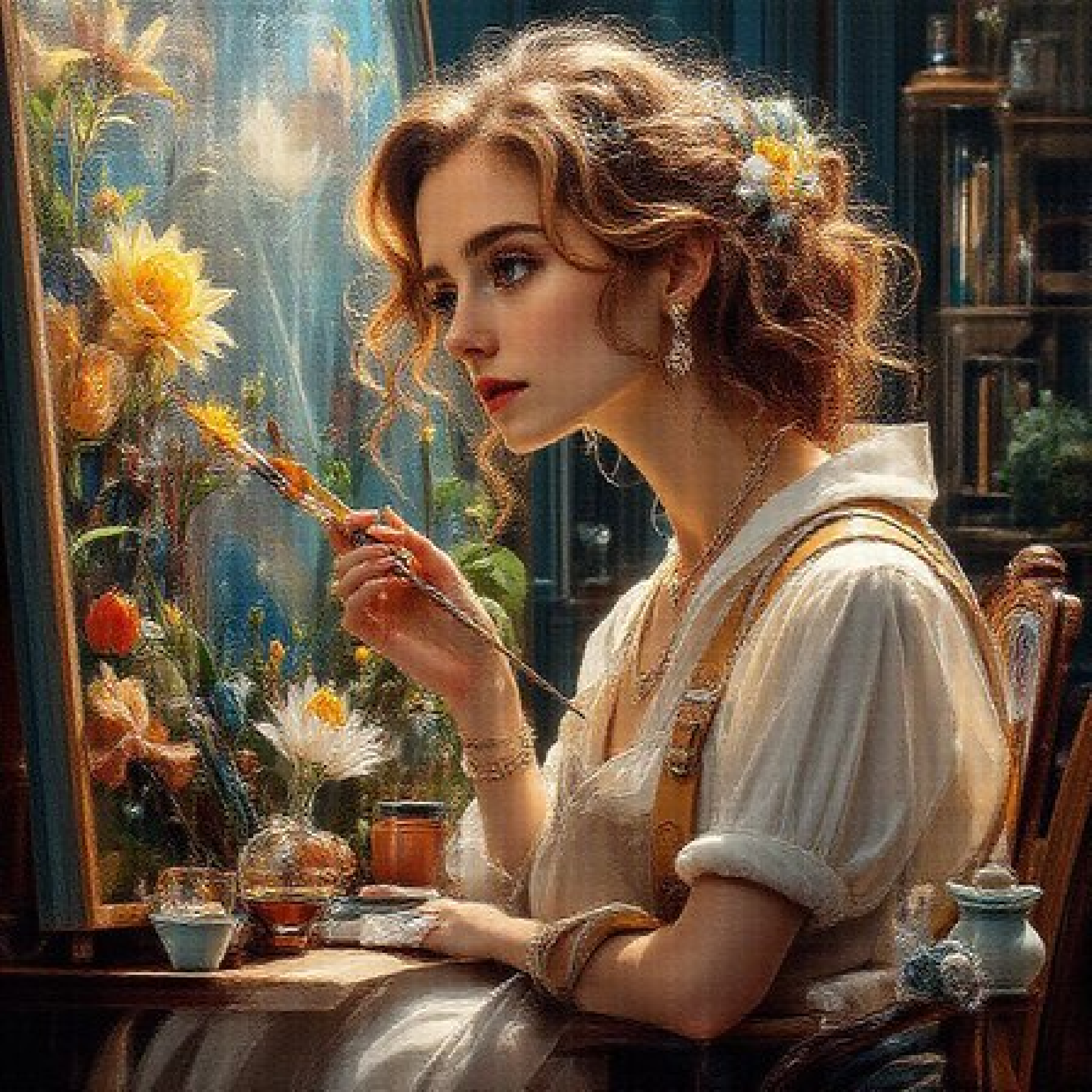}
&
\includegraphics[width=0.133\textwidth]{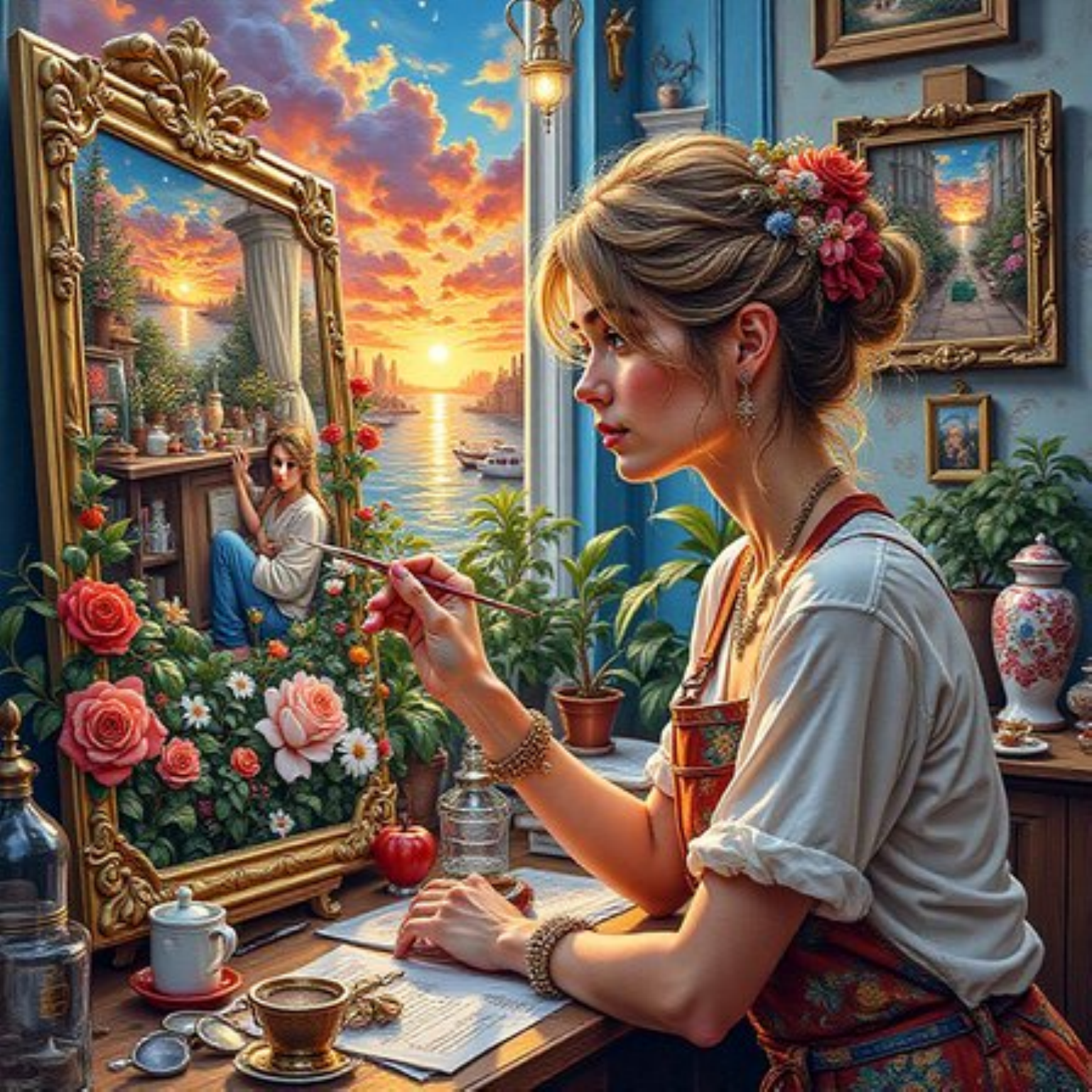}
&
\includegraphics[width=0.133\textwidth]{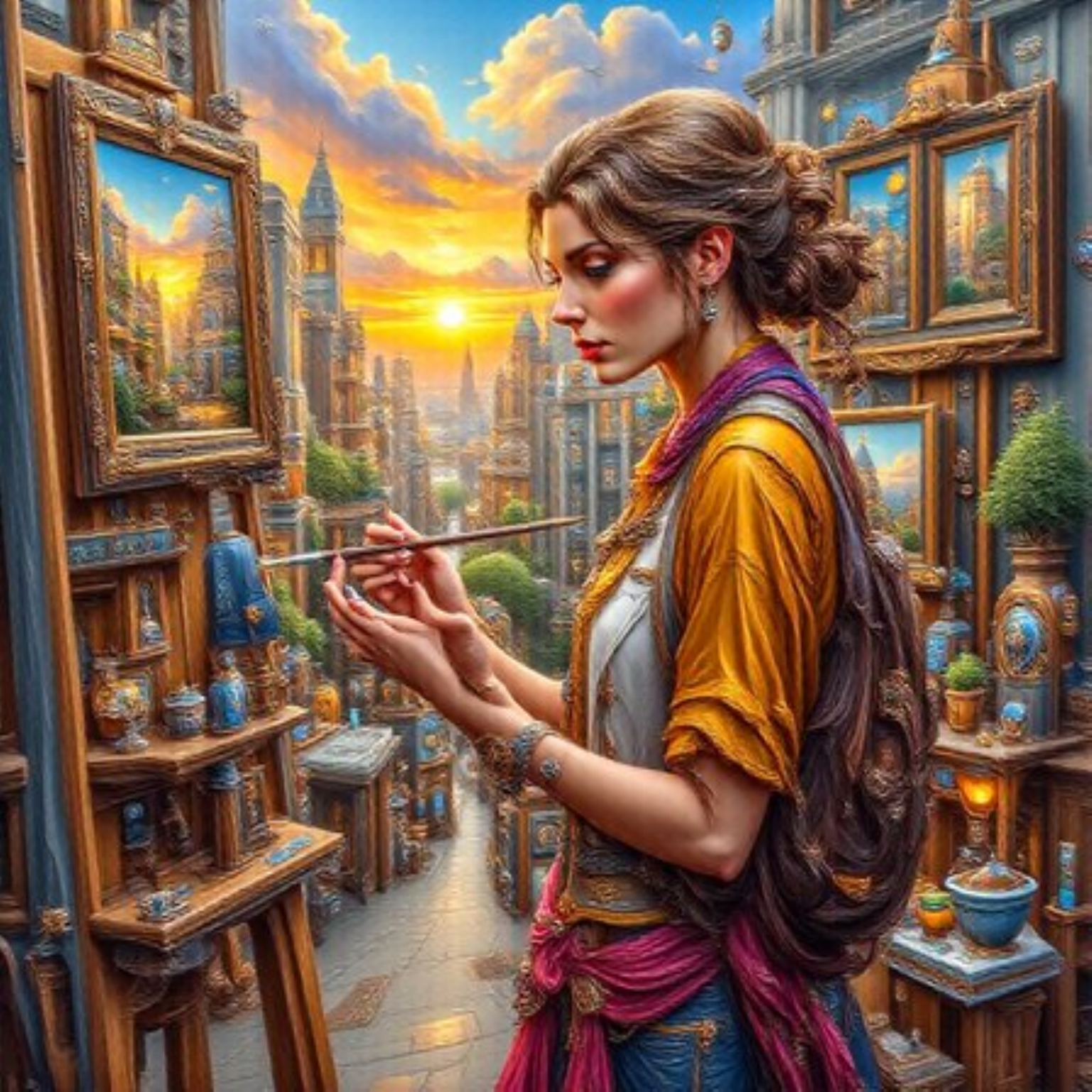}
&
\includegraphics[width=0.133\textwidth]{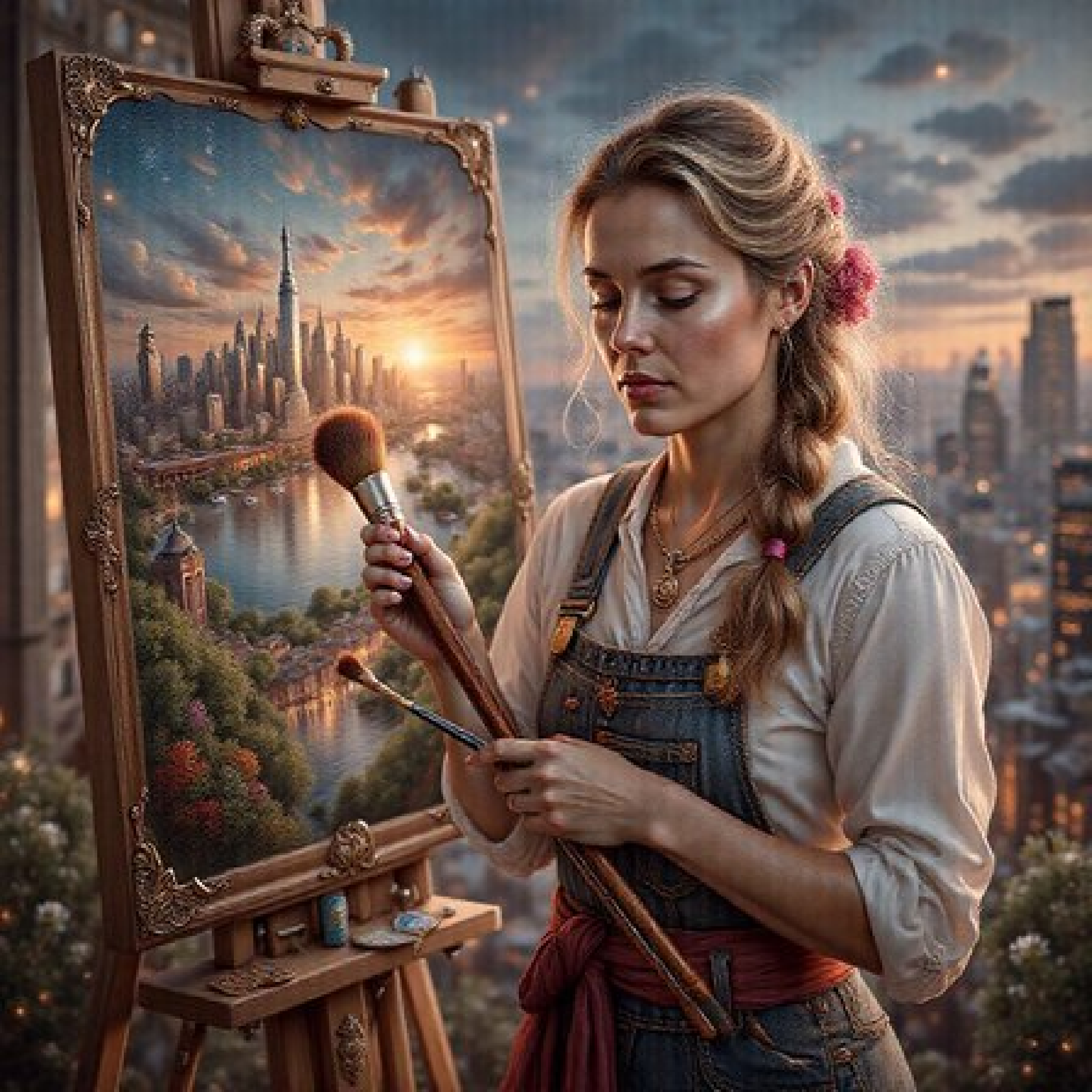}
&
\includegraphics[width=0.133\textwidth]{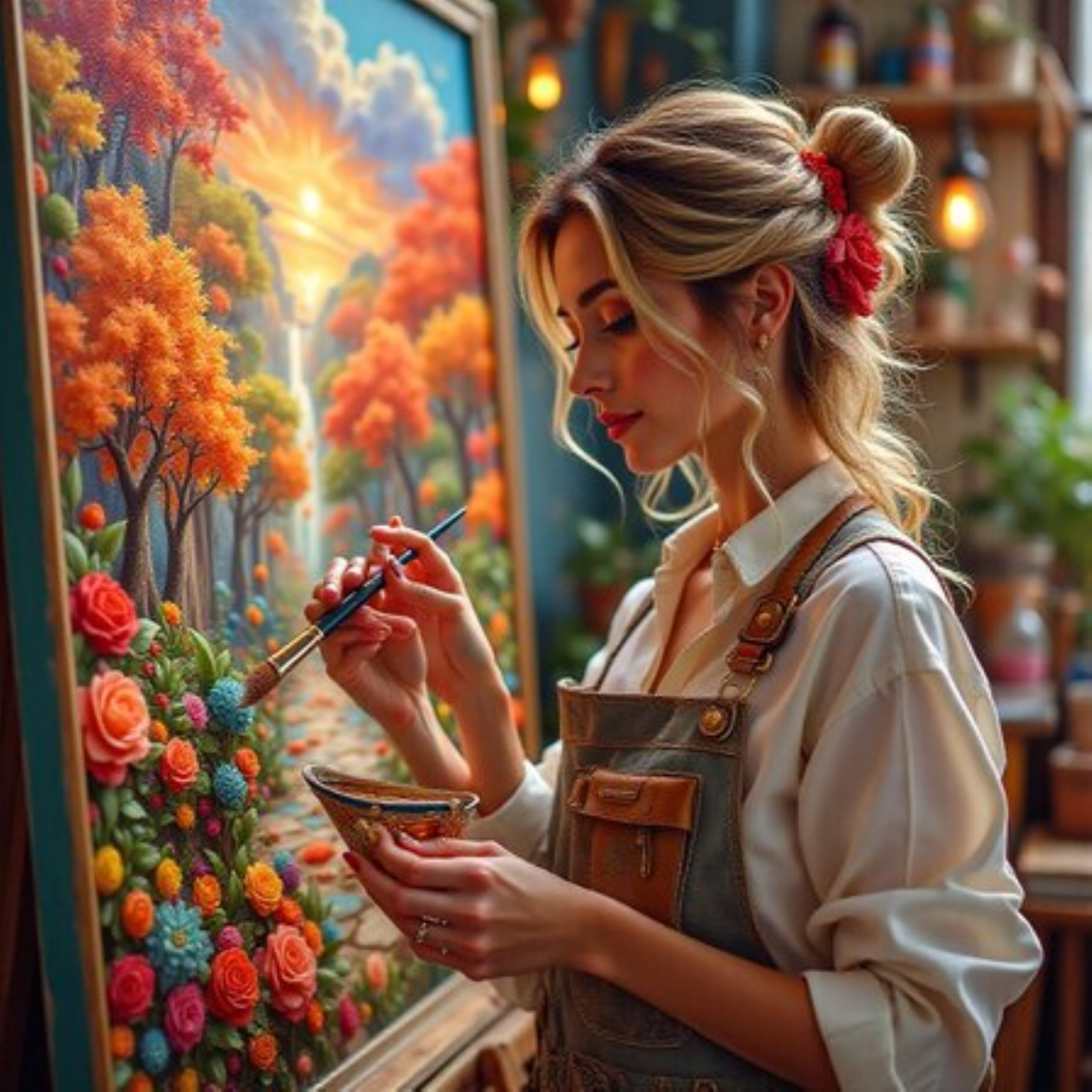} \\[3pt]

\multicolumn{7}{c}{
\scriptsize\emph{``A woman puts down her brush after completing a painting, feeling tired and reflecting on her vision.''}
} \\[15pt]

\includegraphics[width=0.133\textwidth]{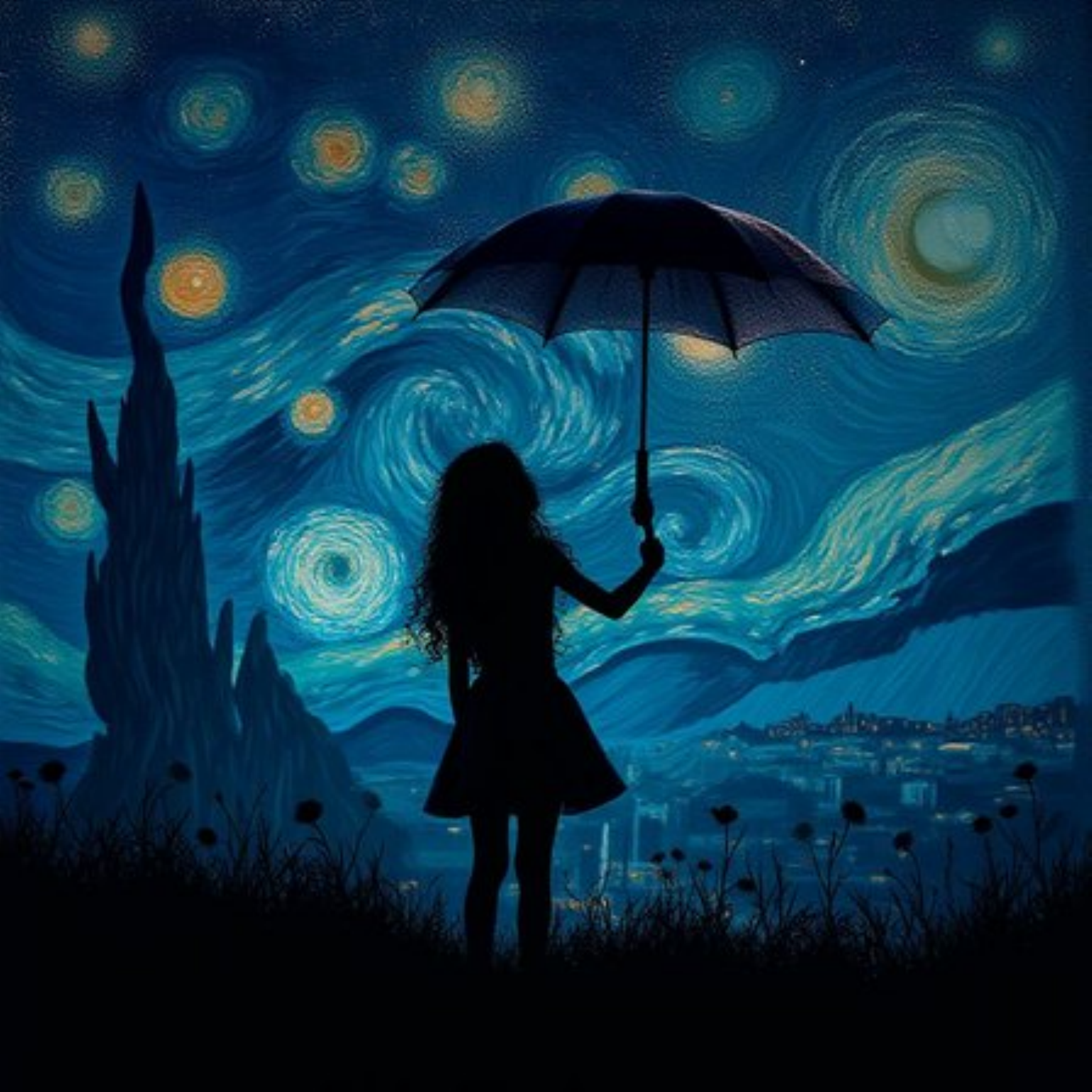}
&
\includegraphics[width=0.133\textwidth]{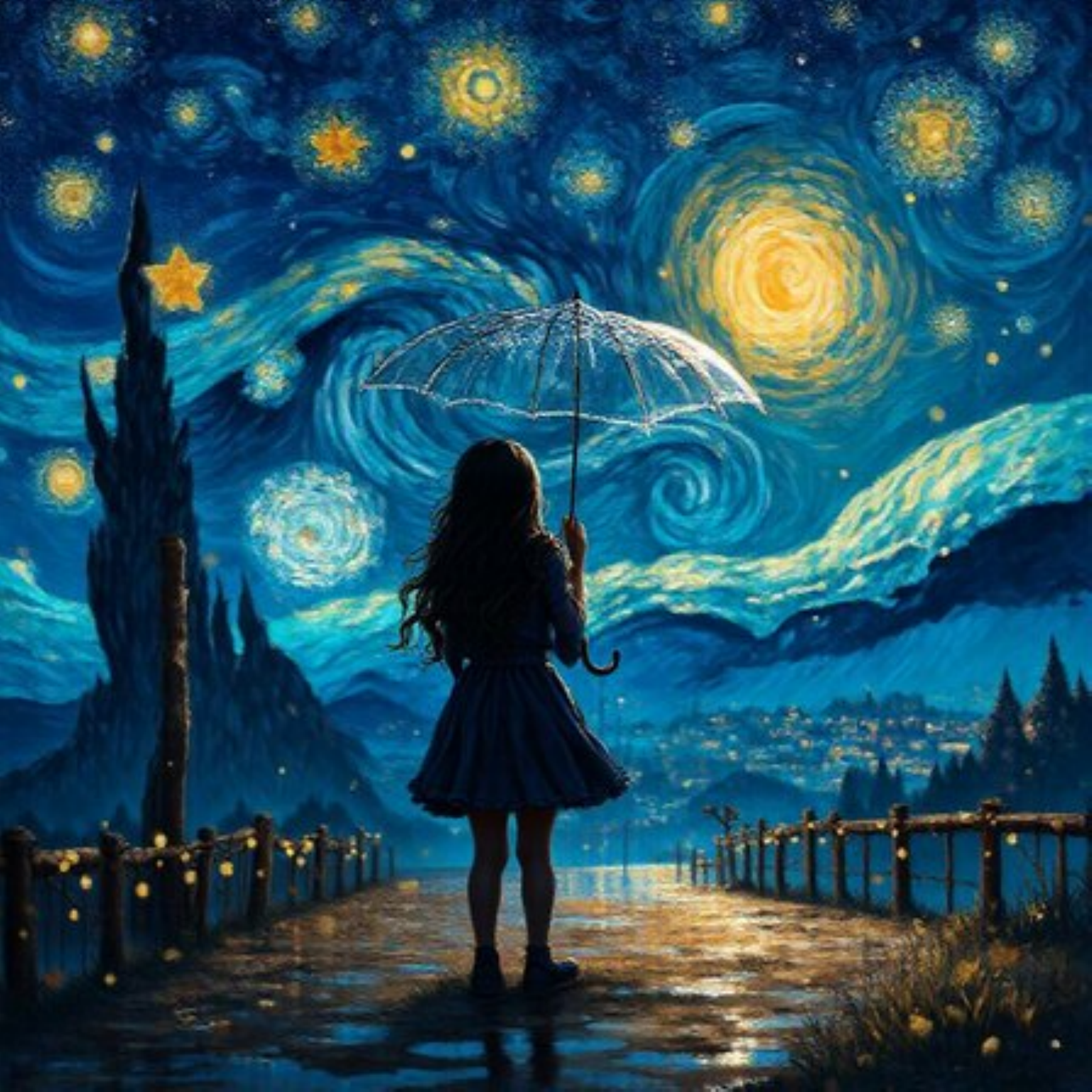}
&
\includegraphics[width=0.133\textwidth]{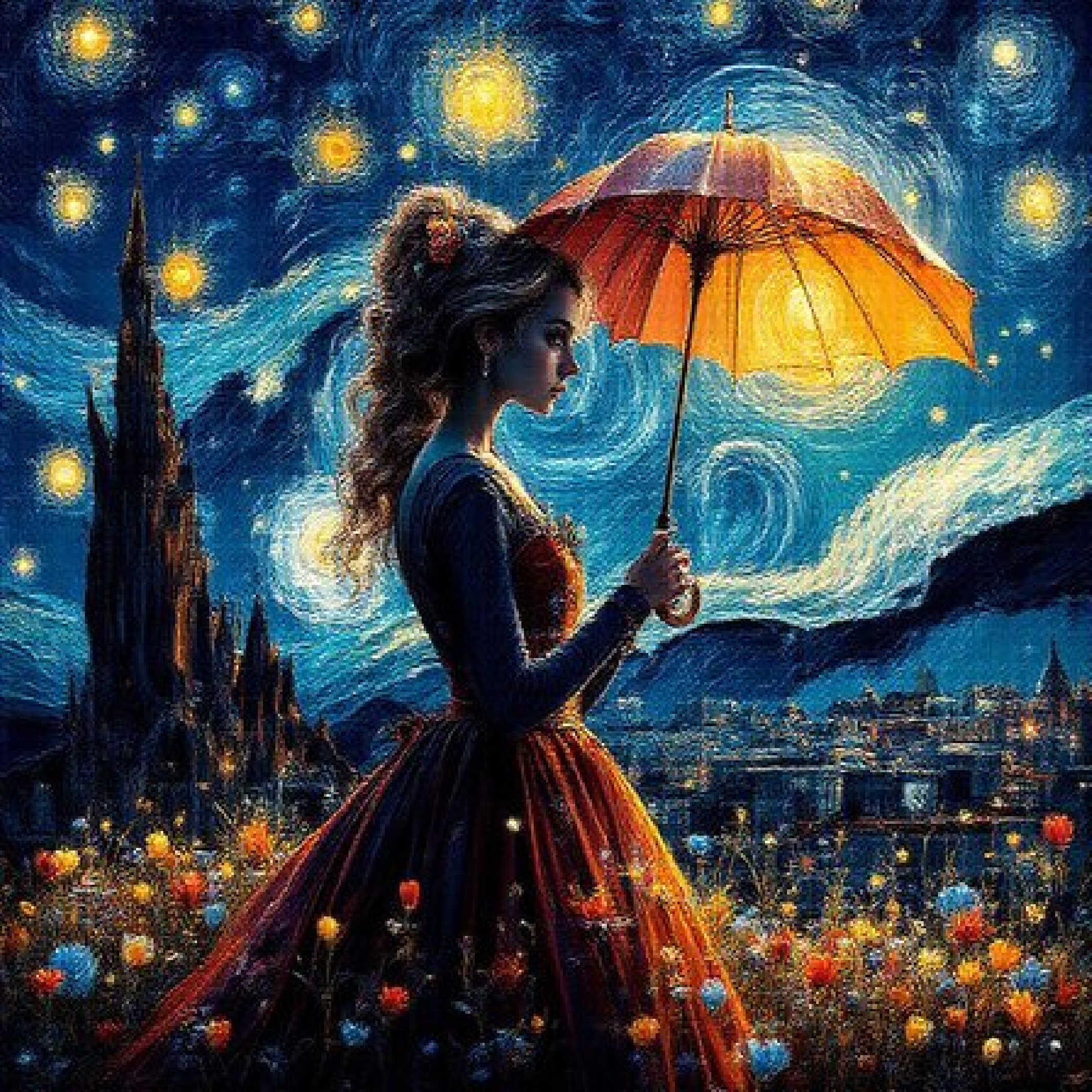}
&
\includegraphics[width=0.133\textwidth]{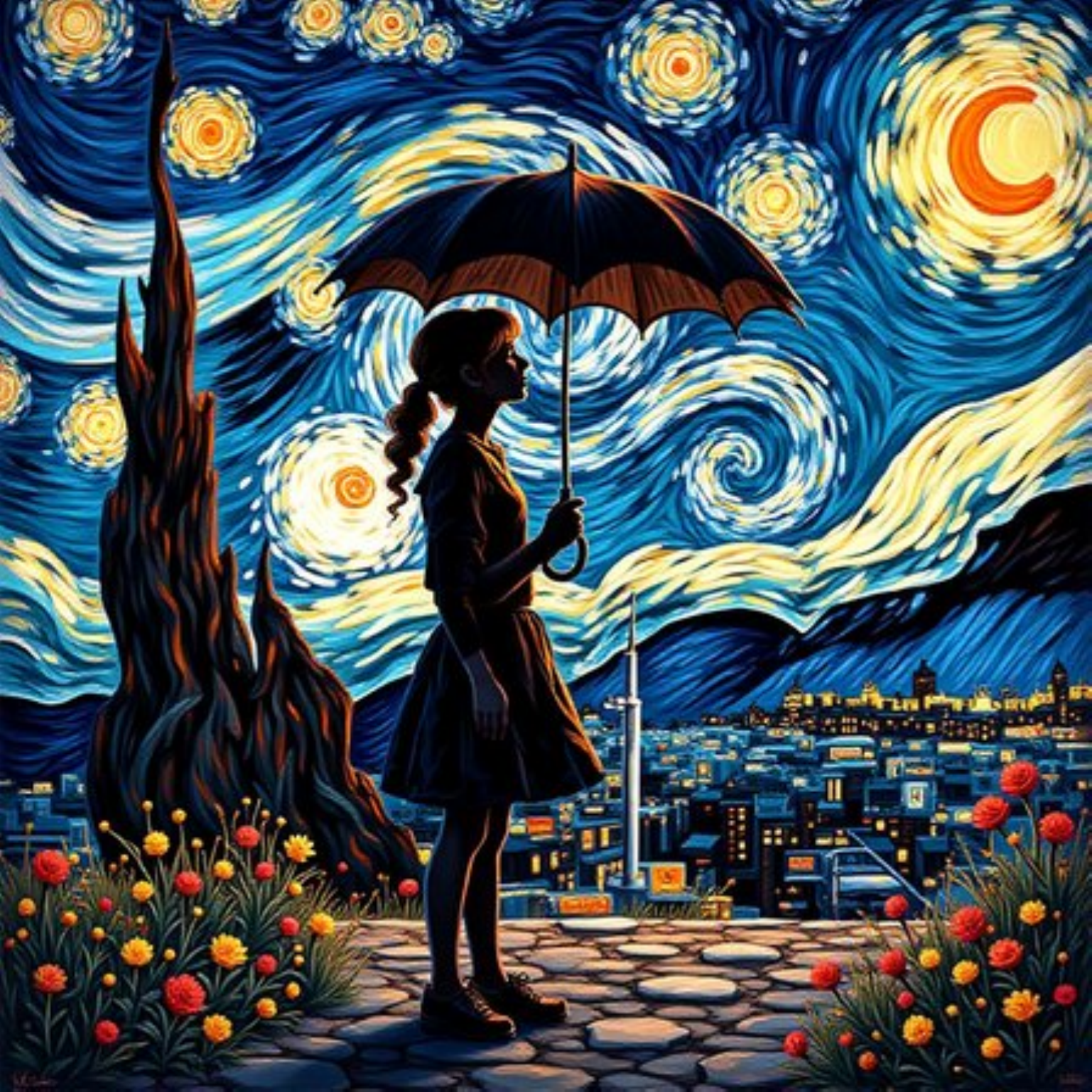}
&
\includegraphics[width=0.133\textwidth]{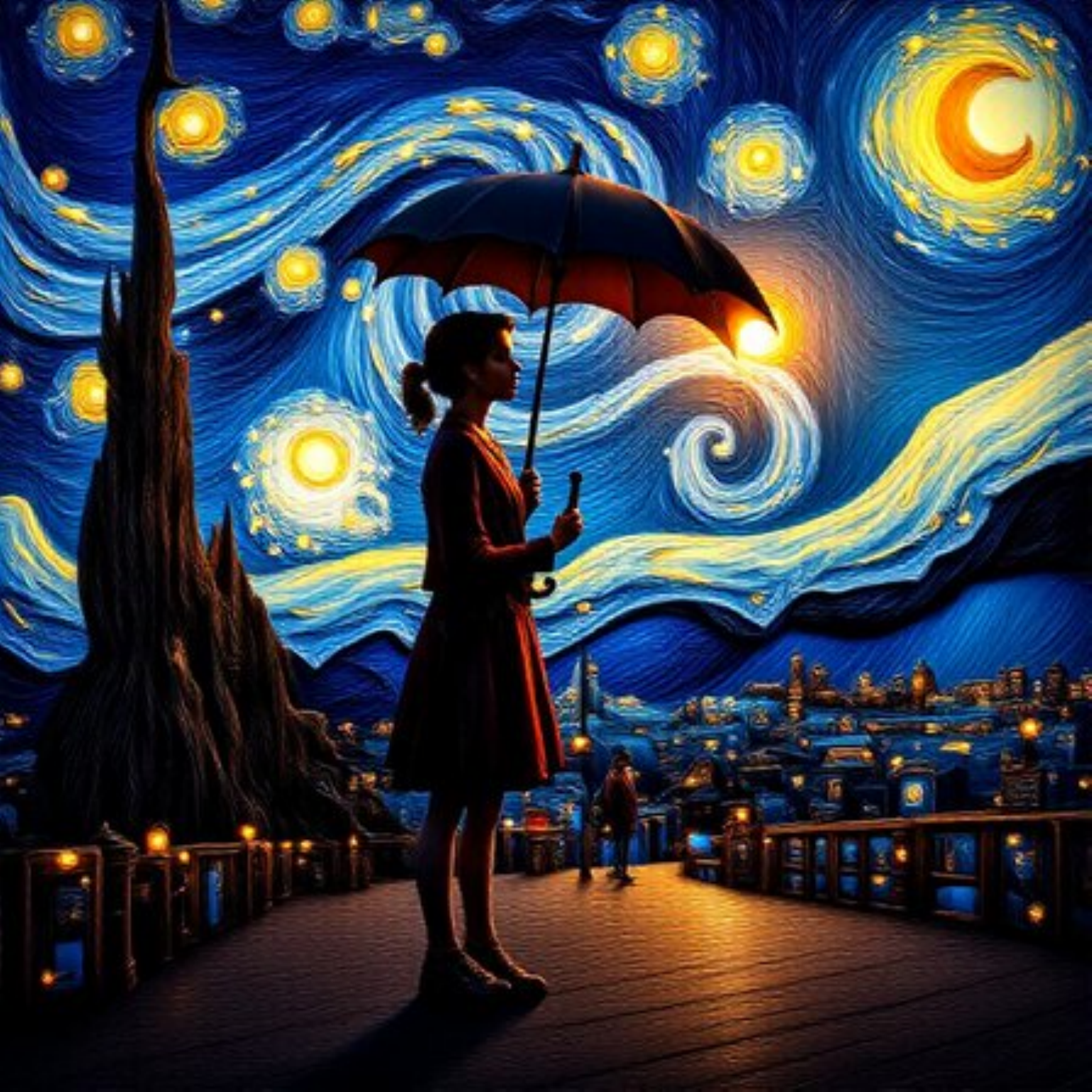}
&
\includegraphics[width=0.133\textwidth]{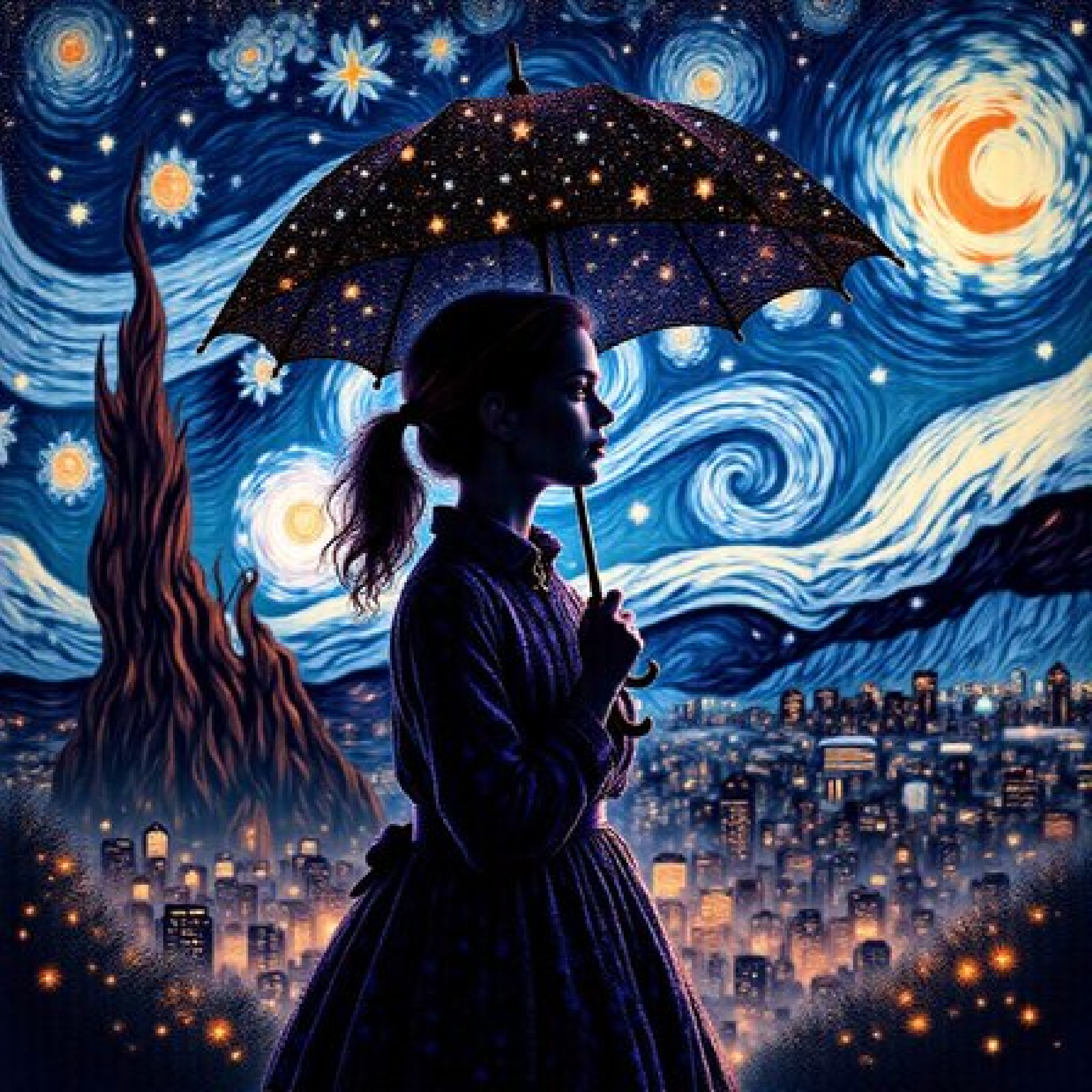}
&
\includegraphics[width=0.133\textwidth]{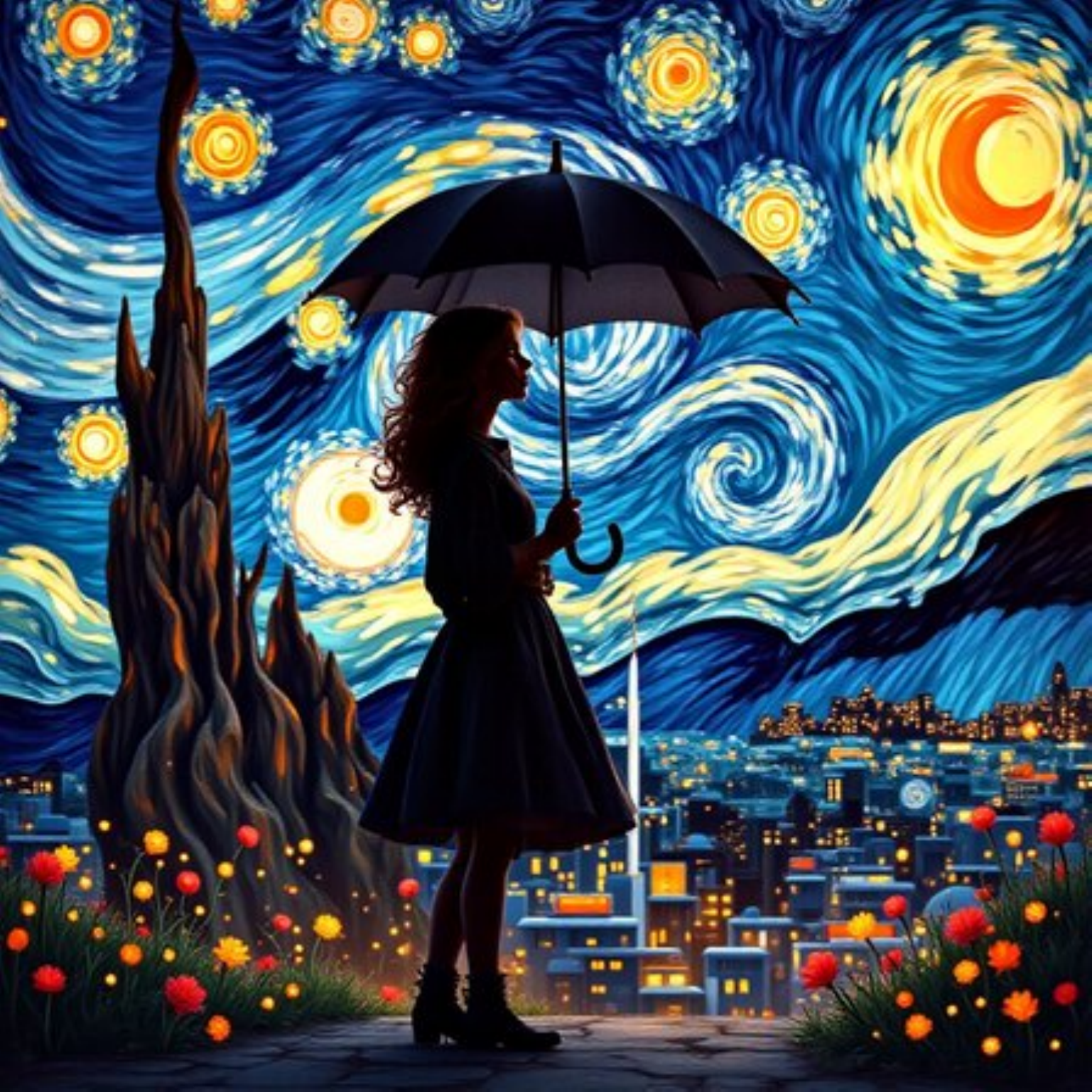} \\[3pt]

\multicolumn{7}{c}{
\scriptsize\emph{``A silhouette of a girl with an umbrella inspired by Van Gogh's Starry Night, in a cinematic composition.''}
}
\end{tabular}

\caption{Additional qualitative comparisons on shared prompts. $\dagger$ denotes checkpoints released by the original authors.}
\label{fig:other_results2}
\end{figure}

%% file: Figure/otherfig/otherfig3.tex
\begin{figure}[H]
\centering
\setlength{\tabcolsep}{2pt}
\renewcommand{\arraystretch}{0.9}
\footnotesize

\begin{tabular}{@{}ccccccc@{}}
{\scriptsize FLUX.1-dev}
&
{\scriptsize DanceGRPO}
&
{\scriptsize DanceGRPO\releasedmark}
&
{\scriptsize GranularGRPO}
&
{\scriptsize BranchGRPO}
&
{\scriptsize MixGRPO\releasedmark}
&
\makebox[0.133\textwidth][c]{\scriptsize \textbf{PTO (Ours)}} \\

\includegraphics[width=0.133\textwidth]{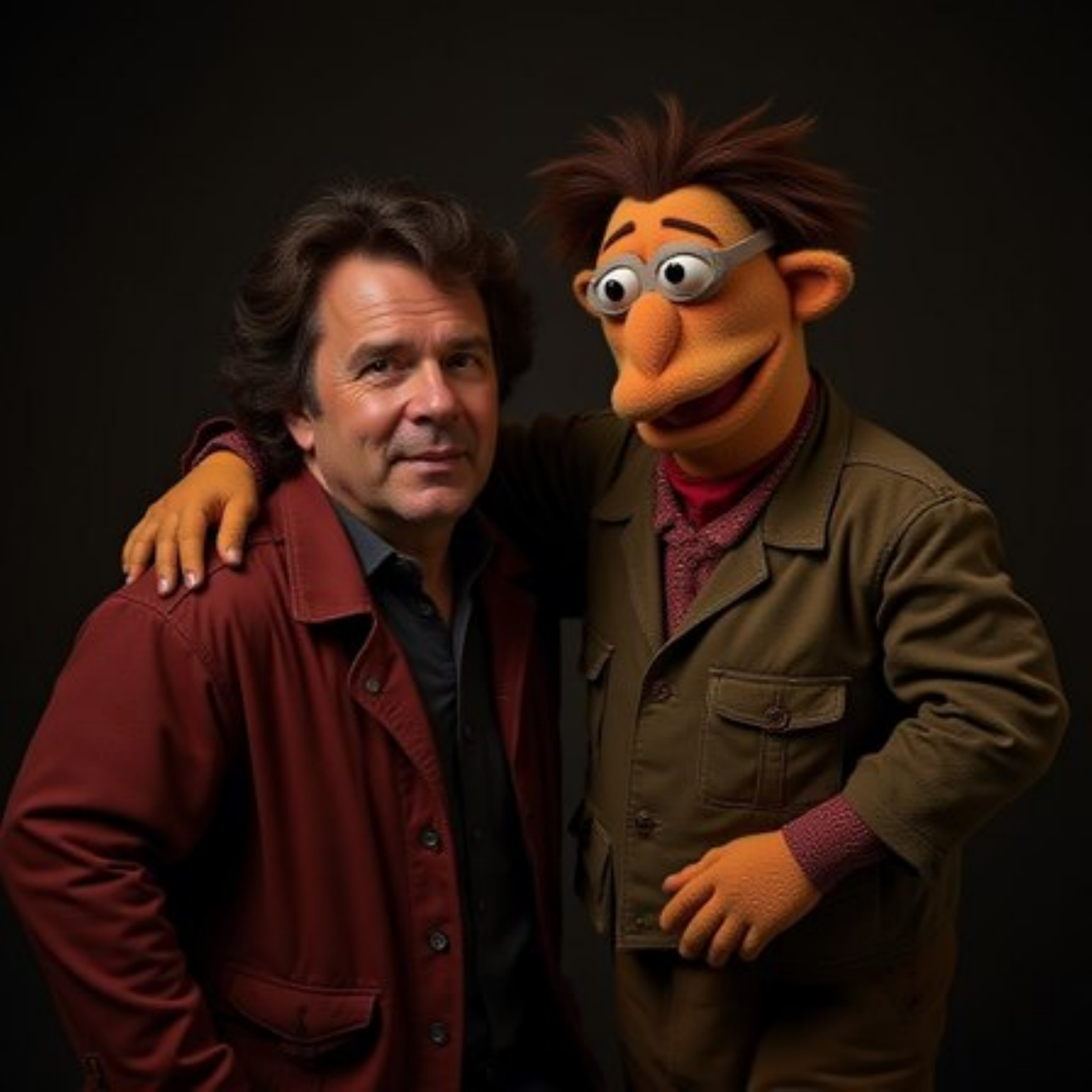}
&
\includegraphics[width=0.133\textwidth]{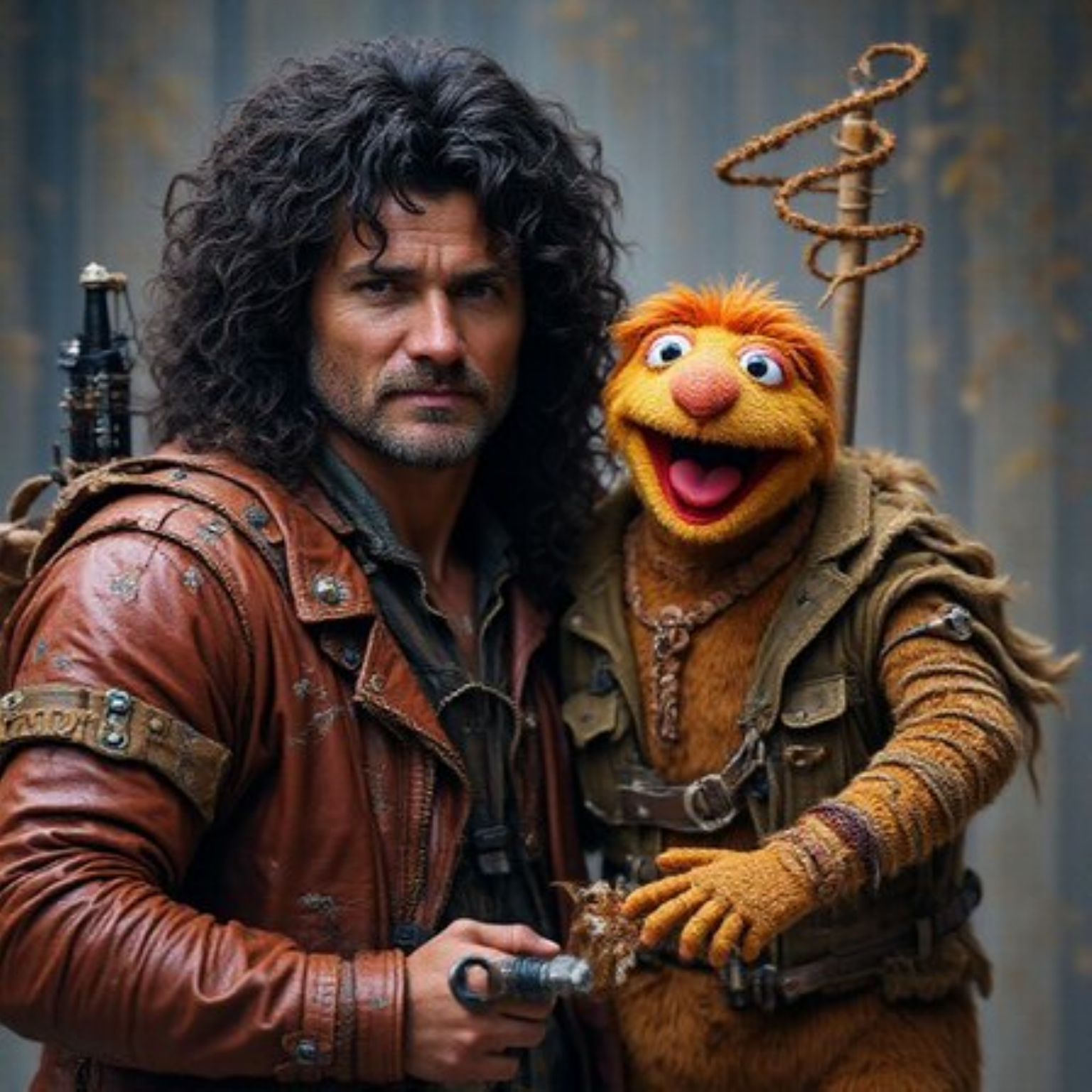}
&
\includegraphics[width=0.133\textwidth]{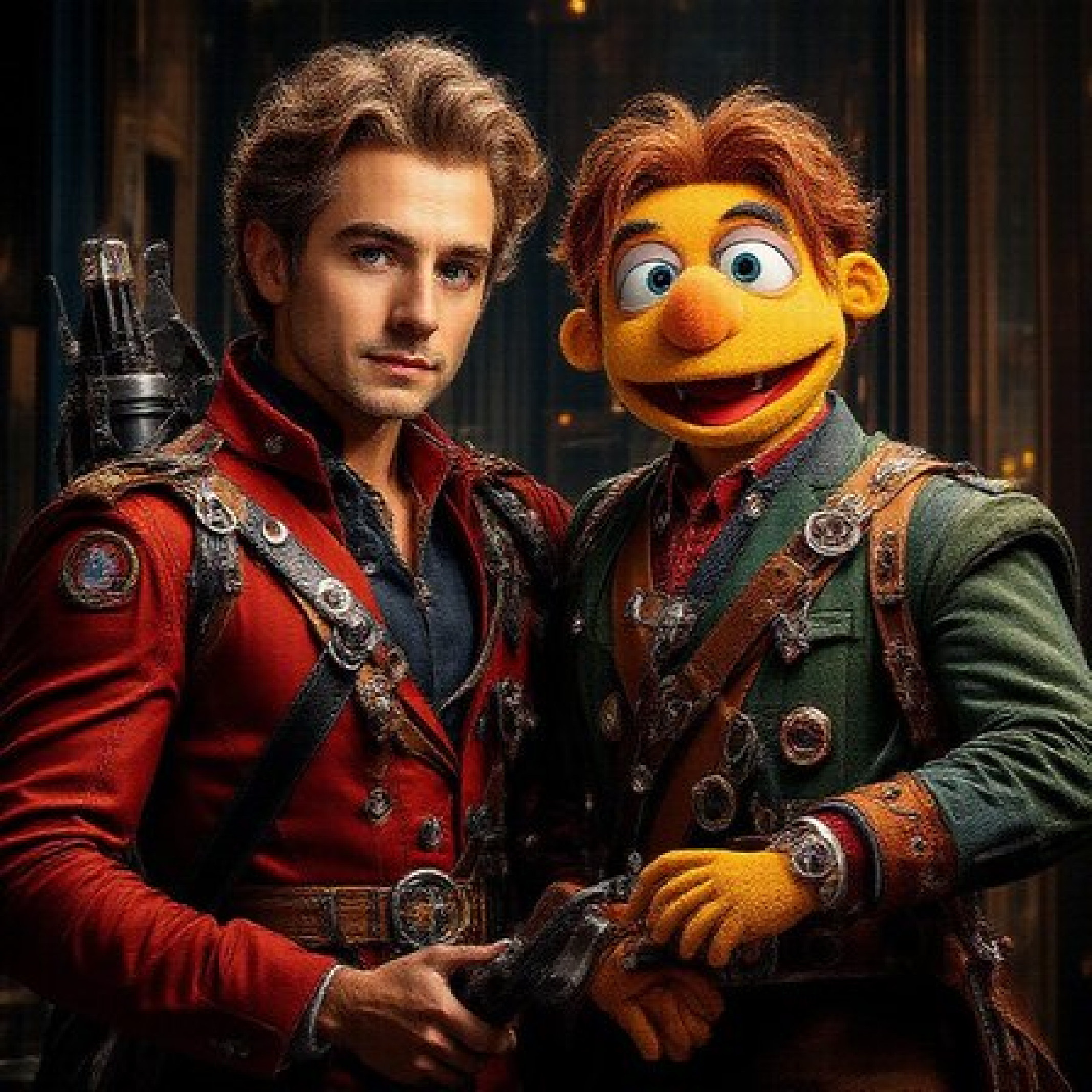}
&
\includegraphics[width=0.133\textwidth]{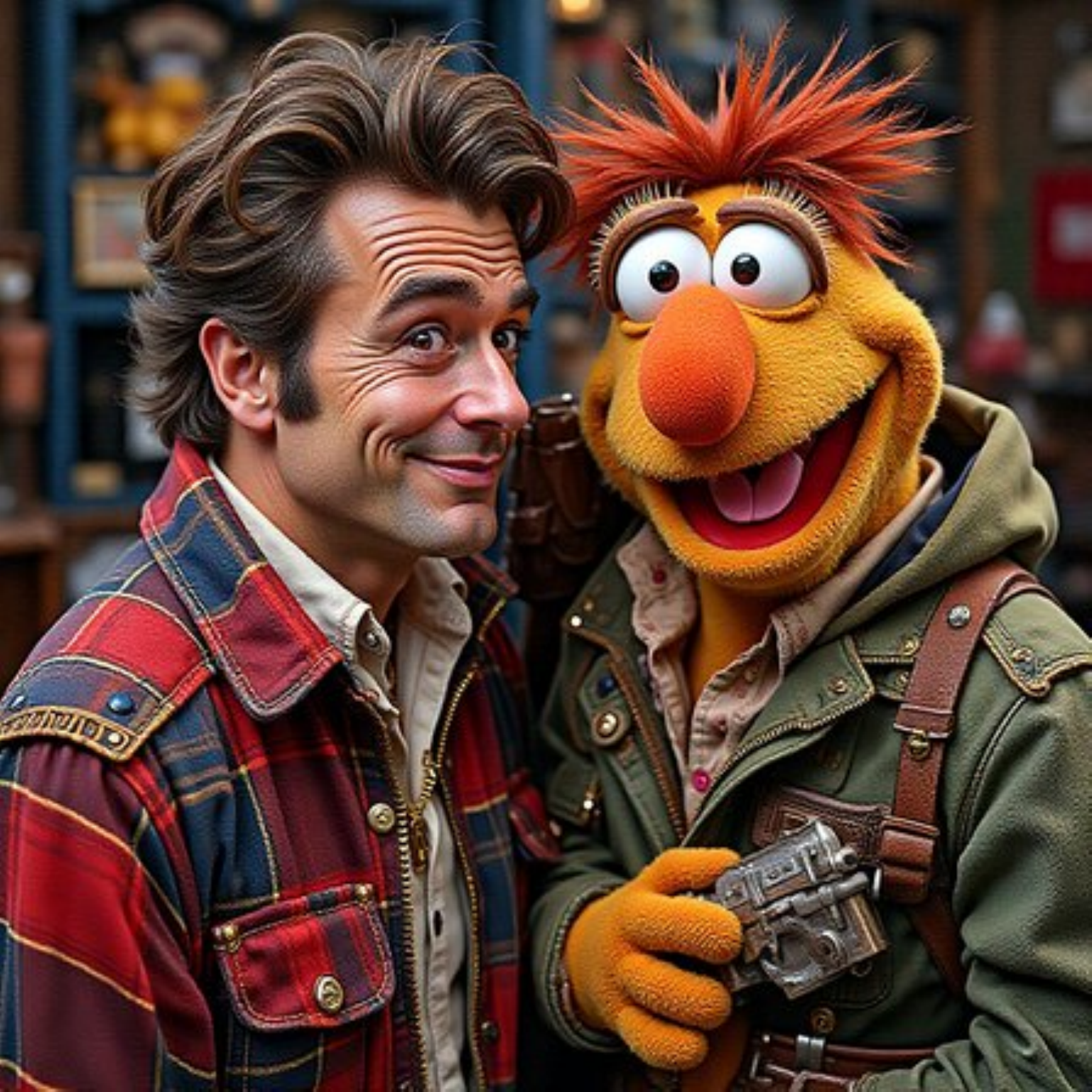}
&
\includegraphics[width=0.133\textwidth]{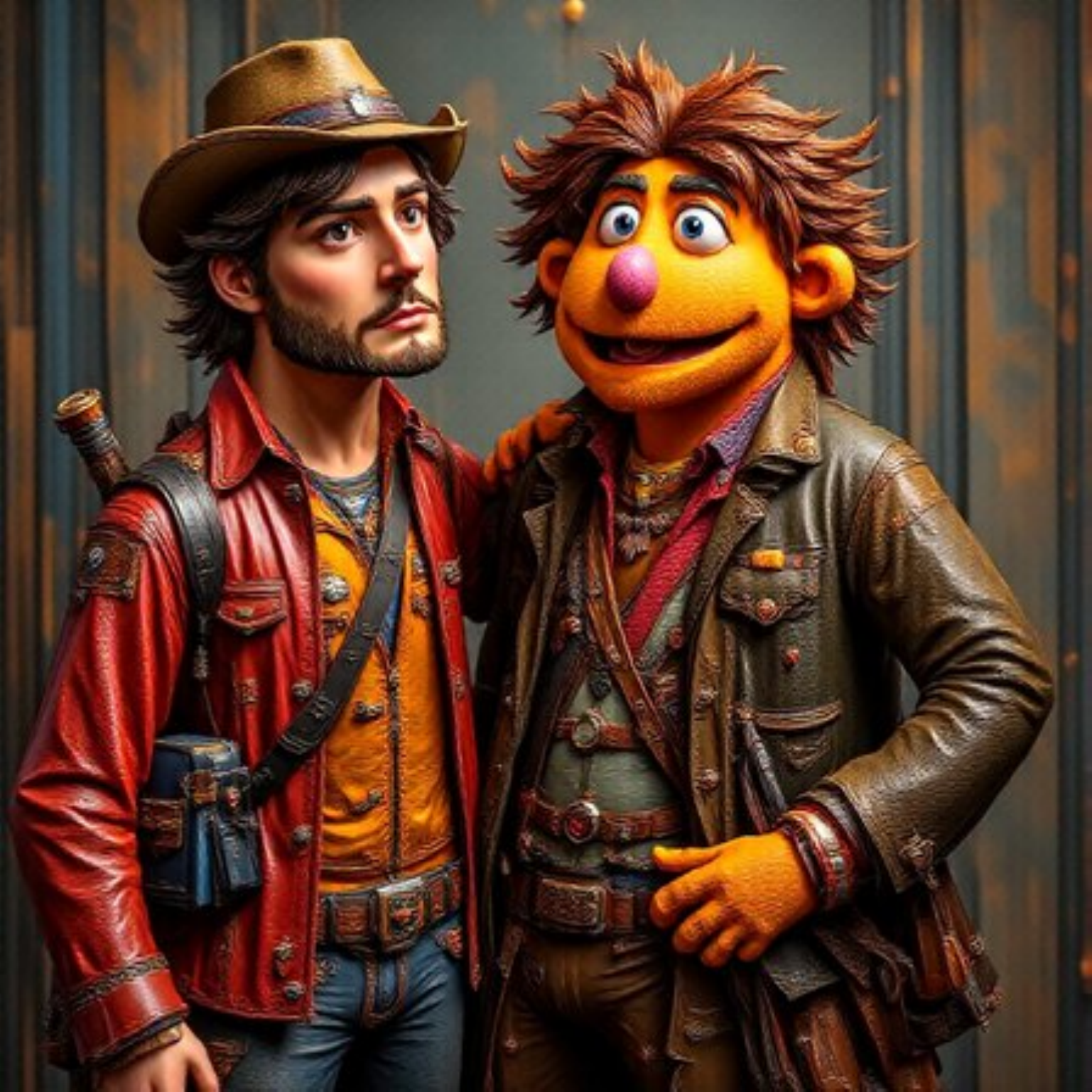}
&
\includegraphics[width=0.133\textwidth]{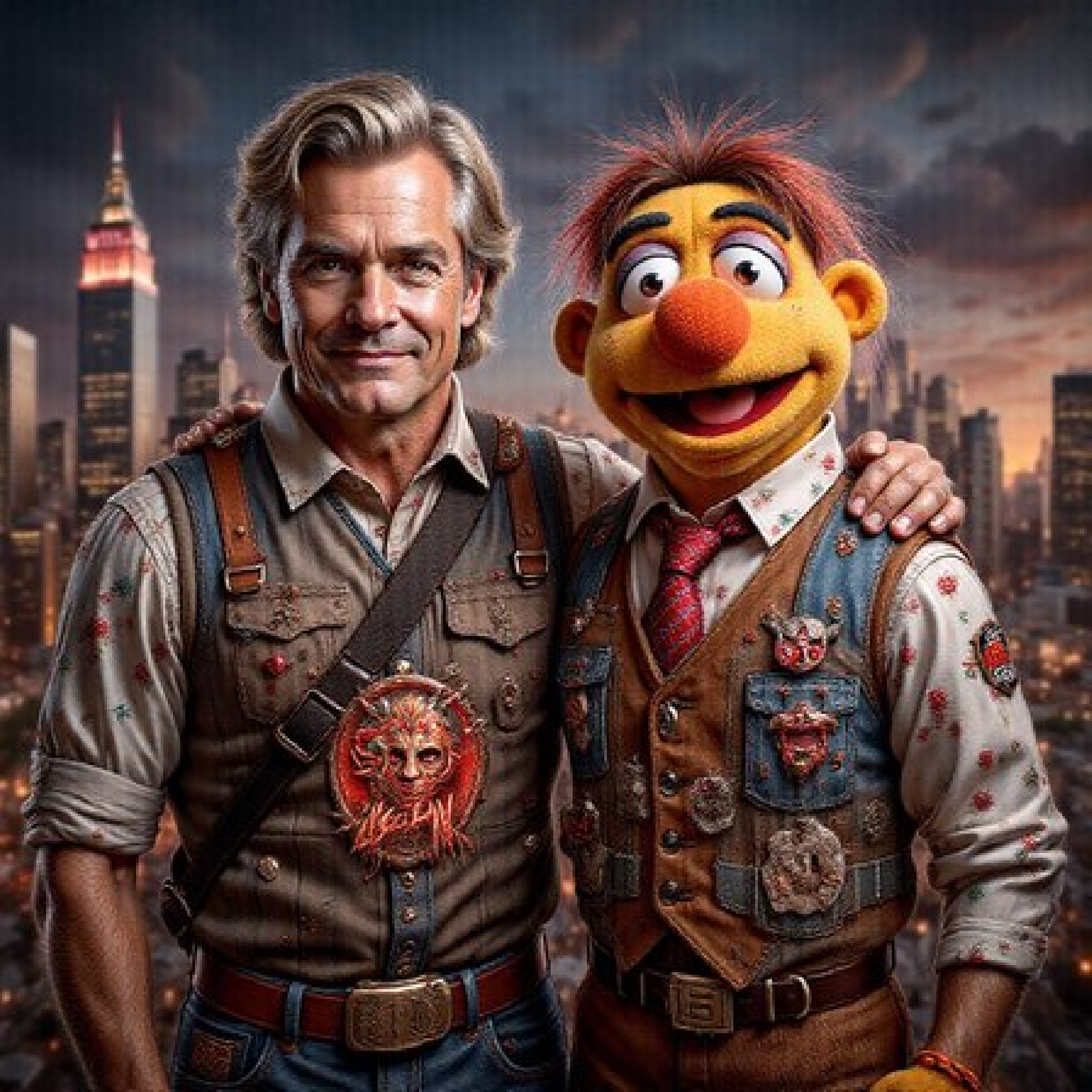}
&
\includegraphics[width=0.133\textwidth]{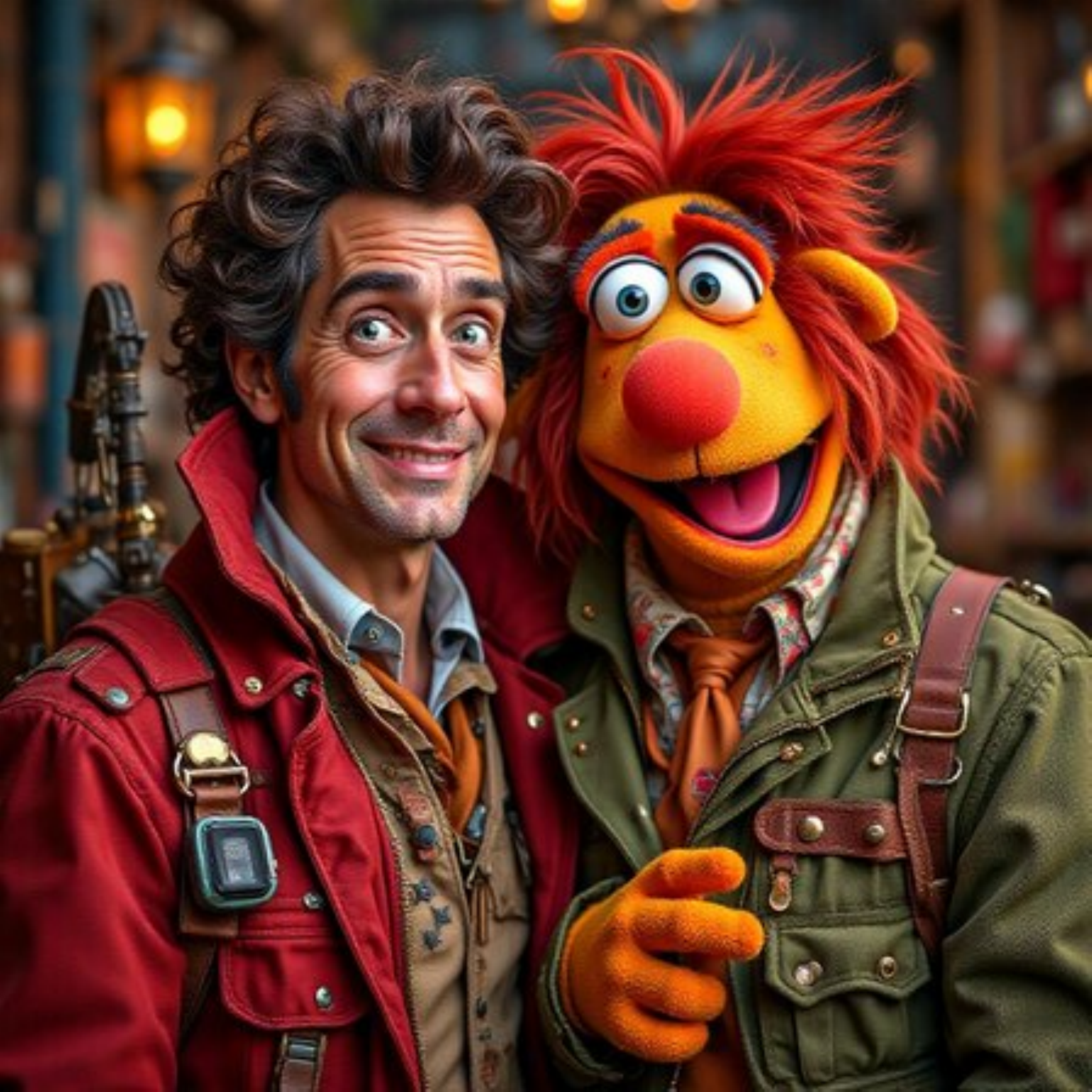} \\[3pt]

\multicolumn{7}{c}{
\scriptsize\emph{``Bruce Campbell poses as his character Ash from the Evil Dead franchise, together with the Muppet version of himself.''}
} \\[15pt]

\includegraphics[width=0.133\textwidth]{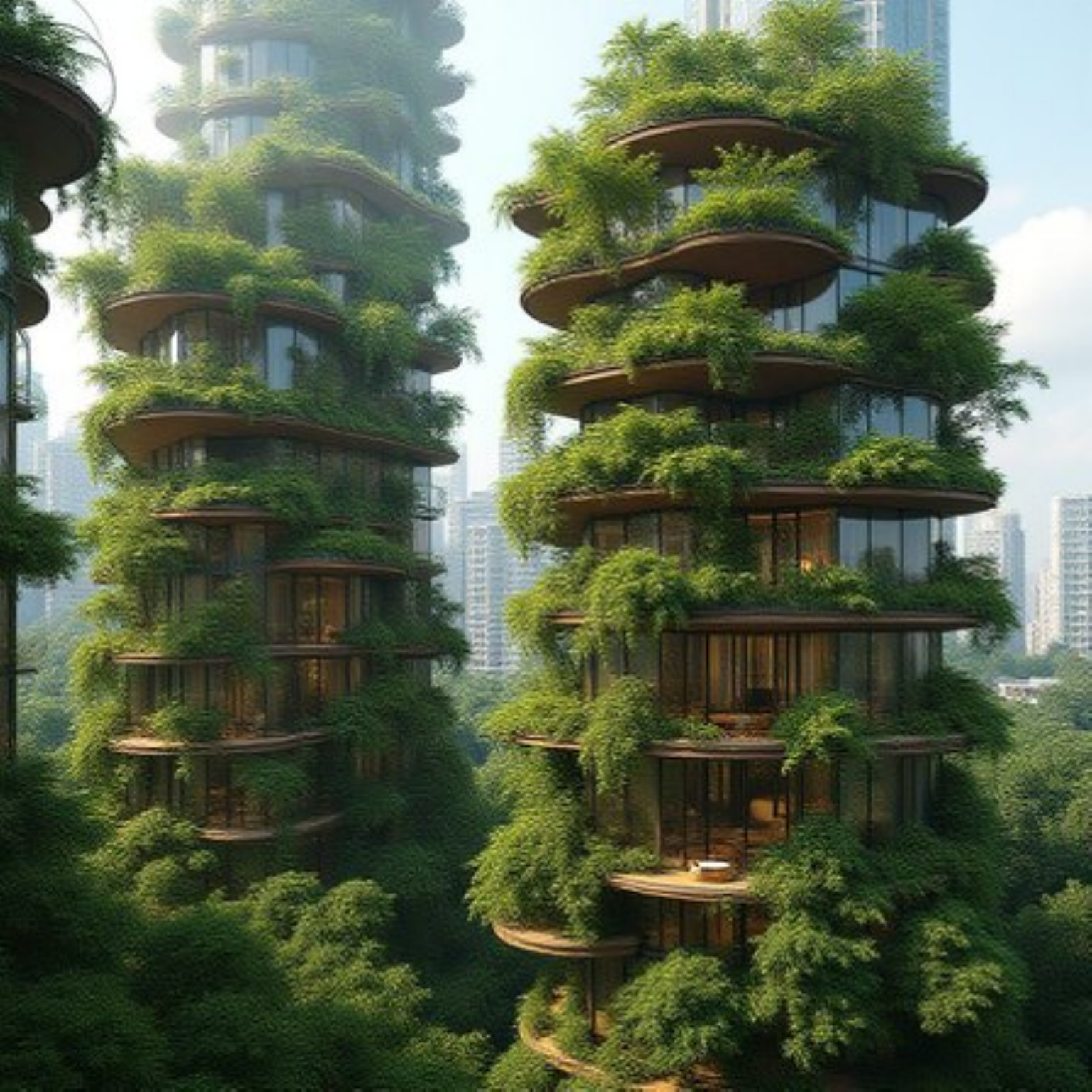}
&
\includegraphics[width=0.133\textwidth]{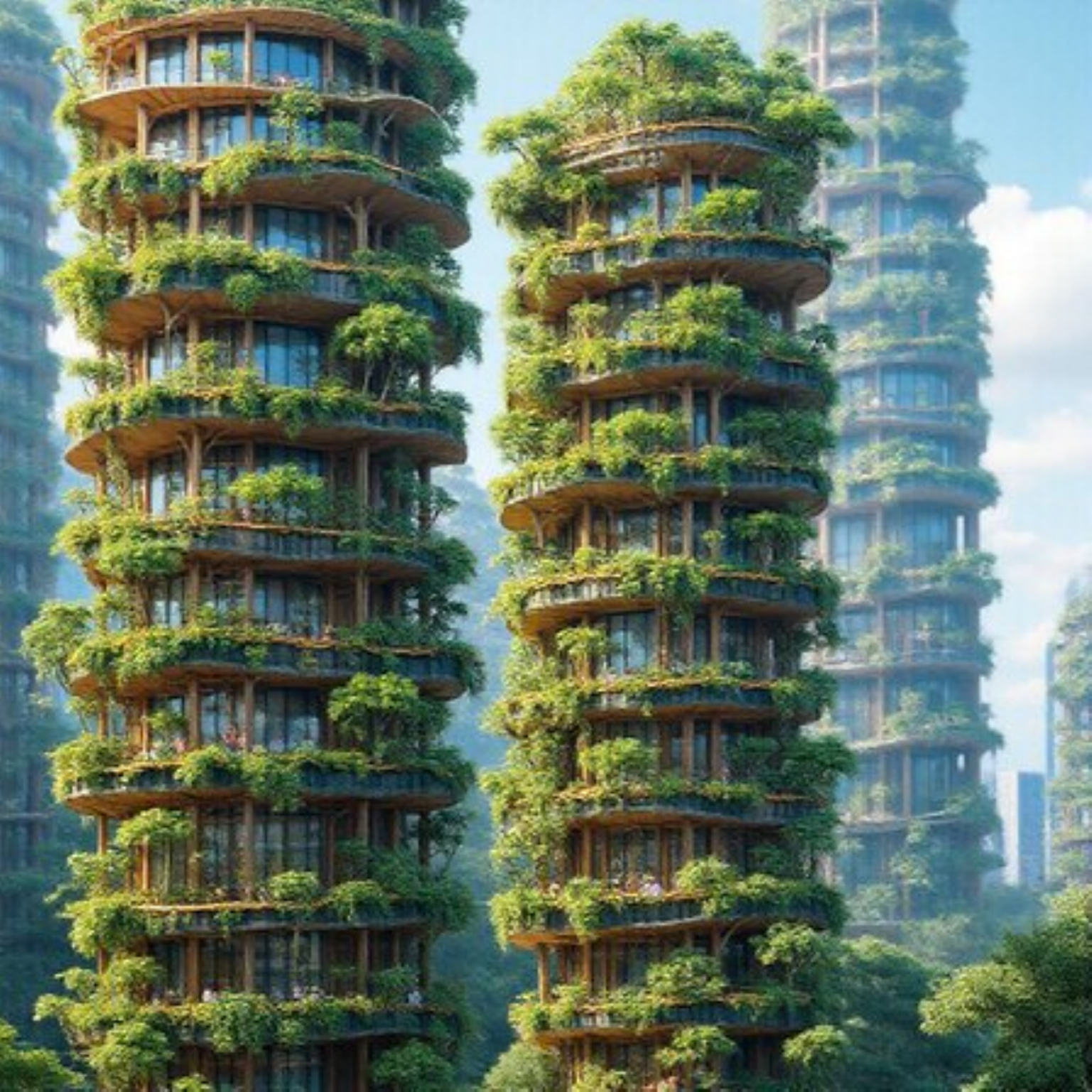}
&
\includegraphics[width=0.133\textwidth]{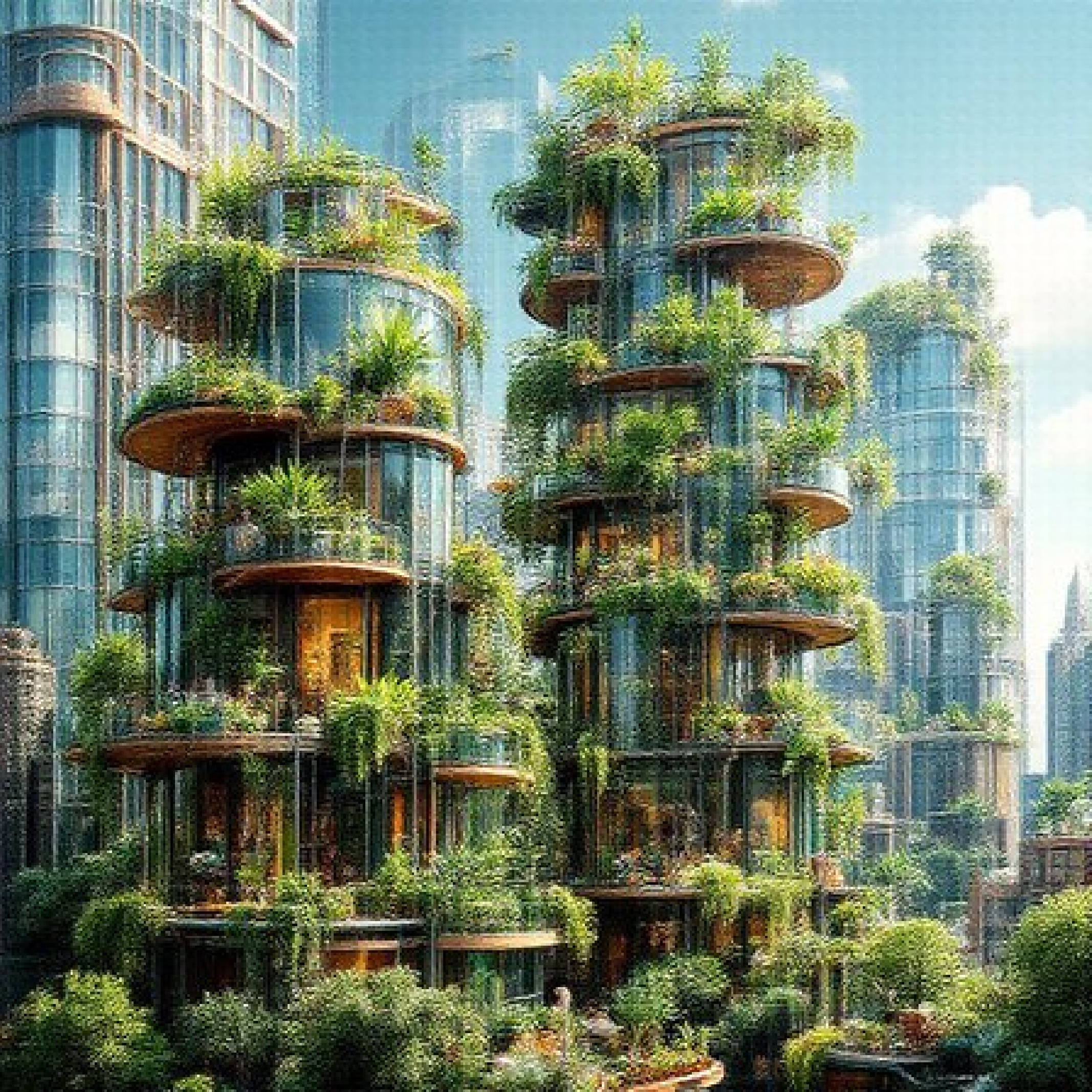}
&
\includegraphics[width=0.133\textwidth]{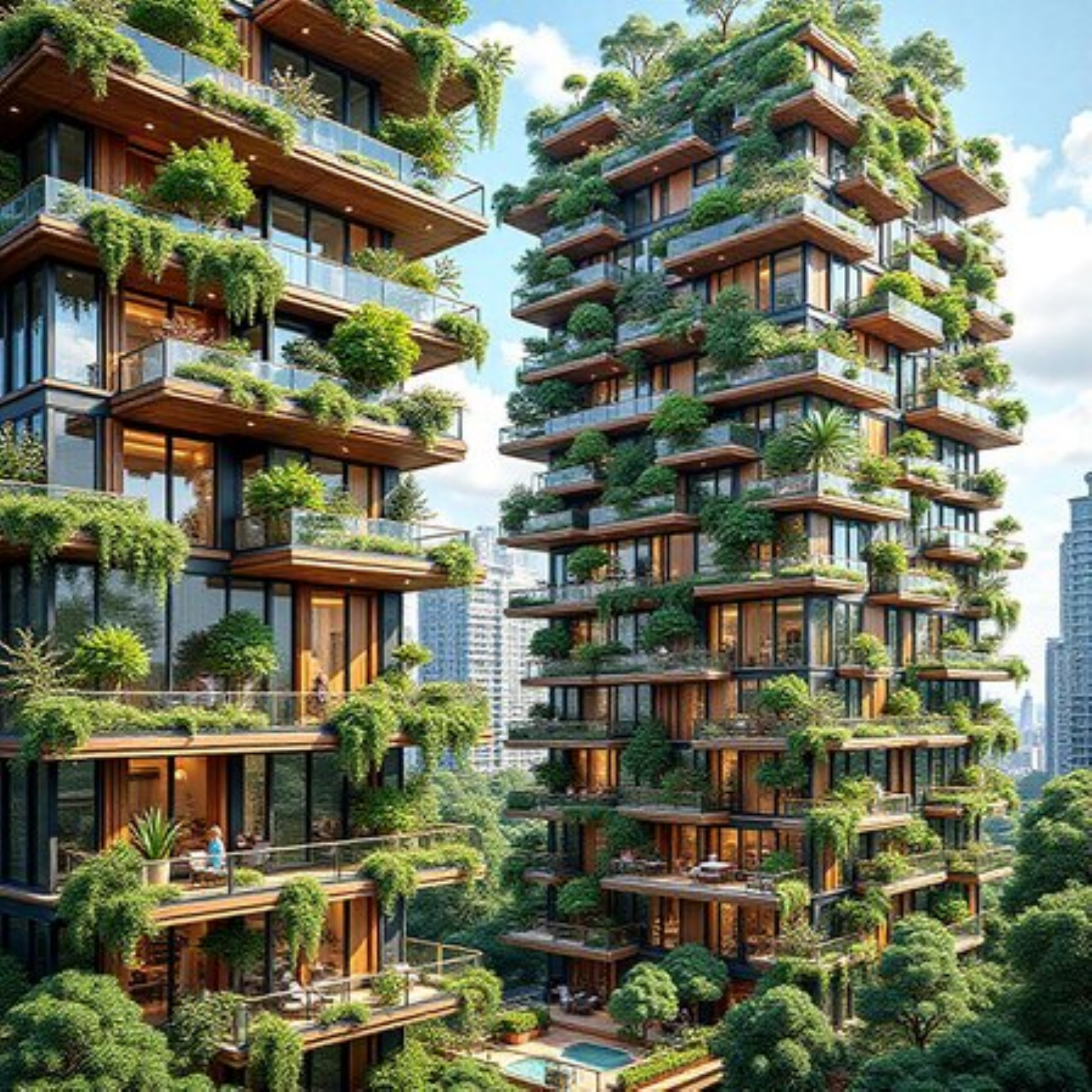}
&
\includegraphics[width=0.133\textwidth]{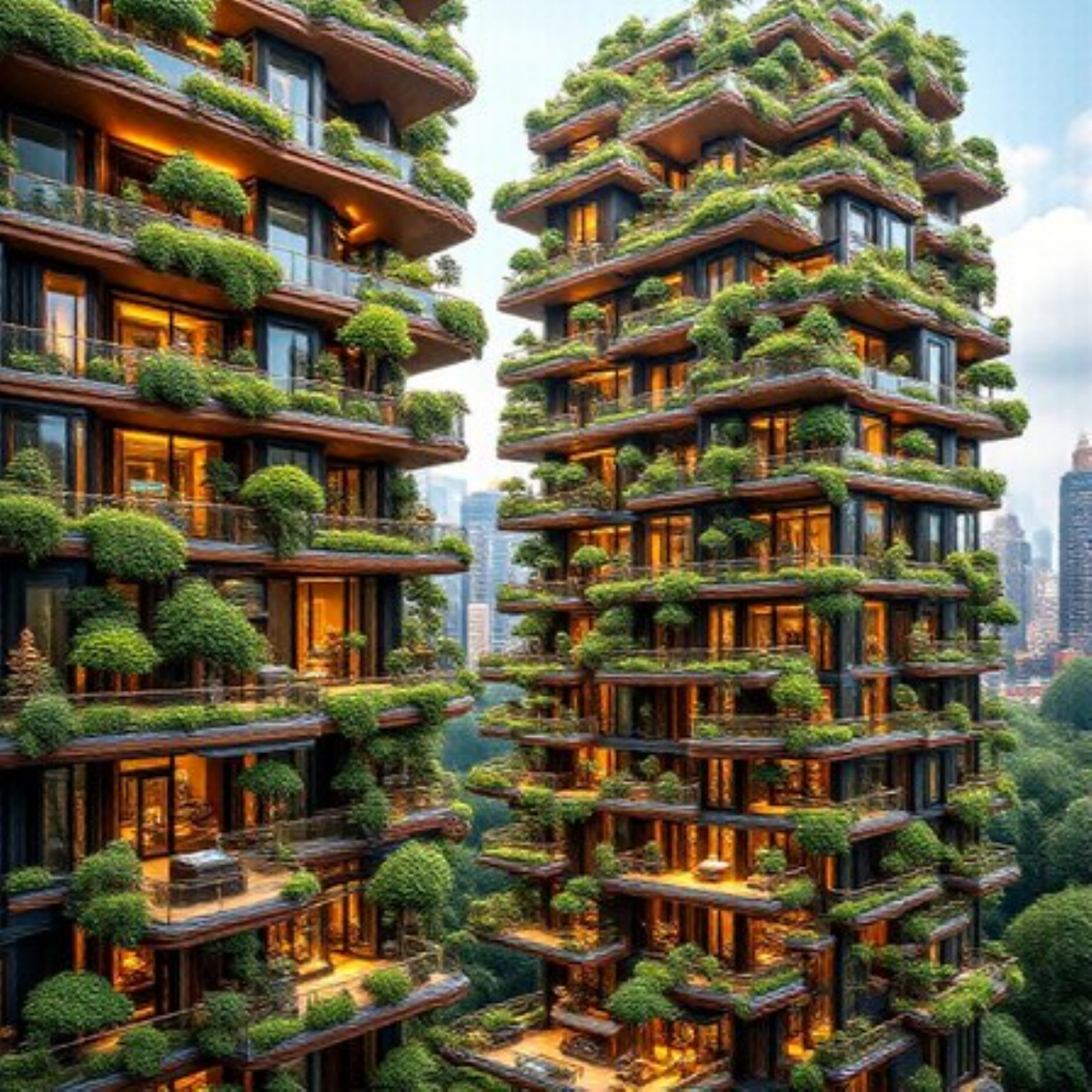}
&
\includegraphics[width=0.133\textwidth]{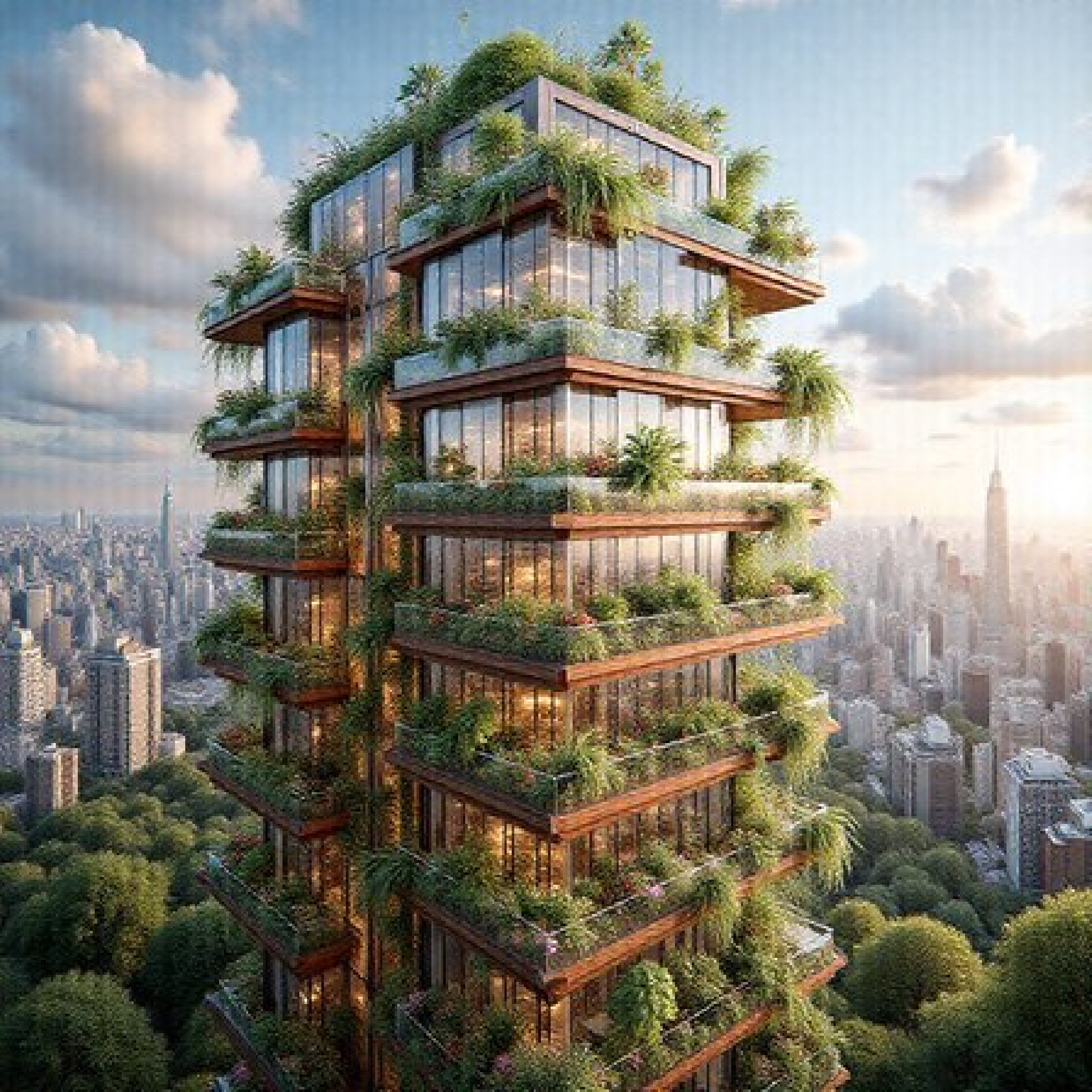}
&
\includegraphics[width=0.133\textwidth]{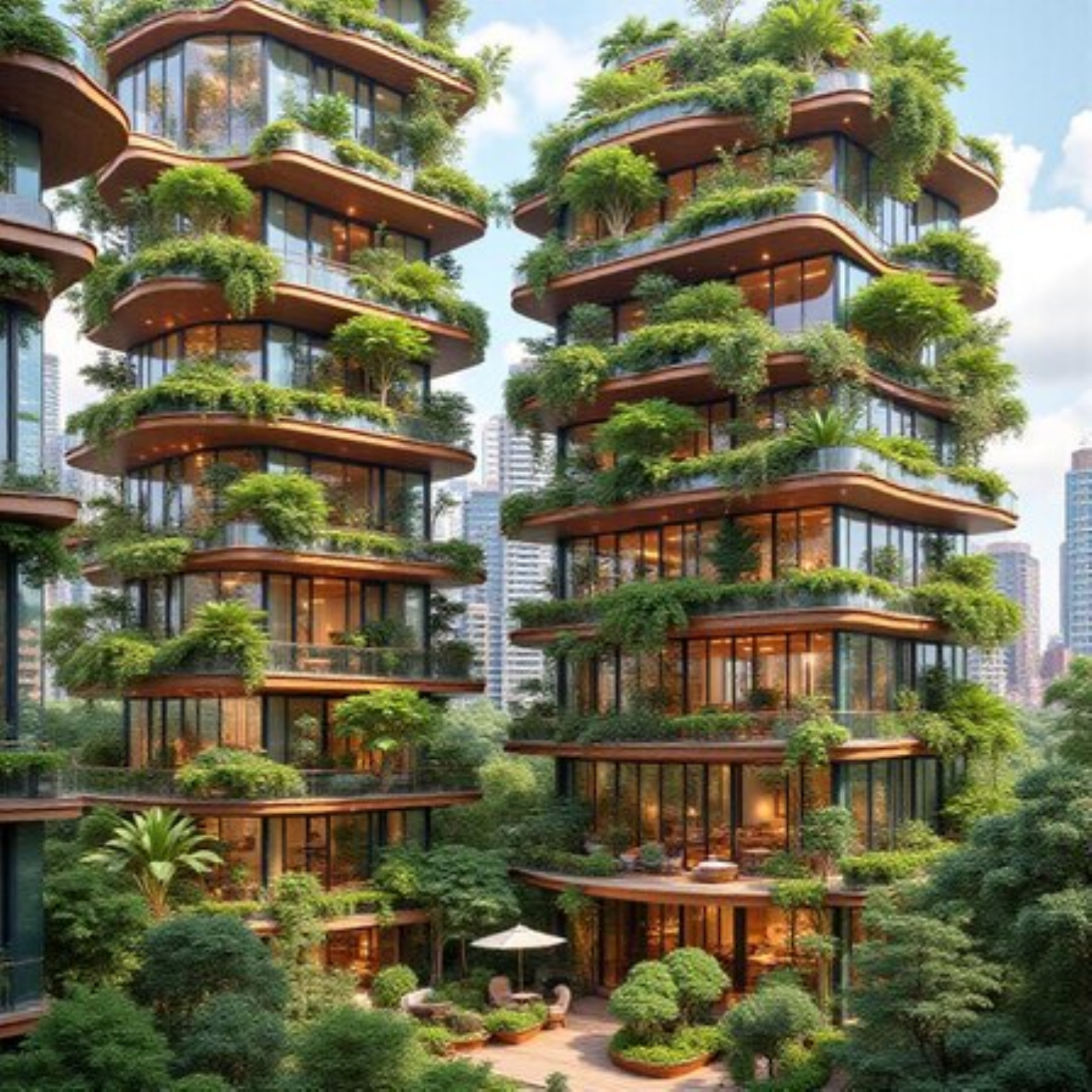} \\[3pt]

\multicolumn{7}{c}{
\scriptsize\emph{``A close-up photo of organic skyscrapers made of glass and wood, with balconies wrapped in verdant plants.''}
} \\[15pt]

\includegraphics[width=0.133\textwidth]{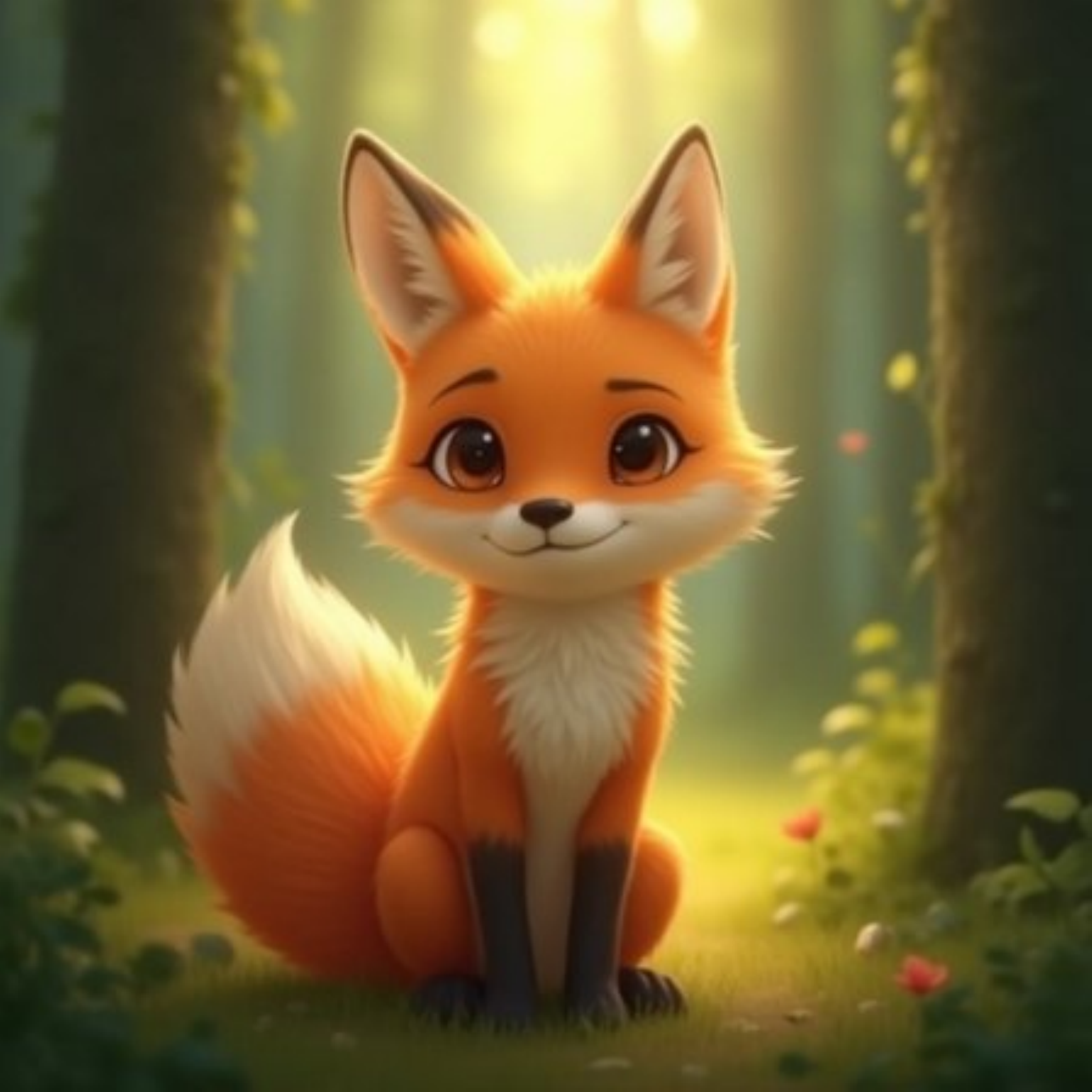}
&
\includegraphics[width=0.133\textwidth]{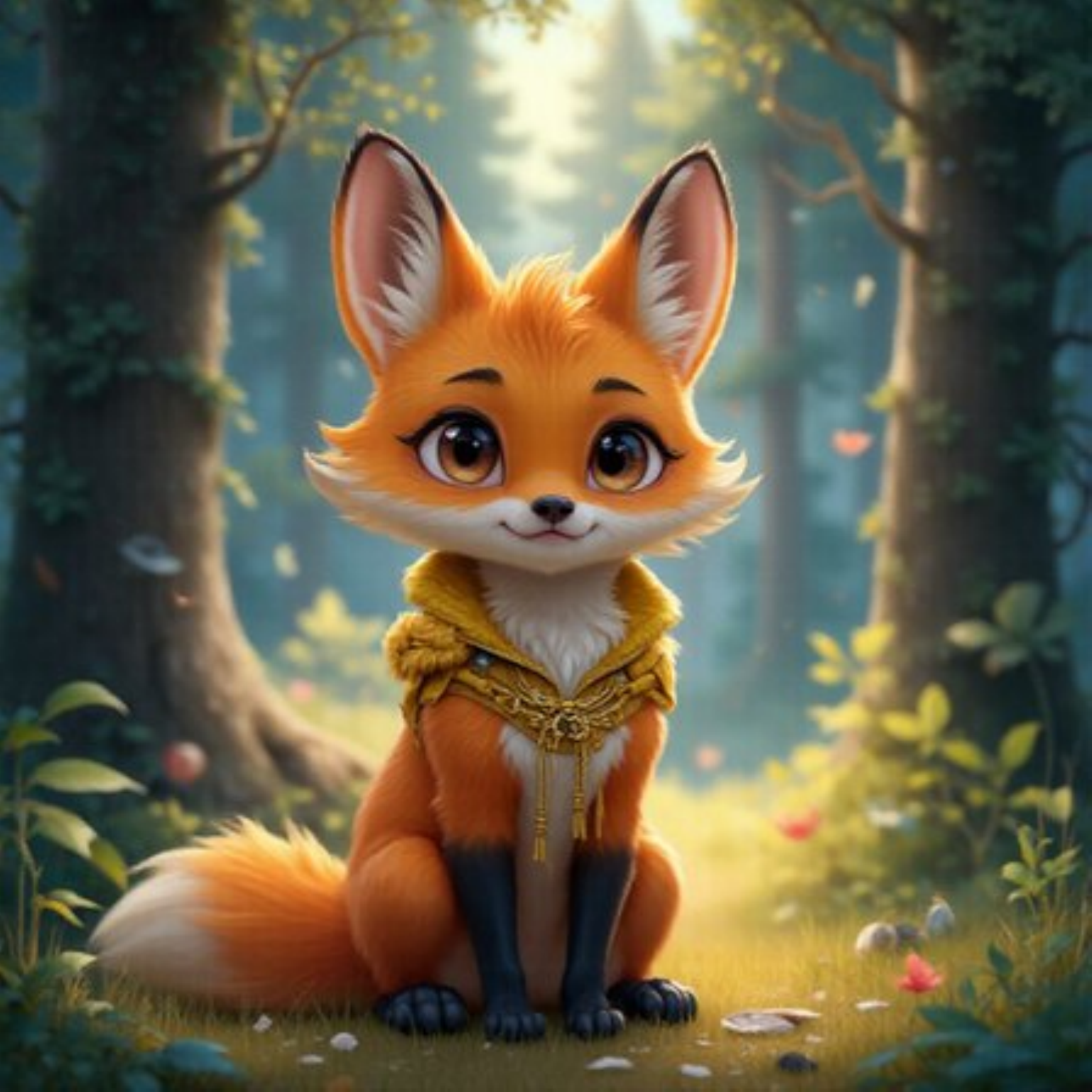}
&
\includegraphics[width=0.133\textwidth]{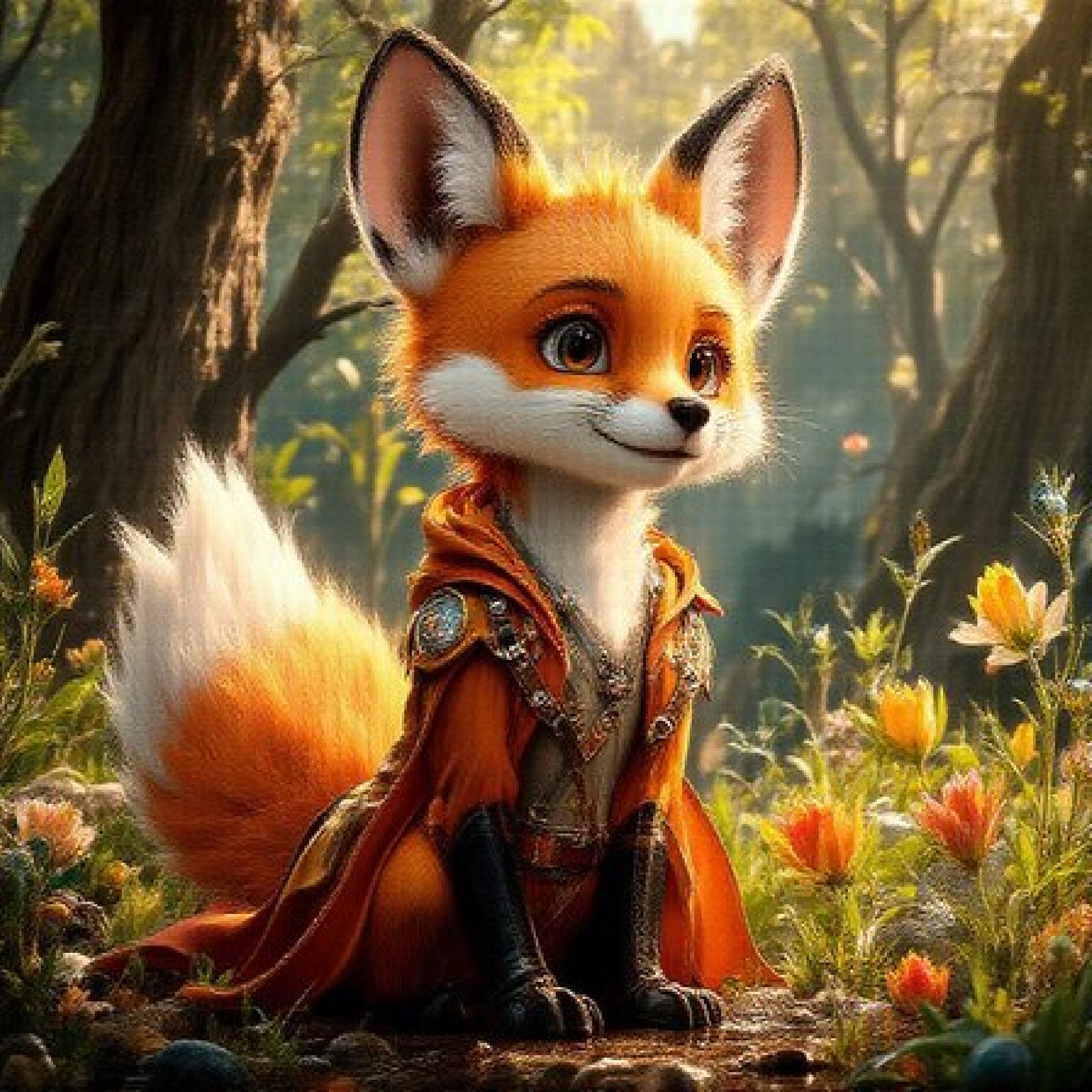}
&
\includegraphics[width=0.133\textwidth]{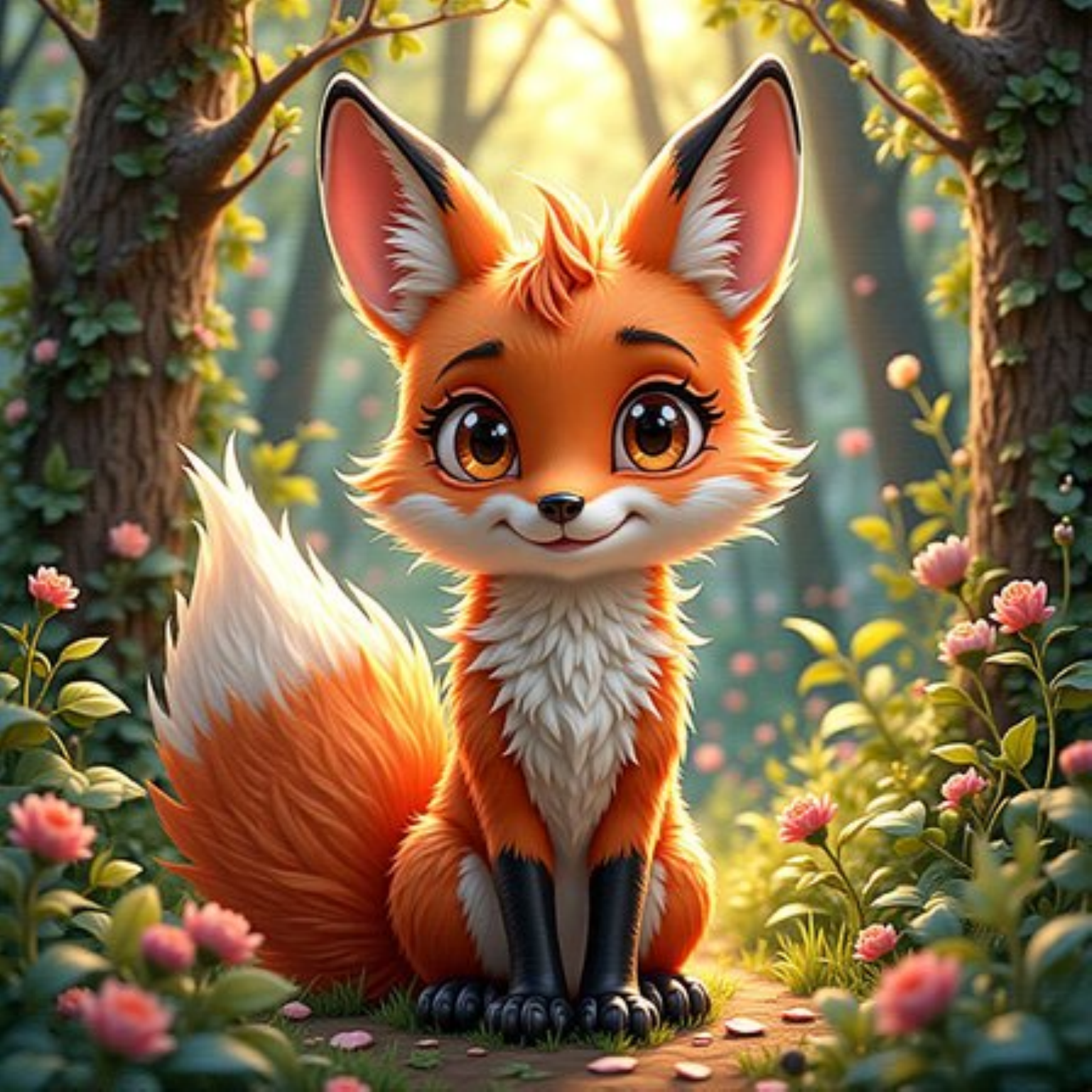}
&
\includegraphics[width=0.133\textwidth]{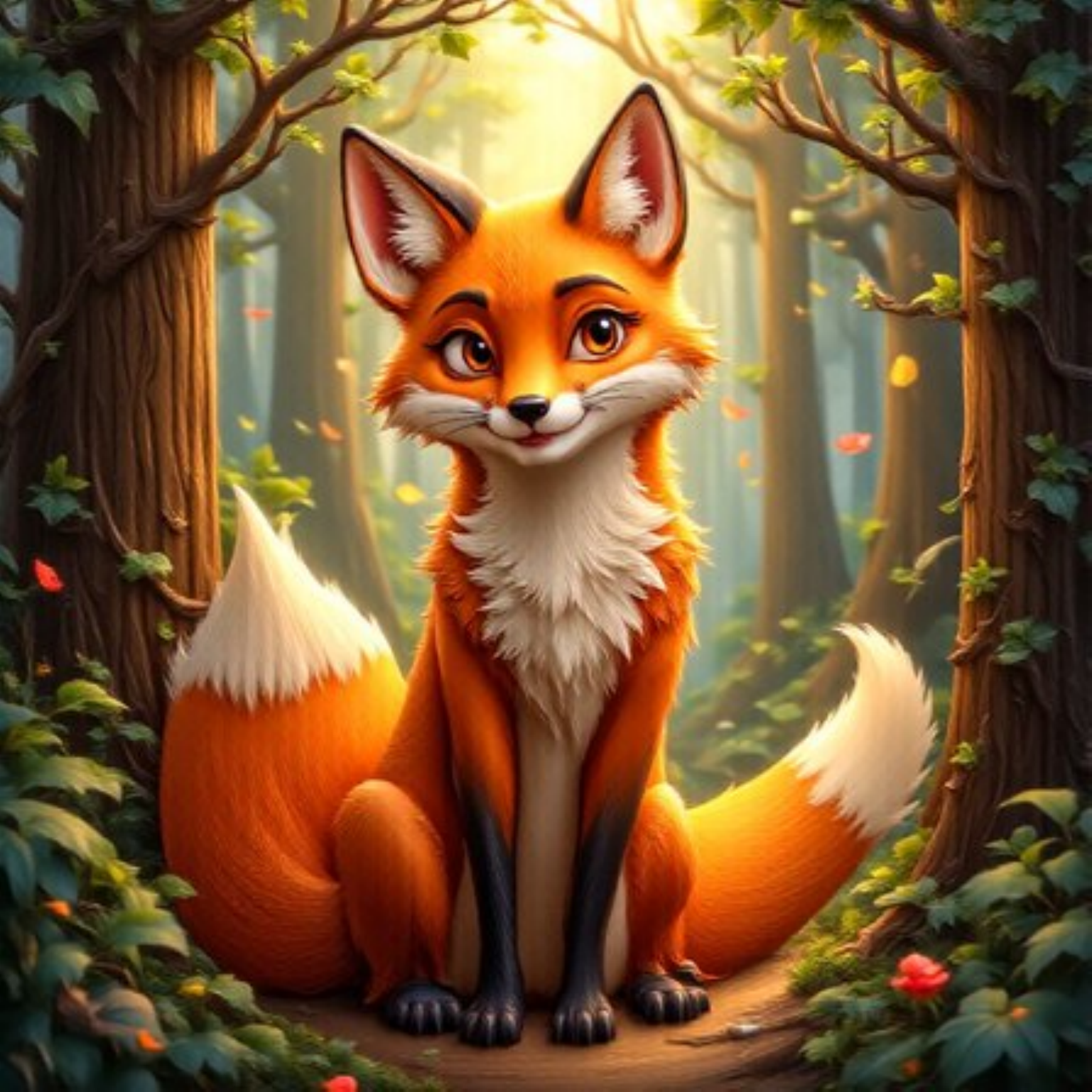}
&
\includegraphics[width=0.133\textwidth]{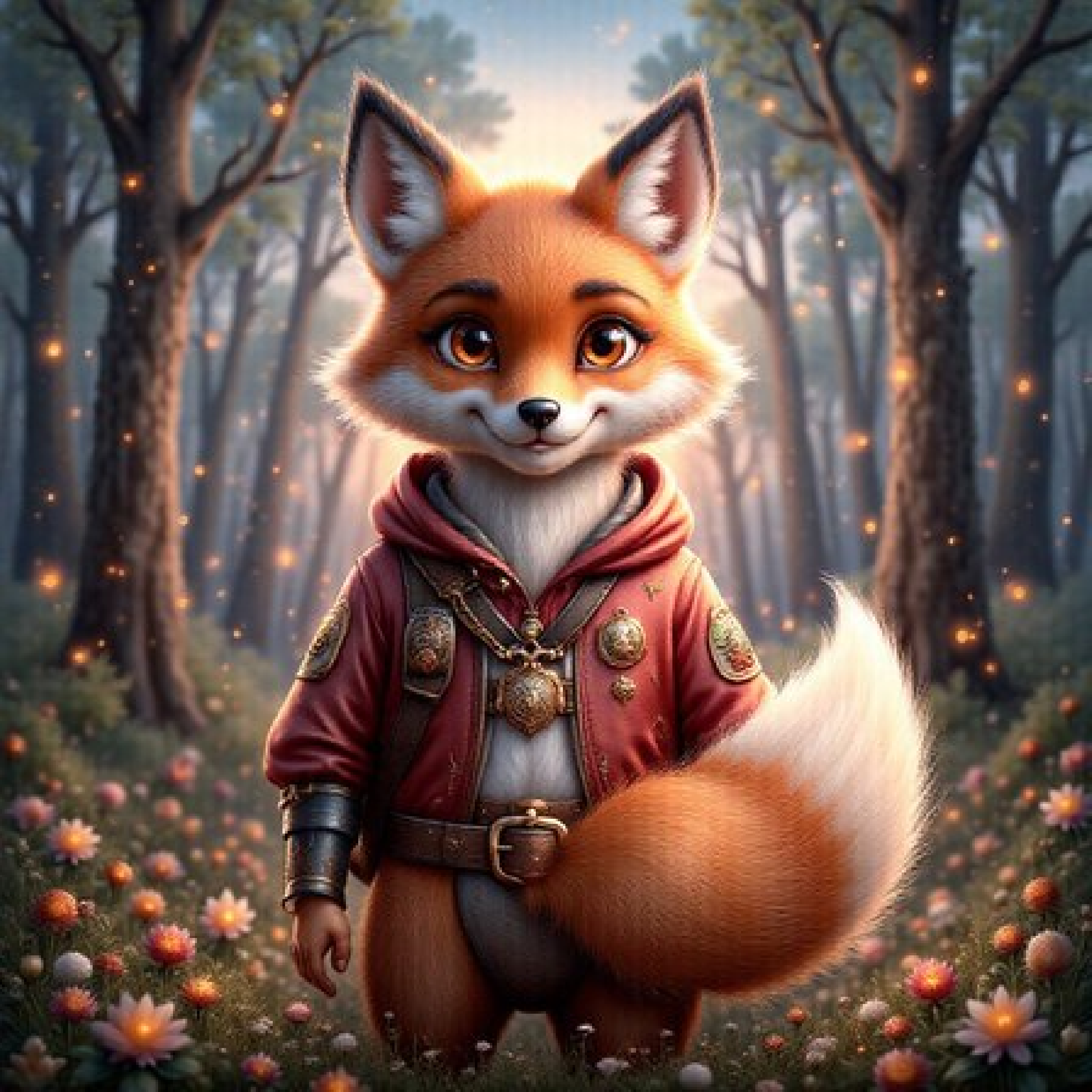}
&
\includegraphics[width=0.133\textwidth]{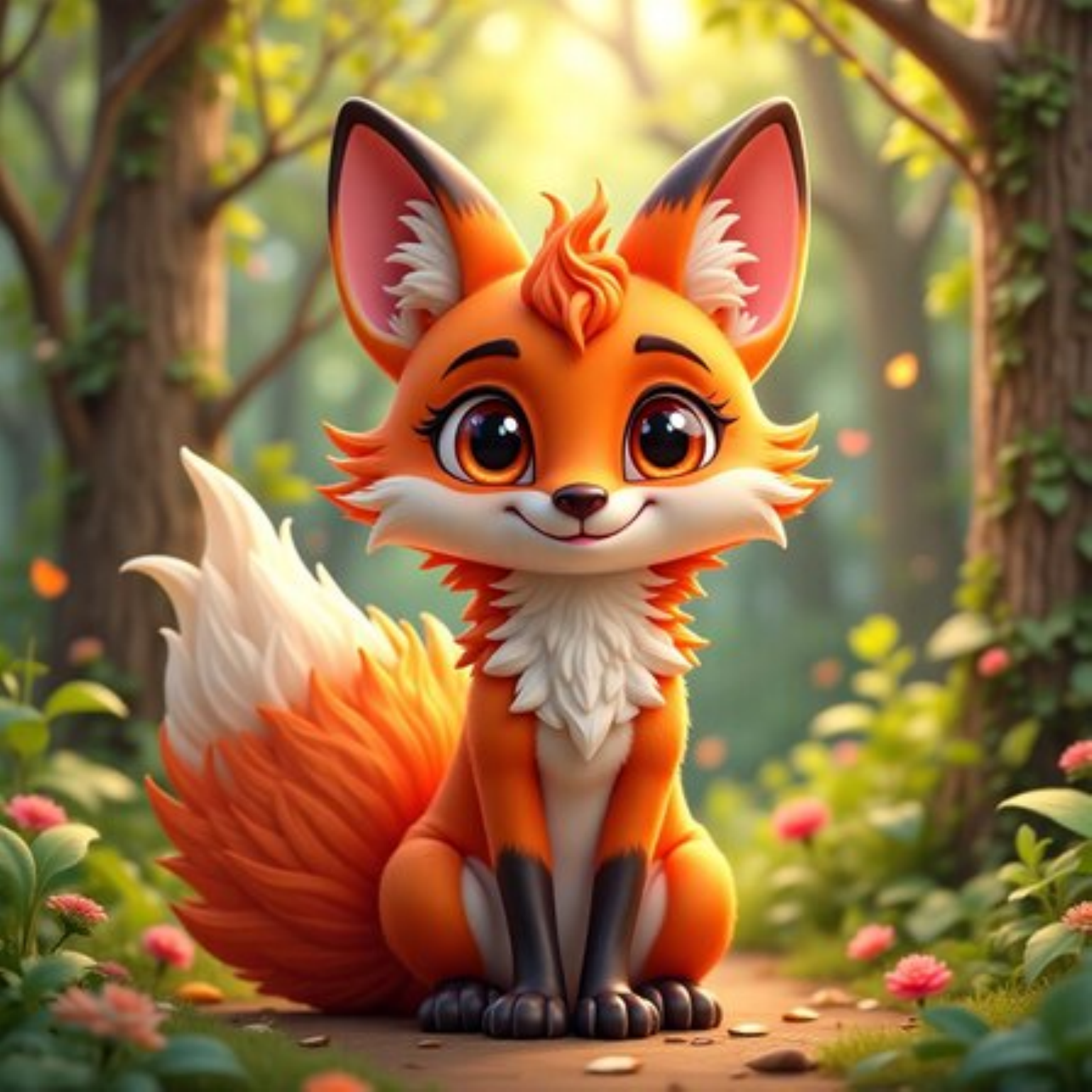} \\[3pt]

\multicolumn{7}{c}{
\scriptsize\emph{``An anthropomorphic fox with a fluffy tail in a forest, backlit and depicted in CGI cartoon style.''}
} \\[15pt]

\includegraphics[width=0.133\textwidth]{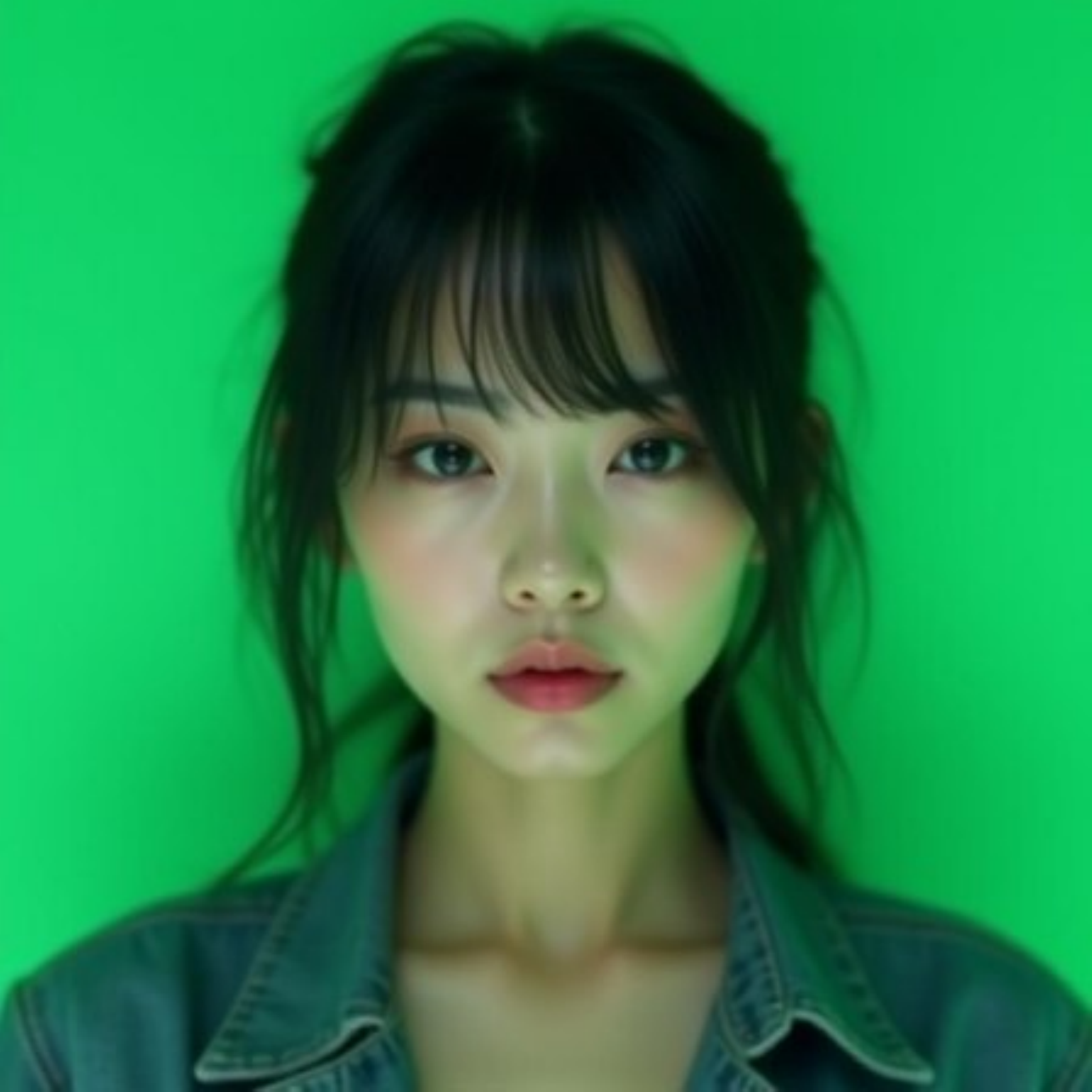}
&
\includegraphics[width=0.133\textwidth]{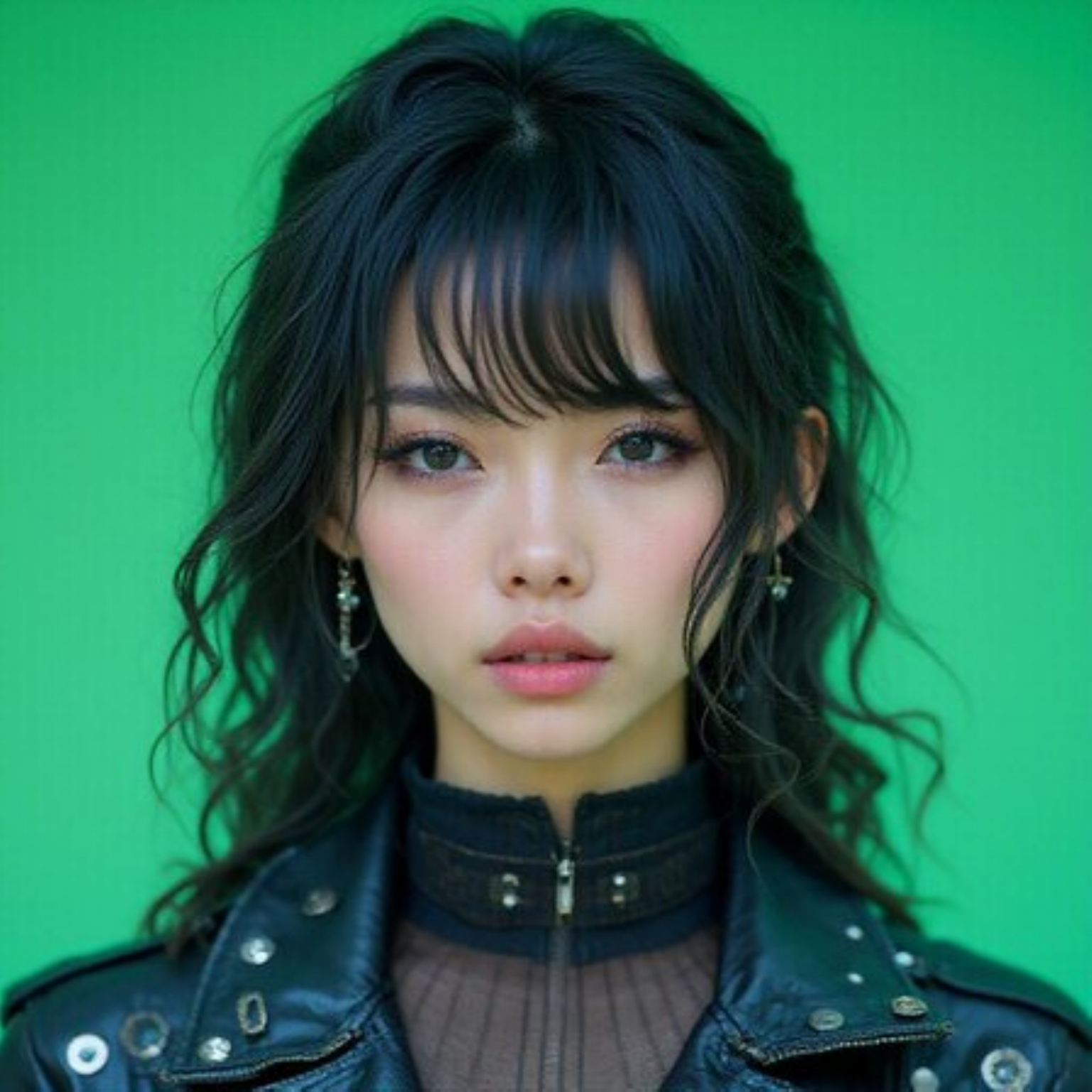}
&
\includegraphics[width=0.133\textwidth]{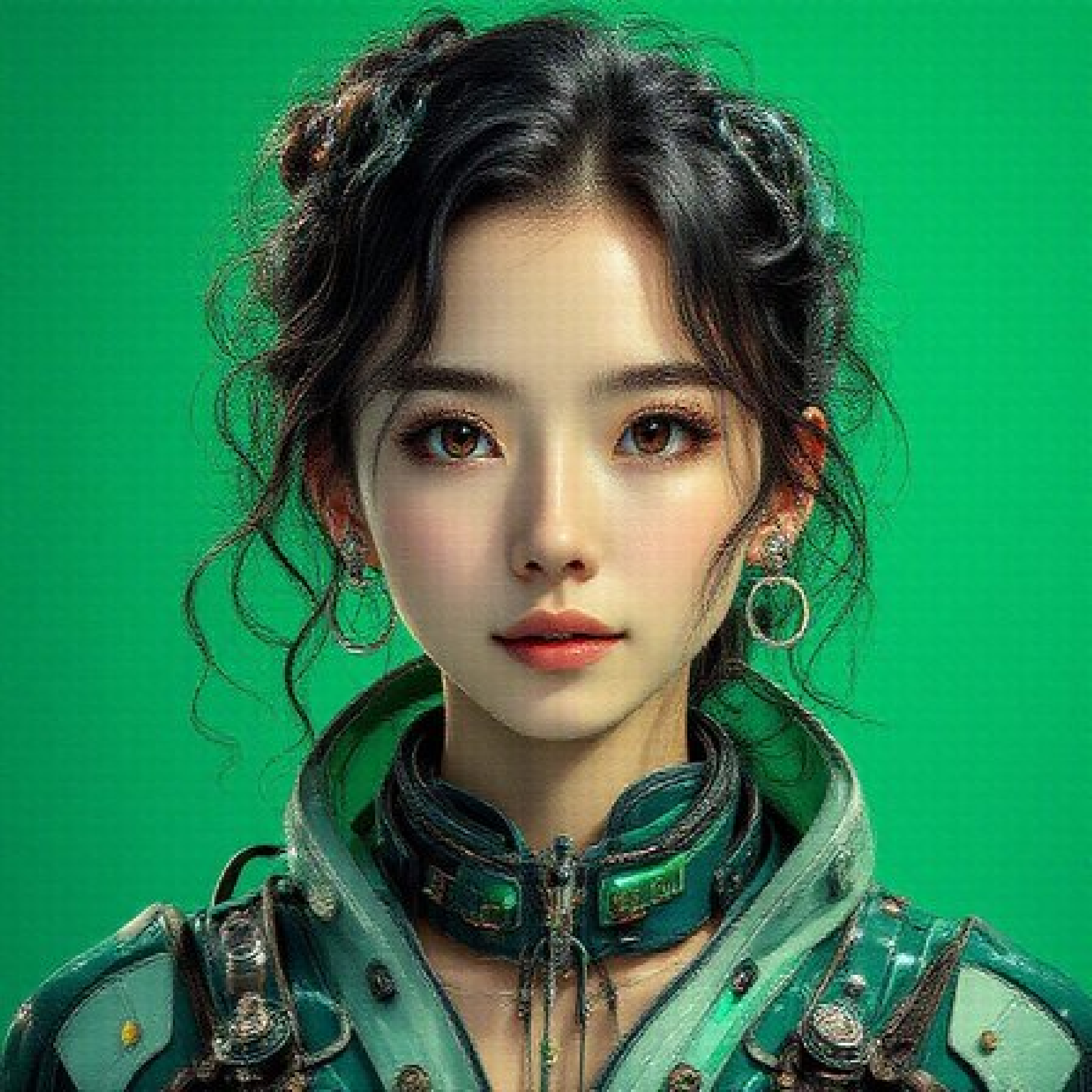}
&
\includegraphics[width=0.133\textwidth]{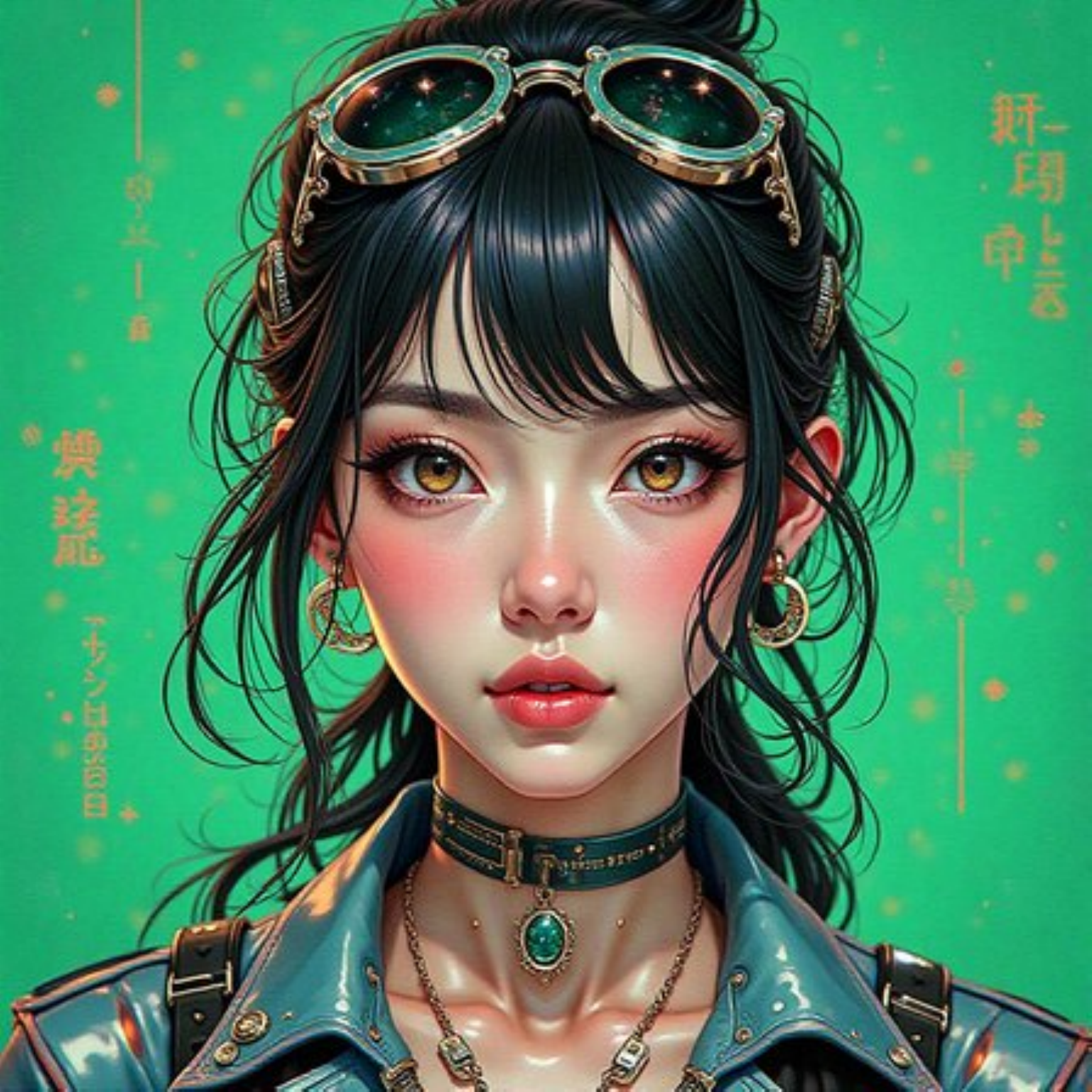}
&
\includegraphics[width=0.133\textwidth]{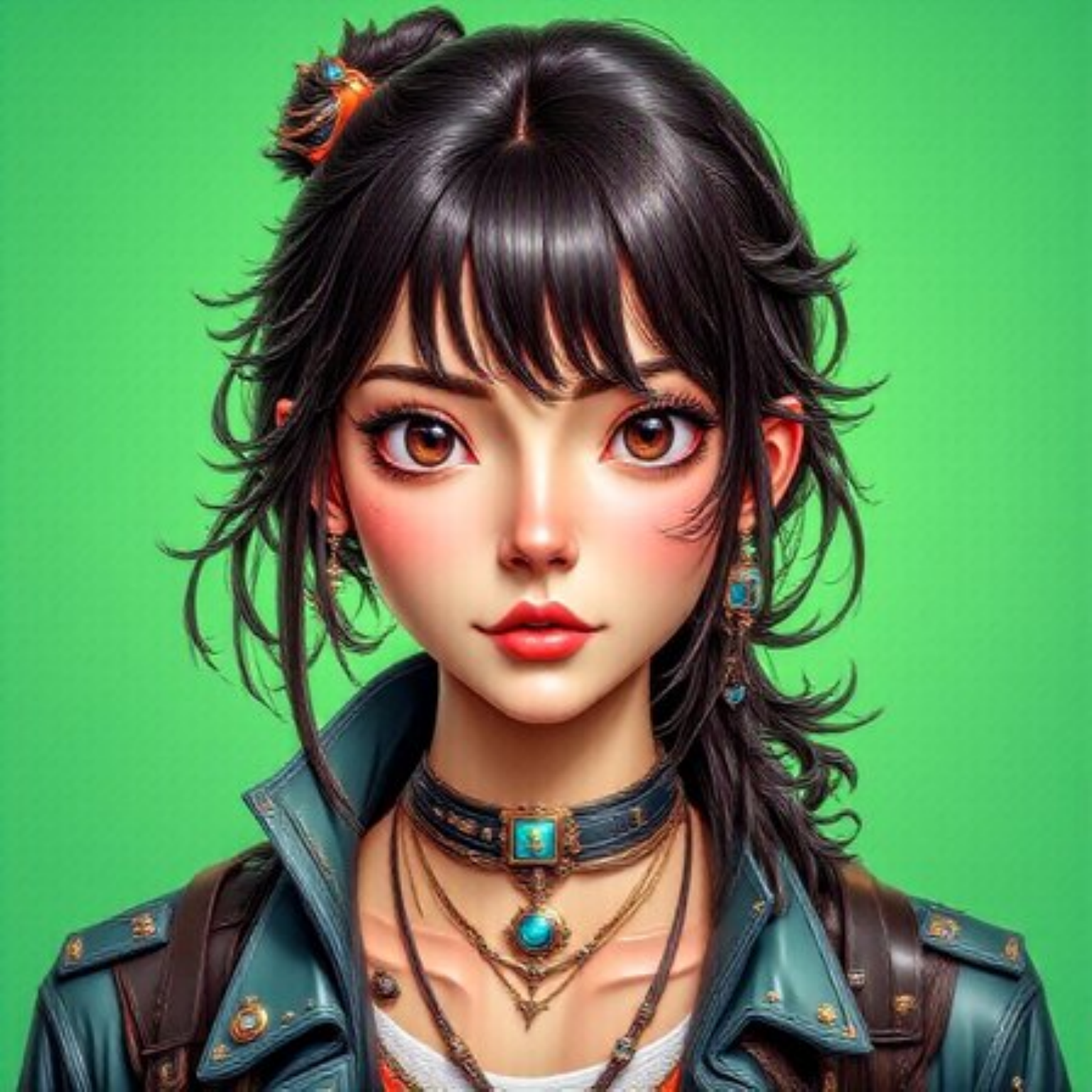}
&
\includegraphics[width=0.133\textwidth]{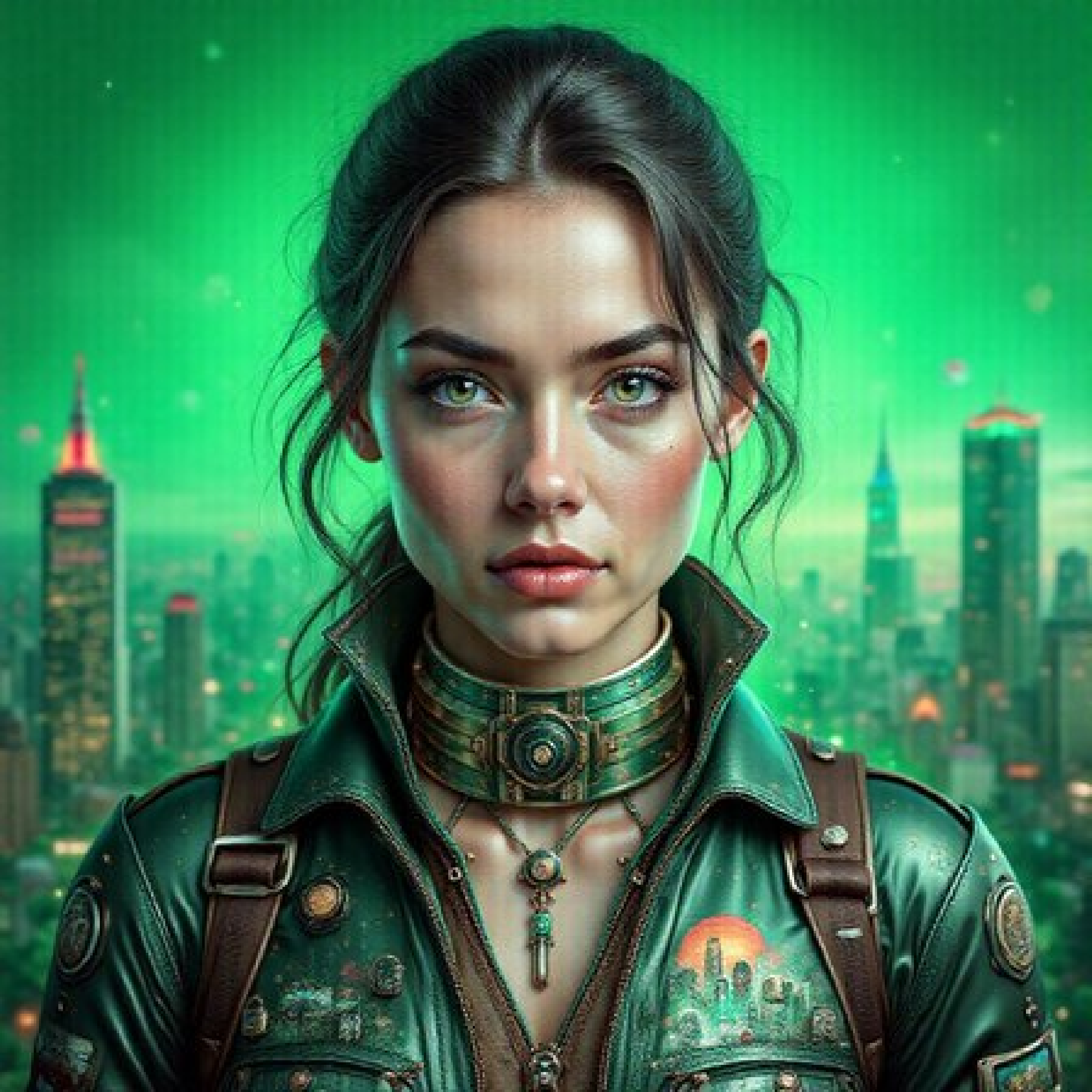}
&
\includegraphics[width=0.133\textwidth]{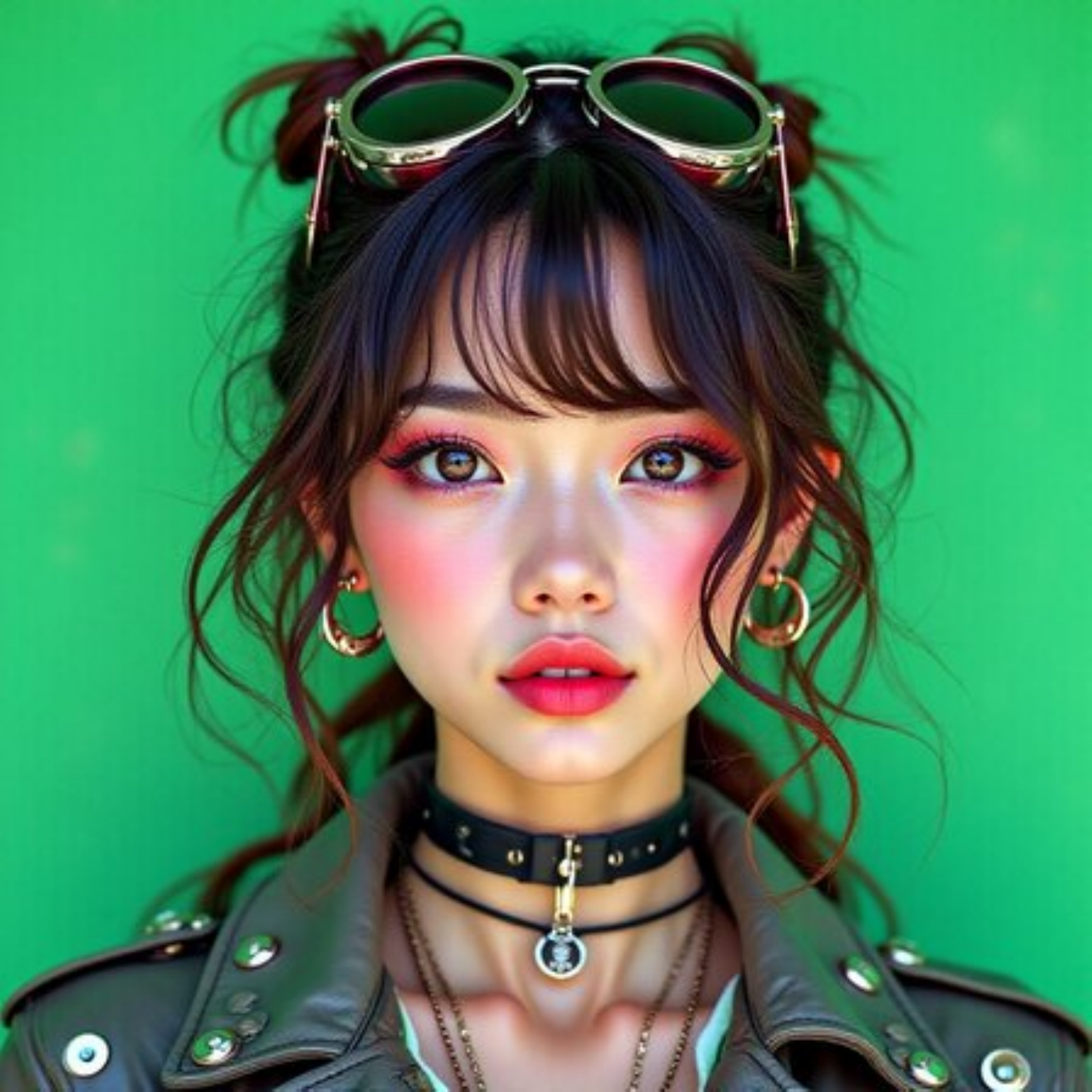} \\[3pt]

\multicolumn{7}{c}{
\scriptsize\emph{``Front-facing mugshot of a delicate and attractive Japanese woman in cyberpunk style against a green background.''}
} \\[15pt]

\includegraphics[width=0.133\textwidth]{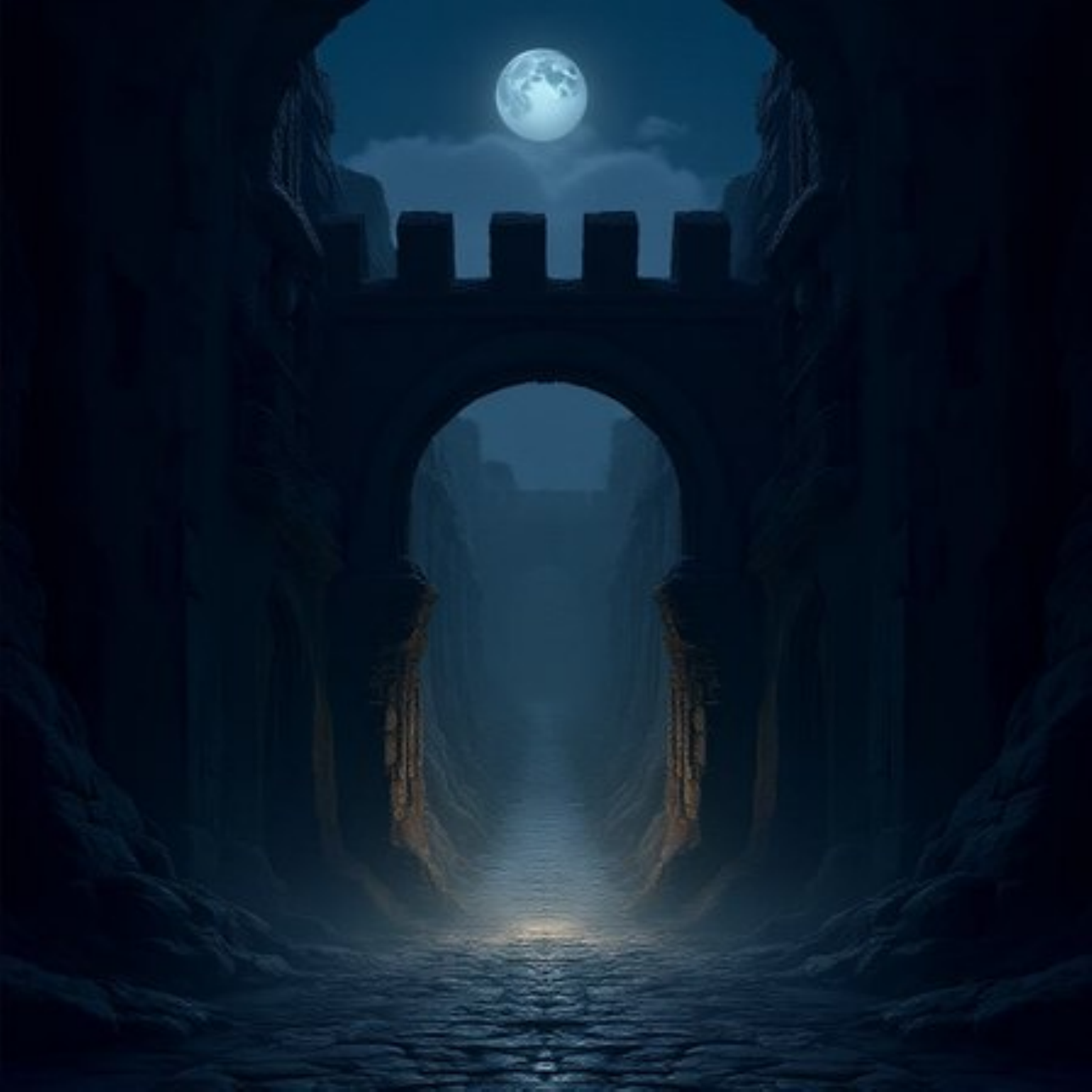}
&
\includegraphics[width=0.133\textwidth]{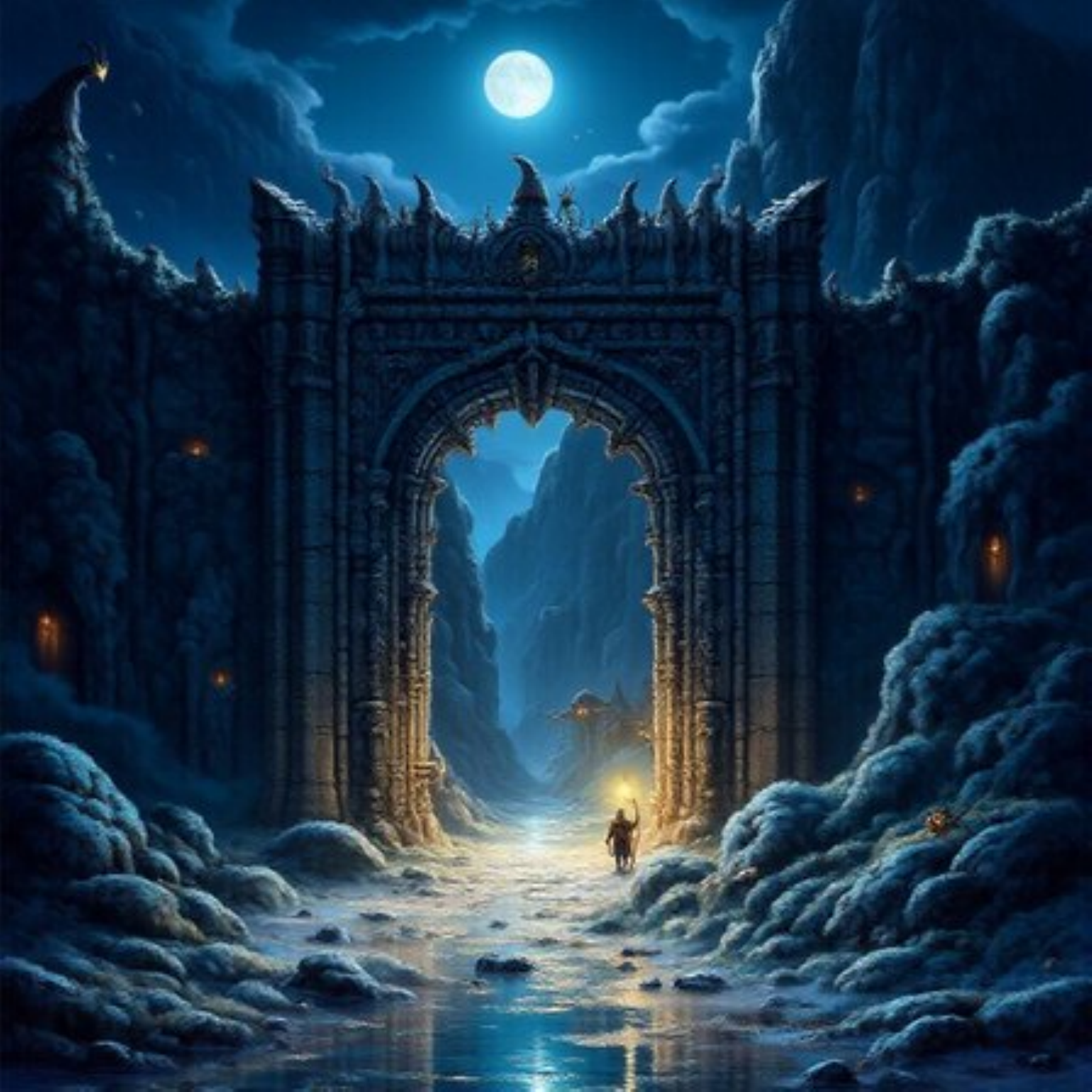}
&
\includegraphics[width=0.133\textwidth]{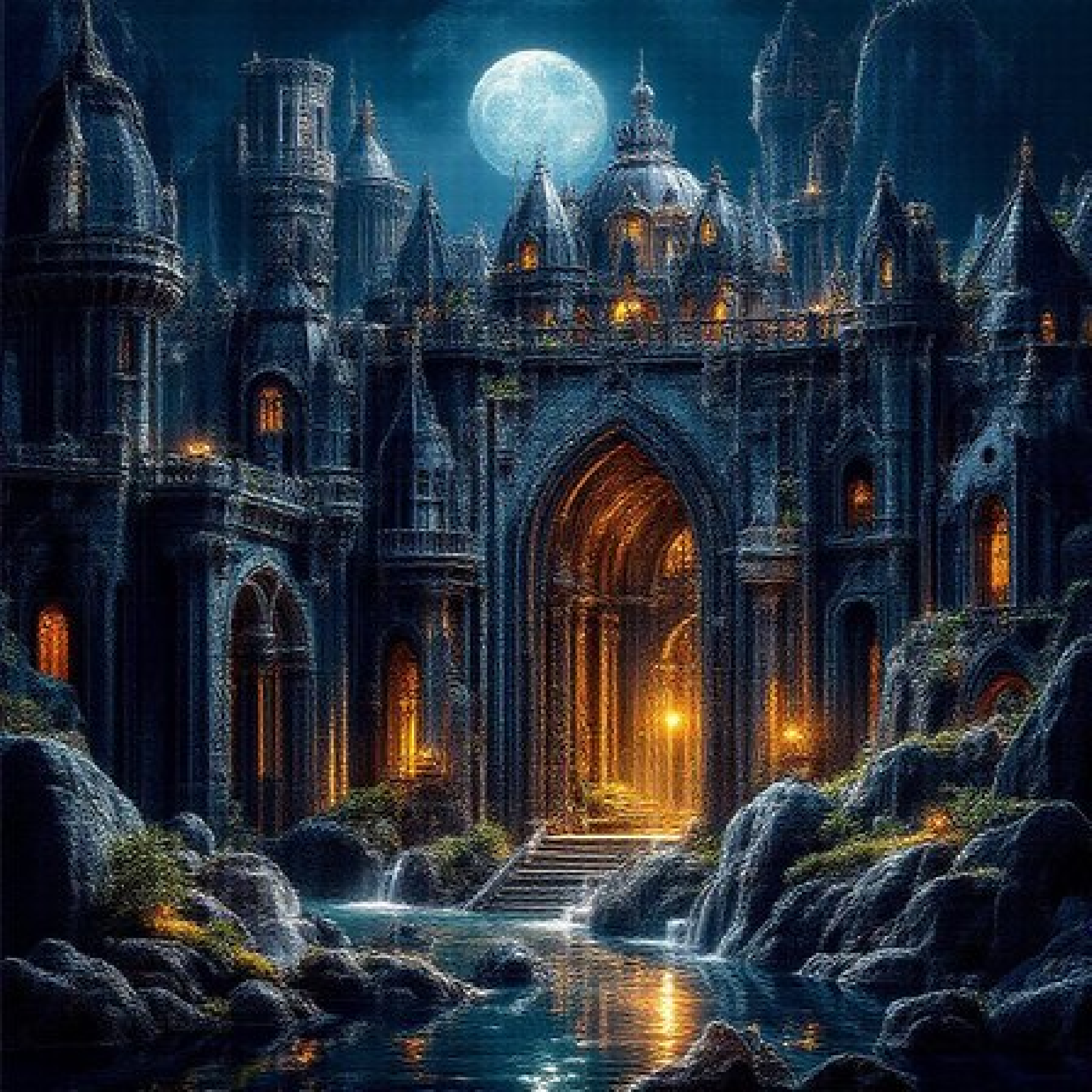}
&
\includegraphics[width=0.133\textwidth]{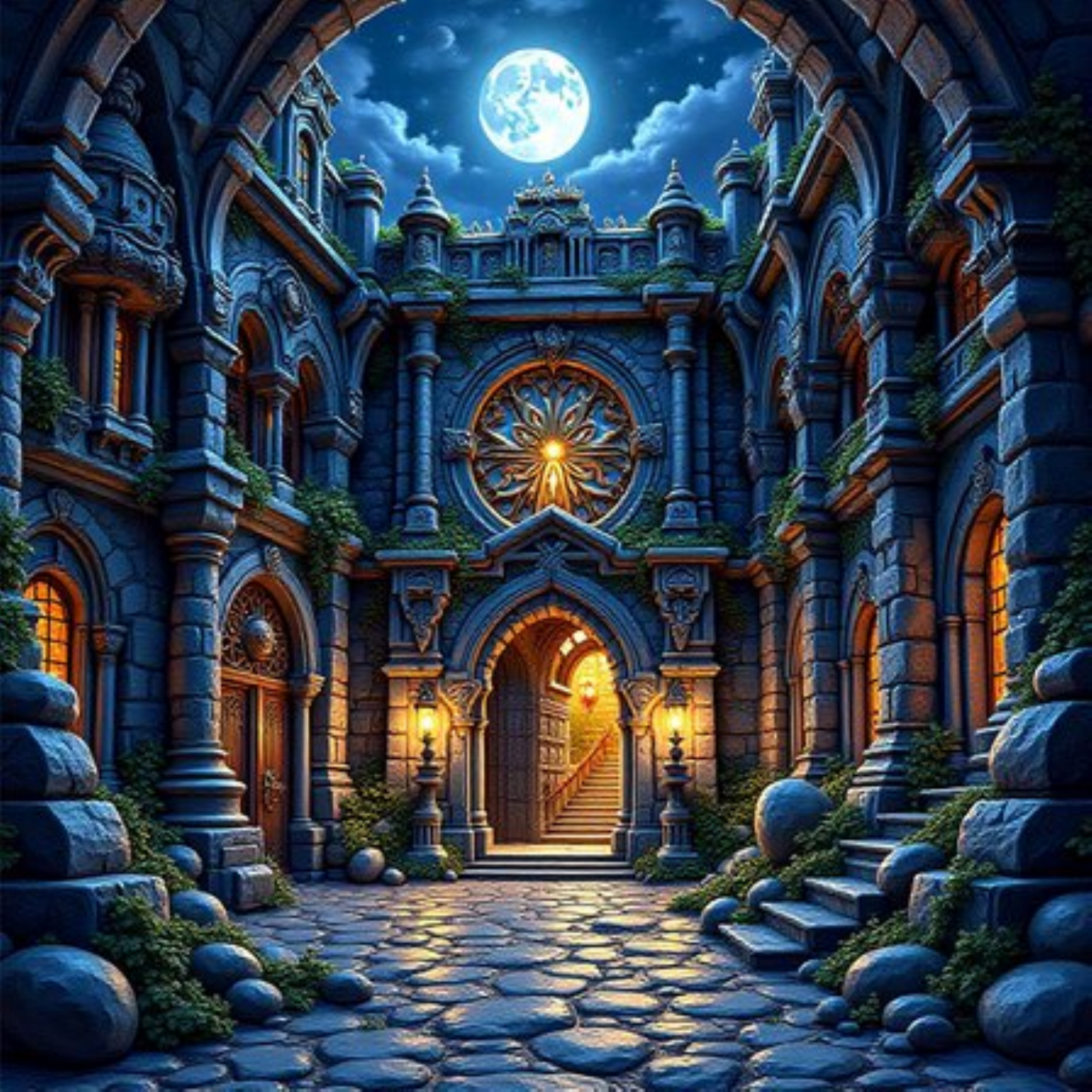}
&
\includegraphics[width=0.133\textwidth]{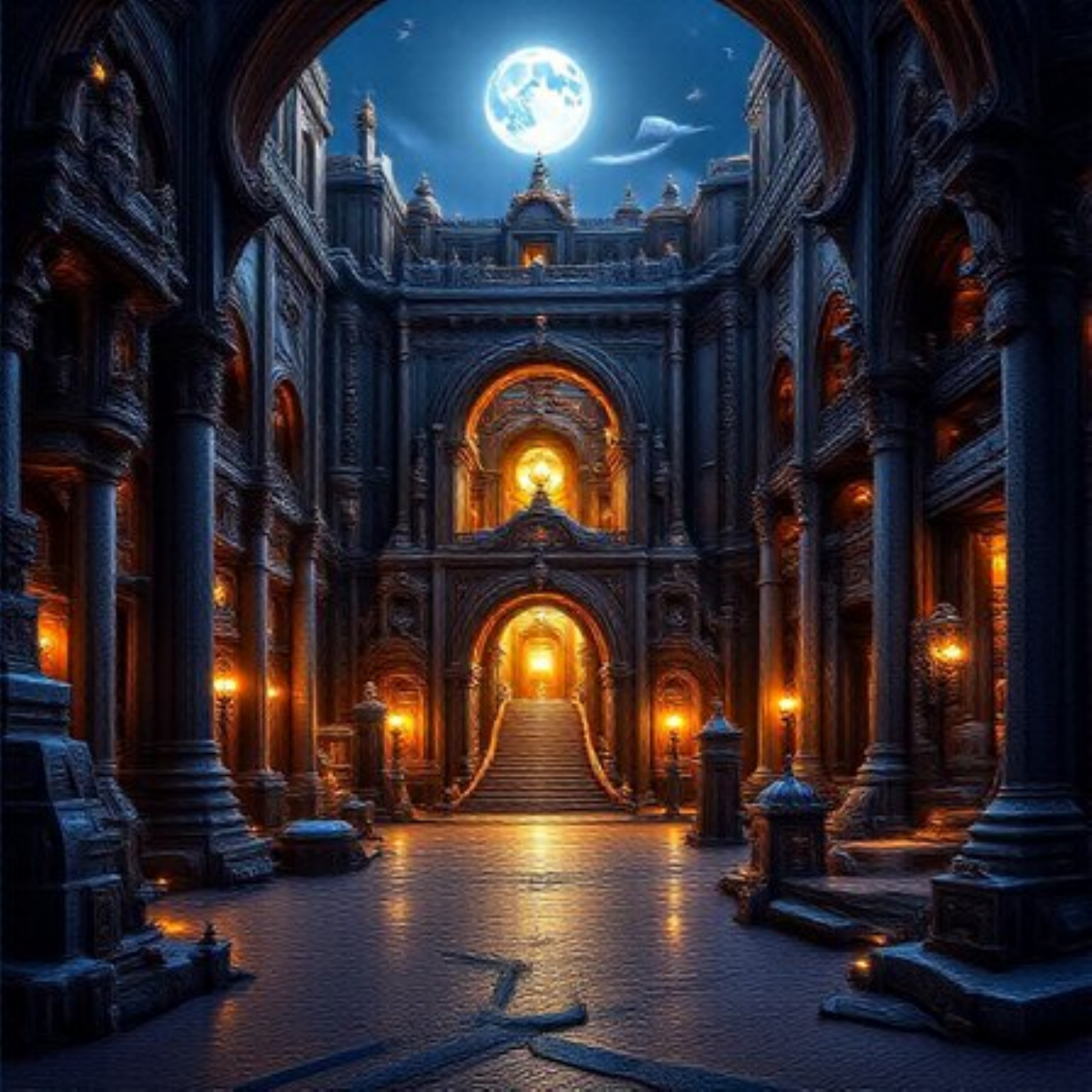}
&
\includegraphics[width=0.133\textwidth]{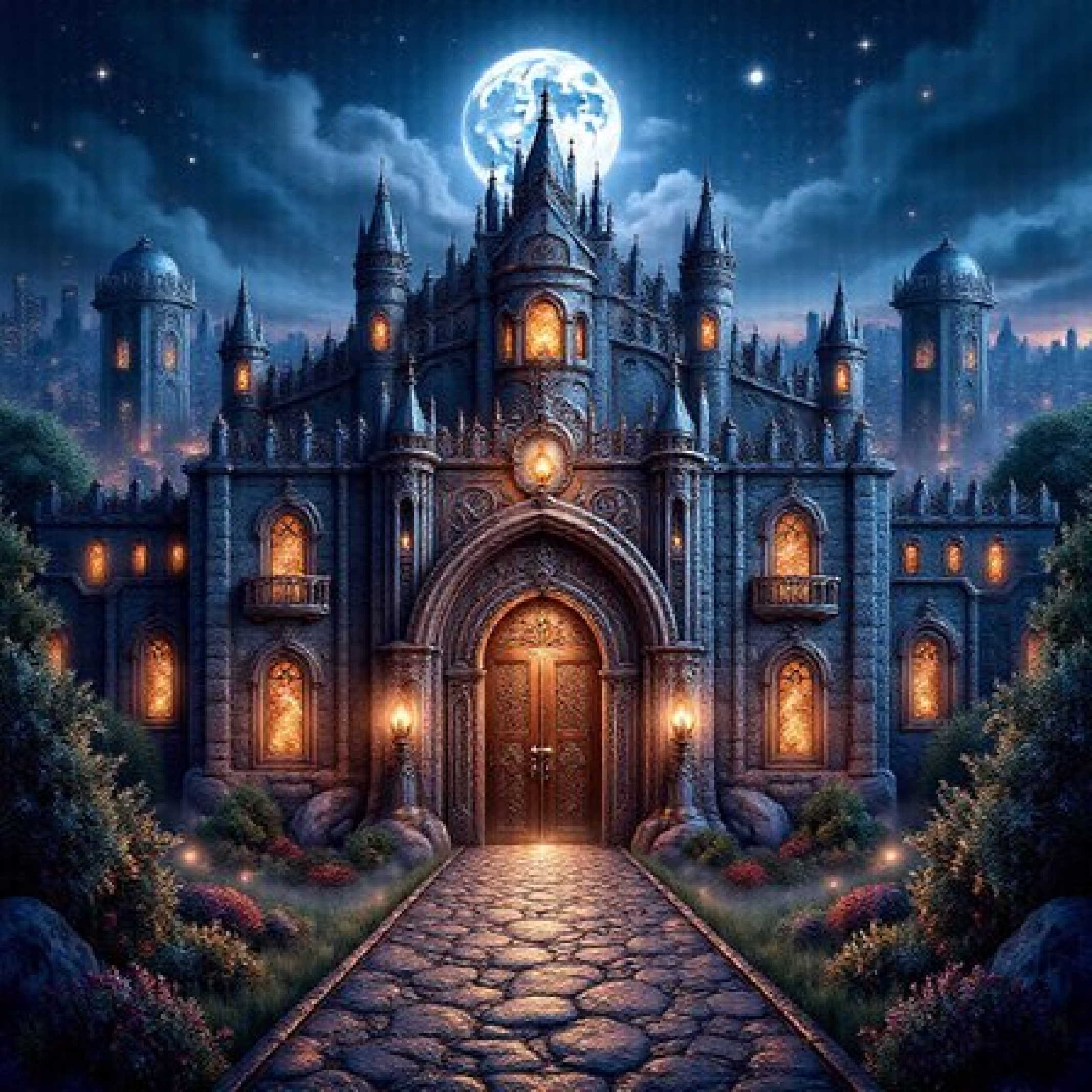}
&
\includegraphics[width=0.133\textwidth]{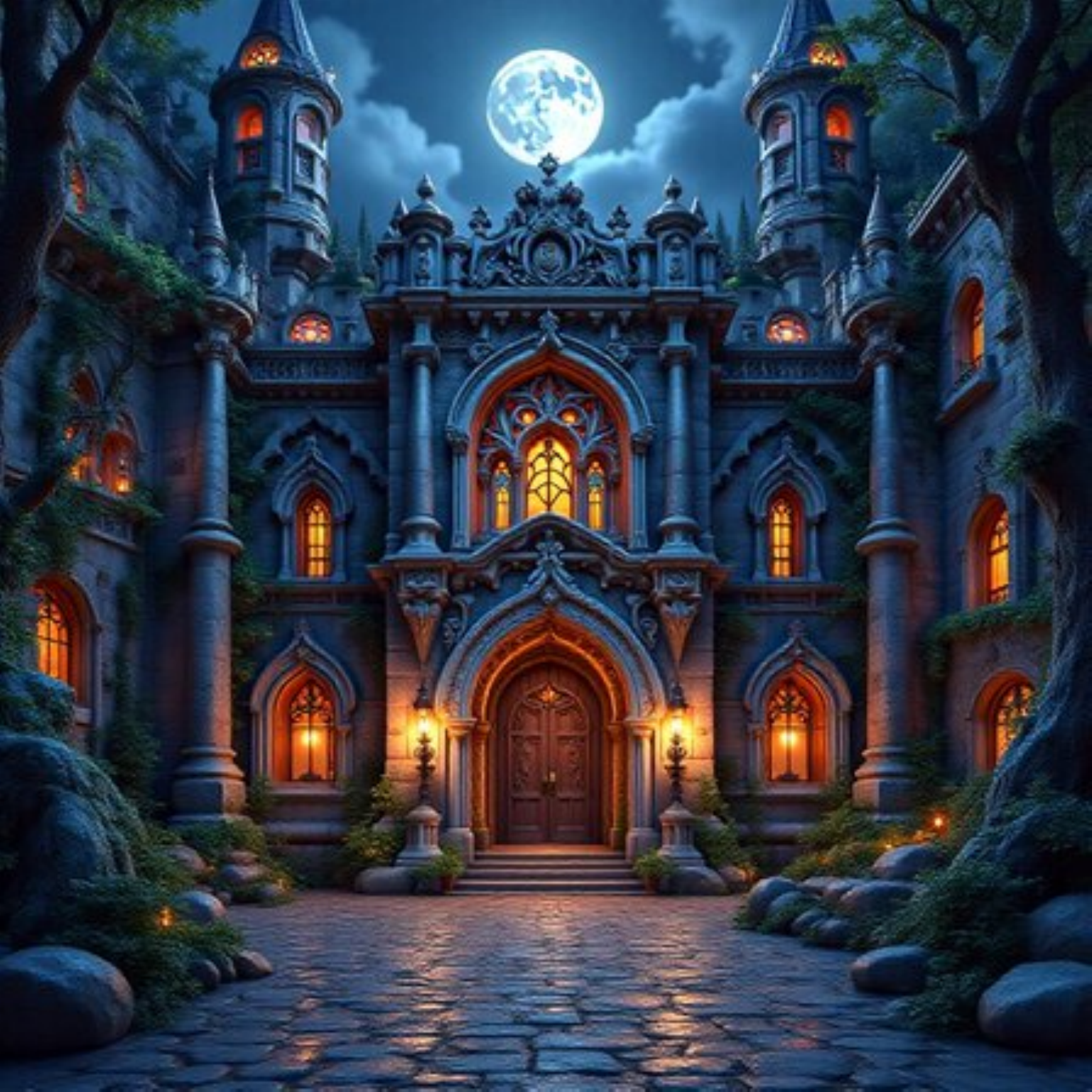} \\[3pt]

\multicolumn{7}{c}{
\scriptsize\emph{``The image depicts a highly detailed and symmetrical dungeon entrance illuminated by moonlight at night.''}
} \\[15pt]

\includegraphics[width=0.133\textwidth]{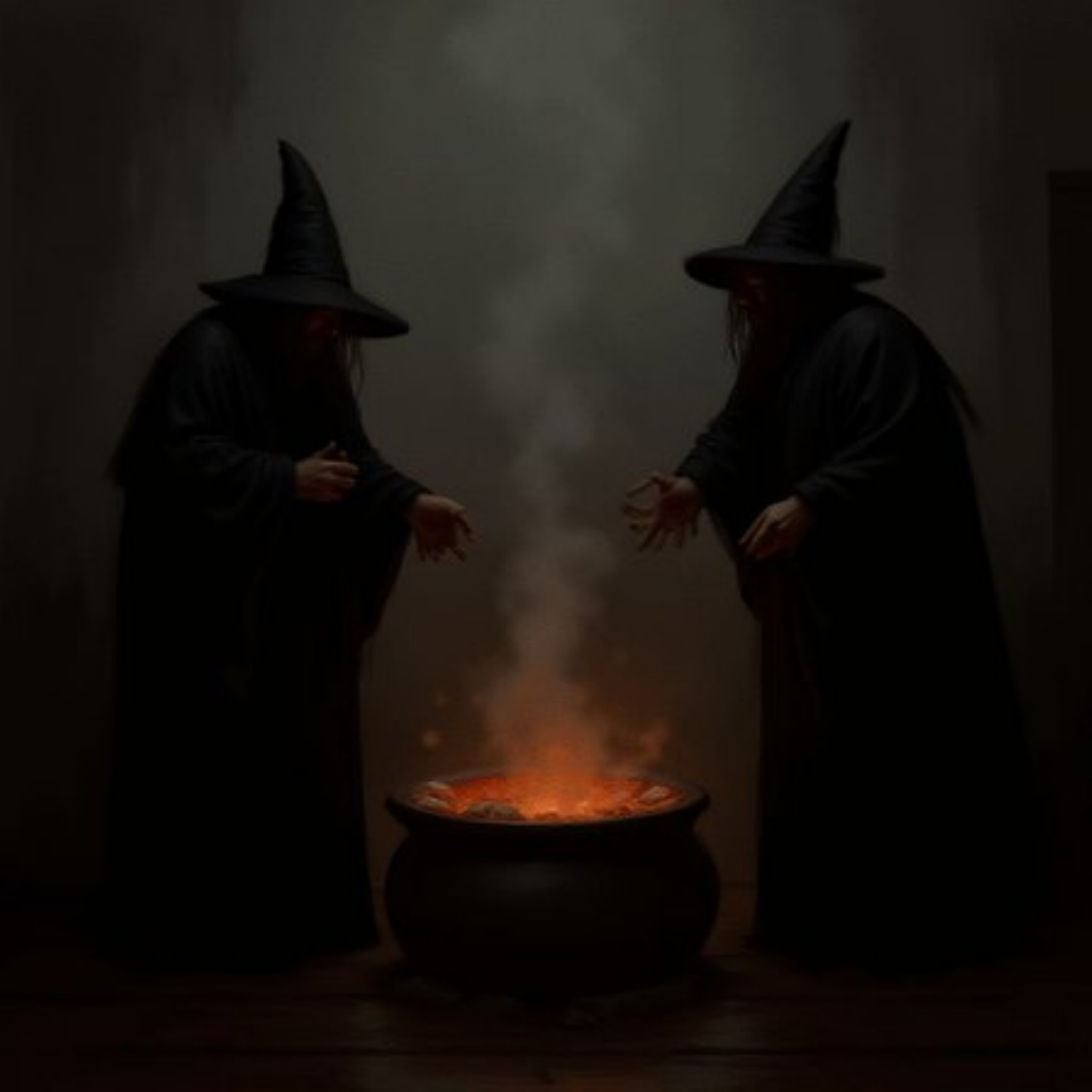}
&
\includegraphics[width=0.133\textwidth]{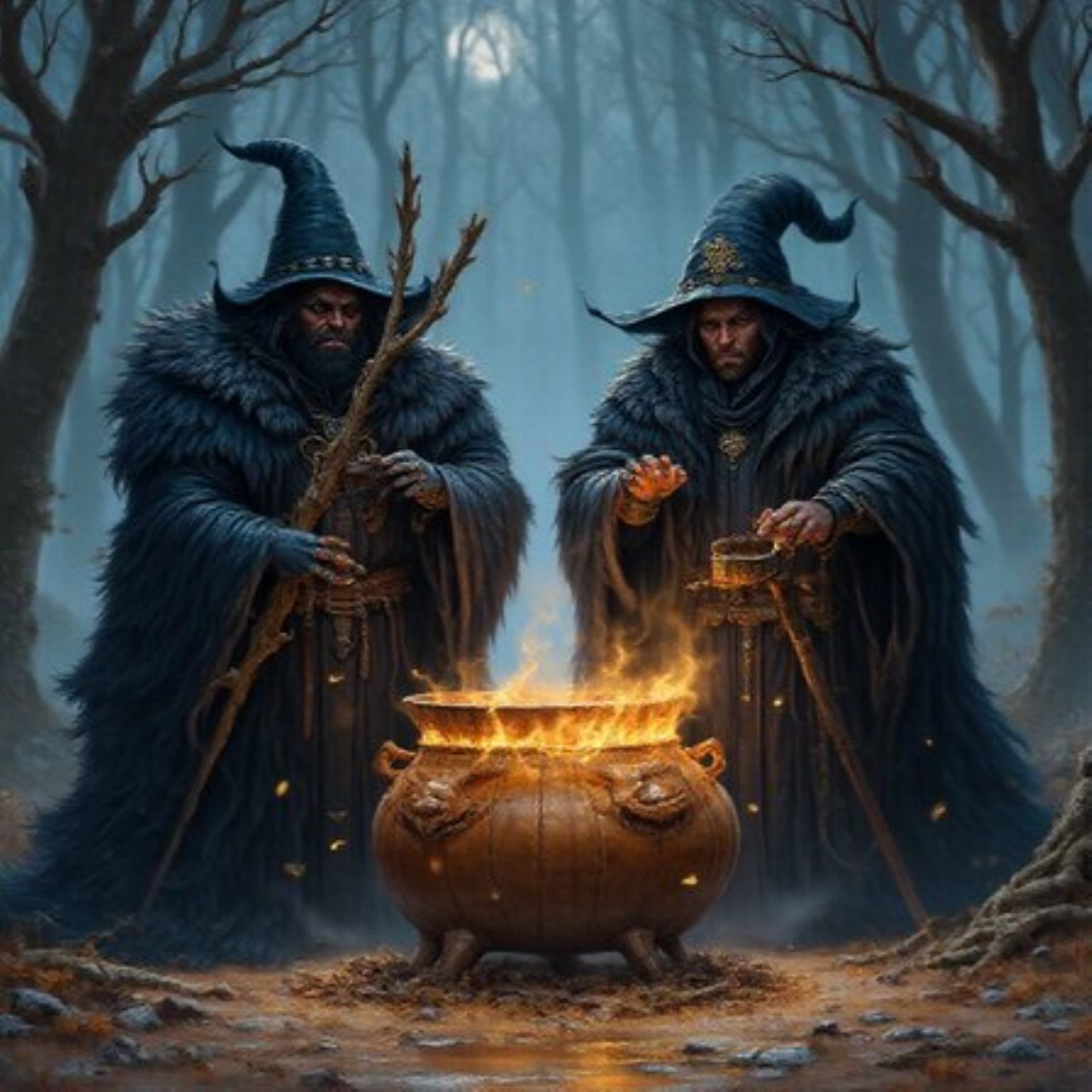}
&
\includegraphics[width=0.133\textwidth]{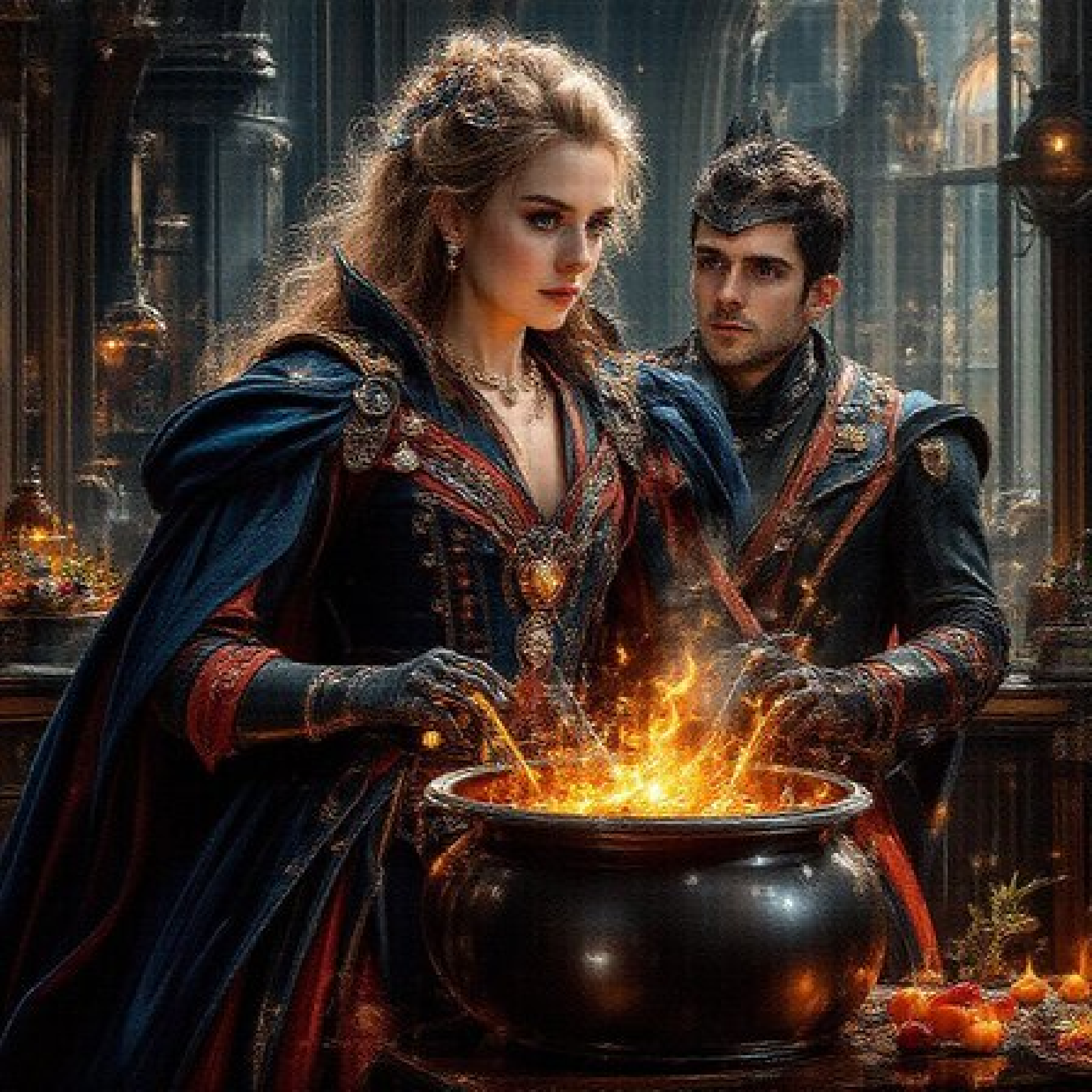}
&
\includegraphics[width=0.133\textwidth]{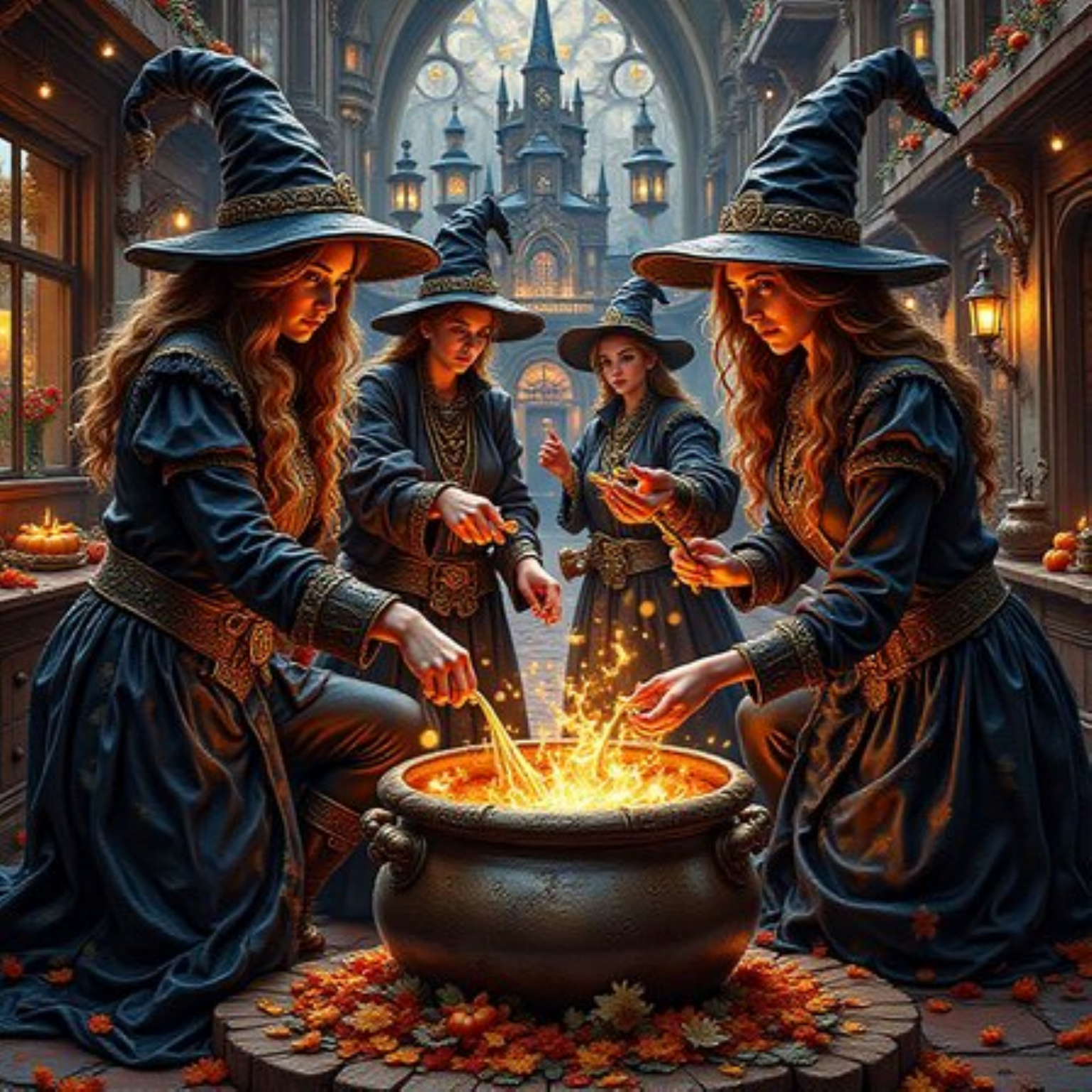}
&
\includegraphics[width=0.133\textwidth]{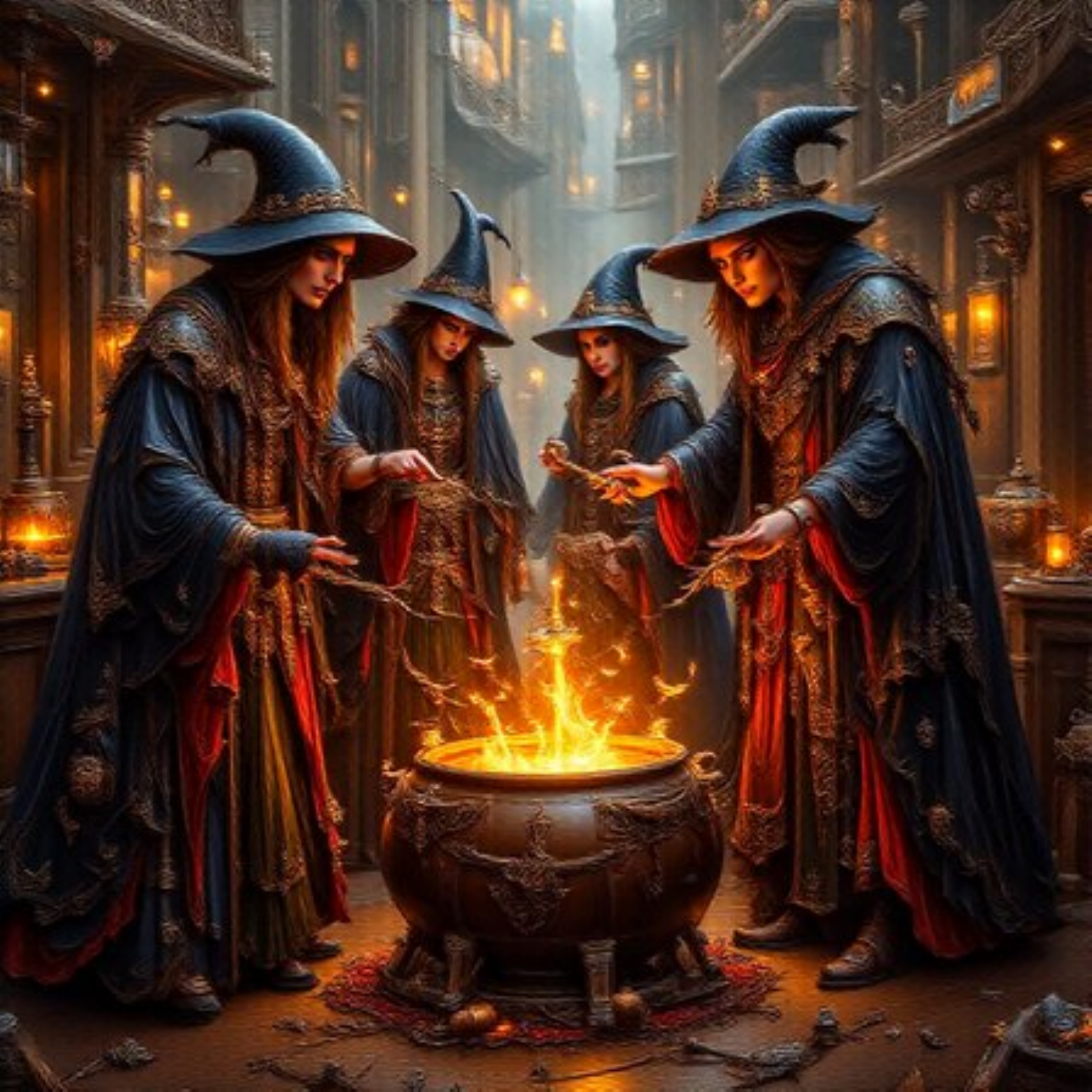}
&
\includegraphics[width=0.133\textwidth]{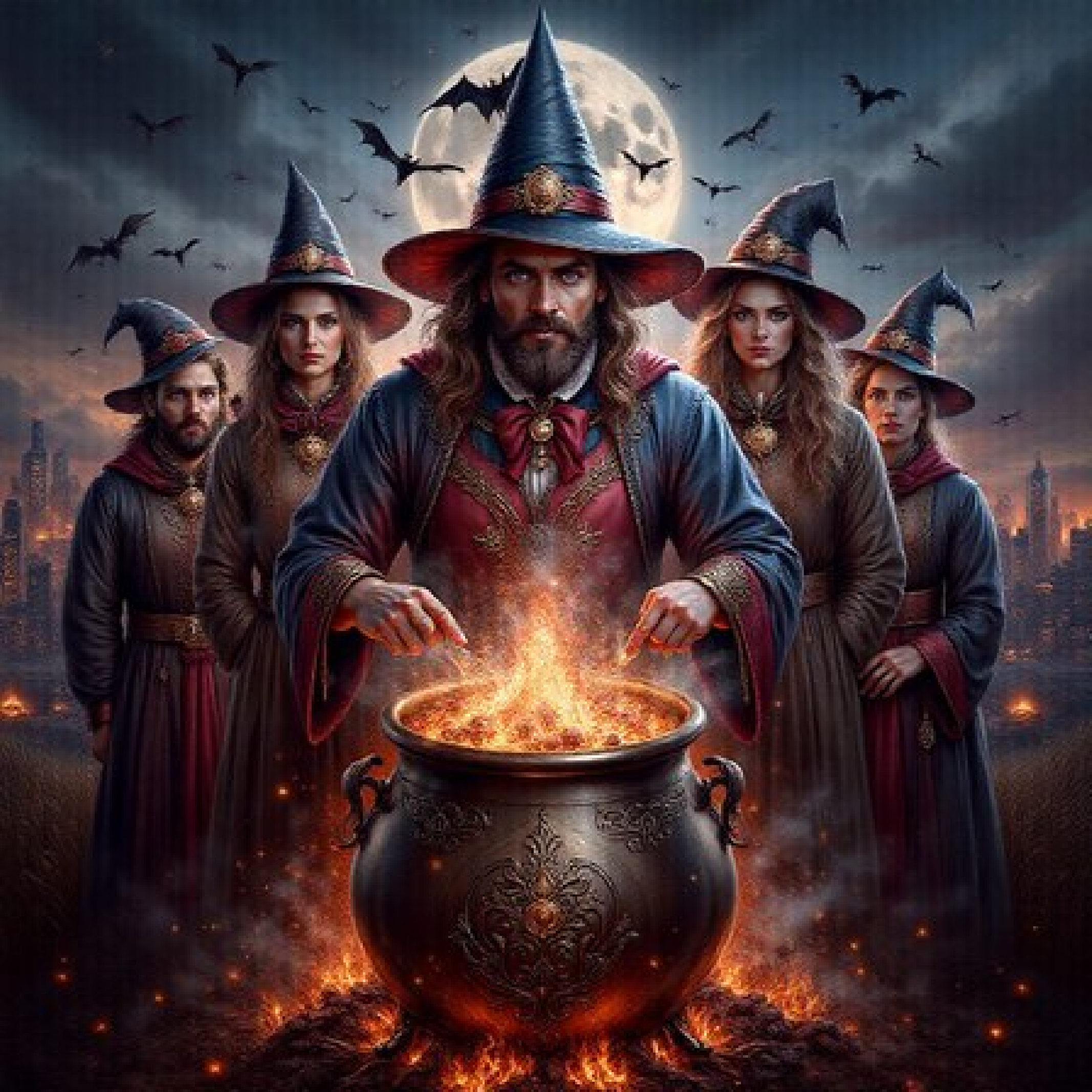}
&
\includegraphics[width=0.133\textwidth]{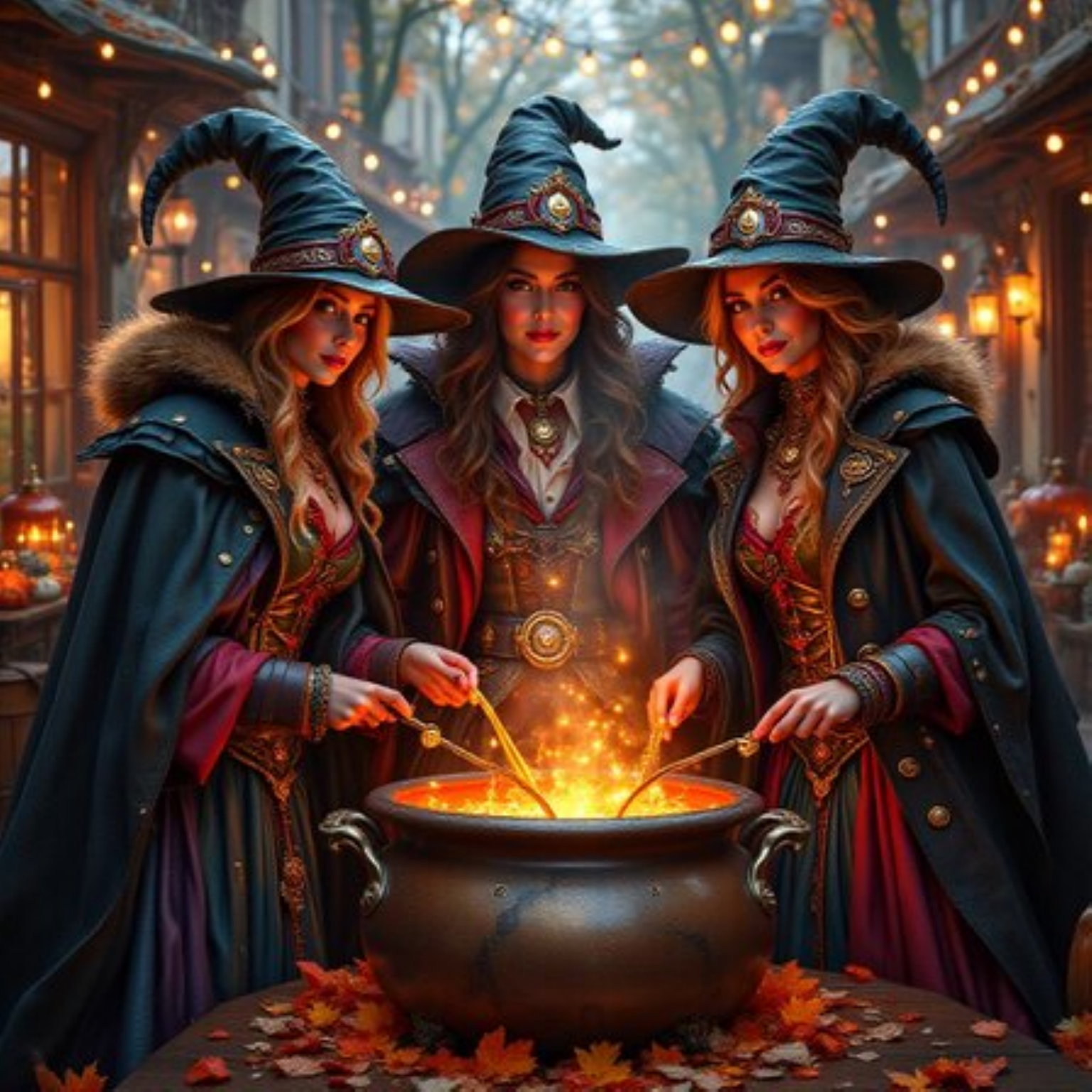} \\[3pt]

\multicolumn{7}{c}{
\scriptsize\emph{``A painting of witches brewing around a cauldron by Greg Rutkowski and Kalin Popov, trending on ArtStation.''}
}
\end{tabular}

\caption{Additional qualitative comparisons on shared prompts. $\dagger$ denotes checkpoints released by the original authors.}
\label{fig:other_results3}
\end{figure}

%% file: Figure/otherfig/otherfig4.tex
\begin{figure}[H]
\centering
\setlength{\tabcolsep}{2pt}
\renewcommand{\arraystretch}{0.9}
\footnotesize

\begin{tabular}{@{}ccccccc@{}}
{\scriptsize FLUX.1-dev}
&
{\scriptsize DanceGRPO}
&
{\scriptsize DanceGRPO\releasedmark}
&
{\scriptsize GranularGRPO}
&
{\scriptsize BranchGRPO}
&
{\scriptsize MixGRPO\releasedmark}
&
\makebox[0.133\textwidth][c]{\scriptsize \textbf{PTO (Ours)}} \\

\includegraphics[width=0.133\textwidth]{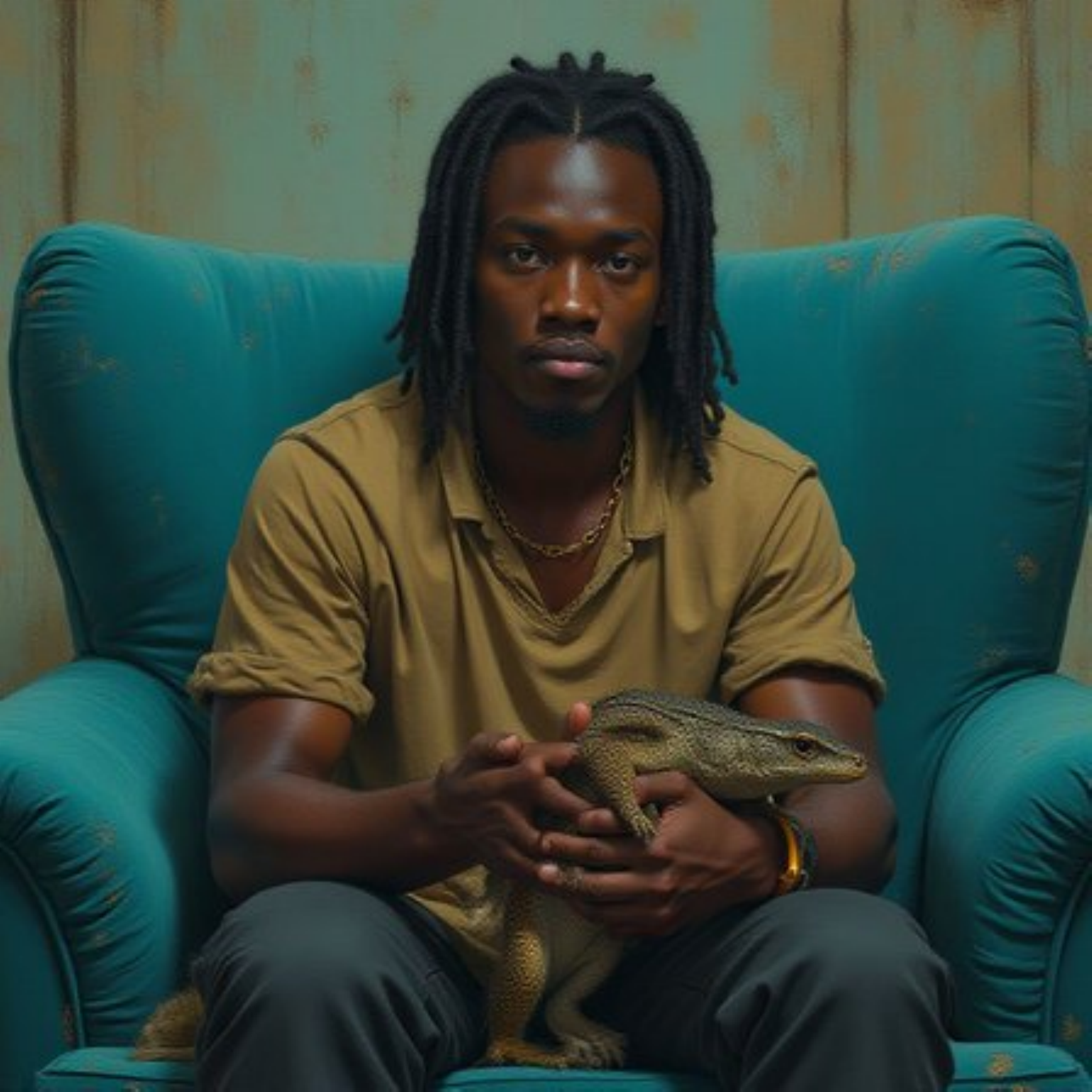}
&
\includegraphics[width=0.133\textwidth]{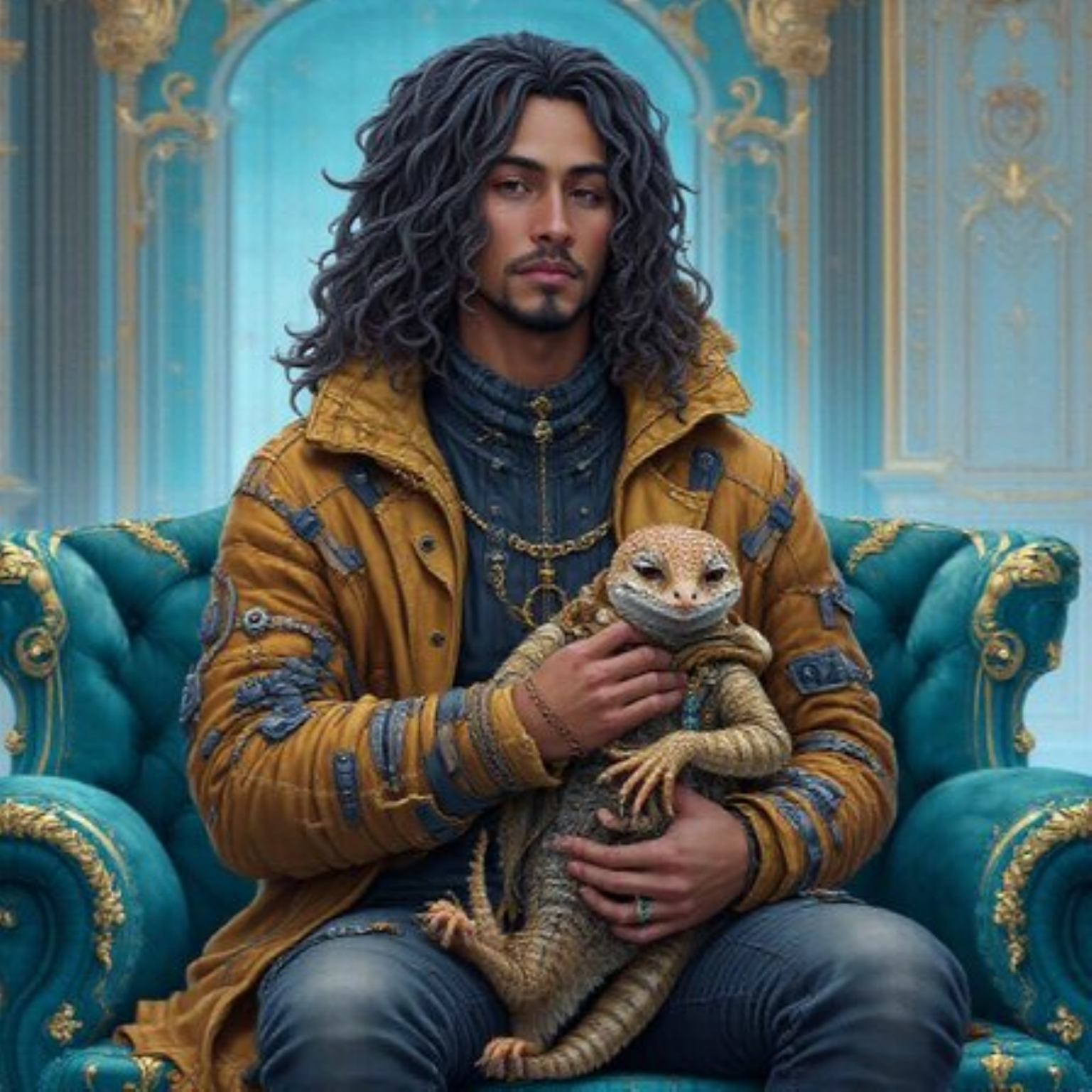}
&
\includegraphics[width=0.133\textwidth]{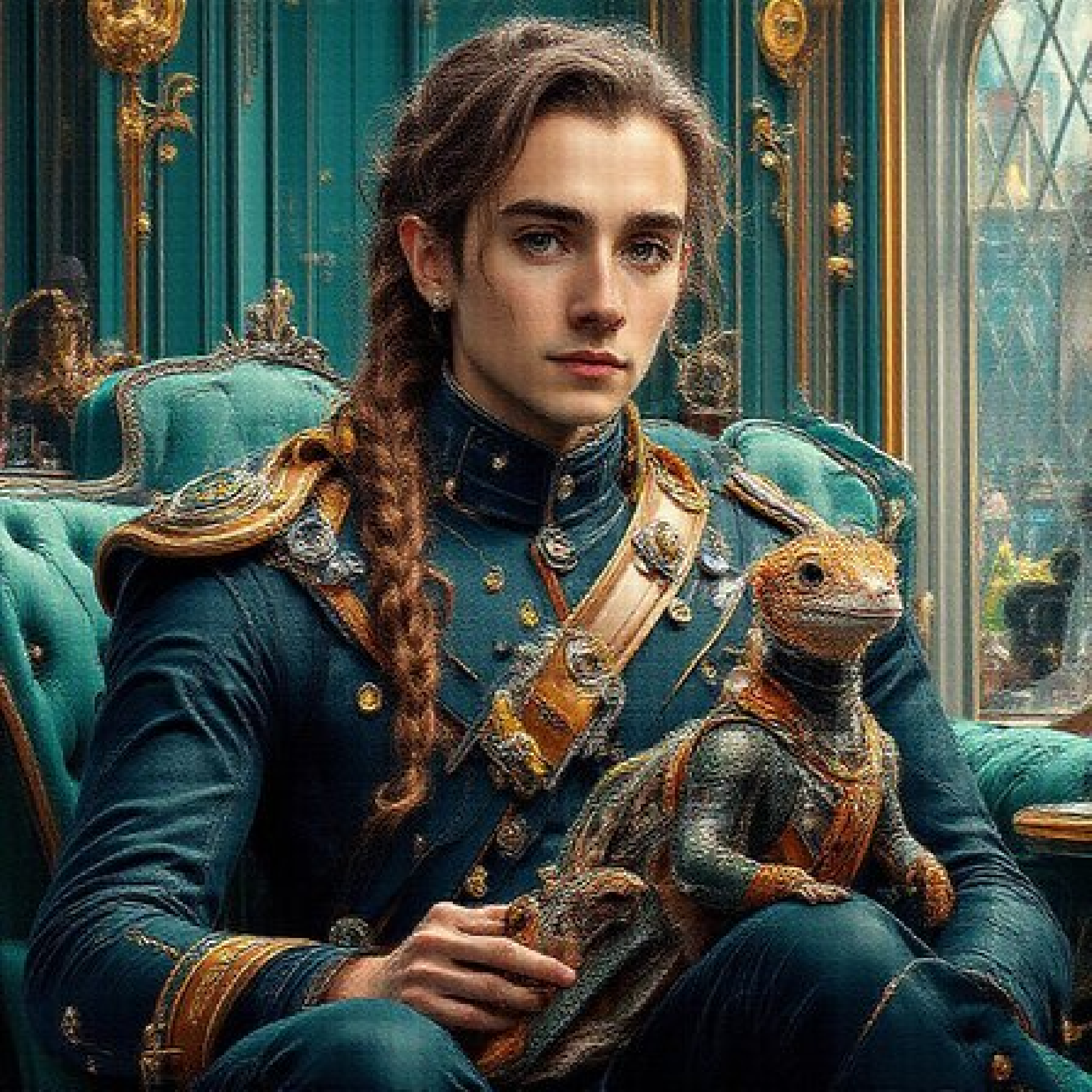}
&
\includegraphics[width=0.133\textwidth]{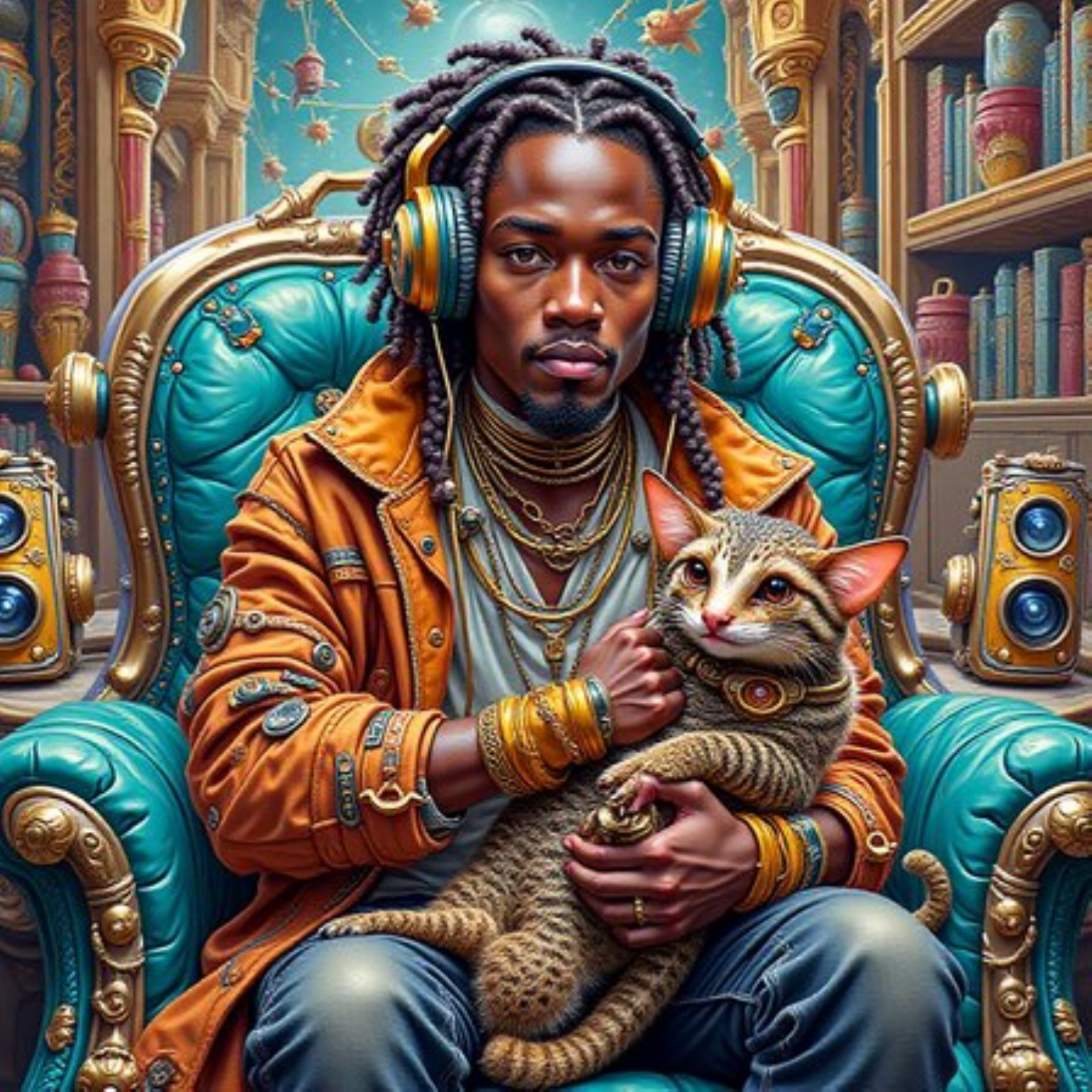}
&
\includegraphics[width=0.133\textwidth]{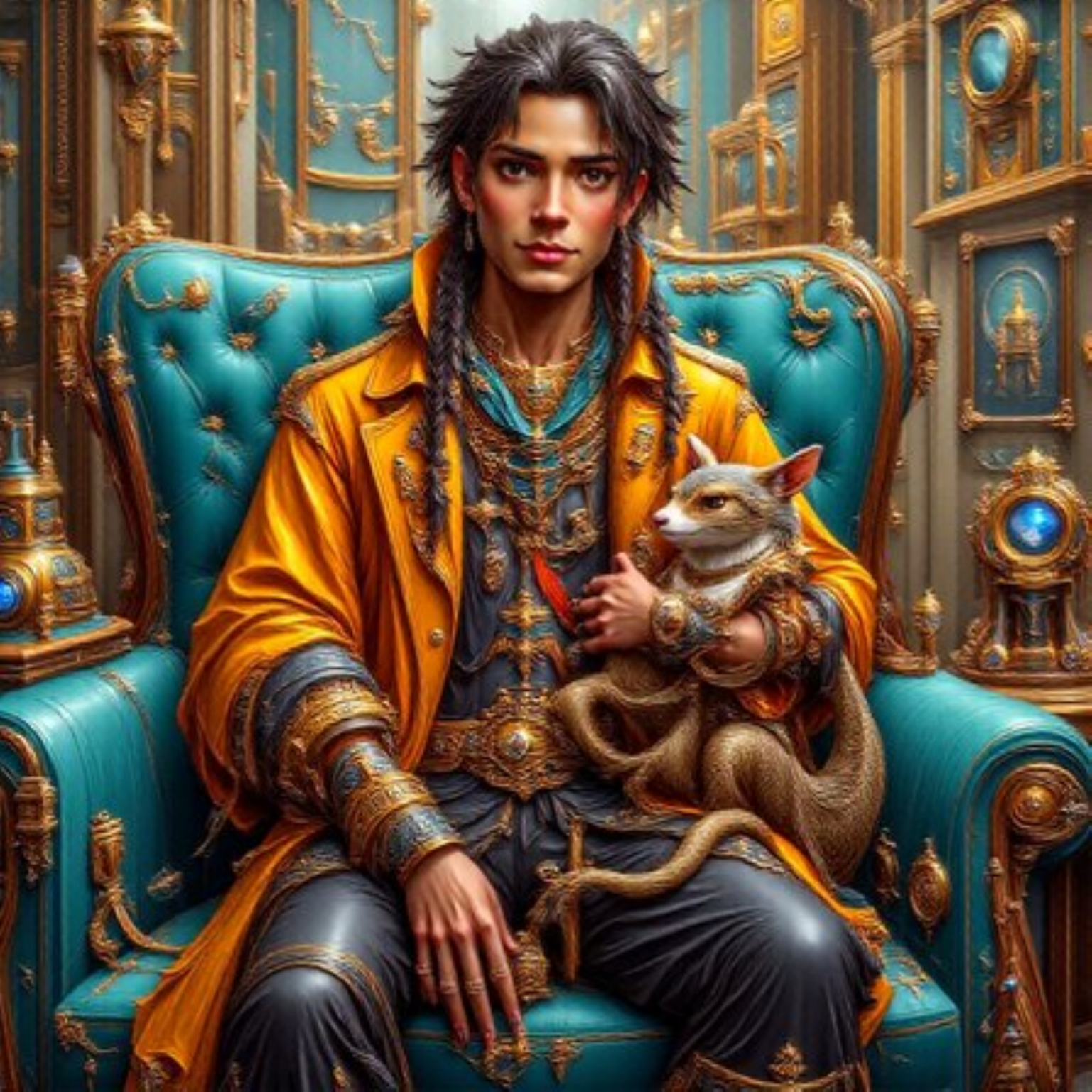}
&
\includegraphics[width=0.133\textwidth]{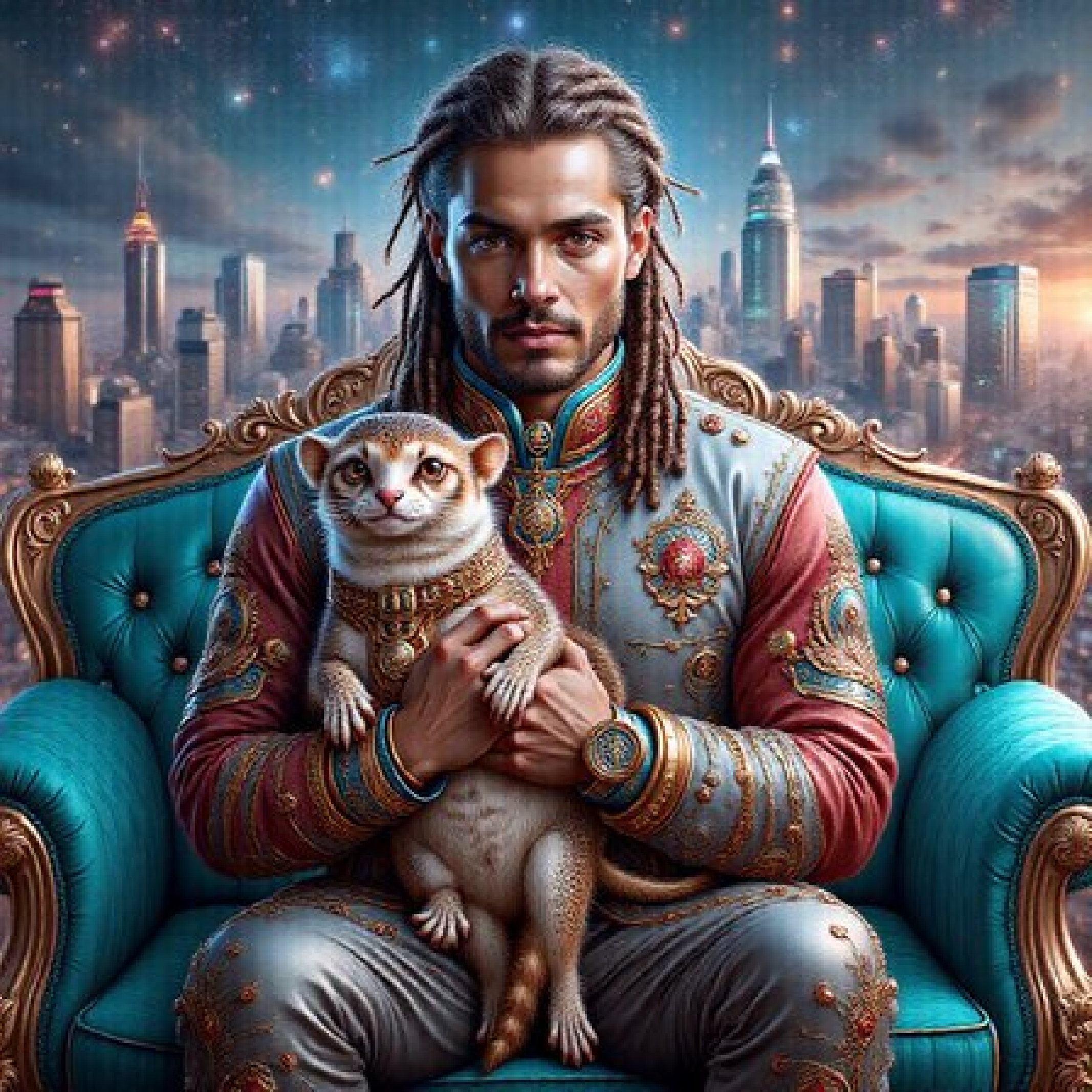}
&
\includegraphics[width=0.133\textwidth]{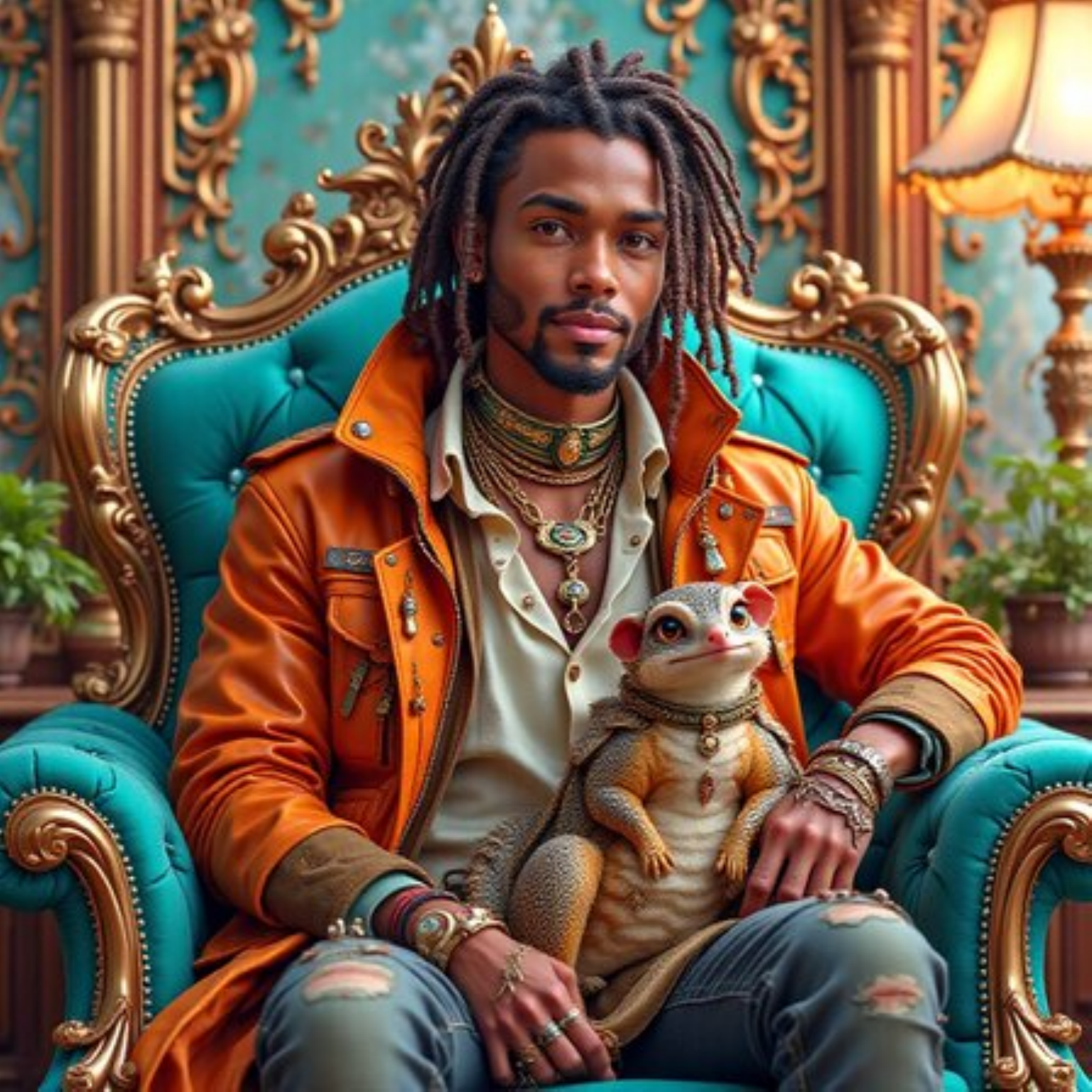} \\[3pt]

\multicolumn{7}{@{}>{\centering\arraybackslash}p{0.94\linewidth}@{}}{
\scriptsize\emph{``A young man with braids holds a pet mongoose while seated on a turquoise velvet sofa in a science-fiction-inspired digital painting.''}
} \\[15pt]

\includegraphics[width=0.133\textwidth]{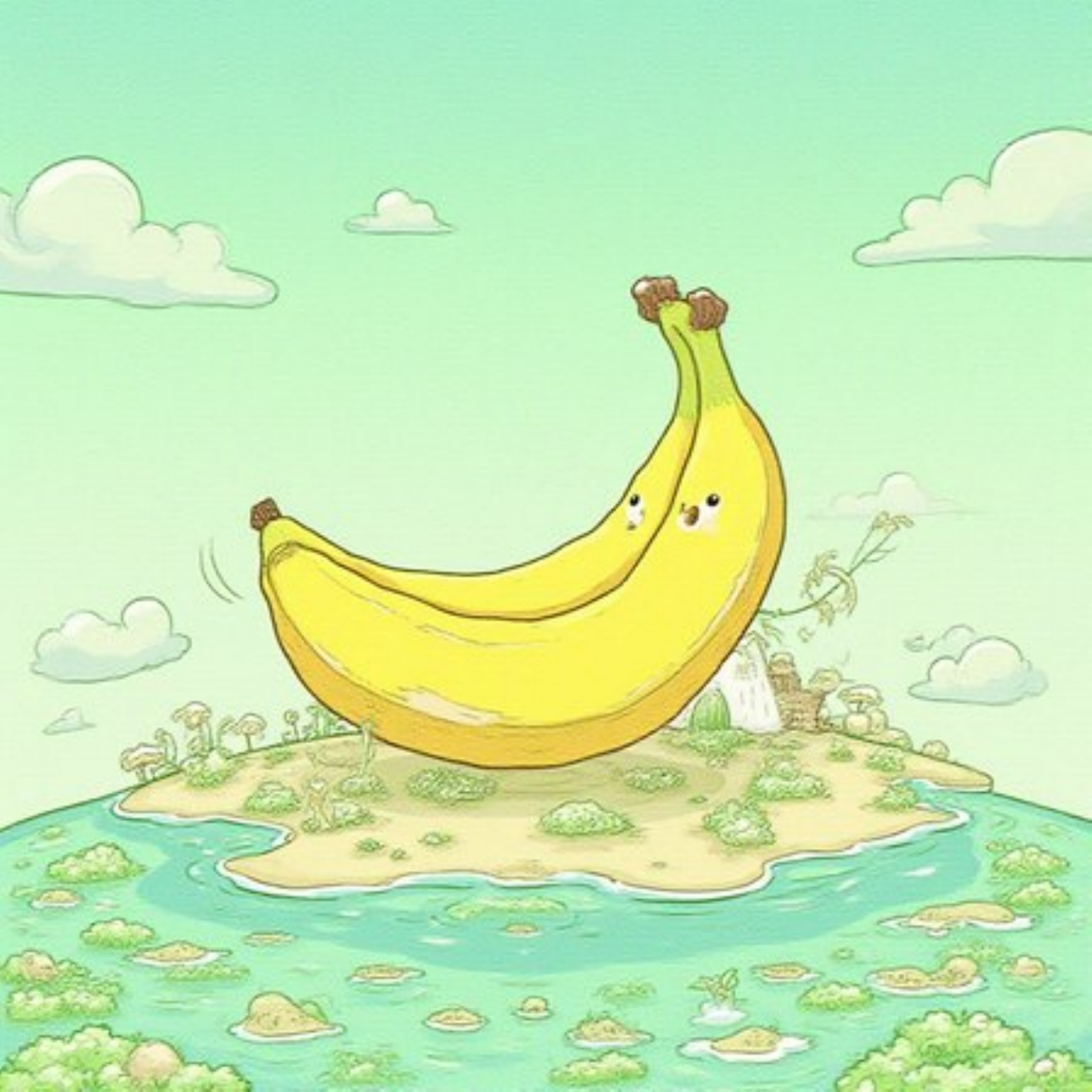}
&
\includegraphics[width=0.133\textwidth]{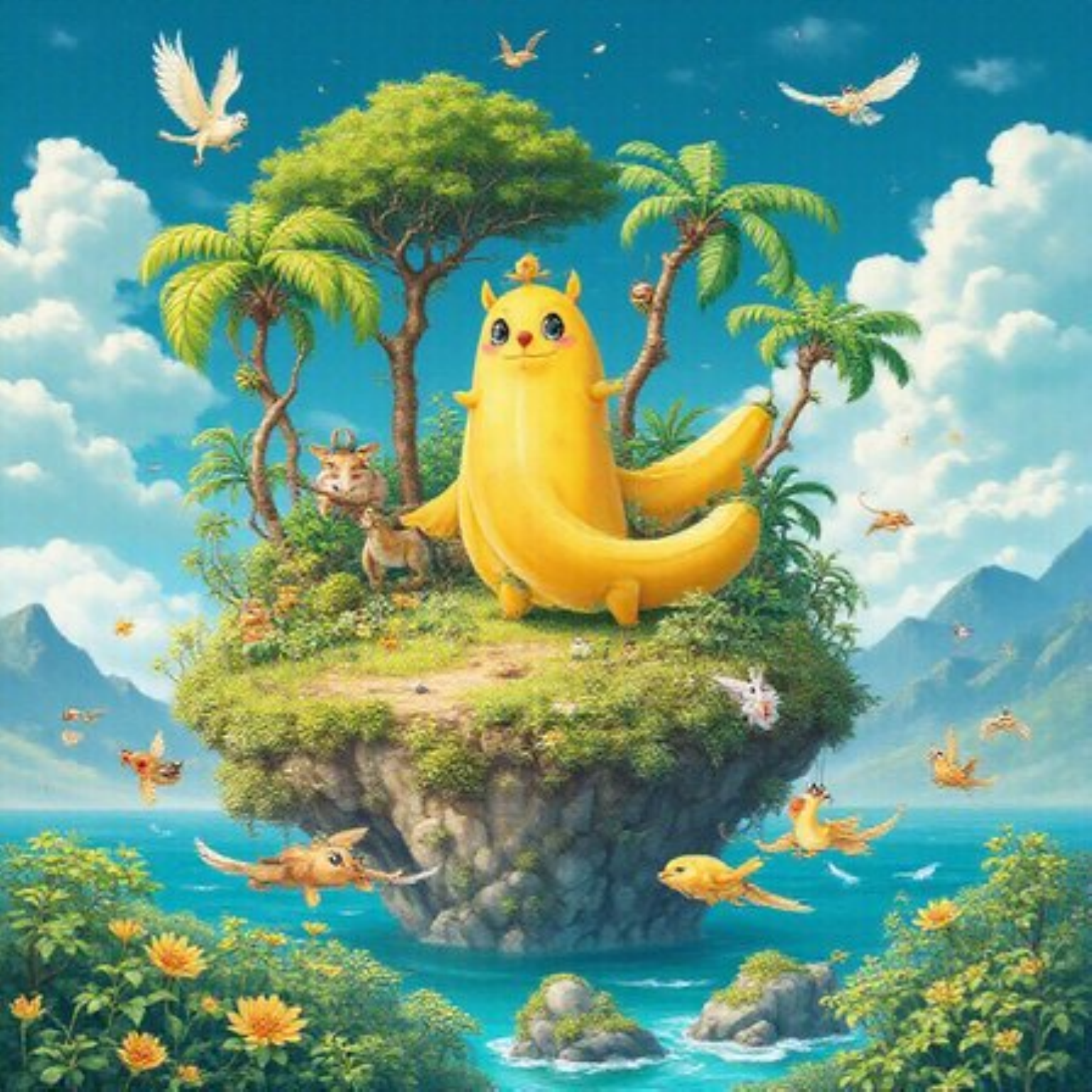}
&
\includegraphics[width=0.133\textwidth]{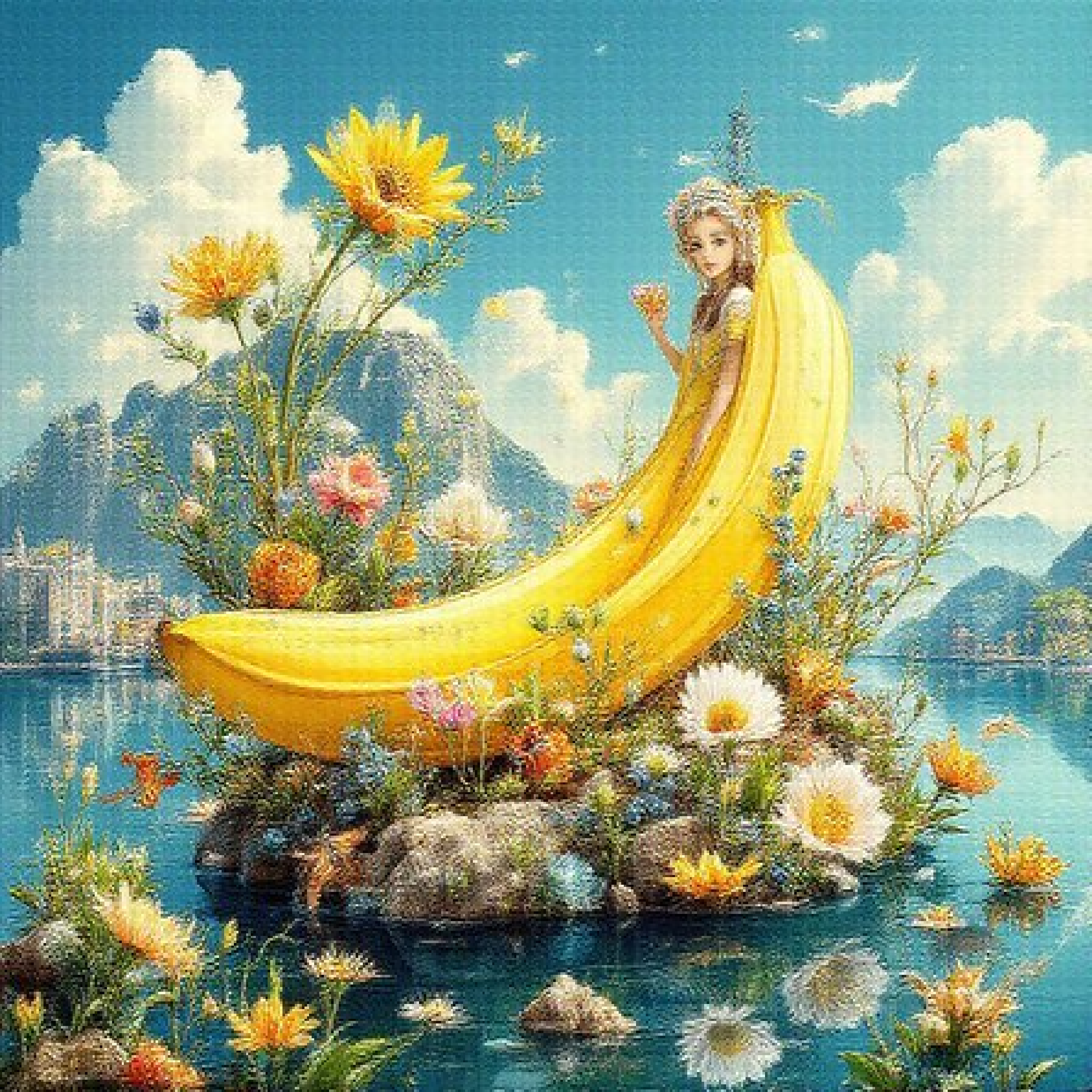}
&
\includegraphics[width=0.133\textwidth]{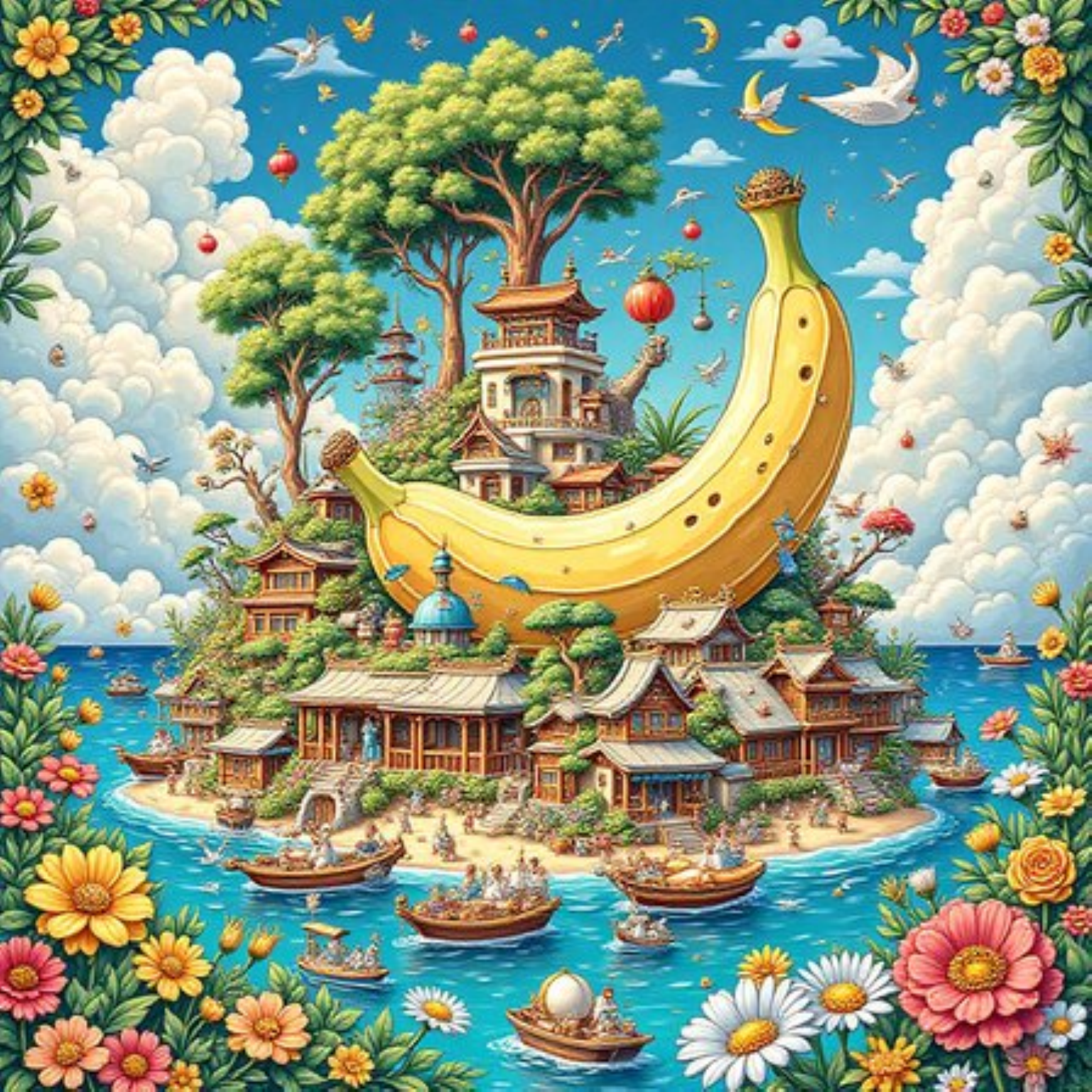}
&
\includegraphics[width=0.133\textwidth]{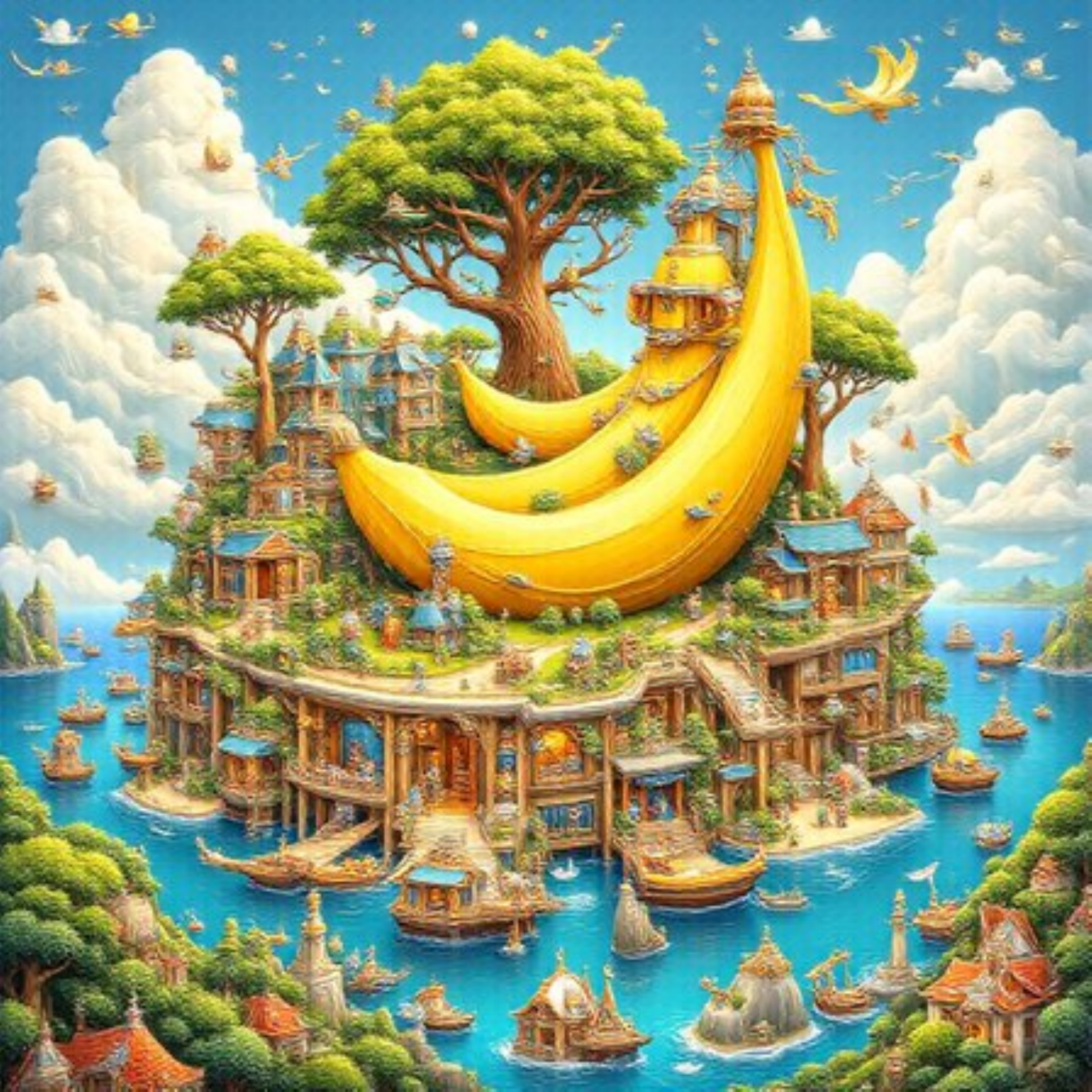}
&
\includegraphics[width=0.133\textwidth]{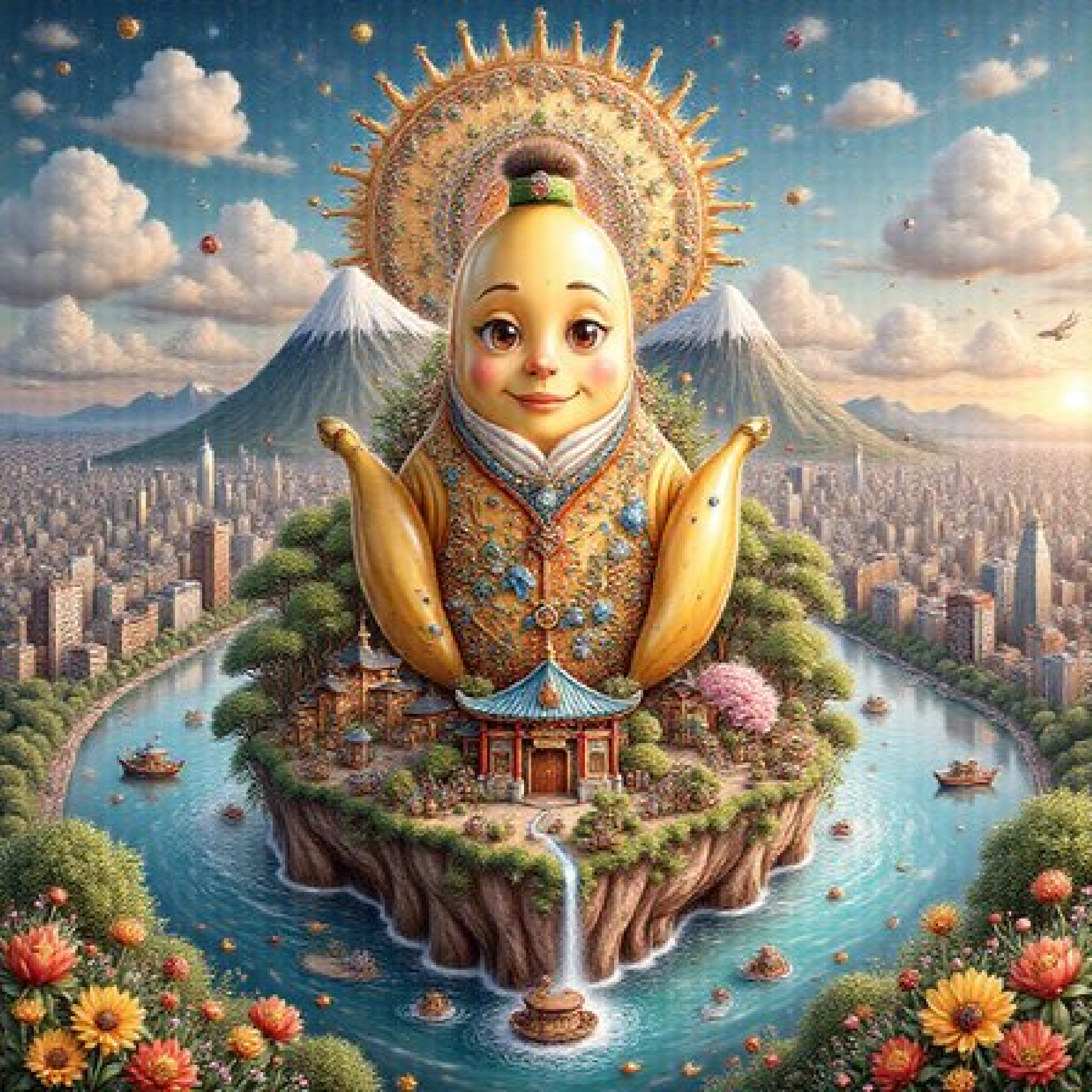}
&
\includegraphics[width=0.133\textwidth]{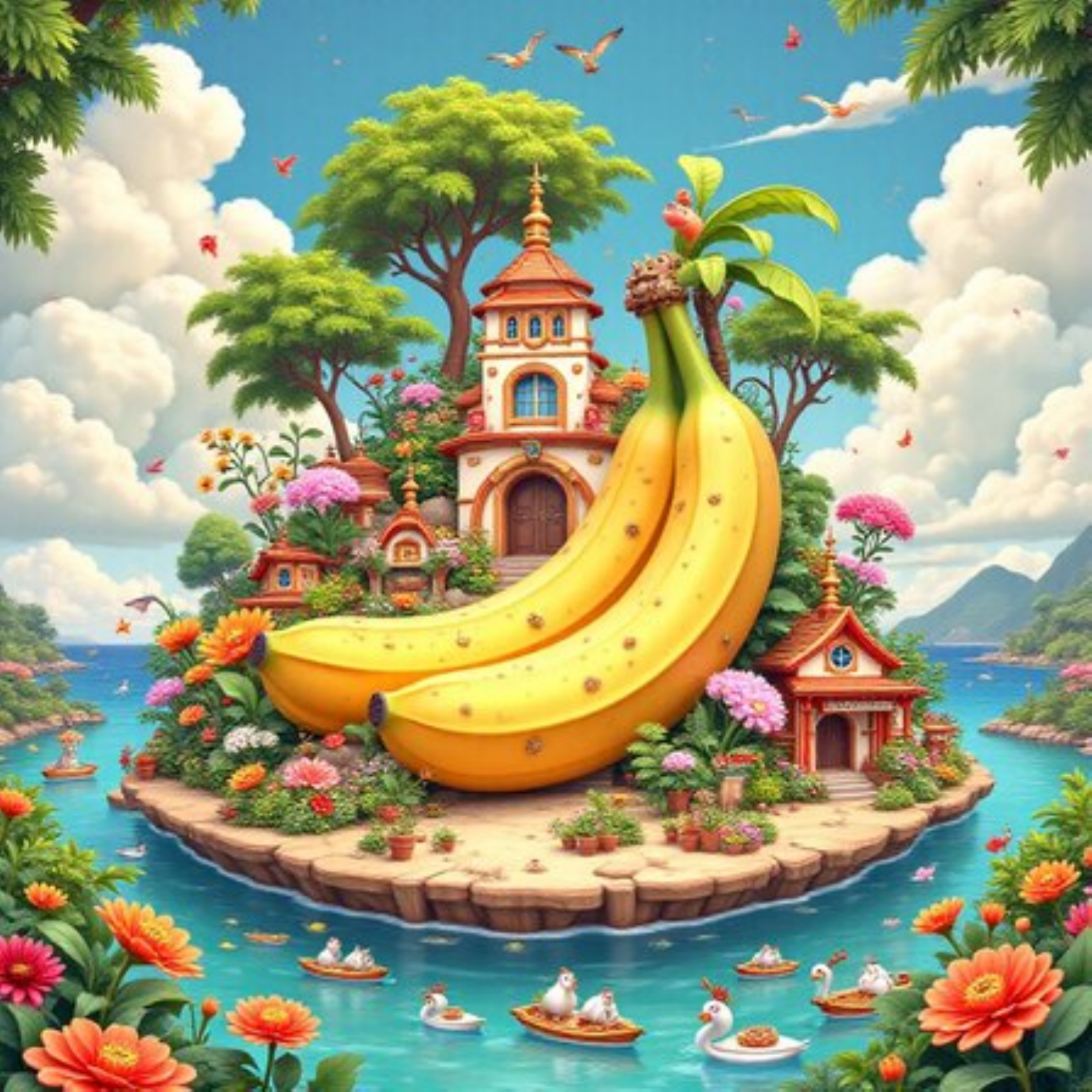} \\[3pt]

\multicolumn{7}{@{}>{\centering\arraybackslash}p{0.94\linewidth}@{}}{
\scriptsize\emph{``One of Asher Durand's Studio Ghibli-inspired pieces features a banana on an island surrounded by intricate artwork.''}
} \\[15pt]

\includegraphics[width=0.133\textwidth]{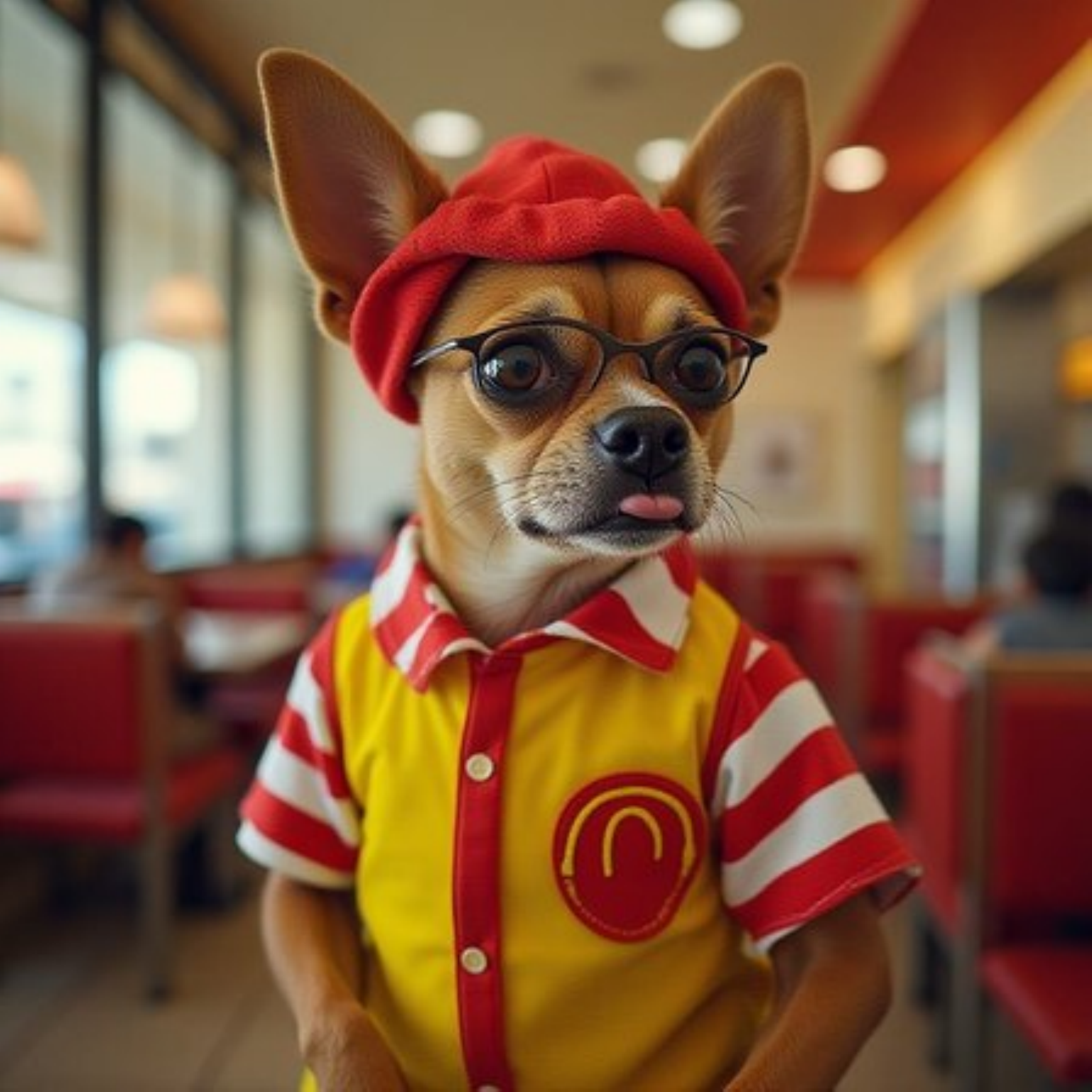}
&
\includegraphics[width=0.133\textwidth]{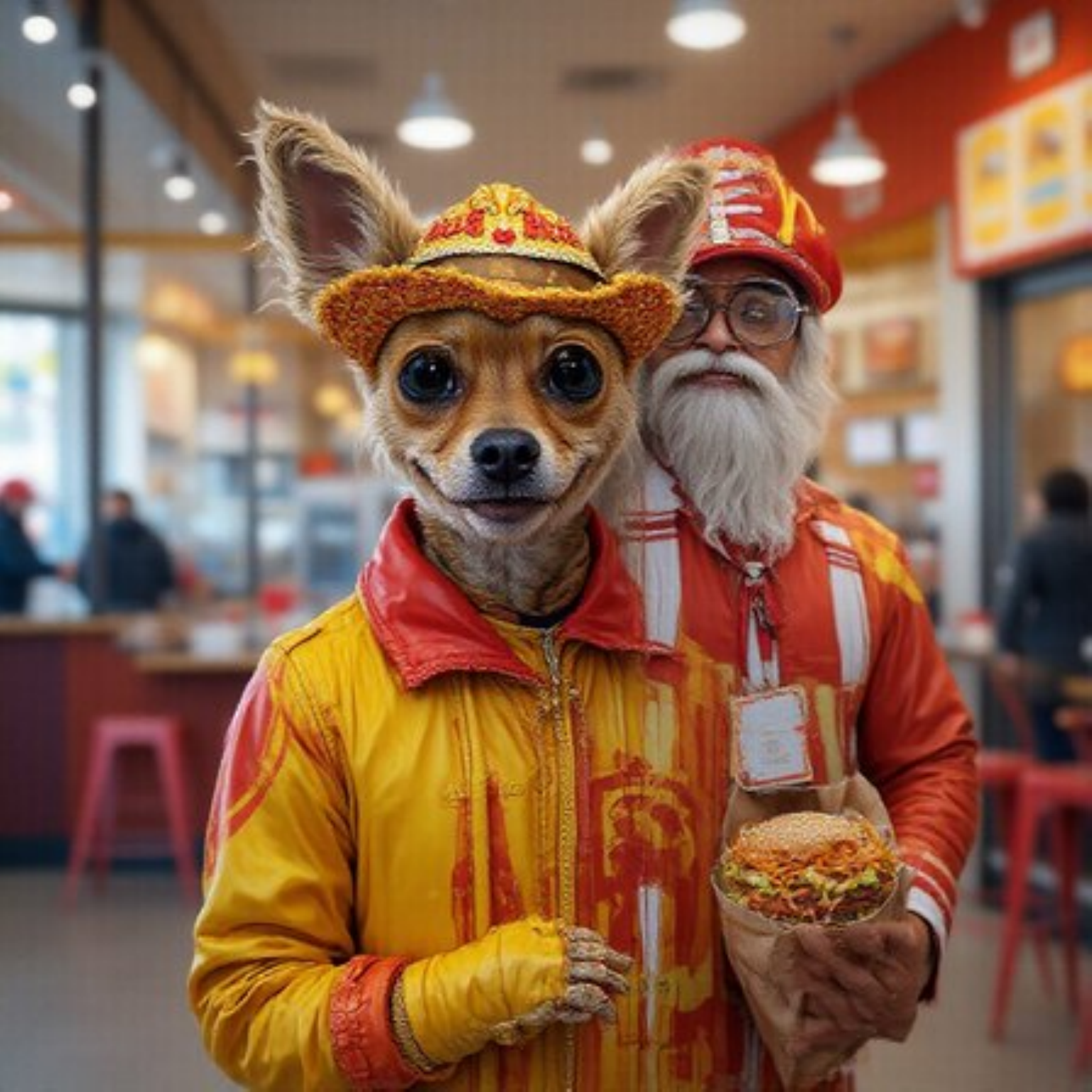}
&
\includegraphics[width=0.133\textwidth]{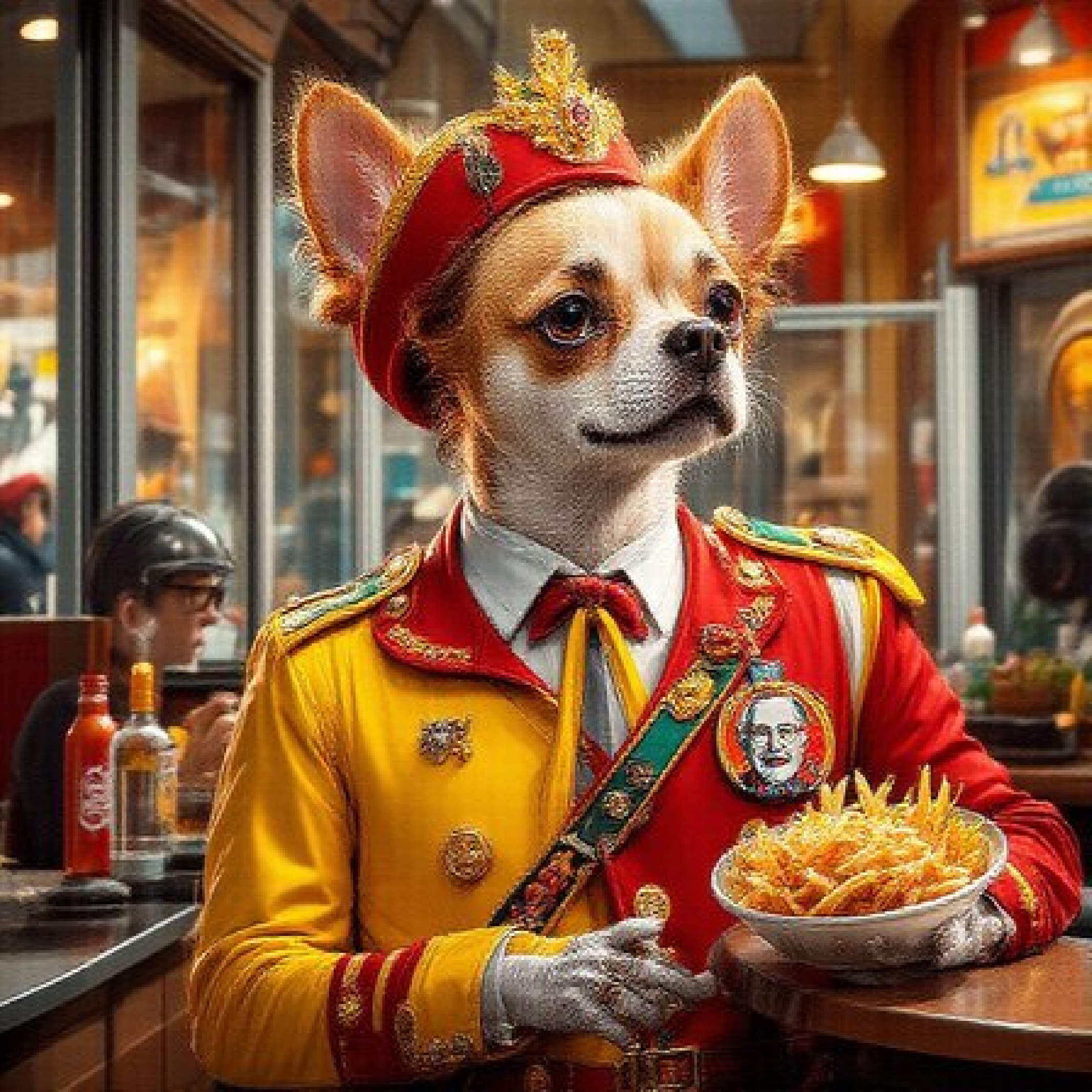}
&
\includegraphics[width=0.133\textwidth]{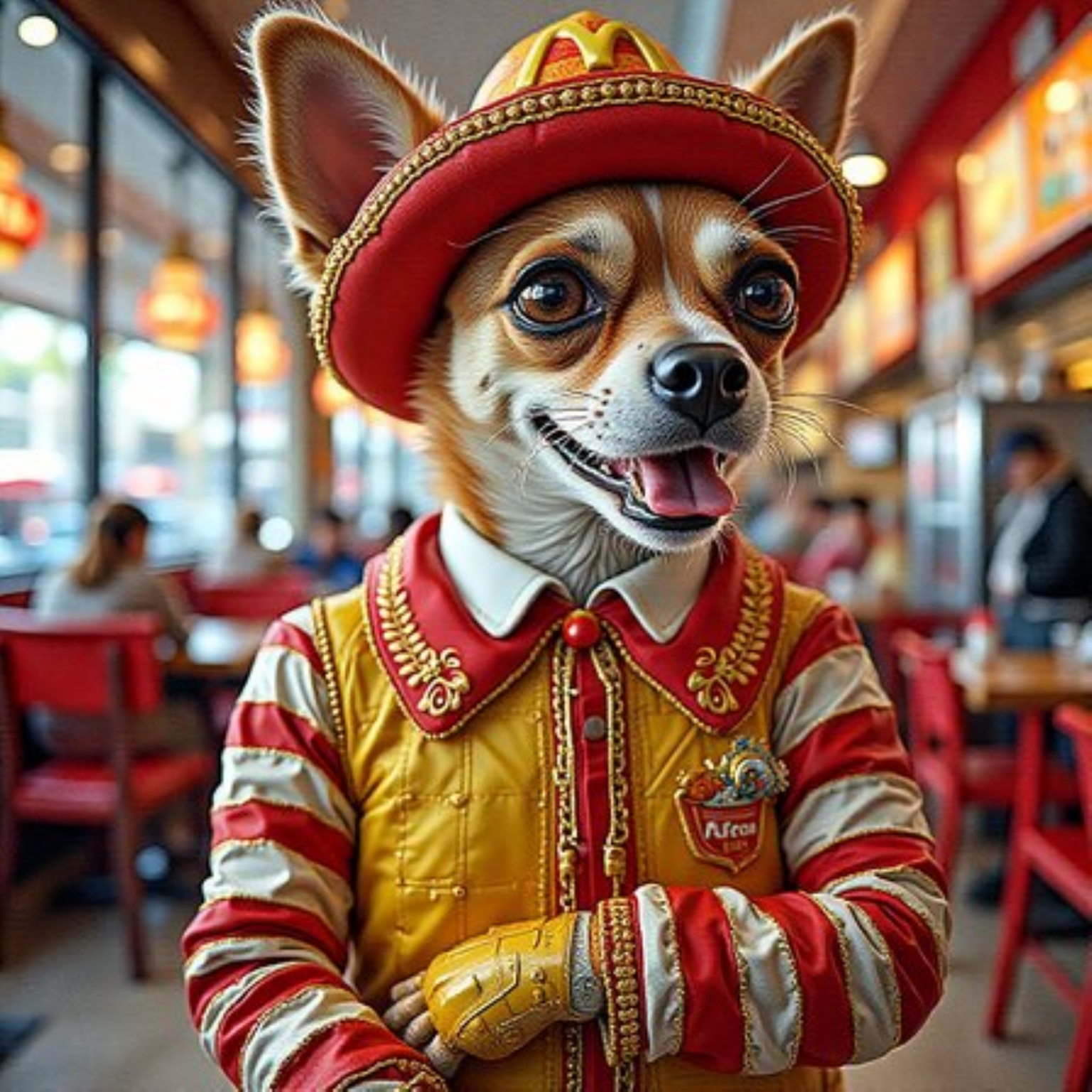}
&
\includegraphics[width=0.133\textwidth]{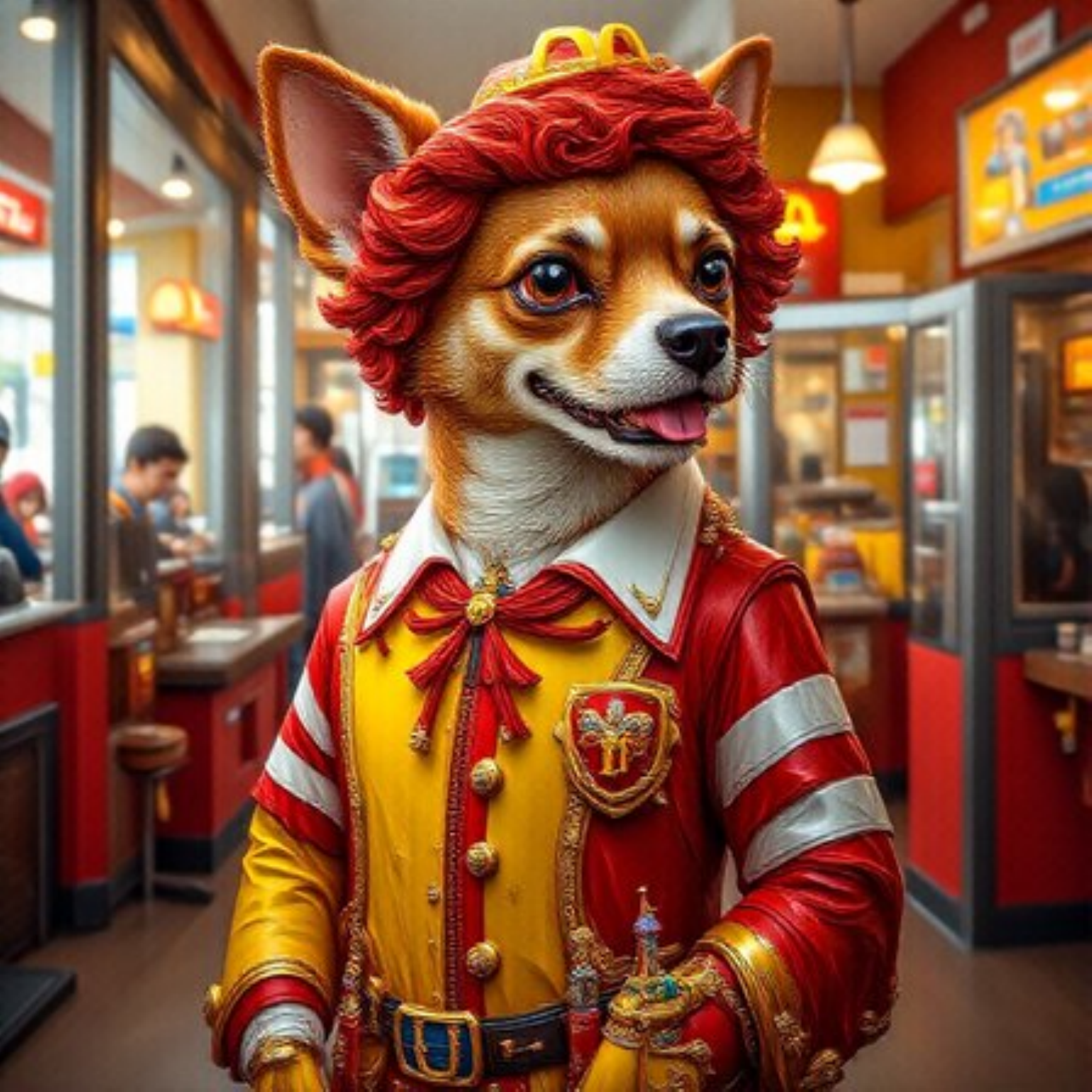}
&
\includegraphics[width=0.133\textwidth]{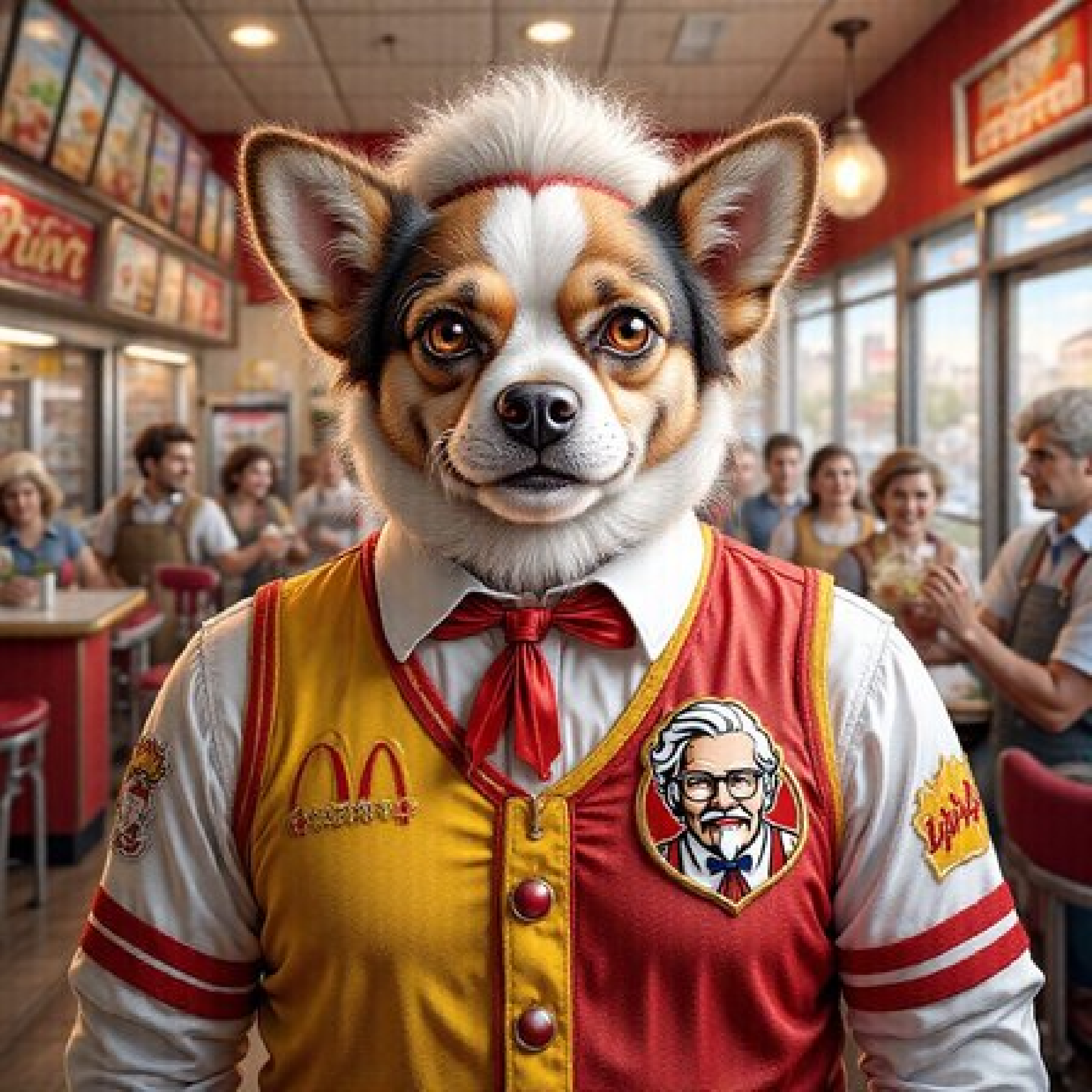}
&
\includegraphics[width=0.133\textwidth]{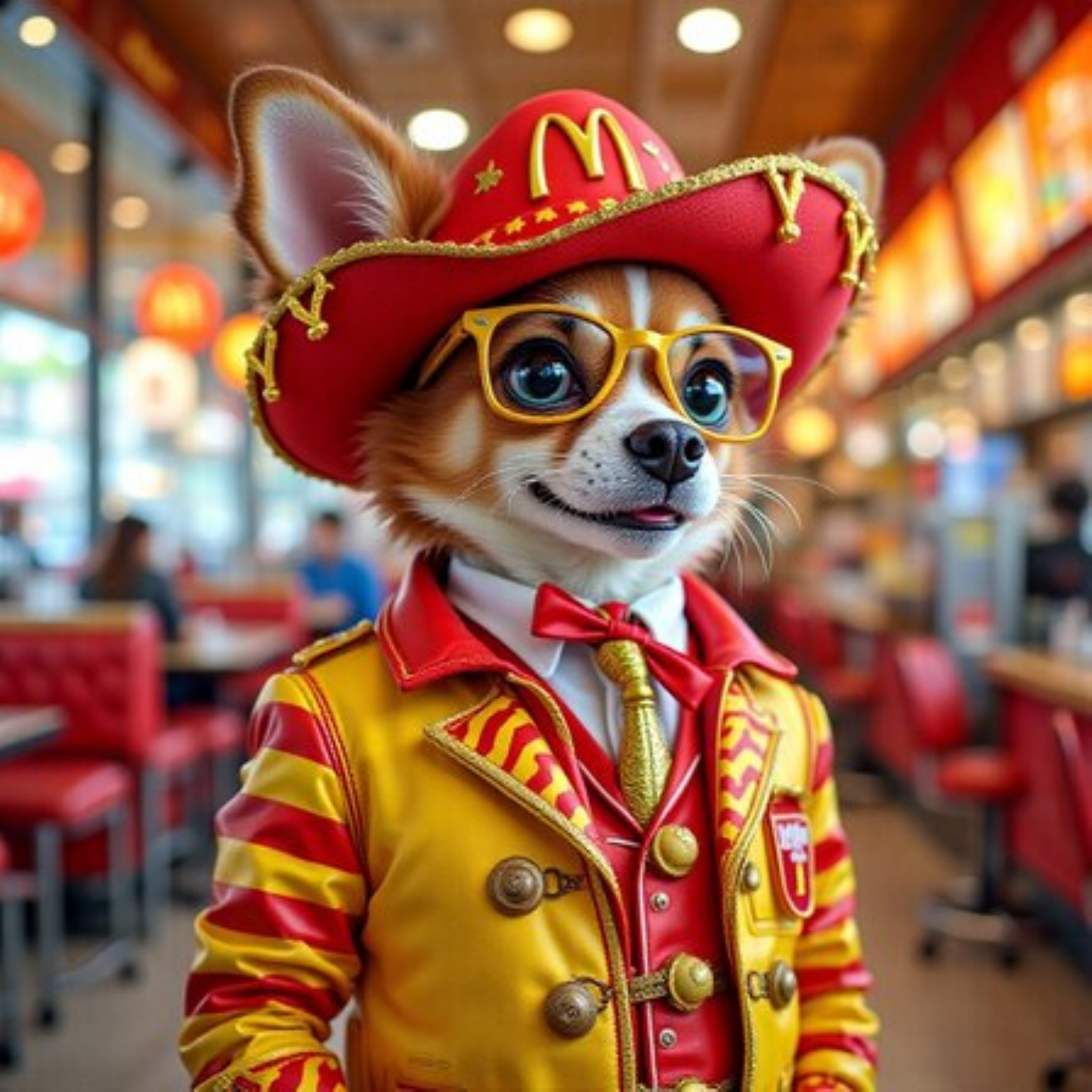} \\[3pt]

\multicolumn{7}{@{}>{\centering\arraybackslash}p{0.94\linewidth}@{}}{
\scriptsize\emph{``A person resembling a mix of a Mexican chihuahua, Ronald McDonald, and Colonel Sanders is inside a fast-food restaurant.''}
} \\[15pt]

\includegraphics[width=0.133\textwidth]{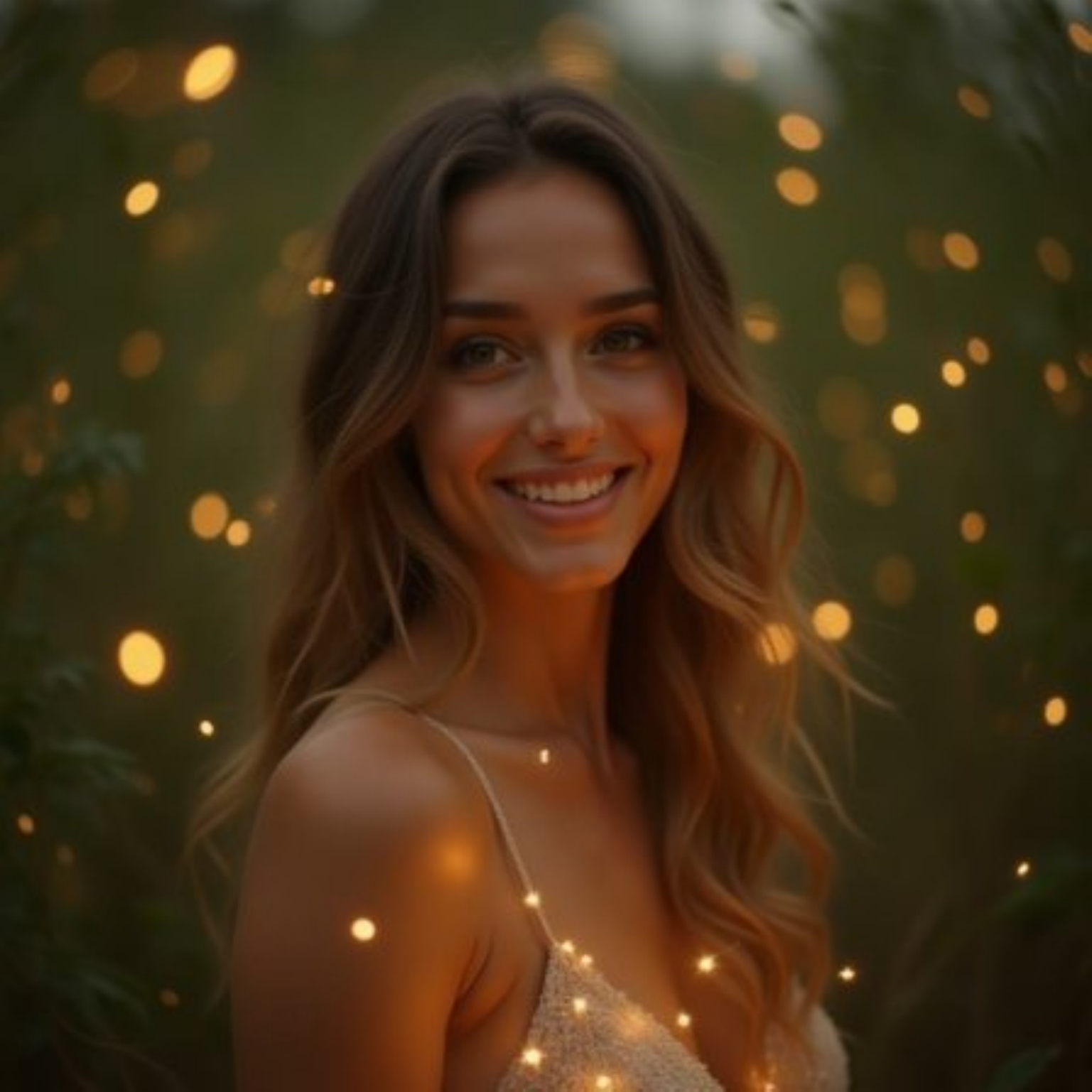}
&
\includegraphics[width=0.133\textwidth]{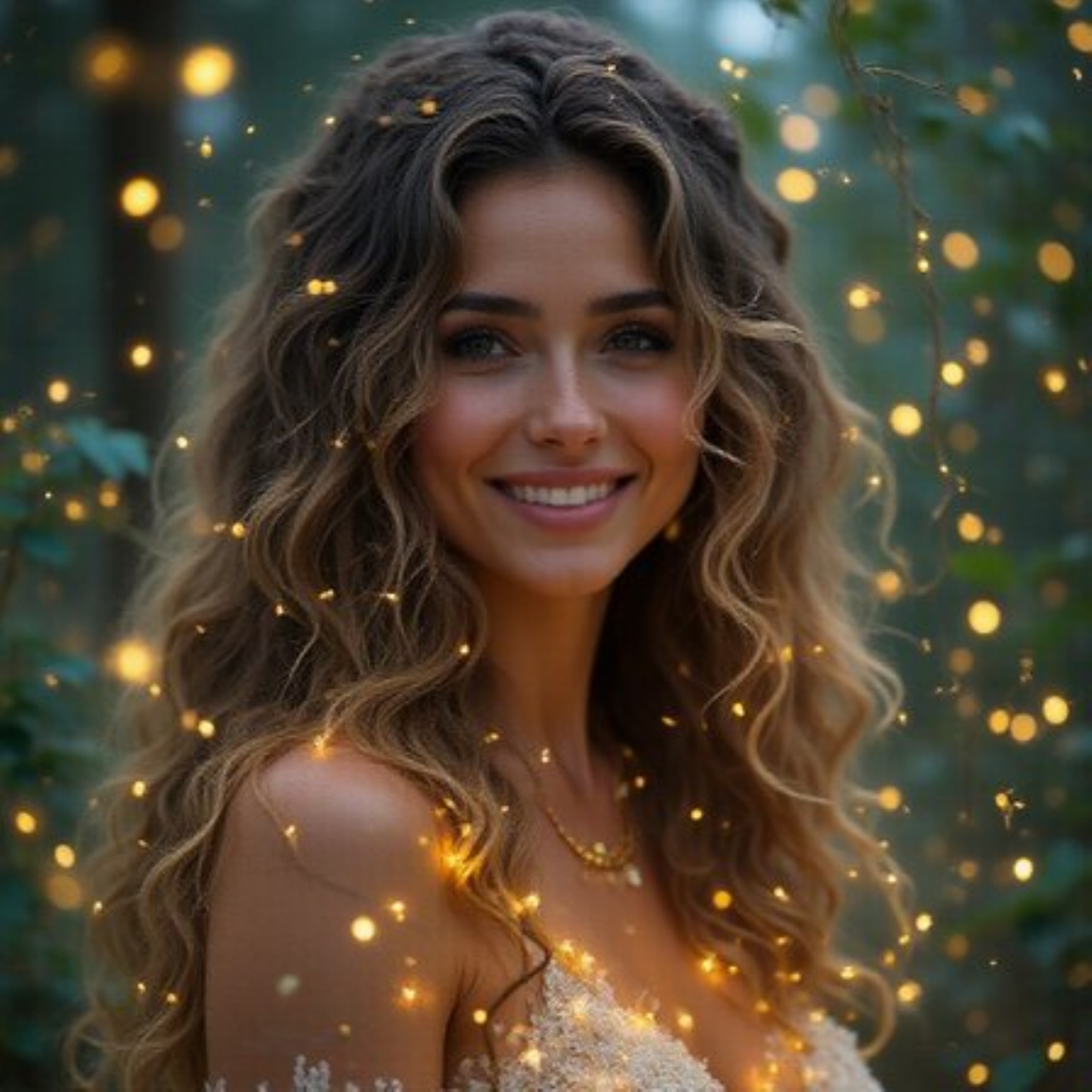}
&
\includegraphics[width=0.133\textwidth]{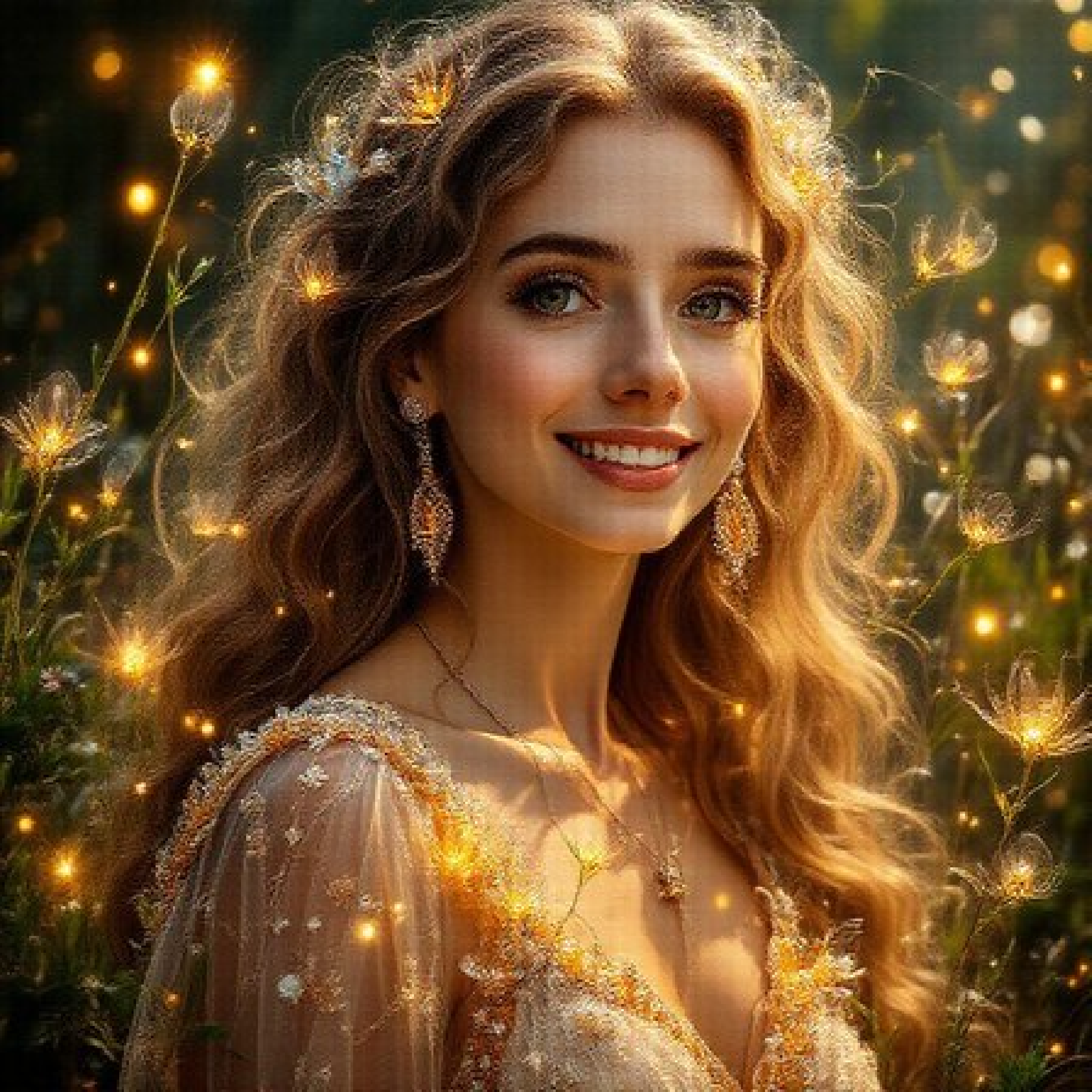}
&
\includegraphics[width=0.133\textwidth]{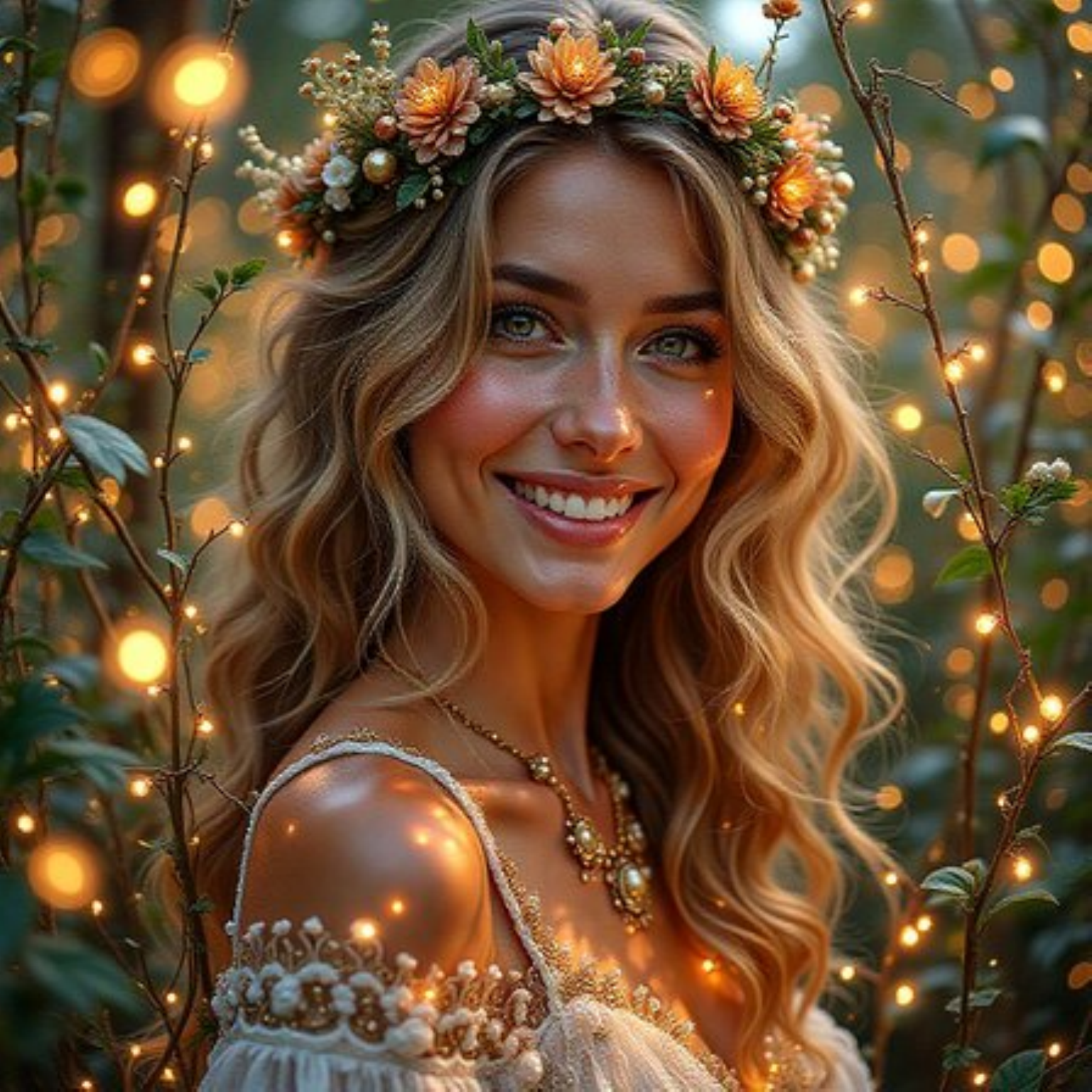}
&
\includegraphics[width=0.133\textwidth]{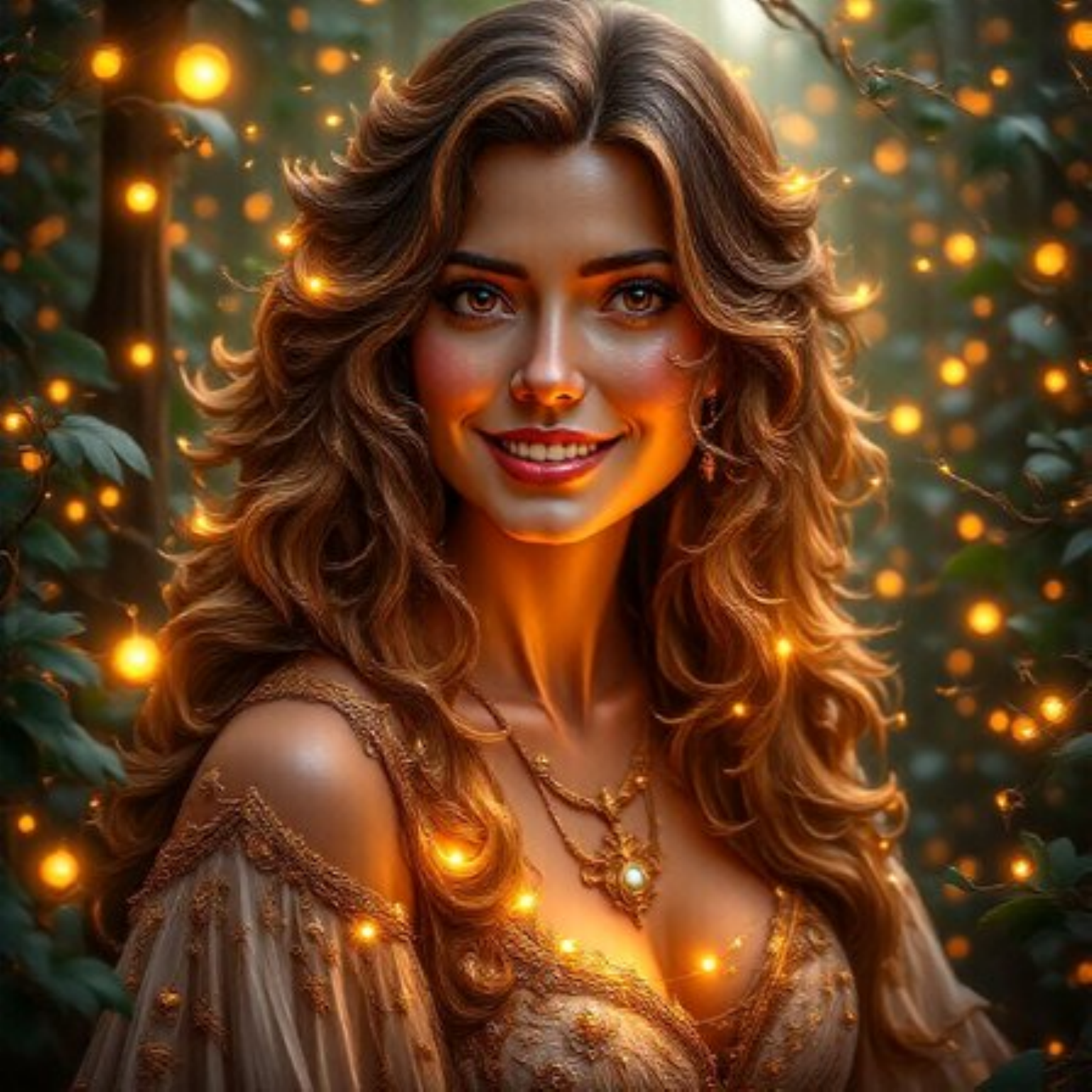}
&
\includegraphics[width=0.133\textwidth]{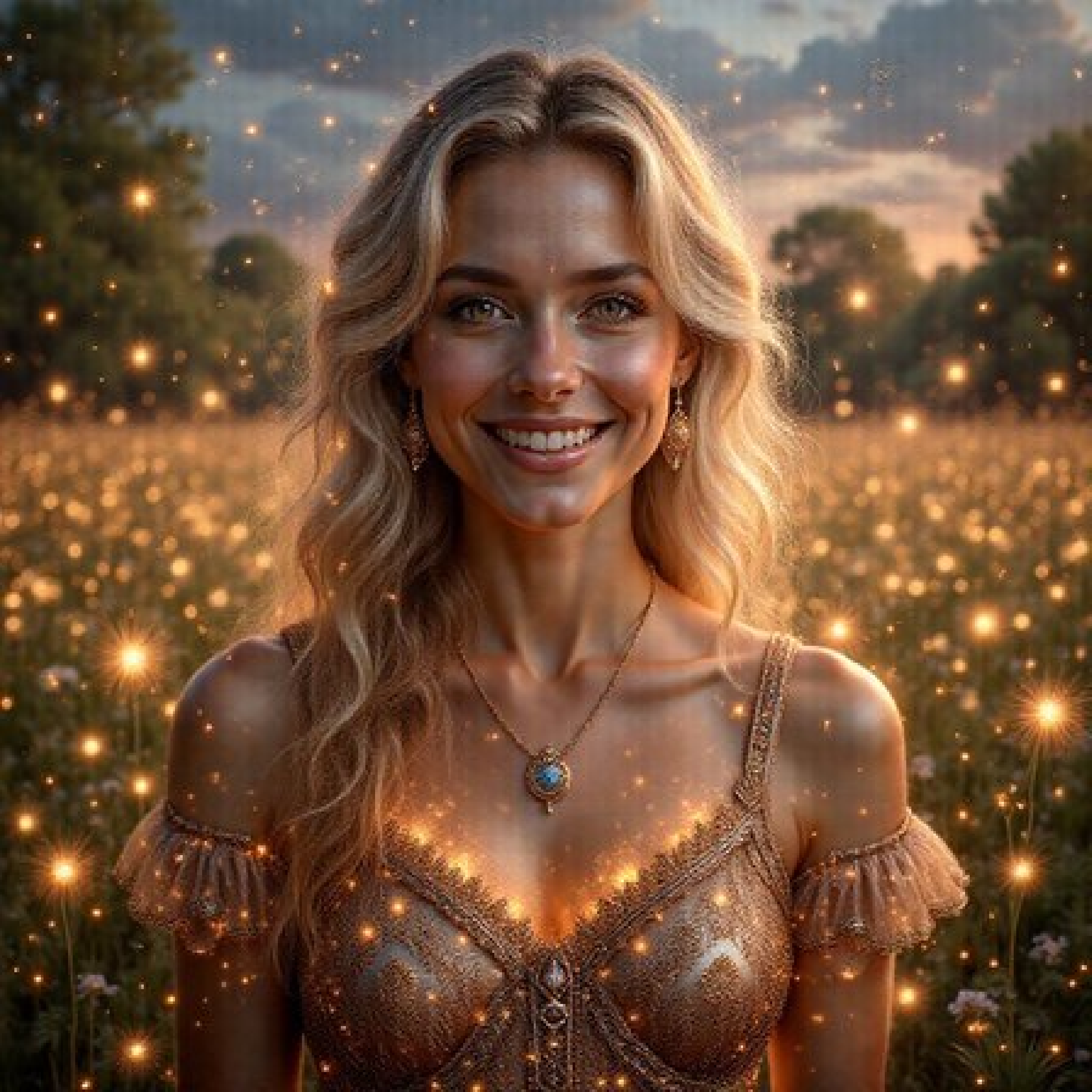}
&
\includegraphics[width=0.133\textwidth]{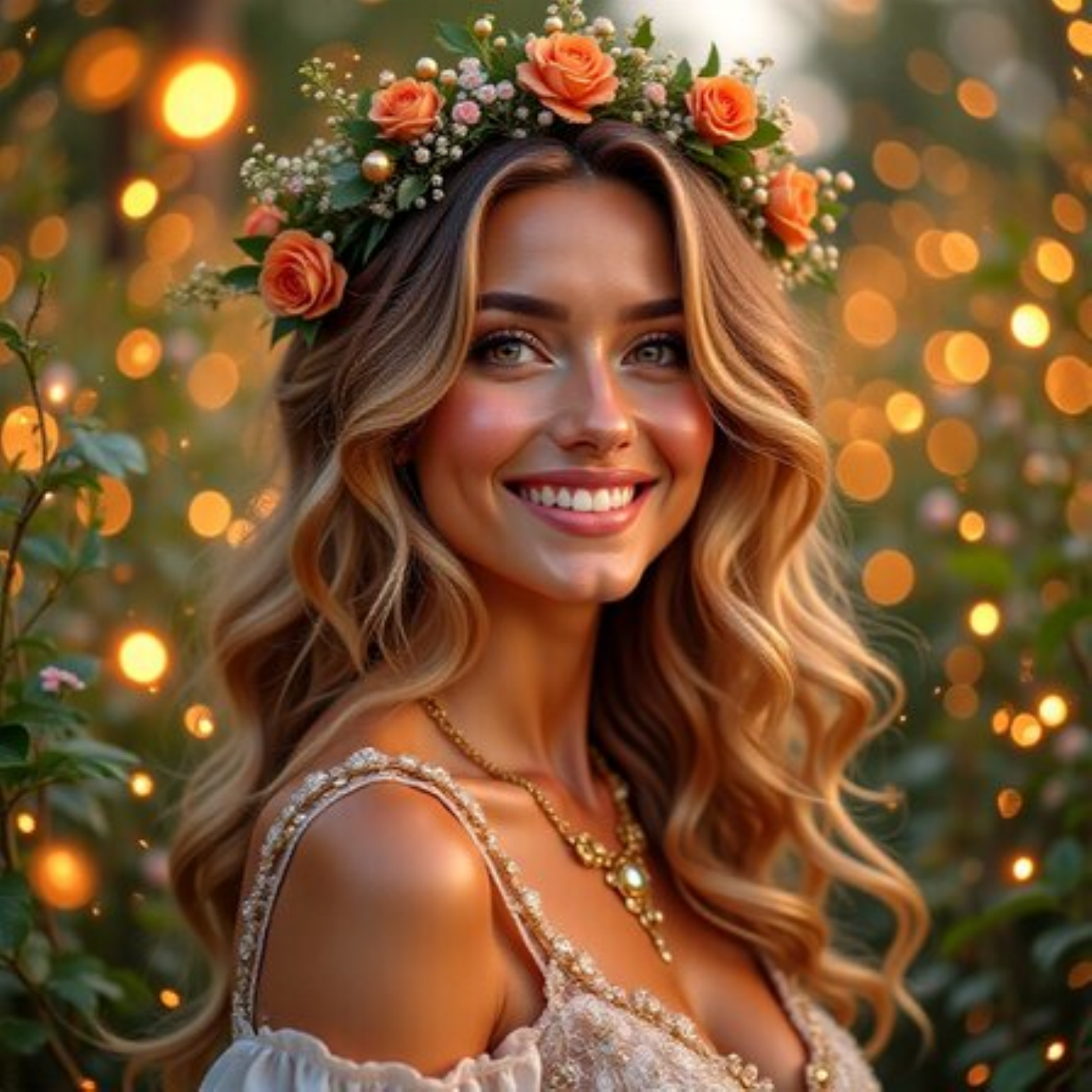} \\[3pt]

\multicolumn{7}{@{}>{\centering\arraybackslash}p{0.94\linewidth}@{}}{
\scriptsize\emph{``A lovely woman with a serene smile in a natural setting, surrounded by golden firefly lights and wearing a detailed dress.''}
} \\[15pt]

\includegraphics[width=0.133\textwidth]{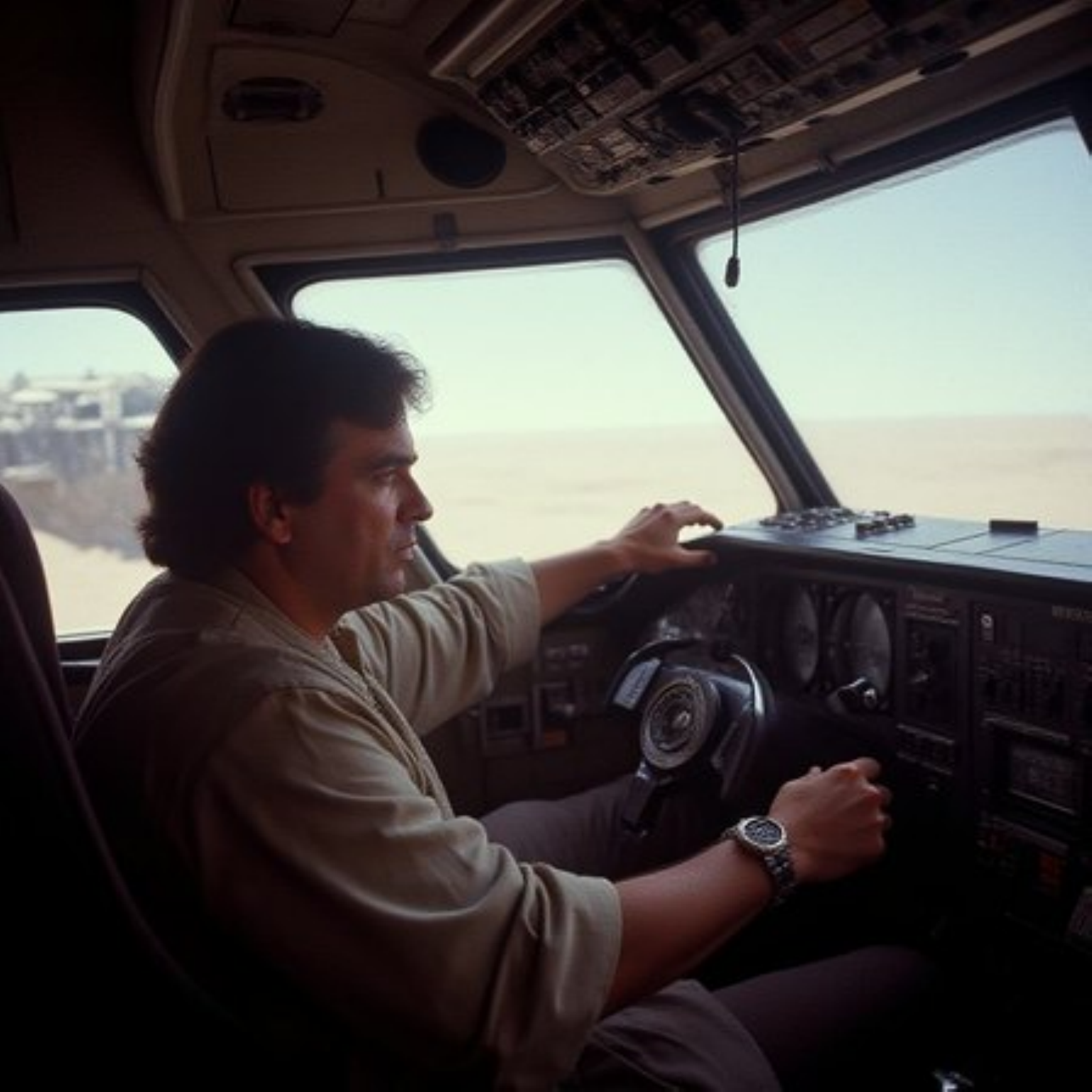}
&
\includegraphics[width=0.133\textwidth]{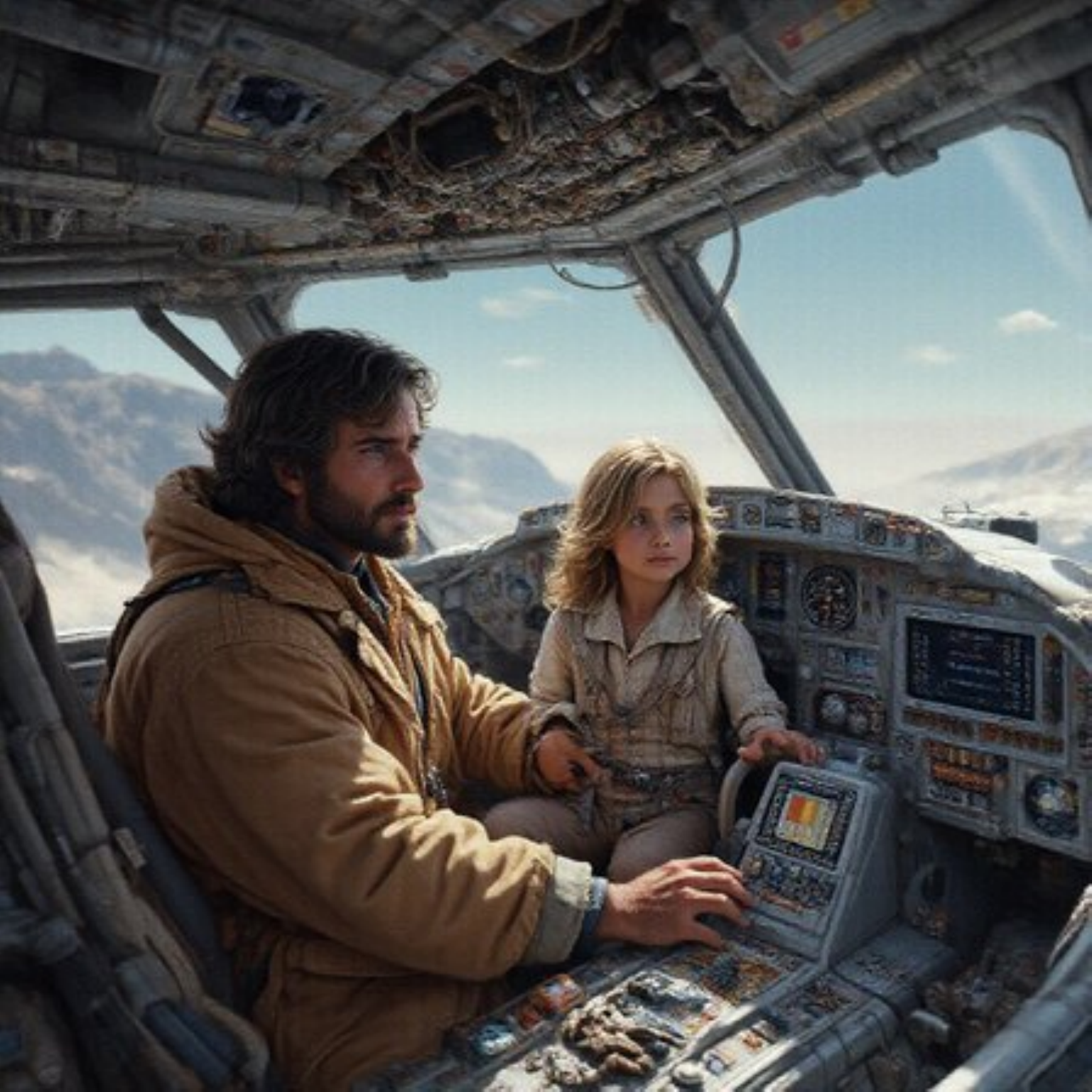}
&
\includegraphics[width=0.133\textwidth]{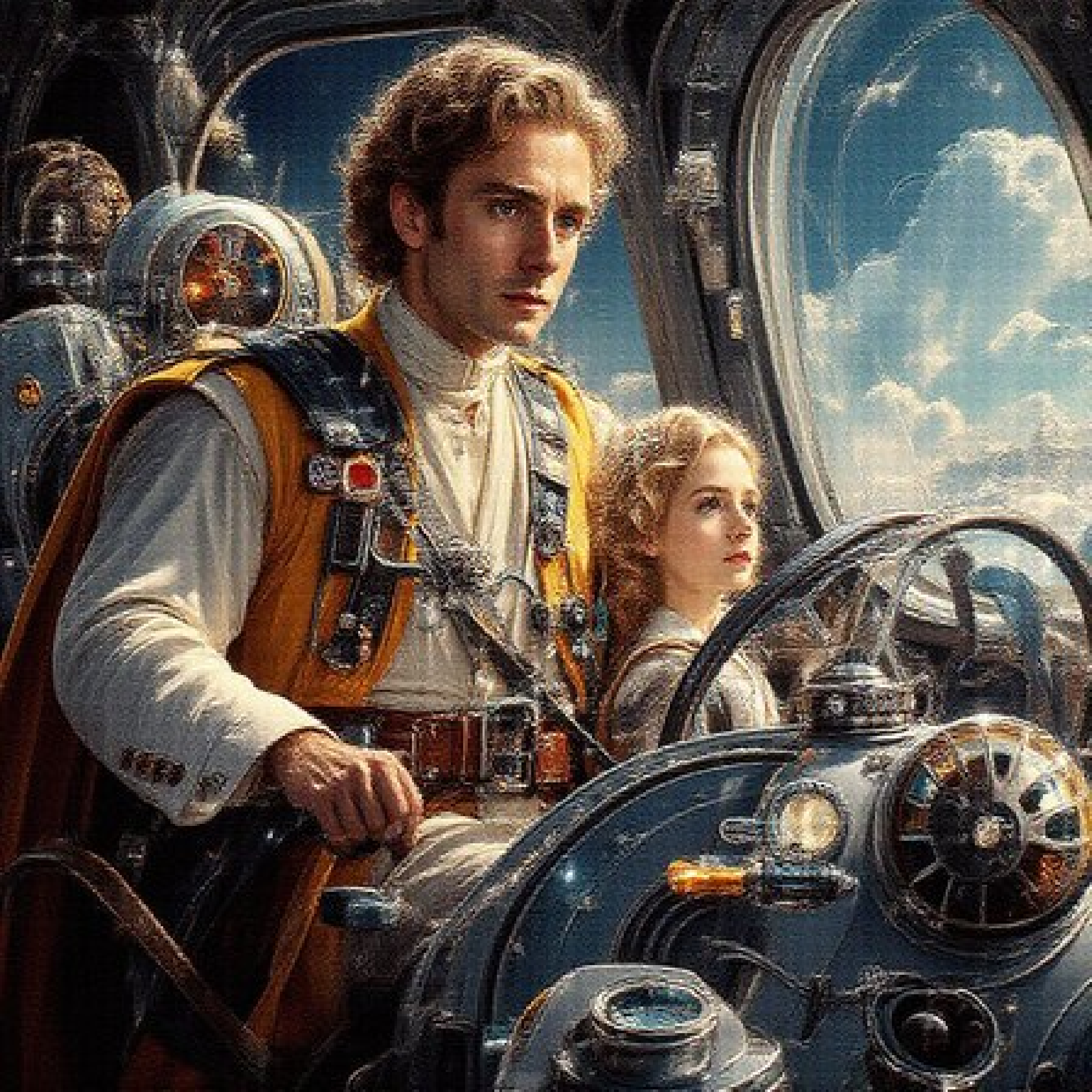}
&
\includegraphics[width=0.133\textwidth]{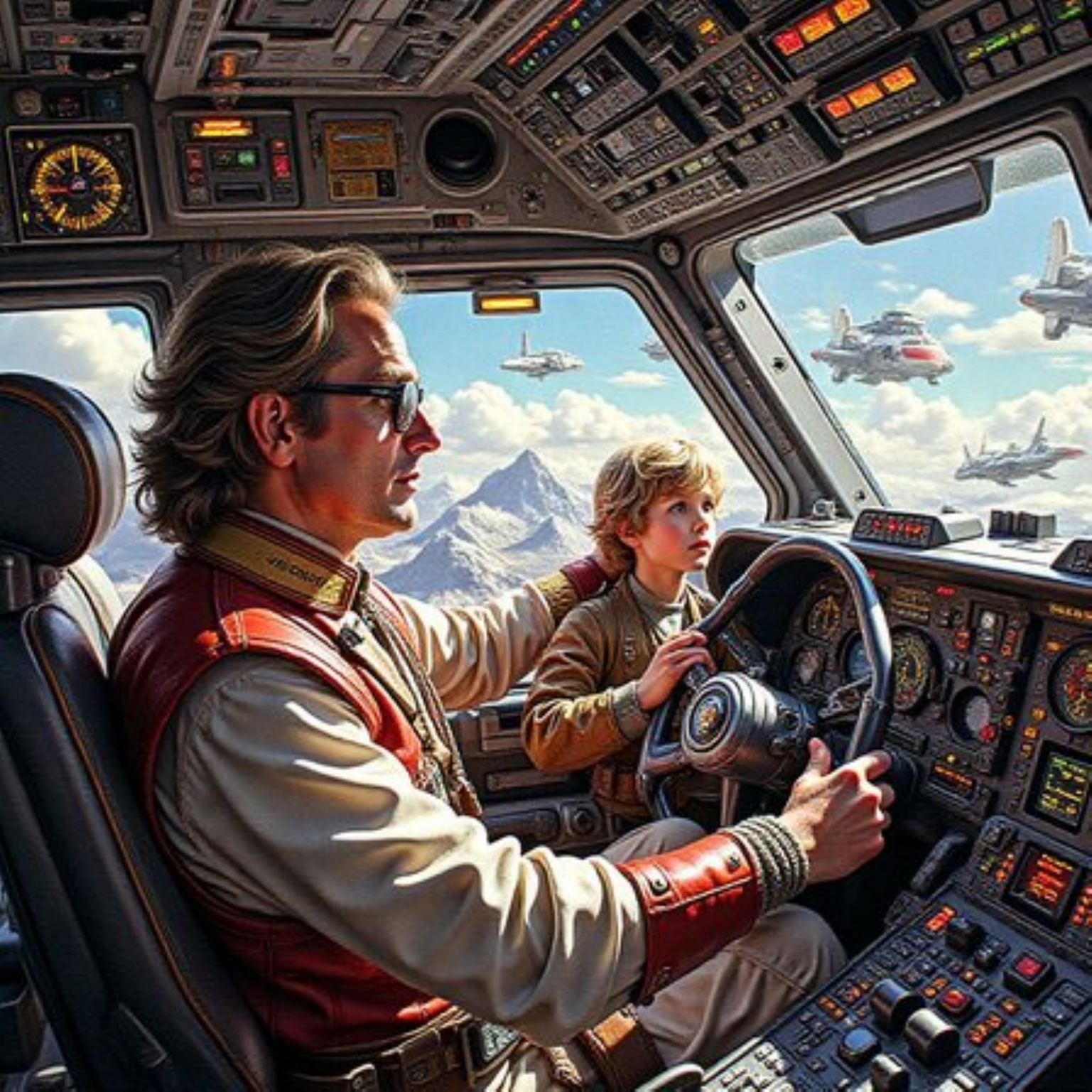}
&
\includegraphics[width=0.133\textwidth]{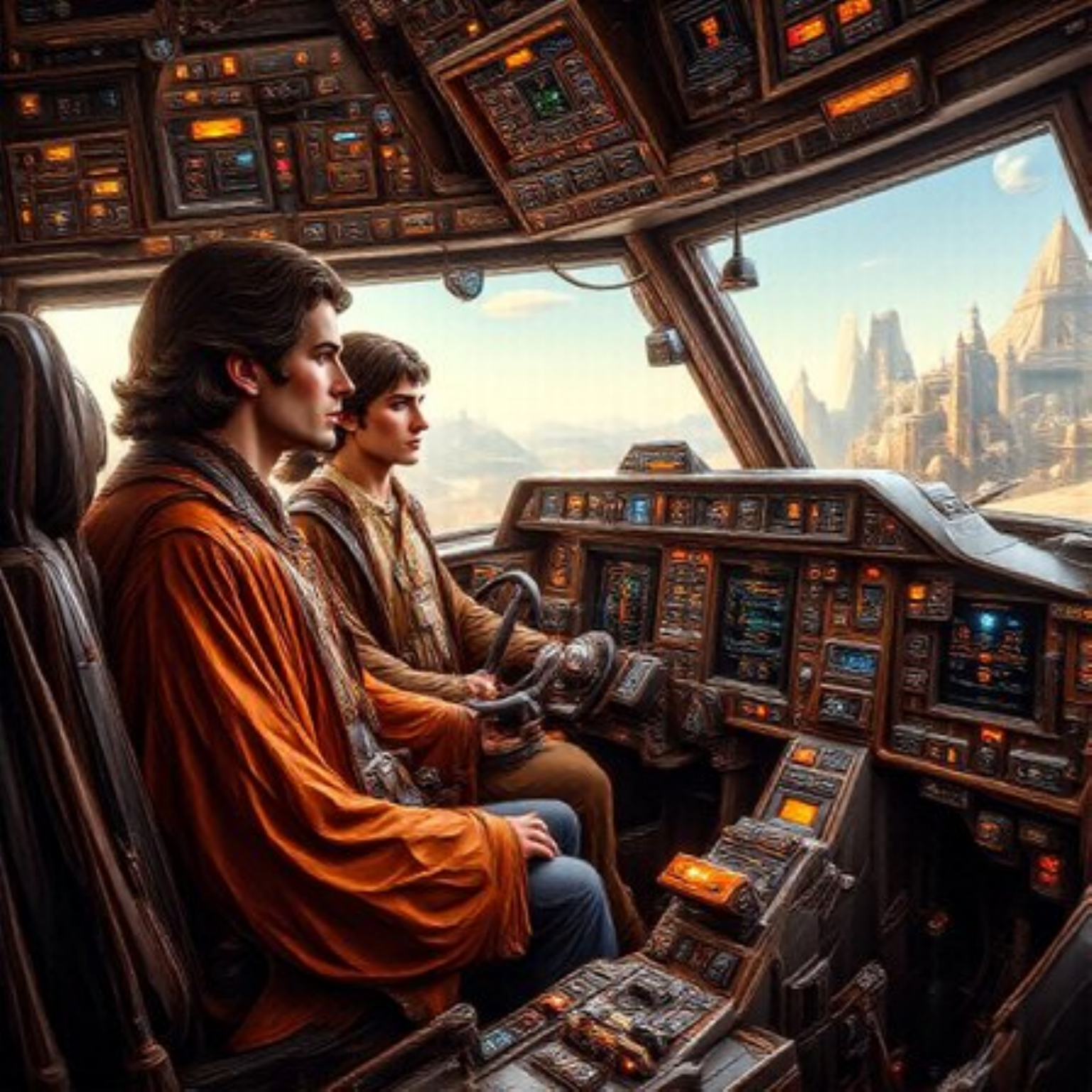}
&
\includegraphics[width=0.133\textwidth]{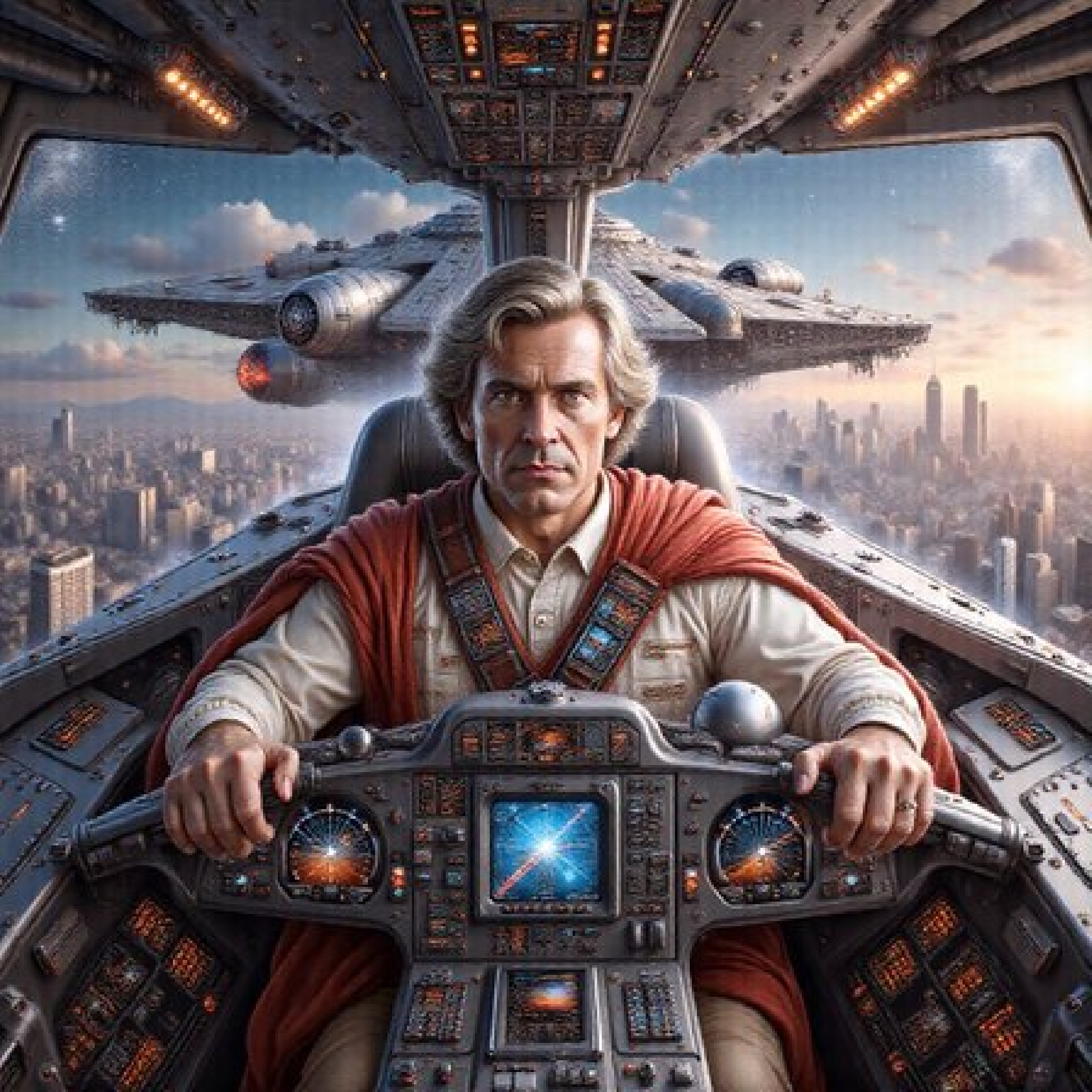}
&
\includegraphics[width=0.133\textwidth]{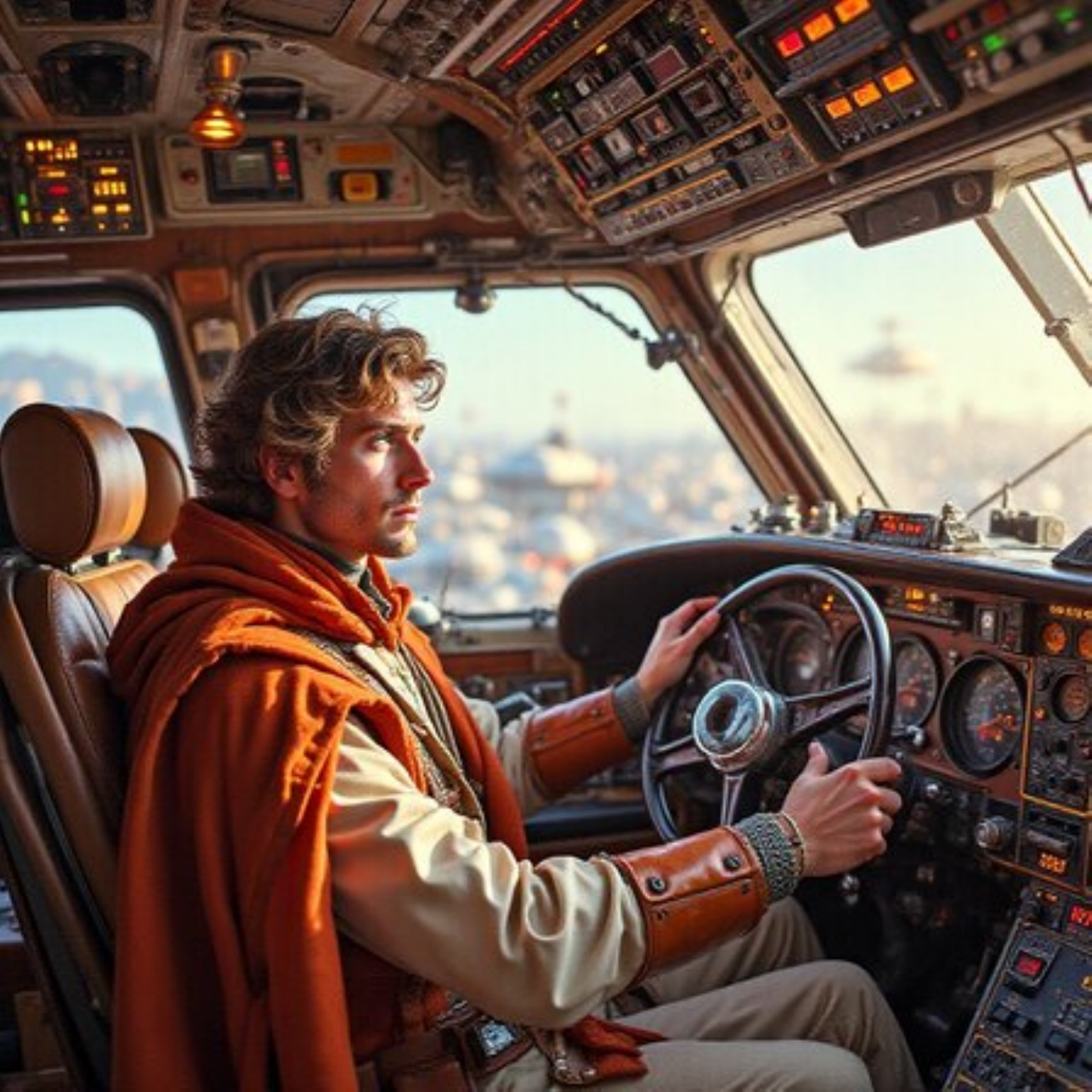} \\[3pt]

\multicolumn{7}{@{}>{\centering\arraybackslash}p{0.94\linewidth}@{}}{
\scriptsize\emph{``A professor flies the Millennium Falcon with Frodo in the cockpit in an iconic scene from the 1977 Star Wars film.''}
} \\[15pt]

\includegraphics[width=0.133\textwidth]{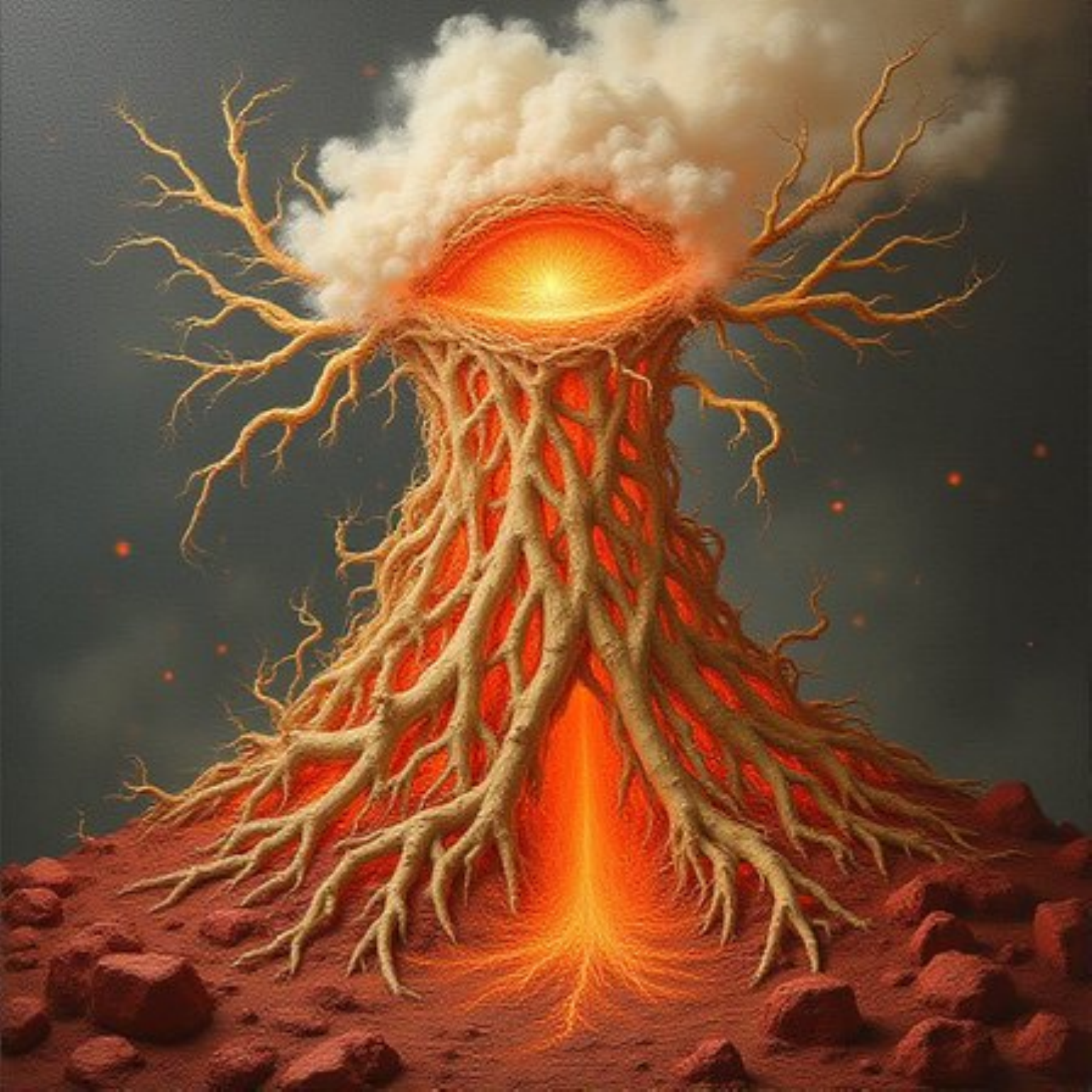}
&
\includegraphics[width=0.133\textwidth]{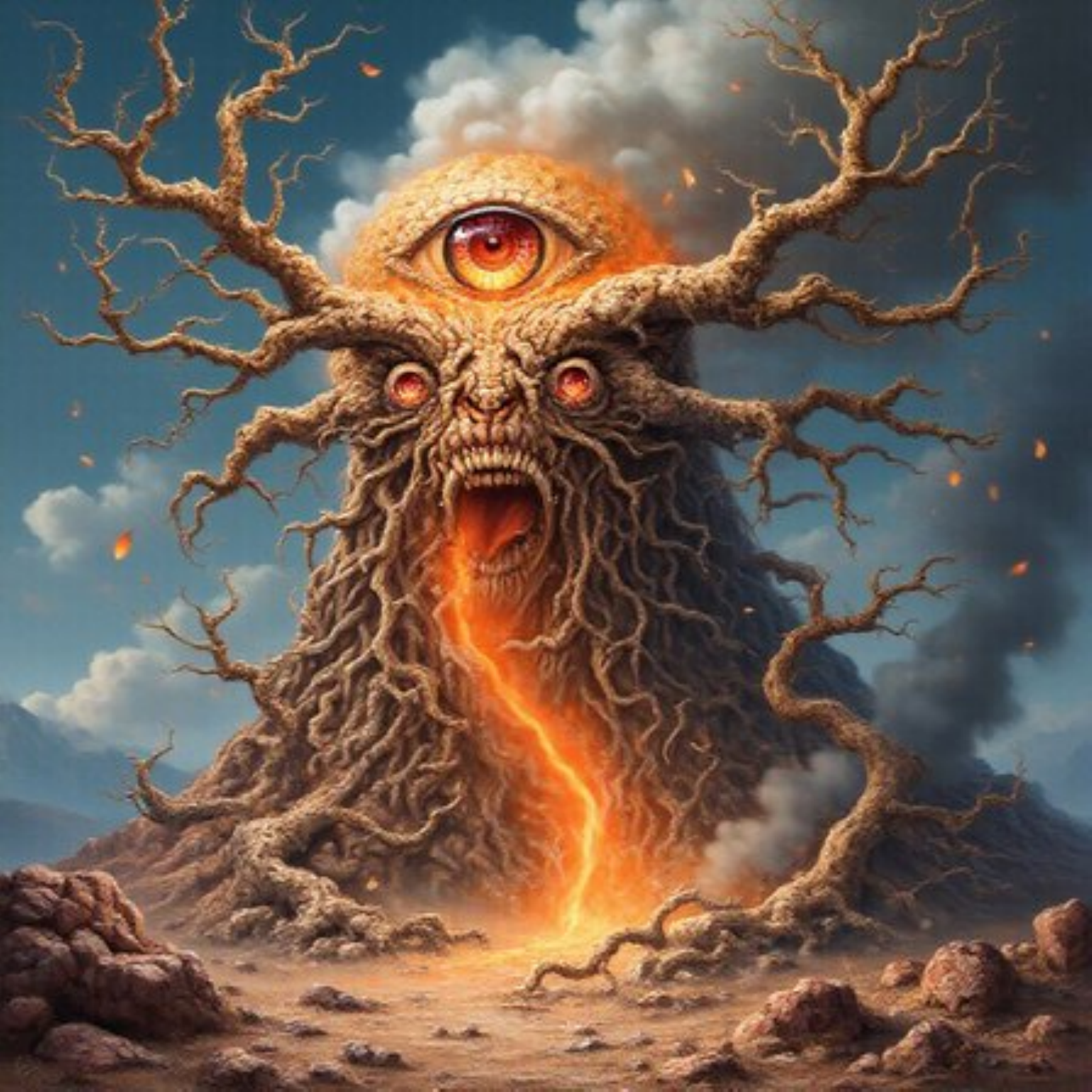}
&
\includegraphics[width=0.133\textwidth]{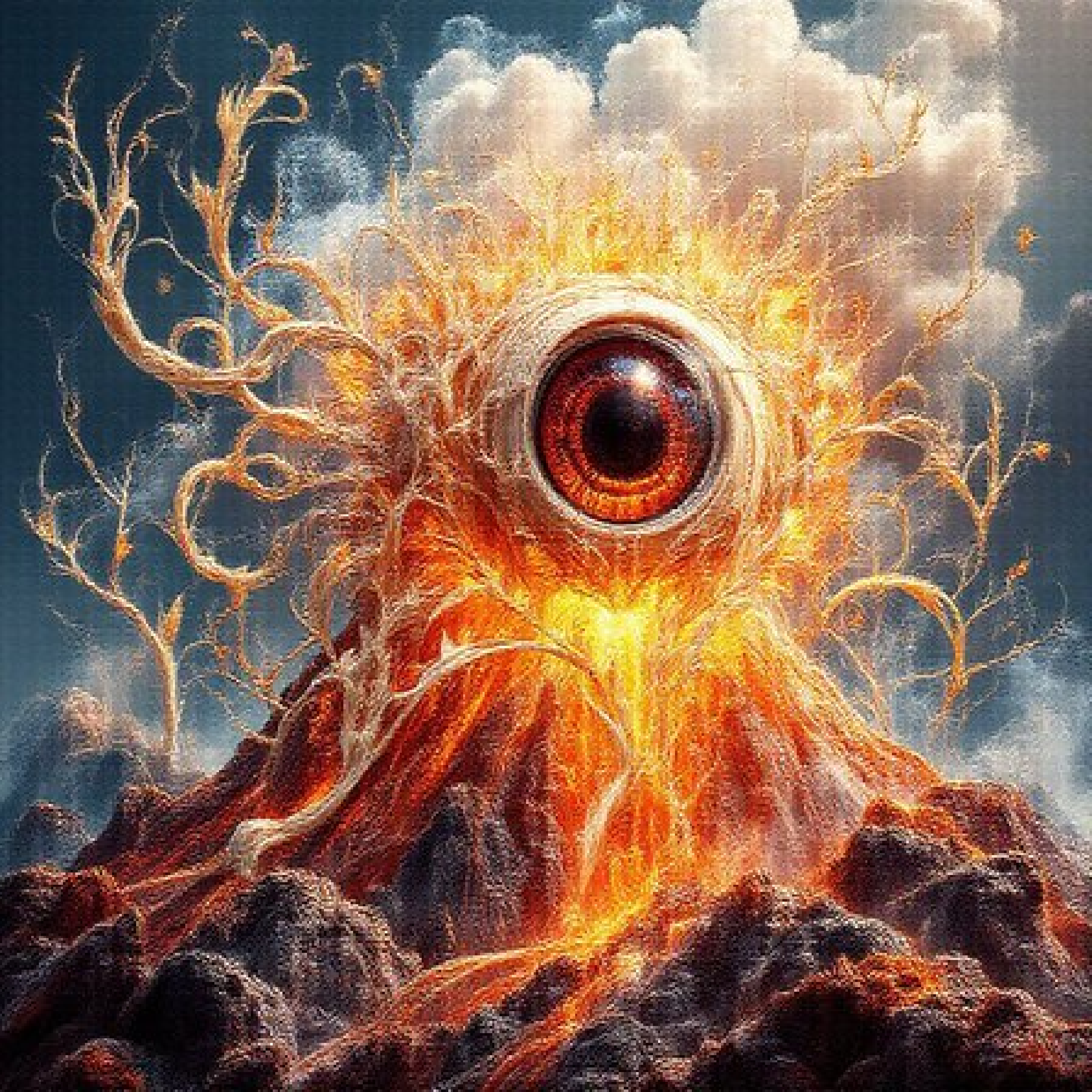}
&
\includegraphics[width=0.133\textwidth]{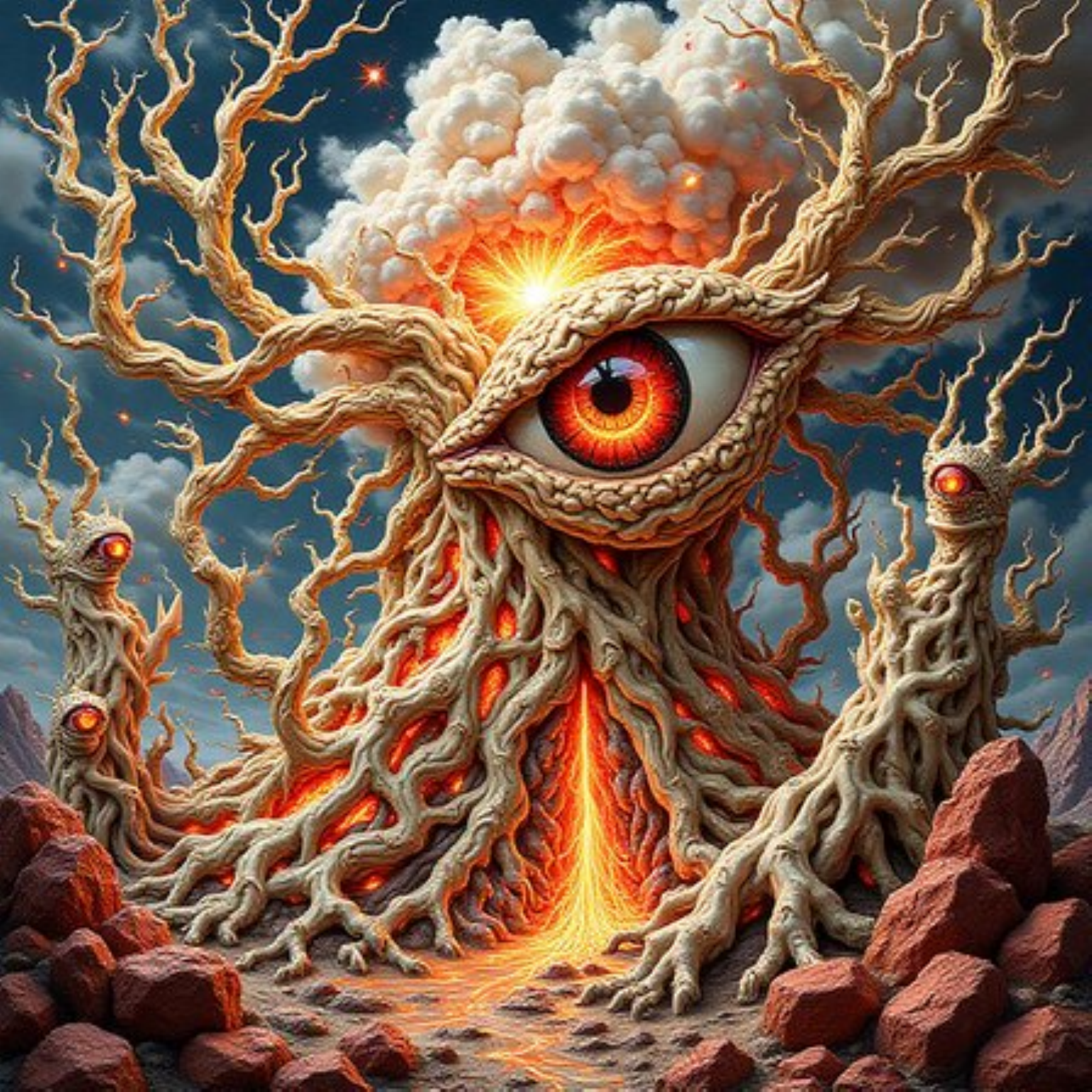}
&
\includegraphics[width=0.133\textwidth]{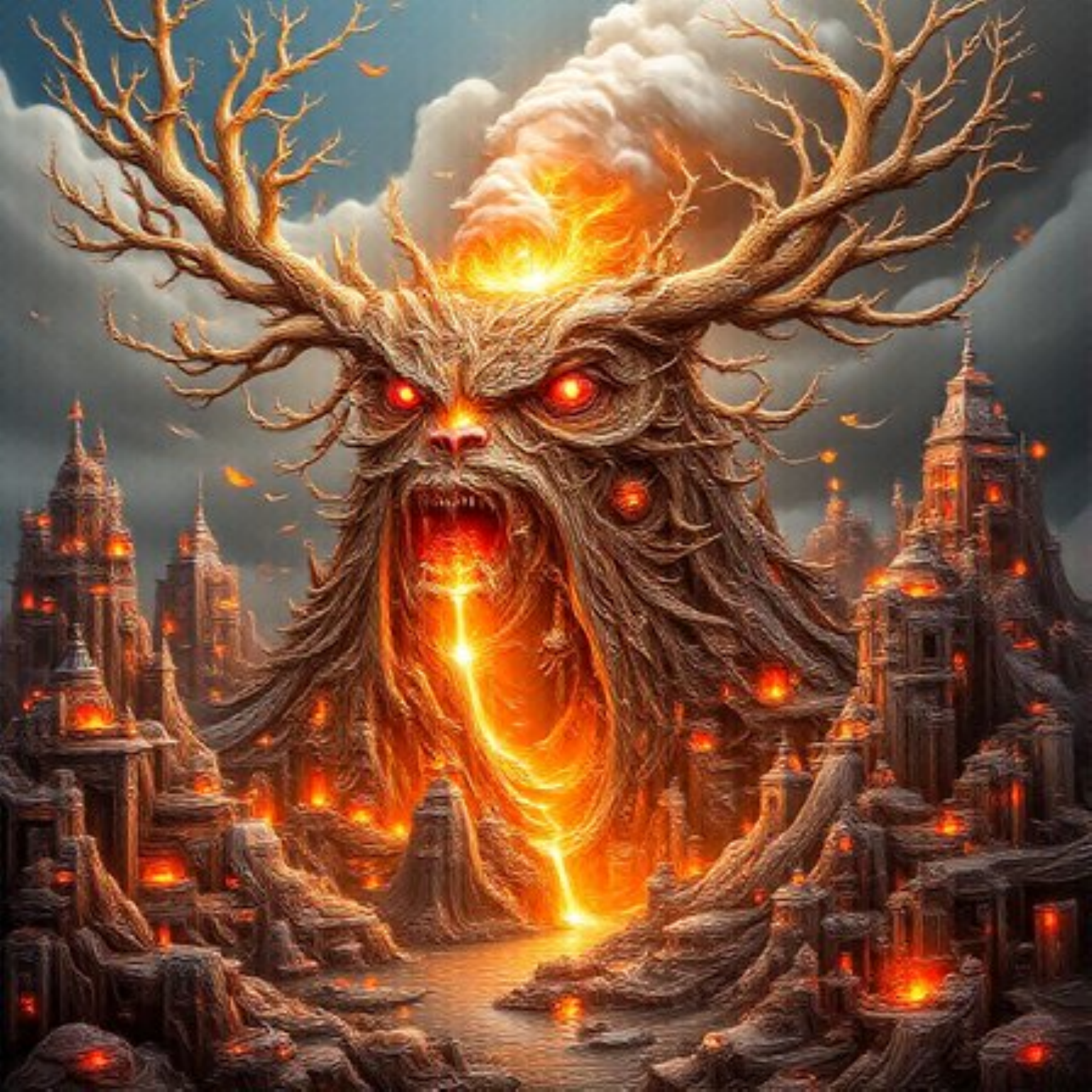}
&
\includegraphics[width=0.133\textwidth]{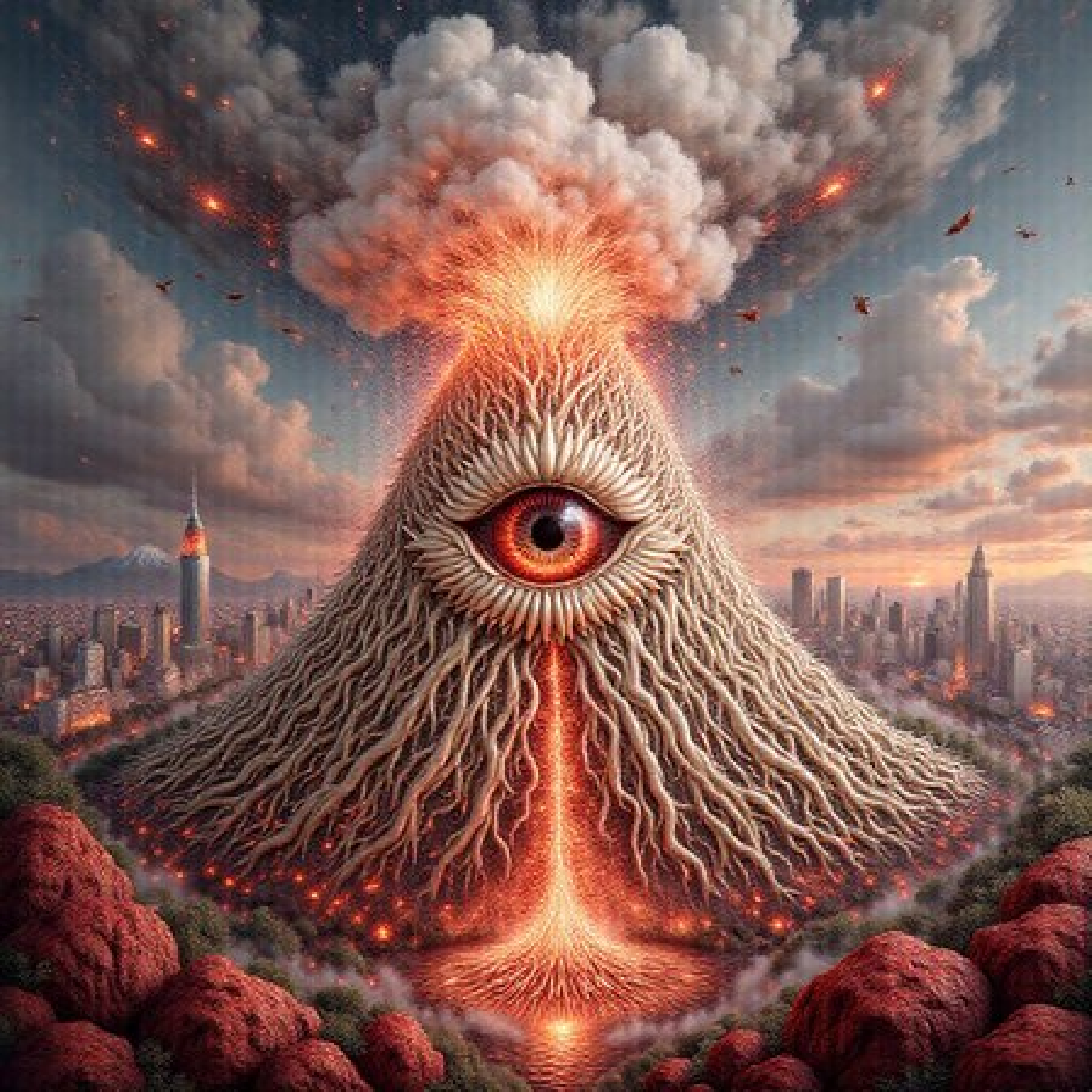}
&
\includegraphics[width=0.133\textwidth]{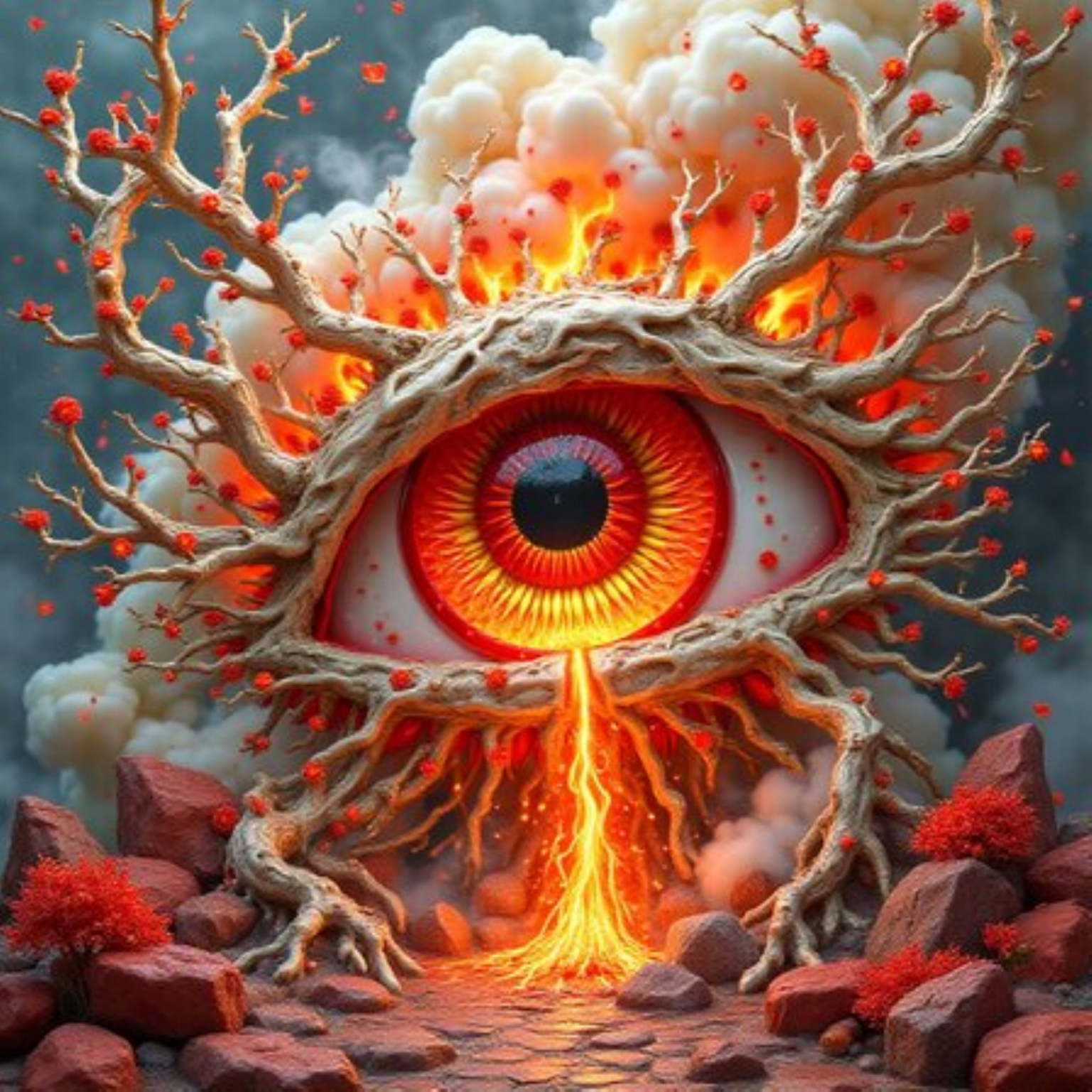} \\[3pt]

\multicolumn{7}{@{}>{\centering\arraybackslash}p{0.94\linewidth}@{}}{
\scriptsize\emph{``An erupting volcano made of ivory vines and crimson rocks spits out smoke in the shape of a demonic eye in Ivan Aïvazovsky's painting.''}
}
\end{tabular}

\caption{Additional qualitative comparisons on shared prompts. $\dagger$ denotes checkpoints released by the original authors.}
\label{fig:other_results4}
\end{figure}